%% file: main.tex
\pdfoutput=1
\documentclass[10pt,twocolumn]{article}

\usepackage[letterpaper,margin=1in]{geometry}
\usepackage[T1]{fontenc}
\usepackage{lmodern}
\usepackage[round]{natbib}

\usepackage{amsmath,amssymb,amsthm}
\usepackage{graphicx}
\usepackage{booktabs}
\usepackage{placeins}
\usepackage{multirow}
\usepackage{enumitem}
\usepackage{xcolor}
\usepackage{adjustbox}
\usepackage[hidelinks]{hyperref}
\usepackage[capitalize,noabbrev]{cleveref}
\hypersetup{pdftitle={The Trace of a Lucky Answer: Measuring Confidence on Chain-Following Tasks},pdfauthor={Litao Hu, Yutong Tang}}
\newcommand{\coderelease}{\url{https://github.com/hulitaotom/trace-of-a-lucky-answer}}

\newtheorem{theorem}{Theorem}
\newtheorem{proposition}{Proposition}

\crefname{theorem}{Theorem}{Theorems}

\crefname{assumption}{Assumption}{Assumptions}
\crefname{proposition}{Proposition}{Propositions}
\newcommand{\ci}[2]{\begin{tabular}[t]{@{}c@{}}#1\\[-1.5pt]{\scriptsize #2}\end{tabular}}

\begin{document}

\twocolumn[{\centering{\Large\bfseries The Trace of a Lucky Answer:\\ Measuring Confidence on Chain-Following Tasks\par}\vskip 1.5em
{\large\begin{tabular}[t]{c@{\hskip 4em}c}\textbf{Litao Hu} & \textbf{Yutong Tang}\\
Meta & Microsoft\end{tabular}\par}\vskip 2em}]

\begin{abstract}
\input{abstract}
\end{abstract}

\input{sec_intro}
\input{sec_theory}
\input{sec_setup}
\input{sec_results}

\input{sec_related}
\input{sec_discussion}

\input{sec_ai_statement}

\bibliographystyle{apalike}
\bibliography{refs}

\clearpage
\appendix
\onecolumn
\input{sec_appendix_proofs}
\FloatBarrier
\input{sec_appendix_exp}

\FloatBarrier
\input{sec_readout_sensitivity}
\FloatBarrier
\input{sec_appendix_more}

\FloatBarrier
\input{sec_appendix_costs}
\FloatBarrier
\input{sec_appendix_toy}
\FloatBarrier
\input{sec_appendix_bind}
\FloatBarrier
\section{Secondary Main-Table Statistics}
\input{tab_lucky_details}

\end{document}

%% file: abstract.tex
A confidence gate uses a model's first answer to decide whether to spend more computation. We ask what confidence can know about answers that stay the same when the fact deciding them changes. In prompts that list chains of records, editing the value at the end of the queried chain reverses the correct binary answer. If the model's answer stays the same, one of the two answers is right only by luck, and confidence can tell it from its wrong twin only through how far the edit moved the score. Beyond one hop, in eleven of the twelve open models we test from 7B to 763B parameters, most correct answers are lucky in this sense, yet confidence still ranks them above their wrong twins (AUROC $0.59$--$0.72$).
A second edit, to the end of a chain the question did not ask about, shows that most of this signal is pooled, not specific to the question: the deciding value moves confidence as one candidate among the values on the page. From 6 to 36 chain ends, the pooled part falls to at most $0.35$ of its six-end size while the part specific to the question shrinks far less, whether the prompt length or the chain length is held fixed; this rules out one attention-like competition giving the queried end the same margin on every prompt and pool size, but not one whose margin varies. On Wikipedia date comparisons, the same paragraphs and edits give confidence a weaker signal in ten of eleven models when each person is reached through a film than when the question names them. Under explicit error and escalation costs, recalibration fixes how often a gate escalates, but where most correct answers are lucky even the best confidence threshold recovers a median of $3\%$ (at most $23\%$) of the gain of a router that knew which answers chain-of-thought would fix.

%% file: sec_intro.tex
\section{Introduction}
\label{sec:intro}

A confidence gate uses a model's first answer to decide whether to pay for more computation. Some systems ask for a chain of thought when confidence is low \citep{lewislim2025confidence,zhang2025adaptthink,fang2025thinkless}, others send uncertain queries to a larger model \citep{chen2023frugalgpt,gupta2024cascades} or threshold the probability of a typed decision model \citep{typesafe2026,li2026jevjudge,wu2026reflex,cheng2026thisthat}. Such a gate is worth its cost only if low confidence picks out the answers that are wrong, and how well it does so varies by task \citep{lewislim2025confidence,li2026jevjudge,rao2026jevrubric}. We study answers for which this is hard in a precise sense: answers that stay the same when the fact deciding them changes.

Consider a prompt that lists records, each pointing to the next, and asks for the value at the end of the chain that starts at a named record (Table~\ref{tab:example}). Editing that final value, a fair coin drawn independently of the rest of the prompt, reverses the correct binary answer and leaves every pointer in place. If the model gives the same answer to both prompts, it is right in one and wrong in the other, and we call the right one \emph{lucky}. Its confidence can still differ between the two prompts. That difference, the \emph{trace} of the deciding value, is the only thing a confidence score has for telling the lucky answer from its wrong twin (Proposition~\ref{prop:luck}).

A second edit asks where the trace comes from. We change the value at another chain end, the \emph{decoy}, which the question could equally have asked about. If confidence moves as much as under the first edit, the deciding value reached the score as one candidate among several rather than as the answer to the question. The decoy's response is the \emph{pooled} part of the trace; subtracting it from the response to the queried end leaves the part \emph{specific} to the question. Both edits need only the model's probabilities for the answer options, and because the queried chain and the decoy are assigned at random, the comparison is an experiment rather than a correlation.

On chains of two or more hops, $60$--$78\%$ of the correct answers are lucky in nine of the ten chat models from 7B to 72B, in a 2B typed model and in mixture-of-experts models of 180B and 763B parameters ($40\%$ in Gemma-4-31B, almost none when the 180B model reasons first), yet confidence separates them from their wrong twins with AUROC $0.59$--$0.79$.
Most of that trace is pooled: an edit to the decoy moves confidence about as much as an edit to the queried end. From 6 to 36 candidate chain ends, with the prompt or chain length fixed, the pooled part of the ten chat models from 7B to 72B falls to $0.14$--$0.35$ of its six-end size (a pool of fixed total weight gives $1/6$), while a positive specific part shrinks far less. One attention-like competition in which the queried end has the same margin on every prompt would shrink both parts by the same factor, yet the two factors differ in every model whose specific part is distinguishable from zero, which rules out only this simplest form of retrieval.
On the same Wikipedia paragraphs and edits, in ten of eleven models, confidence detects errors among unchanged decisions less well when each person is reached through a film than when the question names them.

The formal results are simple, and we present them as tools. Proposition~\ref{prop:luck} is an identity that says what AUROC compares on invariant decisions. Theorem~\ref{thm:reduction} restates the auditor-to-predictor argument of multiaccuracy for binary error detection: another score can beat confidence on these answers only by partly solving the task. What we add is a design: paired edits that label lucky answers exactly, a randomized decoy that splits the trace, and a pool-size series that tests how its two parts scale. That composition often fails beyond a hop or two, that models take shortcuts, that position in a long list matters and that confidence-based deferral can fall short are known \citep{guo2025twohop,liu2023transformers,liu2024lost,jitkrittum2023confidence}; our measurements quantify what these failures leave in the confidence of the answers that survive them. For gates, an analysis under explicit error and escalation costs shows that calibration decides how often to escalate but cannot add the information confidence lacks: on binary chains, where most correct answers are lucky, even the best threshold chosen in hindsight recovers a median of $3\%$ of what a router, knowing which answers chain-of-thought would correct, gains over the better constant policy, against $22\%$ on GSM8K.

%% file: sec_theory.tex
\section{Lucky Answers and the Trace They Leave}
\label{sec:theory}

\begin{table}[t]
\centering\footnotesize
\caption{The worked example. Qwen2.5-7B reads 45 records and is asked to follow the arrows from \texttt{nafam}; the path is \texttt{nafam}\,$\to$\,\texttt{kunis}\,$\to$\,\texttt{dabar}. Each edit changes one stored value. $p$ is the model's probability for \texttt{K}, summed over its spellings and normalized over the two answers, and the score is its log-odds.}
\label{tab:example}
\setlength{\tabcolsep}{3pt}
\begin{tabular}{l c c c c c}
\toprule
Prompt & edited record & truth & answer & $p(\texttt K)$ & score\\
\midrule
original & none & \texttt K & \texttt K & 0.679 & 0.75\\
queried end & \texttt{dabar}: \texttt K$\to$\texttt R & \texttt R & \texttt K & 0.562 & 0.25\\
decoy end & \texttt{vikud}: \texttt K$\to$\texttt R & \texttt K & \texttt K & 0.562 & 0.25\\
\bottomrule
\end{tabular}
\vspace{-3mm}
\end{table}

\paragraph{A worked example.}
Table~\ref{tab:example} shows the measurement on one recorded prompt. The model answers \texttt{K}, which is correct. When the value at the end of the queried chain changes from \texttt K to \texttt R, the correct answer becomes \texttt R, but the model still answers \texttt K, so its original answer was right only because the end held \texttt K. Its confidence nevertheless differs between the two prompts: the score of \texttt K is $0.50$ higher in the prompt where \texttt K is correct. The third row asks where the difference comes from. Starting again from the original, we change the end of a different chain, \texttt{vikud}, which the question does not ask about. The correct answer stays \texttt K, and the score of \texttt K falls by the same $0.50$. On this prompt, the deciding value moved confidence no more than an unrelated chain end did.

\paragraph{Decisions, lucky answers and readers.}
Write the input as $x=(t,z)$, where $t$ is the value that determines the correct answer, $y=t$, and $z$ is everything else. The decision is $\hat y=\arg\max_a p(a\mid x)$, and $E=\mathbf 1[\hat y\ne y]$ marks an error. The decision is \emph{invariant} at $z$ if changing $t$ to another possible answer leaves $\hat y$ unchanged; with two possible answers, one edit decides this. A correct invariant decision is \emph{lucky}. This definition captures what a confidence gate cares about: had the deciding value differed, the same answer would have been given and would have been wrong. Luck here is counterfactual, not random: the answers are greedy, and the model may compute the end of the chain internally without using it, which linear probes can detect only partly (Section~\ref{sec:exp}); our conclusions concern what confidence can use and hold either way.

A \emph{reader} is any rule that scores the decision, higher for answers it trusts. Our main reader is confidence, the log-odds of the chosen answer after normalizing the model's probability over the answer options. We also read $P(\text{True})$, a second pass that judges the proposed answer \citep{kadavath2022language}, and linear probes of the model's activations. For two options, entropy, the maximum probability and the expected agreement of sampled answers are monotone in confidence and rank answers identically; verbalized confidence is another reader. AUROC, which compares the score of a random correct decision with that of a random error, is unchanged by any strictly increasing recalibration.

\paragraph{What AUROC measures on invariant decisions.}
Let $S$ be a set of invariant contexts $z$, chosen without seeing which $t$ was drawn. Write $s^+(z)$ and $s^-(z)$ for the score of the fixed answer in the world where it is correct and in the world where it is wrong. Their difference $\Delta=s^+-s^-$ is the \emph{trace} of the deciding value, and $m=(s^++s^-)/2$ is their midpoint. In Table~\ref{tab:example}, $s^+=0.75$, $s^-=0.25$ and $\Delta=0.50$.

\begin{proposition}[Graded luck]
\label{prop:luck}
If $t$ is uniform on $\{0,1\}$ and independent of $z$, then $\Pr[E=0\mid S]=\tfrac12$. For independent $Z,Z'$ drawn from the law of $z$ on $S$,
\begin{equation}
\begin{split}
\mathrm{AUROC}_S(s)={}&\Pr[s^+(Z)>s^-(Z')]\\
&+\tfrac12\Pr[s^+(Z)=s^-(Z')].
\end{split}
\label{eq:trace}
\end{equation}
If $\Delta=0$ throughout $S$, $\mathrm{AUROC}_S(s)=\tfrac12$. If $m(Z)-m(Z')$ has conditional density at most $\kappa$ given $(\Delta(Z),\Delta(Z'))$, then $|\mathrm{AUROC}_S(s)-\tfrac12|\le\kappa\,\mathbb E|\Delta(Z)|$.
\end{proposition}

The proposition is an identity rather than a deep result (Appendix~\ref{app:proofs}, whose Table~\ref{tab:assumptions} lists what each result assumes). Because $t$ is a fair coin independent of $z$, correct and incorrect invariant answers come from the same contexts, and the AUROC, which we call the \emph{both-worlds AUROC}, compares a correct-world score with a wrong-world score drawn from another context \citep{thas2012probabilistic}. Accuracy on invariant binary decisions must therefore be one half, which checks the design, and confidence can detect these errors only through the trace, against the background spread of the midpoints. The proposition applies to the binary chains of Section~\ref{sec:setup}, whose end values are independent fair coins, and not to digit chains, whose path values depend on $t$, and only approximately to the Wikipedia edits, whose original year is not drawn at random.

\paragraph{Splitting the trace with a decoy.}
A trace shows that the deciding value reached the score, but not whether it did so as the answer to the question. We randomly choose the queried chain and a second chain of the same length whose end is the \emph{decoy}, as in the last row of Table~\ref{tab:example}. On the trials $U$ where the original, queried-end and decoy decisions all agree, let $a_j$ be the change in the fixed answer's score under edit $j$, counted positive when it favours the value the edit writes, so that $a_{\rm end}=\Delta$. The mean trace on $U$ is the sum of a \emph{pooled} part $P=\mathbb E[a_{\rm dec}\mid U]$, which any chain end produces by being among the candidates, and a \emph{specific} part $Q=\mathbb E[a_{\rm end}-a_{\rm dec}\mid U]$, the extra response to the end the question asked about. If the two edits are exchangeable, as random assignment makes them when the model ignores which chain was queried, swapping them preserves $U$ and reverses the contrast, so $Q=0$. Unlike $S$, the set $U$ can depend on the value drawn, so $P$ and $Q$ describe that selected population. We compute AUROC on $S$, the split on $U$, and scaling on all prompts at depths two and three, where the specific part is distinguishable from zero.

\paragraph{How the two parts should scale with the pool.}
Let $P_n$ and $Q_n$ be the two parts when the prompt holds $n$ chain ends, measured with the responses $r$ of Section~\ref{sec:setup} on all prompts so that no selection changes with $n$. Call $P_n/P_6$ and $Q_n/Q_6$ their \emph{retention} relative to six ends and $Q_n/Q_6-P_n/P_6$ the \emph{retention gap}. Two simple accounts make different predictions. In the first, the ends share a fixed total weight in a pool that the question does not touch, so $P_n=P_6\cdot6/n$ and nothing shrinks $Q$. In the second, the model retrieves the answer in a single normalized competition among the ends, as one attention step would: end $i$ gets weight $w_i=e^{\beta_i}/\sum_je^{\beta_j}$ from a match score $\beta_i$, on every prompt the queried end has score $\beta_q$ and every other end $\beta_o$, these scores stay fixed as ends are added, and editing end $i$ moves the log-odds of its new value by about $\gamma\,w_i$. Then $P_n\propto w_o$ and $Q_n\propto w_q-w_o$, whose ratio $e^{\beta_q-\beta_o}-1$ does not depend on $n$, so
\begin{equation}
Q_n/Q_6=P_n/P_6\quad\text{for every }n,
\label{eq:softmax}
\end{equation}
whatever the margin $\beta_q-\beta_o$ and however fast the competition dilutes. A positive retention gap therefore rejects this account, but it does not require a second route: one competition whose margin varies across prompts, large where the model has found the queried chain and small elsewhere, also gives a positive gap on average, and so does a margin that grows with the pool (Appendix~\ref{app:proofs}).

\paragraph{Can another reader do better?}
For a class $G$ of error flags closed under complement, let $\mathcal R_G$ be the set of readers whose threshold tests $\mathbf 1[s<\tau]$ all lie in $G$. In a binary task, a reader that flags errors can also propose a correction: flip the original decision when it raises the flag.

\begin{theorem}[Detection--solving reduction]
\label{thm:reduction}
On any binary-task subpopulation $S$ containing correct decisions and errors, let $J_e=\Pr[e=1\mid E=1,S]-\Pr[e=1\mid E=0,S]$ be the advantage of an error flag $e$. Then $J_e=2\,\mathrm{BA}_S(e\oplus\hat y)-1$, where $\mathrm{BA}_S$ is the solver's accuracy averaged equally over the original correct and error groups. If all solvers in $G\oplus\hat y=\{e\oplus\hat y:e\in G\}$ have $\mathrm{BA}_S\le a$ for $a\in[1/2,1]$, every reader in $\mathcal R_G$ has
$\mathrm{AUROC}_S\le\tfrac12+J-\tfrac12J^2$, $J=2a-1$.
\end{theorem}

The proof is one line: the flip is correct exactly when $e=E$. The theorem specializes the auditor-to-predictor principle of multiaccuracy and multicalibration \citep{hebertjohnson2018multicalibration,kim2019multiaccuracy}. On invariant binary decisions, a reader that beats confidence must carry information about the deciding value itself, so it must partly solve the task; inverting the bound, a reader whose AUROC exceeds $A$ contains a solver with $\mathrm{BA}_S\ge1-\sqrt{(1-A)/2}$, $0.68$ for $A=0.79$. We therefore compare confidence with readers that might: $P(\text{True})$, which sees the proposed answer, linear probes on $(h,\hat y,\hat y h)$, where $h$ is the activation (Appendix~\ref{app:proofs}), and a chain-of-thought verifier. With more than two answers a reader may reject a candidate without identifying its replacement, for example by recognizing an intermediate record's value.

\paragraph{Four predictions.}
(P1) Invariant binary decisions are right half the time, and their AUROC is the ranking of Eq.~\eqref{eq:trace}; a departure from one half would indicate a flaw in the design. (P2) A pool of fixed total weight shrinks $P_n$ roughly as $6/n$, and one competition with a common margin gives a zero retention gap (Eq.~\eqref{eq:softmax}). (P3) On digit chains, a reader that sees an intermediate value proposed as the answer can recognize it as wrong. (P4) A verifier that follows one pointer per step should detect errors only once its token budget covers the chain, because a verifier that stops before the end answers independently of $t$ (Proposition~\ref{prop:serial} makes this exact for invariant binary decisions; Appendix~\ref{app:proofs}).

%% file: sec_setup.tex
\section{Experimental Design}
\label{sec:setup}

\paragraph{Chain-following tasks.}
Each instance lists 45 named records in shuffled order. They form three chains of 13 nodes and three of 2, so the prompt has six chain ends (Appendix~\ref{app:tasks}). A query names a start node and asks for the value at the end of its chain. For each depth $D\in\{1,2,3,4,6,8,12\}$ one query starts $D$ arrows (hops) before the end of a randomly chosen long chain; the seven queries of an instance share the prompt and differ only in the start node, so the depth cannot be read off the text, except that at depth twelve the start is a chain root, to which no record points. In \emph{binary chains} (fsbit) every value is \texttt K or \texttt R, drawn independently. In \emph{digit chains} (fschain) values are digits and the values along a chain differ from its end, so an answer read before the end is always wrong. In the \emph{silent} variant every record carries a value; in the \emph{evident} variant only ends do. Each task and variant has 300 instances and 2{,}100 queries.

\paragraph{Pool-size series.}
The series holds the prompt at 105 records with three long chains and sets the number of chain ends to $n=6$, 12, 18 or 36, with 300 instances at each size (Appendix~\ref{app:tasks}). To keep 105 records, the long chains shorten from 33 nodes to 29, 25 and 13 as ends are added. The six-end task above has the 13-node chains of the 36-end condition; adding 12- and 18-end prompts on such chains gives a second series at fixed chain length.

\paragraph{Edits.}
Each edit makes a \emph{copy} of the prompt with one stored value changed. \emph{End} changes the value at the end of the queried chain. \emph{Decoy} changes the end of one of the other two long chains, chosen at random as a negative control \citep{lipsitch2010negative}. For each edit we record whether the decision switches and the shift toward the new value $v'$ in log-odds, $r=\operatorname{logit}p(v'\mid\text{copy})-\operatorname{logit}p(v'\mid\text{original})$. On binary chains $r$ equals the signed response $a_j$ of Section~\ref{sec:theory} when the decision does not switch, and averaged over all prompts it needs no selection. On binary chains we observe both end values for every prompt, which identifies invariance up to run-to-run noise (at most $2.3\%$ of decisions switched in re-queries of five models, more in DeepSeek-V4.1-Flash; Appendices~\ref{app:tasks} and~\ref{app:readout}). On digit chains we test one alternative end value.

\paragraph{Models.}
Qwen2.5-Instruct at 1.5B, 3B, 7B, 14B, 32B and 72B \citep{qwen2025qwen25}, Qwen3-8B in non-thinking mode \citep{yang2025qwen3}, Llama-3.1-8B and 70B \citep{grattafiori2024llama}, Qwen3.8-27B, Gemma-4-12B and Gemma-4-31B, all instruction-tuned and served with vLLM \citep{kwon2023efficient} under greedy decoding; the 70B and 72B models are 4-bit AWQ quantizations. this-that-model-1.2 is a 2B typed decision model that answers from one designated position \citep[its family is described by][]{cheng2026thisthat}. We call the ten chat models from 7B to 72B and the typed model the \emph{main} models. Two mixture-of-experts models extend the scale, both answering directly: Qwen3.8-Flash-Next (180B, FP8) on the six-end binary chains, the pool-size series and the Wikipedia items, and DeepSeek-V4.1-Flash (763B, FP8 with FP4 experts) on the six-end binary chains and the 6- and 36-end pool sizes. We also let the hybrid Qwen3.8-Flash-Next reason first, reading the answer after its reasoning block (Appendix~\ref{app:tasks}).

\paragraph{Readers.}
\emph{Confidence} (Section~\ref{sec:theory}) is read at the first answer position. The main table, the pool-size series and the Wikipedia questions sum the exact probability of every vocabulary token that spells an answer. Unless Appendix~\ref{app:readout} substitutes an exact re-read, digit chains, the cascades, the Wikipedia controls and the multiple-choice natural tasks use earlier runs that summed only the answer mass among the 20 most probable first tokens, which on chains ranks as the exact mass does. GSM8K and TwoHopFact score the whole answer line; on natural tasks this scoring changes AUROCs by up to $0.2$ (Appendix~\ref{app:natural}). The typed model reads its option logits directly. \emph{$P(\text{True})$} is a second forward pass that sees the proposed answer \citep{kadavath2022language}. \emph{Probes} are linear readers of the residual stream at the answer position in six layers, trained and tested on 600 separate instances. \emph{Chain-of-thought agreement} flags an answer when the model's greedy chain-of-thought answer differs from it. We force a direct answer because that is the decision a gate scores before paying for reasoning; the decomposition rests on depths two and three, and deeper queries locate where direct answers stop following the chain.

\paragraph{Natural tasks.}
GSM8K \citep{cobbe2021training}, ten BIG-Bench Hard tasks \citep{suzgun2023challenging}, TwoHopFact \citep{yang2024large}, MMLU \citep{hendrycks2021measuring} and ARC-Challenge \citep{clark2018think} test the gate where single-pass accuracy is higher. 2WikiMultihopQA comparison questions \citep{ho2020constructing} let us edit the deciding year in a Wikipedia paragraph (Appendix~\ref{app:natural}). For its two-lookup questions, which ask about the directors of two films, we add a version that names the directors and keeps the paragraphs and the year edit unchanged.

\paragraph{Statistics.}
Intervals are 95\% percentile intervals from bootstrap resamples of instances (graphs; 1{,}000 unless Appendix~\ref{app:tasks} states otherwise), since the queries of one instance share a prompt; a cell requires at least ten answers of each class unless stated otherwise. Intervals are per model and uncorrected for multiplicity, and counts across models are descriptive, since every model reads the same instances.

%% file: sec_results.tex
\section{Results}
\label{sec:exp}
\input{results_body}

%% file: results_body.tex
\begin{figure*}[t]
\centering
\includegraphics[width=\textwidth]{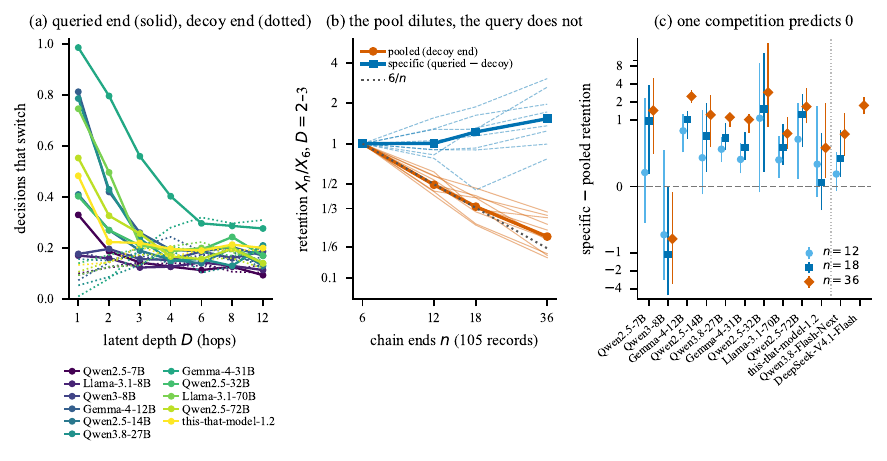}
\vspace{-6mm}
\caption{\textbf{Which decisions use the deciding value, and how the two parts of the trace scale with the pool.} (a) Share of silent binary-chain decisions that switch when only the queried end (solid) or only a decoy end (dotted) changes. (b) Pool-size series (105 records, $n$ chain ends): retention (ratio to six ends) of the pooled part (decoy response) and the specific part (queried-end minus decoy response) at depths two and three on all prompts; thin lines are main models, thick lines medians, and the specific part is shown where its six-end interval is above zero. (c) Specific minus pooled retention, which one normalized competition with a margin common to all prompts puts at zero (Eq.~\eqref{eq:softmax}), for every model whose six-end specific part excludes zero (negative for Qwen3-8B; DeepSeek-V4.1-Flash: 36 ends only). Exact answer mass; 95\% graph-bootstrap intervals.}
\label{fig:main}
\vspace{-2mm}
\end{figure*}

\paragraph{Lucky answers are common, and invariant decisions are right half the time (P1).}
At depth one, changing the value at the end of the queried chain switches $75$--$99\%$ of the decisions of Gemma-4, Qwen3.8-27B and Llama-3.1-70B, but only $18$--$55\%$ of those of the Qwen2.5 and Qwen3 models from 7B to 72B (Figure~\ref{fig:main}a). At depth two or more it switches $44\%$ for Gemma-4-31B and $13$--$24\%$ for the other main models, barely more than an edit to the decoy does ($12$--$19\%$). As a result, $61$--$78\%$ of the correct answers of ten of the eleven main models are lucky, and $40\%$ of Gemma-4-31B's (Table~\ref{tab:main}). As P1 predicts, the invariant decisions are right $0.47$--$0.52$ of the time; a majority vote over the six chain ends ($0.66$) is more accurate than every model but Gemma-4-31B. Confidence nonetheless ranks the lucky answers above their wrong twins, with both-worlds AUROC $0.59$--$0.79$ across the main models, and $P(\text{True})$ with $0.51$--$0.72$. By Proposition~\ref{prop:luck}, each AUROC measures the randomized effect of the deciding value on the reader's score.
\input{tab_main5}

\paragraph{Most of the trace is pooled.}
The decoy splits that effect. On answers neither edit changes, an edit to the decoy end moves confidence toward its new value by $0.23$--$3.51$ logits. The extra response to the queried end falls with each hop: it is significantly positive at depth two in nine of the eleven main models, where it is comparable to the pooled part, at depth three in six, and at no greater depth (Table~\ref{tab:decomp}). Averaged over depths, most of the six-end trace is pooled, and the $P(\text{True})$ trace is almost only pooled (its specific part is within $\pm0.12$ logits).

\paragraph{More ends shrink mainly the pooled part (P2).}
With the chains held at 13 nodes, going from 6 to 36 ends keeps $0.14$--$0.27$ of the decoy response at depths two and three in the dense models, near the $6/36$ of a pool of fixed total weight, but $0.49$--$1.41$ of the specific part. The retention gap excludes zero in all eight dense models with a six-end specific part; Llama-3.1-8B and Qwen3-8B have none (Table~\ref{tab:chainlen}).

With the prompt held at 105 records instead, and the chains shortened from 33 to 13 nodes, the decoy response of the ten dense models at depths $\ge2$ falls with 36 ends to $0.14$--$0.35$ of its six-end value, with power-law exponents of $0.58$--$1.09$ (Figure~\ref{fig:main}b; Table~\ref{tab:poolseries}), while a positive specific part at depths two and three reaches $0.99$--$3.05$ times its six-end size. The growth is mainly a chain-length effect: at six ends, chains of 33 rather than 13 nodes shrink the specific part to $0.28$--$0.86$ of its size (Table~\ref{tab:chainlen}). The retention gap is again positive, with intervals excluding zero at 18 and 36 ends in every chat model with a positive six-end specific part (DeepSeek-V4.1-Flash, not read at 18: $1.75$ [$1.24$, $2.39$]), and at 36 in the typed model (Figure~\ref{fig:main}c; Table~\ref{tab:pooltests}; Qwen3-8B, whose six-end part is negative, differs the other way). In probability it excludes zero in seven of the eight dense models under each control (Appendix~\ref{app:more}).
One normalized competition with a margin common to all prompts would give equal retention at every size; a margin varying across prompts can produce the gap (Appendix~\ref{app:proofs}). Forecasting the queried-end response from six ends by diluting only the pool as $6/n$ significantly beats diluting both parts in six dense models and is significantly worse only in Qwen3.8-Flash-Next, whose pool dilutes faster. Since the series also shortens the chains and the pooled exponent departs from one, P2 rests on the retention gap (Table~\ref{tab:pooltests}; Appendix~\ref{app:more}).

\paragraph{Larger models.} The two mixture-of-experts models trail Gemma-4-31B in accuracy, are more often lucky ($60$--$63\%$) and have mostly pooled traces (Table~\ref{tab:main}; Appendix~\ref{app:readout} on DeepSeek-V4.1-Flash's read noise). Reasoning first, Qwen3.8-Flash-Next is right on $99.7$--$100\%$ of queries, almost never by luck (Table~\ref{tab:strong}).

\paragraph{Other readers beat confidence only by partly solving the task (P3, P4).}
On digit chains, where a value before the end of the queried chain is never the answer, $P(\text{True})$ ranks off-path errors above on-path ones for nine of ten chat models (AUROC $0.55$--$0.67$), as P3 predicts, while confidence ranks the on-path errors higher for six, and in nine of the ten an on-path error follows the record it matches when that record changes ($0.05$--$0.32$ above a position-matched baseline). On unchanged silent-chain decisions, a linear probe trained to solve the task recovers the deciding value with error-balanced accuracy of only $0.53$--$0.61$ (six layers, four models). By Theorem~\ref{thm:reduction}, the AUROC of confidence on these decisions in the same four models ($0.59$--$0.68$) already implies a solver, flipping its least confident answers, with balanced accuracy of at least $0.55$--$0.60$, about what the probes reach; a detection probe likewise finds no more than confidence. A chain-of-thought listing the visited nodes, cut just below a budget of about one node name per hop, detects Qwen2.5-72B's direct-answer errors on digit chains at depths three to twelve with AUROC $0.40$--$0.54$, and at or above that budget with $0.89$--$0.99$, as P4 predicts (Table~\ref{tab:budget}; \citealp{muennighoff2025s1,snell2024scaling}).

\paragraph{Natural tasks: confidence detects errors where few correct answers can be lucky.}
On GSM8K and two-hop composition, where a wrong open-ended answer is rarely right by chance, the probability of a direct answer detects errors with AUROC $0.78$--$0.90$ across eight models from three developers. On web of lies, whose answer flips with the last statement's relation, a fair coin, confidence separates the errors among unchanged decisions with both-worlds AUROC $0.50$--$0.66$. On Wikipedia comparison questions, moving the year that decides the answer labels every decision (a placebo edit to a distractor paragraph switches $0$--$6\%$). Where the question names the two people, accuracy is high: Llama-3.1-70B is right on $93\%$ of the coherent items, yet $34\%$ of its correct decisions do not change when the deciding year moves, and confidence separates them from their wrong twins with AUROC $0.89$. Where each year is reached through a film's paragraph, $54$--$96\%$ of correct decisions do not change (different items and question types; Appendix~\ref{app:natural}). Asked about the directors by name, on the same paragraphs and with the same edits, every model follows the year more often, and confidence separates errors better in all but Gemma-4-31B (AUROC higher by $0.13$--$0.28$; Table~\ref{tab:wiki2d}).

%% file: tab_main5.tex
\begin{table*}[t]
\centering\fontsize{8}{9.2}\selectfont
\caption{Silent binary chains (depth $\ge2$, 1{,}800 queries per model; brackets: 95\% instance-bootstrap intervals), read from the exact probability of each answer option. \emph{Switch}: decision-change rates under the queried-end and decoy edits. \emph{Lucky}: share of correct answers invariant to the queried-end edit. \emph{AUROC}: confidence separating lucky answers from invariant errors across both worlds (Eq.~\ref{eq:trace}). \emph{Pooled/specific}: the two parts of the trace in log-odds on answers neither copy changes. \emph{Retention at 36 ends}: from the pool-size series (Table~\ref{tab:poolseries}; all prompts, graph-bootstrap intervals), the 36-end decoy response at depths $\ge2$ as a ratio to six ends ($6/36\approx0.17$ for a pool of fixed total weight), and the same ratio for the specific part at depths two and three, which also reflects the shorter chains of the 36-end prompts (Table~\ref{tab:chainlen}). Retention is relative to the series' own six-end prompts (105 records, 33-node chains), whose specific part is the depth-2--3 response on all prompts; a dash: no series, or that six-end value's interval includes zero. Secondary statistics: Table~\ref{tab:lucky_details}. Below the rule: mixture-of-experts models added in December, with FP8 weights (FP4 experts in DeepSeek-V4.1-Flash). $^\S$The typed model reads its two option logits directly, so its one readout is exact. $^\ddagger$Qwen2.5-1.5B answers \texttt{R} to 95\% of queries.}
\label{tab:main}
\setlength{\tabcolsep}{2.5pt}
\begin{adjustbox}{max width=\textwidth}
\begin{tabular}{l c cc c c cc cc}
\toprule
 & & \multicolumn{2}{c}{Switch} & Lucky & & \multicolumn{2}{c}{Confidence trace} & \multicolumn{2}{c}{Retention at 36 ends}\\ \cmidrule(lr){3-4}\cmidrule(lr){7-8}\cmidrule(lr){9-10}
Model & Acc. & end & decoy & share & AUROC & pooled & specific & decoy & specific, $D{=}2$--3\\
\midrule
Qwen2.5-1.5B$^{\ddagger}$ & 0.54 & 0.02 & 0.02 & 0.97\,{\fontsize{7}{8}\selectfont [0.95,0.98]} & 0.55\,{\fontsize{7}{8}\selectfont [0.54,0.56]} & +0.12\,{\fontsize{7}{8}\selectfont [0.10,0.14]} & $-$0.01\,{\fontsize{7}{8}\selectfont [$-$0.03,0.01]} & 0.21\,{\fontsize{7}{8}\selectfont [0.08,0.37]} & --\\
Qwen2.5-3B & 0.48 & 0.09 & 0.11 & 0.91\,{\fontsize{7}{8}\selectfont [0.88,0.93]} & 0.50\,{\fontsize{7}{8}\selectfont [0.49,0.51]} & +0.02\,{\fontsize{7}{8}\selectfont [$-$0.03,0.06]} & $-$0.03\,{\fontsize{7}{8}\selectfont [$-$0.08,0.01]} & $-$1.98\,{\fontsize{7}{8}\selectfont [$-$13.98,6.05]} & --\\
Qwen2.5-7B & 0.54 & 0.13 & 0.12 & 0.78\,{\fontsize{7}{8}\selectfont [0.75,0.81]} & 0.59\,{\fontsize{7}{8}\selectfont [0.58,0.60]} & +0.45\,{\fontsize{7}{8}\selectfont [0.39,0.52]} & +0.03\,{\fontsize{7}{8}\selectfont [$-$0.04,0.10]} & 0.31\,{\fontsize{7}{8}\selectfont [0.22,0.40]} & 1.72\,{\fontsize{7}{8}\selectfont [0.86,5.25]}\\
Llama-3.1-8B & 0.57 & 0.13 & 0.13 & 0.78\,{\fontsize{7}{8}\selectfont [0.74,0.81]} & 0.62\,{\fontsize{7}{8}\selectfont [0.61,0.64]} & +0.23\,{\fontsize{7}{8}\selectfont [0.21,0.26]} & +0.01\,{\fontsize{7}{8}\selectfont [$-$0.02,0.03]} & 0.17\,{\fontsize{7}{8}\selectfont [0.14,0.21]} & --\\
Qwen3-8B & 0.59 & 0.17 & 0.16 & 0.72\,{\fontsize{7}{8}\selectfont [0.67,0.76]} & 0.67\,{\fontsize{7}{8}\selectfont [0.65,0.68]} & +2.63\,{\fontsize{7}{8}\selectfont [2.41,2.85]} & $-$0.17\,{\fontsize{7}{8}\selectfont [$-$0.39,0.03]} & 0.21\,{\fontsize{7}{8}\selectfont [0.17,0.25]} & $-$0.59\,{\fontsize{7}{8}\selectfont [$-$3.08,0.12]}\\
Gemma-4-12B & 0.63 & 0.24 & 0.18 & 0.63\,{\fontsize{7}{8}\selectfont [0.59,0.66]} & 0.69\,{\fontsize{7}{8}\selectfont [0.68,0.70]} & +1.04\,{\fontsize{7}{8}\selectfont [0.95,1.12]} & +0.17\,{\fontsize{7}{8}\selectfont [0.07,0.26]} & 0.14\,{\fontsize{7}{8}\selectfont [0.12,0.17]} & 2.63\,{\fontsize{7}{8}\selectfont [2.11,3.38]}\\
Qwen2.5-14B & 0.59 & 0.18 & 0.16 & 0.71\,{\fontsize{7}{8}\selectfont [0.68,0.75]} & 0.65\,{\fontsize{7}{8}\selectfont [0.64,0.67]} & +1.77\,{\fontsize{7}{8}\selectfont [1.60,1.97]} & +0.24\,{\fontsize{7}{8}\selectfont [0.05,0.43]} & 0.35\,{\fontsize{7}{8}\selectfont [0.28,0.42]} & 1.53\,{\fontsize{7}{8}\selectfont [0.96,2.91]}\\
Qwen3.8-27B & 0.59 & 0.22 & 0.14 & 0.64\,{\fontsize{7}{8}\selectfont [0.60,0.67]} & 0.72\,{\fontsize{7}{8}\selectfont [0.71,0.73]} & +0.44\,{\fontsize{7}{8}\selectfont [0.40,0.48]} & +0.16\,{\fontsize{7}{8}\selectfont [0.12,0.19]} & 0.24\,{\fontsize{7}{8}\selectfont [0.18,0.30]} & 1.36\,{\fontsize{7}{8}\selectfont [1.20,1.56]}\\
Gemma-4-31B & 0.73 & 0.44 & 0.25 & 0.40\,{\fontsize{7}{8}\selectfont [0.36,0.44]} & 0.79\,{\fontsize{7}{8}\selectfont [0.78,0.81]} & +3.51\,{\fontsize{7}{8}\selectfont [3.21,3.81]} & +0.83\,{\fontsize{7}{8}\selectfont [0.53,1.11]} & 0.22\,{\fontsize{7}{8}\selectfont [0.19,0.25]} & 1.24\,{\fontsize{7}{8}\selectfont [1.05,1.48]}\\
Qwen2.5-32B & 0.61 & 0.21 & 0.19 & 0.65\,{\fontsize{7}{8}\selectfont [0.61,0.69]} & 0.68\,{\fontsize{7}{8}\selectfont [0.66,0.69]} & +2.03\,{\fontsize{7}{8}\selectfont [1.84,2.21]} & +0.16\,{\fontsize{7}{8}\selectfont [0.00,0.35]} & 0.15\,{\fontsize{7}{8}\selectfont [0.13,0.19]} & 3.05\,{\fontsize{7}{8}\selectfont [1.08,19.76]}\\
Llama-3.1-70B & 0.60 & 0.24 & 0.17 & 0.61\,{\fontsize{7}{8}\selectfont [0.58,0.65]} & 0.68\,{\fontsize{7}{8}\selectfont [0.67,0.69]} & +0.63\,{\fontsize{7}{8}\selectfont [0.59,0.68]} & +0.07\,{\fontsize{7}{8}\selectfont [0.01,0.13]} & 0.20\,{\fontsize{7}{8}\selectfont [0.17,0.24]} & 0.99\,{\fontsize{7}{8}\selectfont [0.77,1.31]}\\
Qwen2.5-72B & 0.59 & 0.21 & 0.16 & 0.66\,{\fontsize{7}{8}\selectfont [0.62,0.69]} & 0.68\,{\fontsize{7}{8}\selectfont [0.67,0.70]} & +0.68\,{\fontsize{7}{8}\selectfont [0.63,0.74]} & +0.15\,{\fontsize{7}{8}\selectfont [0.09,0.22]} & 0.29\,{\fontsize{7}{8}\selectfont [0.24,0.34]} & 1.97\,{\fontsize{7}{8}\selectfont [1.27,3.71]}\\
this-that-model-1.2$^{\S}$ & 0.57 & 0.21 & 0.18 & 0.66\,{\fontsize{7}{8}\selectfont [0.62,0.70]} & 0.66\,{\fontsize{7}{8}\selectfont [0.65,0.67]} & +0.67\,{\fontsize{7}{8}\selectfont [0.60,0.73]} & +0.10\,{\fontsize{7}{8}\selectfont [0.03,0.17]} & 0.22\,{\fontsize{7}{8}\selectfont [0.17,0.26]} & 0.77\,{\fontsize{7}{8}\selectfont [0.37,2.09]}\\
\midrule
Qwen3.8-Flash-Next & 0.59 & 0.25 & 0.19 & 0.60\,{\fontsize{7}{8}\selectfont [0.56,0.63]} & 0.70\,{\fontsize{7}{8}\selectfont [0.69,0.72]} & +0.39\,{\fontsize{7}{8}\selectfont [0.35,0.43]} & +0.07\,{\fontsize{7}{8}\selectfont [0.03,0.10]} & 0.13\,{\fontsize{7}{8}\selectfont [0.09,0.16]} & 0.90\,{\fontsize{7}{8}\selectfont [0.61,1.41]}\\
DeepSeek-V4.1-Flash & 0.59 & 0.23 & 0.18 & 0.63\,{\fontsize{7}{8}\selectfont [0.60,0.66]} & 0.69\,{\fontsize{7}{8}\selectfont [0.68,0.70]} & +0.62\,{\fontsize{7}{8}\selectfont [0.56,0.68]} & +0.17\,{\fontsize{7}{8}\selectfont [0.10,0.24]} & 0.21\,{\fontsize{7}{8}\selectfont [0.11,0.31]} & 1.84\,{\fontsize{7}{8}\selectfont [1.45,2.38]}\\
\bottomrule
\end{tabular}
\end{adjustbox}
\end{table*}

%% file: sec_related.tex
\section{Related Work}
\label{sec:related}

\paragraph{Deferral, cascades and uncertainty.}
Deferring uncertain inputs is classical in selective prediction \citep{chow1970optimum,elyaniv2010foundations,geifman2017selective} and cascades \citep{viola2001rapid}, and the value of deferring depends on the downstream model \citep{jitkrittum2023confidence}. For language models, confidence gates chain-of-thought \citep{lewislim2025confidence}, learned policies decide when to think \citep{zhang2025adaptthink,fang2025thinkless}, cascades pass queries to larger models \citep{chen2023frugalgpt,gupta2024cascades,bouchard2026escalation}, and typed decision models escalate on their probabilities \citep{typesafe2026,cheng2026thisthat,li2026jevjudge,wu2026reflex}. \citet{rabanser2025selective} separate ranking error from other sources of loss in selective classification. The scores used are token probabilities and their calibration \citep{kadavath2022language,guo2017calibration}, verbalized confidence \citep{xiong2024can,tian2023just}, $P(\text{True})$ \citep{kadavath2022language}, agreement among samples \citep{wang2023selfconsistency,kuhn2023semantic,farquhar2024detecting} and probes of hidden states \citep{azaria2023internal,kossen2024semantic,orgad2025llms}. Consistent errors defeat sampling-based detectors \citep{tan2025consistent}, and probes recover a correct answer when a completed computation is misreported \citep{sun2025probing,ravulapalli2026legible,karim2026attention,villuri2026probes} but not the final correctness of multi-hop arithmetic \citep{knowingsaying2026}. Our paired edit measures how one input fact affects the score a gate ranks by.

\paragraph{Interventions and theory.}
Input interventions are the basic tool of causal mediation analysis \citep{vig2020investigating,geiger2021causal,meng2022locating,stolfo2023mechanistic}; our interventions are behavioural, and the random choice of the queried chain supplies an exchangeable decoy. Disagreement between direct and decomposed answers has been proposed as a label-free gate \citep{bottman2026operadic}; we use the intervention to evaluate gates, not as one. The conditional probability of error is the optimal ranking statistic \citep{clemencon2008ranking}, predicting a model's loss better than its entropy is a multicalibration failure \citep{gollakota2025predictor,hebertjohnson2018multicalibration}, and auditors that find structure in residuals improve predictors \citep{kim2019multiaccuracy,dwork2021outcome}; Theorem~\ref{thm:reduction} is the binary AUROC form of this principle.

\paragraph{Latent multi-step computation.}
Constant-depth transformers are limited to shallow circuit classes \citep{merrill2023parallelism,merrill2023expressive}, although log-depth models and learned graph search can compose many steps \citep{sanford2024transformers,merrill2025little,saparov2025search}, and chain-of-thought extends the serial computation available \citep{feng2023towards,li2024cot,liu2025serial}. Latent multi-hop composition often fails \citep{press2023measuring,biran2024hopping,yang2024large,balesni2024twohop,dziri2023faith}, including in context \citep{guo2025twohop} and in pointer-value retrieval \citep{zhang2021pointer}, and transformers learn shortcuts rather than serial computation \citep{liu2023transformers,nikankin2025arithmetic}; weighing the chain ends is a shortcut of this kind. Retrieval from context is often pictured as a single attention step that matches the query against stored keys \citep{olsson2022context}; the pool-size series rules out only its simplest form, one competition with a margin common to all prompts. Mechanistic studies trace multi-step reasoning and binding \citep{brinkmann2024mechanistic,feng2024bind,prakash2026lookbacks}. Multi-hop question answering admits shortcuts \citep{min2019compositional,trivedi2020multihop}, edited facts rarely carry through a second hop \citep{zhong2023mquake}, and context and memory compete when they conflict \citep{longpre2021entity,xie2024adaptive,xu2024knowledge}; we use such edits to label decisions.

%% file: sec_discussion.tex
\section{Discussion}
\label{sec:discussion}

\paragraph{What the theory predicts, and what it does not.}
Proposition~\ref{prop:luck} and Theorem~\ref{thm:reduction} are identities, which no data could refute: they say what to measure on lucky answers and bound what any reader can do with it, but not how large the trace is or where it comes from. The measurements could have failed: invariant decisions right more or less than half the time (P1), a decoy response that did not shrink with more ends or two parts with equal retention (P2), or a verifier that succeeded before its budget covered the chain (P4). None did. The deciding value reaches confidence mostly as one candidate among the values on the page, and the specific part, which shrinks far less, rules out only the simplest single competition.
A model would show this if it sometimes locates the queried chain and reads its end and otherwise falls back on the ends it can see; whether this happens within one attention step whose margin varies across prompts or in a separate step, behavioural edits cannot tell. What the literature on multi-hop failures, shortcuts and serial position does not predict is that the answers that survive these failures still carry an above-chance signal in their confidence, mostly shared with every candidate and weakening as candidates are added.

\paragraph{Using the measurements.}
The paired edit is an offline audit. Whenever a stored fact can be changed coherently and its new answer is known, as with a value in a tool result, a retrieved record or a date in a passage, the share of lucky answers and the AUROC against their wrong twins can be measured from the model's outputs alone, even at high accuracy. The decoy also needs a second fact that the question could equally have asked about, such as another row of the same table. Because the trace is mostly shared with every candidate, a gate audited on prompts with few candidates can overstate its error detection on tool outputs or retrieved records that list more: in every model of the pool-size series the both-worlds AUROC falls as ends are added (for Gemma-4-12B from $0.71$ with six ends to $0.57$ with 36). For a closed-book question with no editable fact, a gate can only be evaluated on outcomes.

When an error costs one and an escalation to chain-of-thought costs $c$ (Appendix~\ref{app:costs}), raw confidences overstate accuracy and so escalate too rarely; recalibrating or tuning a threshold on held-out outcomes lowers the loss significantly in 37 of the 48 model--task cells. A monotone recalibration followed by a threshold is again a threshold on confidence, however, so none can beat the best threshold (Proposition~\ref{prop:ceiling}). On binary chains, where most correct answers are lucky, even the best threshold chosen in hindsight recovers, at $c=0.1$, a median of $3\%$ of what an oracle router gains over the better of never and always escalating (itself $0.11$ errors per query), against $22\%$ on GSM8K and $45\%$ on the other BIG-Bench Hard tasks. Theorem~\ref{thm:reduction} says why other readers do not lift this ceiling: on invariant binary decisions a reader that beats confidence must partly solve the task, and neither $P(\text{True})$ nor our probes do so beyond two or three hops.

\paragraph{Scope.}
We studied greedy direct answers from open models up to 763B parameters and one hybrid model reasoning first, which left almost no lucky answers (Table~\ref{tab:strong}); closed models served through an API do not expose the probability of every spelling of both answers that the trace needs.
Wikipedia year edits need not be equally plausible given the rest of the text or the model's prior knowledge (on the original paragraphs alone the AUROC is higher; Appendix~\ref{app:natural}). The decomposition needs an editable deciding value and an exchangeable decoy, which synthetic chains supply exactly and natural text only approximately, and we measured it only where direct accuracy over depths of two or more is at most $0.81$, apart from a check at depth one, where accuracy is higher (Appendix~\ref{app:more}).

%% file: sec_ai_statement.tex
\subsection*{AI use statement}
In this work, we used generative AI tools to assist with the initial literature search, novelty checking, and development of the initial codebase. We personally reviewed the relevant literature, continued developing the codebase, and conducted the experiments. We also used generative AI tools for editing and feedback on methodology, mathematical claims, interpretation of results, and presentation. These tools also assisted with code review, debugging, and corrections to analysis code. The research-assistance tools were not used to generate or alter benchmark inputs or recorded experimental model outputs. Empirical estimates were computed by our code from the evaluated models' recorded outputs; analytical and Monte Carlo predictions were computed from the stated statistical models. We reviewed the AI-assisted work: we checked related-work claims against the cited papers, tested the code, and checked the proofs line by line. We take responsibility for the final content of this work, including text, claims, and artifacts produced with the assistance of generative AI.

Later, generative AI tools also assisted with editing the manuscript, writing and reviewing analysis code, and launching and monitoring the model runs added in December. Every recorded score was produced by the evaluated model; the tools did not generate or alter benchmark inputs or model outputs. The appendices distinguish the runs added in December from the September ones.

%% file: sec_appendix_proofs.tex
\section{Proofs}
\label{app:proofs}

Table~\ref{tab:assumptions} collects the assumptions of the formal results; the proofs follow.

\begin{table}[ht]
\centering\footnotesize
\caption{Assumptions of the formal results: what each result assumes, how the design meets the assumption, and where the assumption fails or holds only approximately.}
\label{tab:assumptions}
\setlength{\tabcolsep}{4pt}
\begin{tabular}{@{}p{0.12\textwidth}p{0.28\textwidth}p{0.28\textwidth}p{0.26\textwidth}@{}}
\toprule
\raggedright Result & \raggedright Assumption & \raggedright How the design ensures it & \raggedright Where it fails\tabularnewline
\midrule
\raggedright Proposition~\ref{prop:luck} &
\raggedright The deciding value $t$ is uniform on $\{0,1\}$ and independent of $z$, and $S$ is chosen without seeing which $t$ was drawn. The bound also needs $m(Z)-m(Z')$ to have conditional density at most $\kappa$ given the two traces. &
\raggedright On binary chains every stored value, the queried end included, is an independent fair coin. Both end values are scored on every prompt, so invariance is a property of $z$, identified up to run-to-run noise (Section~\ref{sec:setup}). &
\raggedright Digit chains, whose path values depend on $t$. It holds only approximately for the Wikipedia year edits, whose original year is real rather than drawn (Appendix~\ref{app:natural}).\tabularnewline
\addlinespace
\raggedright Decoy contrast, $Q=0$ &
\raggedright The end and decoy edits are exchangeable: swapping them preserves the joint law of the original decision and of each edit's decision and signed response. &
\raggedright The queried chain is drawn at random among the long chains and the decoy among the other long chains, so the two ends lie on chains of the same length, with the same distributions of record positions and values. &
\raggedright This is the null under test; it fails when the model singles out the queried chain, which the prompt identifies. Because $U$ can depend on $t$, $P$ and $Q$ describe that selected set. The Wikipedia edits and web of lies have no exchangeable decoy.\tabularnewline
\addlinespace
\raggedright Eq.~\eqref{eq:softmax} &
\raggedright One normalized competition among the ends, with match scores that do not depend on the stored values; the queried end's score and the common score of every other end are the same on every prompt and fixed as ends are added; responses $\gamma w_i$ to first order, with $\gamma$ common to the ends of a prompt. &
\raggedright Nothing ensures it: it is the account under test. The pool-size series holds the prompt at 105 records and three long chains while the number of ends changes (the long chains shorten; Table~\ref{tab:chainlen}), and $r$ is read on all prompts at depths two and three, so no selection changes with $n$. &
\raggedright A margin that varies across prompts or grows with $n$, or a readout that saturates, gives a positive retention gap within one competition, so a positive gap rejects only a common, fixed margin.\tabularnewline
\addlinespace
\raggedright Theorem~\ref{thm:reduction} &
\raggedright A binary task, so that flipping a flagged decision gives the other answer; a class $G$ of error flags that is closed under complement and contains every threshold test of the reader; both classes present in $S$. &
\raggedright Binary chains have two answers. Linear thresholds on $(h,\hat y,\hat y h)$, the probe class, are closed under complement up to the tie convention (Remark (ii)), as are the threshold tests of any one score taken in both directions. &
\raggedright With more than two answers, as on digit chains, a reader can reject a candidate without identifying its replacement (P3), so detection need not imply solving.\tabularnewline
\addlinespace
\raggedright Proposition~\ref{prop:serial} &
\raggedright The setting of Proposition~\ref{prop:luck}; the verifier reaches the end with a probability $c_B(z)$ that does not depend on $t$, returns $y$ if it does, and otherwise gives an answer whose law does not depend on $t$; $k$ runs are independent given the input. &
\raggedright In part: on binary chains the path to the end is the same at either end value, so the node listing of the budget study needs the same nodes, and so the same budget, to reach the end in both worlds. &
\raggedright A verifier whose answer before the end moves with $t$, for instance through the pooled route that gives confidence its trace. Digit chains, which have ten answers and path values that depend on $t$.\tabularnewline
\bottomrule
\end{tabular}
\end{table}

\paragraph{Conventions.} For a score $s$ with larger values indicating correct answers,
$\mathrm{AUROC}(s)=\Pr[s_0>s_1]+\tfrac12\Pr[s_0=s_1]$ with independent $s_0\sim\mathcal{L}(s\mid E=0)$ and
$s_1\sim\mathcal{L}(s\mid E=1)$; equivalently, the area under the ROC curve with linear interpolation between thresholds.
The advantage of a binary error flag $e$ on a population $S$ is its true-positive rate minus its false-positive rate, $J_e=\Pr[e=1\mid E=1,S]-\Pr[e=1\mid E=0,S]$, as in Theorem~\ref{thm:reduction}. In Fact 1, $\mathrm{TPR}(\alpha)$ is the true-positive rate at false-positive rate $\alpha$.

All class-conditional quantities assume that both classes have positive probability in the population being evaluated.
For randomized readers, augment $z$ with an independent random seed and use the same seed in the two counterfactual worlds;
independent draws of $Z,Z'$ include independent seeds. The accuracy ceiling $a$ in Theorem~\ref{thm:reduction} lies in $[1/2,1]$.

\emph{Fact 1.} Use low $s$ to flag errors (equivalently, high $s$ to flag correct answers). If every such threshold test has advantage at most $J^*\in[0,1]$, each threshold and every linear interpolation between thresholds lies below the same envelope:
$\mathrm{TPR}(\alpha)\le\min(1,\alpha+J^*)$, so $\mathrm{AUROC}(s)\le\int_0^1\min(1,\alpha+J^*)\,d\alpha=\tfrac12+J^*-\tfrac12J^{*2}$.
The bound is attained by a score whose ROC curve follows $\min(1,\alpha+J^*)$.

\paragraph{Proof of Proposition~\ref{prop:luck}.}
On $S$ the decision is $\hat y(z)$ in both worlds, so $E=\mathbf{1}[t\neq\hat y(z)]$. Since $t$ is uniform and independent of
$z$, $\Pr[E=0\mid z]=\tfrac12$ for every $z\in S$; hence $\Pr[E=0\mid S]=\tfrac12$, and the law of $z$ given $(E=0,S)$ and given
$(E=1,S)$ is in both cases the marginal law of $z$ restricted to $S$. Given $E=0$ the score is $s(\hat y(z),z)=s^+(z)$, and given $E=1$ it
is $s^-(z)$ (for a randomized reader, with its own randomness drawn independently). The AUROC compares an independent draw from
each class, which gives Eq.~\eqref{eq:trace} with $Z,Z'$ independent. If $\Delta=0$ on $S$ under this coupling, both scores equal $m$ and
$\mathrm{AUROC}_S=\Pr[m(Z)>m(Z')]+\tfrac12\Pr[m(Z)=m(Z')]=\tfrac12$ by exchangeability.

For the bound, write $s^+(Z)-s^-(Z')=D+V$ with $D=m(Z)-m(Z')$ and $V=\tfrac12(\Delta(Z)+\Delta(Z'))$. Exchangeability of
$(Z,Z')$ makes $D$ symmetric, and the density assumption excludes ties, so $\Pr[D>0]=\tfrac12$ and
$\mathrm{AUROC}_S-\tfrac12=\Pr[D>-V]-\Pr[D>0]$. The two events differ only when $D$ lies in the half-open interval between $-V$
and $0$, whose length is $|V|$, so $|\mathrm{AUROC}_S-\tfrac12|\le\mathbb{E}\big[\Pr[D\text{ between }-V\text{ and }0\mid\Delta(Z),\Delta(Z')]\big]
\le\kappa\,\mathbb{E}|V|\le\kappa\,\mathbb{E}|\Delta(Z)|$. If $m(Z)\sim\mathcal{N}(\mu,\sigma^2)$ and $\Delta\equiv\delta$, then
$D\sim\mathcal{N}(0,2\sigma^2)$ and $\mathrm{AUROC}_S=\Pr[D>-\delta]=\Phi(\delta/(\sqrt2\sigma))$, the equal-variance binormal AUROC
\citep{green1966signal,pepe2003statistical}. \qed

\paragraph{The binormal summary.} When the trace varies across prompts we summarize the proposition by
$\Phi\big(\mathbb{E}[\Delta]/\mathrm{sd}(D)\big)$ with $\mathrm{sd}(D)=\sqrt2\,\mathrm{sd}(m)$. It is exact when the
midpoints are Gaussian and the trace is constant. When the trace varies it is an approximation even if the trace is
independent of Gaussian midpoints (the exact form is then $\mathbb{E}\big[\Phi\big((\Delta+\Delta')/(2\sqrt2\,\sigma)\big)\big]$ over independent
traces), and it is poor for scores that take a few discrete values
(Appendix~\ref{app:toy}). Because it is computed from the same score pairs whose AUROC it summarizes, agreement with the observed
AUROC checks the approximation. An earlier analysis used this summary to transfer the trace across pool sizes; the pool-size series of Section~\ref{sec:exp} replaces that test with forecasts of the mean response on all prompts. For transfer we took the six-end estimates $P_6,Q_6$ on $U$ and predict a mean trace $P_6/6+Q_6$ at 36 ends; the common-dilution comparator is $(P_6+Q_6)/6$. Each predicted mean is divided by $\sqrt{2}$ times the observed standard deviation of the 36-end base scores on end-invariant decisions before applying $\Phi$ (Section~\ref{sec:exp}). This uses the target end edits to identify invariant decisions and the target base scores to set the scale. Neither an inverse law at other pool sizes nor invariance of $Q$ follows from Proposition~\ref{prop:luck}.

\paragraph{Two selections.}
For a fixed reader score, including $P(\text{True})$, whose prompt proposes $\hat y$ in the original and both edited copies on $U$, the signed response is
$a_j=(2\mathbf{1}[v'_j=\hat y]-1)(s_j-s_{\rm base})$ for a binary value $v'_j$ on the edited record $j$. In particular, the end edit either takes the invariant answer from wrong to correct or from correct to wrong, so $a_{\rm end}=s^+-s^-$. The exchangeability null requires that swapping the end and decoy edits preserve the joint law of the corresponding decisions and signed responses, including their relation to the base decision. Randomization matches the two chain lengths and their distributions of record positions and values; the prompt still identifies which chain was queried. The event $U$ is symmetric under the swap. This gives $\mathbb E[a_{\rm end}-a_{\rm dec}\mid U]=0$ under the null even though selection into $U$ can depend on $t$. By contrast, on $S$ the decision agrees across both end values regardless of the value drawn, giving the fair-coin accuracy in Proposition~\ref{prop:luck}. A strictly increasing change of score preserves rankings but can alter the size of either signed response; we use log-odds throughout the decomposition.

\paragraph{The single-competition prediction, Eq.~\eqref{eq:softmax}.}
Suppose the log-odds of \texttt K are $\ell=g\big(\sum_iw_i\,u(v_i)\big)$, where $v_i$ is the value stored at chain end $i$, $u$ maps a value to a vector, $g$ is differentiable, and the weights $w_i=e^{\beta_i}/N_n$, $N_n=\sum_je^{\beta_j}$, come from one normalization over the $n$ ends with match scores $\beta_j$ that do not depend on the stored values. Changing the binary value at end $i$ moves the log-odds of its new value by $r_i=\gamma\,w_i+O(w_i^2)$, exactly $\gamma\,w_i$ if $g$ is linear, where $\gamma=\nabla g\cdot(u(\texttt K)-u(\texttt R))$ depends on the prompt but not on which end was edited or in which direction. With match score $\beta_q$ for the queried end and $\beta_o$ for every other end, the same on every prompt and at every pool size, the decoy response is $P_n=\mathbb E[\gamma]\,e^{\beta_o}/N_n$, the queried-end response is $\mathbb E[\gamma]\,e^{\beta_q}/N_n$, and their difference is $Q_n=\mathbb E[\gamma](e^{\beta_q}-e^{\beta_o})/N_n$, where $\mathbb E[\gamma]$ is taken at pool size $n$. Both parts carry the same factor $\mathbb E[\gamma]/N_n$, so $Q_n/Q_6=P_n/P_6$ for every $n$, whatever $\beta_q-\beta_o$, however $\gamma$ depends on $n$, and whether the dilution is fast or slow. When the scores vary across prompts but stay fixed as ends are added, each prompt's two responses still shrink by one factor, $\gamma_nN_6/(\gamma_6N_n)$, but $P_n/P_6$ averages these factors with weights proportional to each prompt's six-end decoy response and $Q_n/Q_6$ with weights proportional to its six-end specific part. Prompts on which the queried end holds more of $N_6$ dilute less and carry more of $Q$, so a margin $\beta_q-\beta_o$ that varies across prompts, by position, by depth or because the model sometimes finds the queried chain, makes the retention gap positive within one competition; variation in the decoy's score relative to the other ends works the other way. With half the prompts at margin zero and half with the queried end weighted $1000$ times every other end, the decoy retains $0.17$ and the specific part $0.97$ at 36 ends. A margin that grows with $n$ also makes the gap positive. If $\gamma$ and each prompt's scores stay fixed as ends are added and no margin is negative, every factor is below one and so is $Q_n/Q_6$; a specific part that grows with $n$ therefore means that the margin or $\gamma$ changes with the pool, or that the first-order account fails. A readout $g$ that saturates is one such failure: it compresses the larger six-end queried-end response more than its diluted counterpart and can also produce a positive gap. The test therefore rejects a margin that is common to all prompts and fixed across pool sizes, not one competition in general. We test the prediction with the responses $r$ of Section~\ref{sec:setup} on all prompts at depths two and three, where no selection on the decisions occurs and the specific part is distinguishable from zero, computing the decoy's retention at the same depths.

\paragraph{Proof of Theorem~\ref{thm:reduction}.}
Fix a test $e$ and let $f=e\oplus\hat y$. For binary $y$, $f(x)=y(x)$ if and only if $e(x)=y(x)\oplus\hat y(x)=E(x)$. Hence on
$S$, $\Pr[f=y\mid E=1,S]=\Pr[e=1\mid E=1,S]$ and $\Pr[f=y\mid E=0,S]=\Pr[e=0\mid E=0,S]$, and
$\mathrm{BA}_S(f)=\tfrac12\big(1+\Pr[e=1\mid E=1,S]-\Pr[e=1\mid E=0,S]\big)=\tfrac12(1+J_e)$. If every function in $G\oplus\hat y$
has $\mathrm{BA}_S\le a$, then $J_e\le2a-1=J$ for every $e\in G$, and, since $G$ is closed under complement, $|J_e|\le J$. Every
threshold test of a reader in $\mathcal{R}_G$ lies in $G$, and Fact 1 gives the bound. \qed

\paragraph{Serial verification and P4.} Prediction P4 rests on the following proposition, which fixes no relation between the budget and the probability of reaching the end. P4 adds that a verifier that follows one pointer per step, as the node listing of the budget study does, can reach the end only once its budget covers the chain. Faster pointer-chasing algorithms exist \citep{sanford2024transformers,merrill2025little}; a verifier that used one would reach the end with a smaller budget, and the proposition would apply to it unchanged.

\begin{proposition}[Serial verification]
\label{prop:serial}
Let the task be binary with $t$ uniform and independent of $z$, and let $S$ be a set of contexts on which the model's decision
is invariant. A verifier with budget $B$ reaches the end of the chain with a probability $c_B(z)$ that does not depend on $t$,
returns $y$ if it does, and otherwise returns an answer that does not depend on $t$, with its own randomness drawn independently.
Then on $S$ the error flag $d=\mathbf{1}[\hat y_B\ne\hat y]$ has advantage $\mathbb E[c_B(Z)\mid Z\in S]$.
For $k$ repetitions independent given the input, every threshold test on the share of answers that differ from $\hat y$ has advantage at most $1-\mathbb E[(1-c_B(Z))^k\mid Z\in S]$, the probability that at least one reaches the end on $S$.
\end{proposition}

\begin{proof}
Fix $z\in S$ and let $F$ denote failure to reach the end. On $F^c$, $d=E$. On $F$ the verifier's answer has the same conditional law at either $t$, so $\Pr[d=1\mid E=1,z,F]=\Pr[d=1\mid E=0,z,F]$ whenever $\Pr(F\mid z)>0$. Both classes have the same reach probability $c_B(z)$, giving advantage $c_B(z)$ at $z$. By Proposition~\ref{prop:luck}, averaging over $Z\mid Z\in S$ gives the first claim. For $k$ independent runs, failure of all runs has conditional probability $(1-c_B(z))^k$ in either class, and the disagreement share on that event has the same law in both. A threshold test's class-conditional probabilities can therefore differ by at most $1-(1-c_B(z))^k$. Averaging as above proves the bound.
\end{proof}

\paragraph{Remarks.}
(i) The identity in Theorem~\ref{thm:reduction} explains why a binary disagreement test with a solver $\tilde y$, scored by the
agreement $1-e$ so that a higher score means a correct answer, has $\mathrm{AUROC}(1-e)=\mathrm{BA}(\tilde y)$: the test is
$e=\mathbf{1}[\tilde y\ne\hat y]$ and $e\oplus\hat y=\tilde y$; scored by $e$ itself its AUROC is $1-\mathrm{BA}(\tilde y)$.
(ii) For a linear threshold on $(h,\hat y,\hat y h)$ with $\hat y\in\{0,1\}$ there is a separate affine rule for each value of $\hat y$. Complement the rule in the $\hat y=1$ group, reversing the tie convention if needed, to obtain $e\oplus\hat y$. Thus each fitted detection flag corresponds to a solver; separately optimized probes need not attain the class optimum or have equal performance.
(iii) Invariance is a property of decisions. A reader that sees only the answer distribution can still carry a trace on an invariant decision,
because the answer distribution can move with $t$ without crossing the decision boundary; pooling the deciding value with other
candidate values does exactly this.

%% file: sec_appendix_exp.tex
\section{Experimental Details}
\label{app:tasks}

The code release (\coderelease) contains task generators, prompts, model runners, analysis scripts and reported summaries, the recorded
model outputs that the analyses of the original runs read, and every run added in December. Its README lists the outputs it omits
for size and how to regenerate them. Released summaries
use full-precision outputs; recomputation from the compact archive is approximate, with discrepancies documented in the README.

\subsection{Fixed-surface chains}
An instance has 45 records with pronounceable names (two syllables and a consonant), forming three chains of 13 records and three
chains of 2, listed once in random order. Each record reads \texttt{name: value=V -> next} or, for the last record of a chain,
\texttt{name: value=V (end)}. For each depth $D\in\{1,2,3,4,6,8,12\}$ one long chain is drawn uniformly at random and the query
starts $D$ arrows before its end; the seven queries of an instance share the record list and differ only in the start node.
The query reads: ``Start at node $n$. Follow the arrows (->) from node to node until you reach a node marked (end). What is the
value of that final node?''

\emph{fsbit.} Every value is \texttt{K} or \texttt{R}, drawn independently and uniformly, including the values along the queried
chain, so an answer read from any record other than the end of the queried chain is correct with probability one half. We tried
the value pairs \texttt{0}/\texttt{1}, \texttt{3}/\texttt{8}, \texttt{red}/\texttt{blue} and \texttt{K}/\texttt{R} on 56 queries
with Qwen2.5-7B and Llama-3.1-8B; the share of the more frequent direct answer was $0.88$ and $0.98$ with \texttt{0}/\texttt{1}
and $0.54$ and $0.63$ with \texttt{K}/\texttt{R}, in line with the option-name effects reported by \citet{sun2026typesafe}. An
earlier binary task asked whether the end value was even; its direct answers
were nearly constant (one answer on 91--100\% of queries for five of six models), which makes error detection and solving
trivially identical, and we do not use it.

\emph{fschain.} Values are digits. The end value of each chain is uniform, and the other values of that chain are drawn uniformly
from the nine remaining digits, so an answer read before the end of the queried chain is always wrong.

\emph{Evident variant.} The same instance with \texttt{value=none} printed for every record that is not the end of a chain.

\emph{Single-record copies.} \emph{End}: the end value of the queried chain is flipped (fsbit) or redrawn among digits that differ
from the old value and from the values on the queried path (fschain; when the path holds every other digit, which happens in 9
of the 300 depth-twelve instances, the new value avoids only the old one, and excluding those instances changes the digit switch
rates and lucky shares by at most $0.01$). On digit chains an unchanged decision is therefore unchanged under the tested
replacement, not under every alternative value. \emph{Decoy}: the end value of one of the other two long
chains, chosen at random, is changed in the same way (for digits, avoiding its old value and the values
on the $D$ records before that chain's end, with the same fallback in 7 of the 300 depth-twelve instances). For $D<12$
neither the end nor the decoy redraw avoids the $12-D$ non-end records further up its chain, so the new end digit can equal
one of their values, which the base construction rules out. On the silent variant this happens in 1{,}041 of the 1{,}800 end
copies and 1{,}067 of the 1{,}800 decoy copies with $D<12$; in such an end copy an answer read from a record upstream of the
start node is correct.
\emph{Null}: one non-end record of the other two long chains, chosen at random, is flipped or redrawn (for digits, avoiding its
old value and that chain's end value). \emph{Start}: the start record of the query is flipped or redrawn (avoiding its old value and the queried chain's end value).
Every copy differs from its base prompt in exactly one line, which we check. The evident variant gets only the end and decoy
copies. Copies are generated with separate random streams, so the base prompts are identical across all runs
(\texttt{tasks\_v3\_single.py}).

\emph{Multi-record copies.} On both tasks we also make copies that change every value on the queried chain before its end
(\emph{path}, silent variant only) and copies that change every value on the other five chains (\emph{other}, both variants;
\texttt{tasks\_v3.py}). A placebo on the silent variant of both tasks changes the records upstream of the queried start and the
first record of each short chain, values the correct computation never reads (\texttt{tasks\_v3\_placebo.py}). We use the path
copies only on digit chains, where they test whether an error depends on the path record whose value it matches
(Appendix~\ref{app:more}).

\emph{Dilution variant.} As fsbit silent, with three long chains of 13 records and 33 short chains of 2 (105 records, 36 chain
ends), 300 new instances, and the end, decoy, null and start copies. \emph{Length-matched control.} As fsbit silent, with three
long chains of 33 records and three short chains of 2 (105 records, six chain ends), 300 new instances, the same depths and the
same copies; the queried start node is $D$ arrows before the end of its chain as in the other variants. At depth twelve it therefore has 20 records upstream and, unlike in the main task and the dilution variant, is not a chain root.
\emph{Fixed-chain sizes.} As fsbit silent, with three long chains of 13 records and $n-3$ short chains of 2 for $n=12$ and 18 chain ends (57 and 69 records), 300 new instances per size, the same depths, and only the end and decoy copies, built by the code of the main task (\texttt{tasks\_pool\_fixed.py}). With the main task (six ends, 45 records) and the dilution variant (36 ends, 105 records) they give four pool sizes at one chain length, the prompt growing with the pool.

\emph{Sizes.} 300 instances for the main runs (2{,}100 queries per task and variant, 8{,}400 base queries; 25{,}200 single-record
copies, namely 8{,}400 end, 8{,}400 decoy, 4{,}200 null and 4{,}200 start copies; 12{,}600 multi-record copies, namely 4{,}200 path copies (2{,}100 per task on the silent variant)
and 8{,}400 other copies; and 4{,}200 placebo copies), 300 instances each for the dilution variant and the length-matched control (2{,}100 queries and 8{,}400 copies each) and for the 12- and 18-end conditions of the pool-size series and the two fixed-chain sizes (2{,}100 queries and 4{,}200 copies each), 300 for the
binding task (Appendix~\ref{app:bind}), 600 separate instances for probe training (8{,}400 fsbit queries), and 100 instances for
the budget study (700 queries per task).

\subsection{Prompts, readout and decoding}
\begin{table}[t]
\centering\scriptsize
\caption{Which reader each experiment uses and how its score is read. \emph{Exact}: the summed probability of every token spelling an answer; \emph{top-20}: the same sum over the 20 most probable first tokens (original runs). Confidence is always the log-odds of the chosen answer after renormalizing over the answer options, so any strictly increasing recalibration leaves every AUROC unchanged. Appendix~\ref{app:compute} gives the runs and readout of every table.}
\label{tab:readers}
\setlength{\tabcolsep}{2pt}
\begin{tabular}{p{2.3cm} p{2.9cm} p{3.8cm}}
\toprule
Experiment & Readers & Readout\\
\midrule
Binary chains, six ends & confidence, $P(\text{True})$ & exact (both stored) for Figure~\ref{fig:main}(a) and Tables~\ref{tab:example}, \ref{tab:main}, \ref{tab:readout}, \ref{tab:readout_main}, \ref{tab:decomp}--\ref{tab:unsel}, \ref{tab:chainlen}, \ref{tab:costs} and~\ref{tab:lucky_details}; top-20 for the rest\\
Pool-size series and fixed-chain sizes & confidence, $P(\text{True})$, responses $r$ & exact (both stored)\\
Stronger models (Table~\ref{tab:strong}) & confidence, direct and after reasoning & exact\\
Digit chains, on-path errors & confidence, $P(\text{True})$ & top-20; Gemma-4-31B also exact (both stored; Appendix~\ref{app:readout})\\
Probes & linear probes on the residual stream & activations\\
Serial budget & answer forced after $B$ trace tokens & greedy decoding\\
Wikipedia comparisons & confidence, $P(\text{True})$ over the letters & exact (both stored) for Tables~\ref{tab:wiki2} and~\ref{tab:wiki2d}; top-20 for Tables~\ref{tab:wiki2x} and~\ref{tab:wiki2y}\\
GSM8K, TwoHopFact & answer-line probability, sample entropy & sequence probability\\
BIG-Bench Hard, MMLU, ARC & option-letter confidence, answer-line probability & top-20; exact (both stored) for the rows marked $\dagger$ in Tables~\ref{tab:bbhcf} and~\ref{tab:wol} and the second AUROCs of Table~\ref{tab:trunc}\\
Escalation costs & raw and recalibrated confidence & exact on binary chains, as Table~\ref{tab:main}; elsewhere as in its source table\\
\bottomrule
\end{tabular}
\end{table}
\emph{Direct answer.} System prompt ``You are a precise assistant. Reply with only the final answer, no explanation.''; the
query is followed by ``Reply with a single letter (K or R) and nothing else.'' or ``Reply with a single digit (0-9) and nothing
else.''. We read the next-token distribution at the first assistant position and aggregate the probability of tokens that decode,
after stripping whitespace and parentheses and lower-casing, to an element of the answer space; the aggregated mass exceeds $0.98$ on average for every model. The original runs recorded only the 20 most probable tokens, so
answer-token forms outside that set contributed zero recorded mass, which can create artificial saturation and ties, distinct from the numerical clipping below. The prediction is the argmax of the renormalized distribution, and confidence is the log-odds of its
maximum. \emph{$P(\text{True})$}: the query, then ``Proposed answer: $\hat y$. Is the proposed answer correct? Reply with only True or
False.''; we renormalize the mass on \texttt{True} and \texttt{False}.

\emph{Exact answer mass.} The December runs (\texttt{run\_readout\_full.py}, vLLM 0.30.0) add, on the same prompts and in the same job, the exact log-probability of every vocabulary token whose decoded form, stripped of whitespace and parentheses and lower-cased, is an answer label, requested with vLLM's \texttt{logprob\_token\_ids} in groups of at most 128 ids. The log-probability of a label is the log-sum-exp of those of its spellings, that is, the probabilities of all its spellings are summed (for example 8 to 11 spellings each of \texttt K and \texttt R across the chat models), and the labels are then renormalized as before. $P(\text{True})$ is read the same way over every token that begins with \texttt{true} or \texttt{false}; its prompt proposes the top-20 decision, which differs from the exact-mass decision on at most 120 of the 5{,}400 six-end prompts at depth two or more of any re-read model other than DeepSeek-V4.1-Flash, whose noisy calls disagree on 421 of them (Appendix~\ref{app:readout}). Confidence and $P(\text{True})$ are turned into log-odds exactly as under the top-20 readout, with probabilities clipped at $10^{-9}$ (Appendix~\ref{app:stats}), so an exact-mass score is tied at the clip only when one label's log-probability exceeds the other's by more than $20.7$. On the six-end re-read this happens for at most $0.7\%$ of the 6{,}300 prompts of any model (Gemma-4-31B, against $2.5\%$ under its top-20 readout) and for no exact $P(\text{True})$ score, in all fourteen re-read models (\texttt{results/audit\_r18/clip\_share.py}).
The same files also store the top-20 readout, so Appendix~\ref{app:readout} compares the two readouts on the same prompts. Tables~\ref{tab:example} and~\ref{tab:main}, the decomposition and dilution tables (Tables~\ref{tab:decomp}--\ref{tab:unsel}), the pool-size series and its chain-length controls (Tables~\ref{tab:poolseries}, \ref{tab:pooltests} and~\ref{tab:chainlen}) and the Wikipedia comparisons of Tables~\ref{tab:wiki2} and~\ref{tab:wiki2d} use the exact readout, and Appendix~\ref{app:compute} gives the readout of every table. For the six-end binary chains we re-read the 6{,}300 base, queried-end and decoy prompts of the silent variant for every chat model.

\emph{Reasoning before answering.} The mixture-of-experts models answer directly as described in Appendix~\ref{app:compute}. For the reasoning condition (\texttt{run\_readout\_think.py}), Qwen3.8-Flash-Next receives the same system prompt and question with reasoning enabled, generates greedily until it closes its reasoning block or reaches 8{,}192 tokens, and the answer is read with the exact readout at the first position after the closed block; a block that reaches the limit is closed there and counted as truncated. Each of the original, queried-end and decoy prompts is reasoned about separately, so invariance and the trace refer to the decisions the model returns after reasoning. The run reads the 6- and 36-end conditions of the pool-size series (\texttt{pool\_series.jsonl}, tasks \texttt{fsbitl} and \texttt{fsbitm}; 105 records each): all 300 instances of each size at all seven depths, each query with its original, queried-end and decoy prompts, 12{,}600 prompts in all, the same prompts the direct answers of those two sizes read. Retention at 36 ends after reasoning can therefore be measured at depths two and three, as without it. No $P(\text{True})$ pass follows the reasoning. Two of the 12{,}600 reasoning blocks reached the limit; at depth two or more the median block is $1{,}038$ tokens long with six ends, where the chains have 33 nodes, and $123$ with 36 ends, where they have 13 (\texttt{analyze\_think.py}).

\emph{Chain-of-thought}: ``Work it out step by step. Finish
with a line of the form `Answer: <value>'.'', greedy, at most 1{,}536 tokens. Qwen3 models run with thinking disabled.

\emph{Typed decision model.} We evaluated \texttt{flock-io/this-that-model-1.2}. The cited 1.0 report describes the model
family; we rely on it for nothing specific to version 1.2 and have not established how the 1.2 weights or training differ from
those of 1.0. What we use is the interface the reference package implements for 1.2, a state and a question with a closed list
of options in, a choice and a confidence out (\texttt{TypedDecider}; \texttt{verify\_typed.py}), and its published prompt
format (\texttt{thisthat/prompt.py}, state-first layout, re-implemented in \texttt{run\_typed.py}): ``Context:'' followed by the records, ``Question:'' and the query, then ``Options:''
and one line per value, from ``(A) K'' to ``(B) R'' or ``(A) 0'' to ``(J) 9'', ending with ``Answer: (''. One unpadded bfloat16
Transformers forward pass gives the last-position logits. We restrict the softmax to the designated option-letter tokens,
choose the largest probability, and use its log-odds for confidence. Our decisions agree with the vendor implementation on
396/400 binary and 197/200 digit queries. Maximum-option probabilities correlate at $0.993$ and $0.995$, with median
absolute differences of $0.007$ and $0.010$ (\texttt{verify\_typed.py}). Both loaders used their default revisions.
Upstream histories identify a \href{https://huggingface.co/flock-io/this-that-model-1.2/tree/c4d1c30b8d512d278726de439b8cc81fccc70c8f}{checkpoint revision (\texttt{c4d1c30})}
and a \href{https://github.com/FLock-io/this-that-model/tree/6af11c63c8bb260aa4bed2b7717f33f25decd16e}{reference implementation revision (\texttt{6af11c6})}
for reproducing the comparison. We reconstructed these hashes after the runs from the upstream histories of the run period;
the September jobs did not record resolved revisions. The December pod that downloaded the checkpoint recorded the same revision,
\texttt{c4d1c30} (\texttt{logs/r18\_env.txt}). Rerun in December on the 6- and 36-end prompts of the pool-size series, which
repeat its September prompts, the typed model returns the September decision on $98.6\%$ and $98.5\%$ of the 6{,}300 prompts of
each size, with a median absolute change in confidence of $0.06$ logits (\texttt{results/audit\_r18/rerun\_agree.py}).

\emph{Natural tasks.} System prompt ``You are a precise assistant.''. The direct answer follows an instruction to give only the
final number, letter, Yes/No or short answer. The first runs, which Table~\ref{tab:natural_all} reports for the two Qwen2.5
models, decode greedily for at most 24 tokens and stop at the first line break. Without a prefix, five of the eight models in
Table~\ref{tab:natural_multi} began a chain of thought on many BIG-Bench Hard items, which that protocol cuts off, so for
Table~\ref{tab:natural_multi} the assistant turn is prefilled with ``Answer:'' and we decode greedily for at most 32 tokens with no
stop sequence and keep the first non-empty line. Confidence is the probability of that line's tokens. For six models the line ends
in the end-of-turn token, whose probability is then part of the score (Llama-3.1-8B, Gemma-4-12B, Gemma-4-31B and Qwen2.5-72B on
nearly every item, Qwen3-8B on nearly every GSM8K and TwoHopFact item and about half of the BIG-Bench Hard items, Llama-3.1-70B on
TwoHopFact); end-of-turn markers are removed only before the answer is matched. One model
is the exception to the prefix: Qwen3.8-27B ends its turn right after the prefilled ``Answer:'' on $30\%$ of GSM8K items but answers
every item without it, so for it we use the first runs. The rule, a prefix is used unless it raises the share of non-answers on
GSM8K by more than five points, is fixed in \texttt{analyze\_natural\_multi.py}. It leaves $4.2\%$ of that model's two-hop
composition outputs (123 of 2{,}943) empty; like every output without an answer, they are reported as non-answers and left out of
the AUROC, and counting them as errors would give $0.905$ instead of $0.901$. On TwoHopFact some models decline to name an entity
they do not know; such answers count as errors. A text answer matches when it equals an alias after normalization or one contains
the other as whole words of at least four characters; matching substrings instead changes the two-hop AUROCs by at most $0.002$.
Answer entropy uses ten samples at temperature one, read by the same rule. Chain-of-thought answers are read from a final line
``Answer: ...'' after at most 1{,}024 generated tokens (768 for Llama-3.1-8B and Qwen3-8B, and 512 for Qwen2.5-72B on TwoHopFact;
\texttt{run\_natural.py}). Counted at these caps, at most $2.6\%$ of the GSM8K chains, which enter Table~\ref{tab:natural_gate},
are cut; on BIG-Bench Hard and TwoHopFact up to $10.7\%$ and $10.8\%$ are (Qwen3-8B and Qwen3.8-27B), but those chains enter only
Table~\ref{tab:natural_all} and the pooled figures of the two Qwen2.5 models, of whose chains at most $0.2\%$ are cut. MMLU,
ARC-Challenge and the multiple-choice BIG-Bench Hard tasks are also read with the letter-restricted readout
(\texttt{run\_readout.py}), with the chain tasks' system prompt (``You are a precise assistant. Reply with only the final
answer, no explanation.'') and no ``Answer:'' prefix. The readout renormalizes the next-token probabilities over the option letters,
whose total mass has a median of at least $0.997$ in every model; Gemma-4 opens its answer with a parenthesis, so for it the
readout follows a prefilled ``(''. Its own chains of thought, which the gates of Table~\ref{tab:natural_gate} use on BIG-Bench
Hard, run for at most 1{,}536 tokens; at most $4.7\%$ of the BIG-Bench Hard chains reach the cap (Llama-3.1-8B, $12\%$ on
seven-object deduction), and at most $3.3\%$ of the MMLU and ARC chains and $6.3\%$ of the BIG-Bench Hard chains end without a
readable answer.

\emph{Wikipedia comparisons.} We use the development set of 2WikiMultihopQA \citep{ho2020constructing} as repackaged at
\texttt{huggingface.co/datasets/voidful/2WikiMultihopQA}, with its comparison (3{,}040) and bridge-comparison (2{,}751)
questions, visited in a random order (\texttt{prep\_2wiki.py}). An item is kept when its two options can be parsed from the
question, the gold answer is one of them, its evidence gives exactly two dated facts (for comparison questions the two date
triples, for bridge-comparison questions the two triples after the bridge links), the two years differ and sit in different
paragraphs, each occurs exactly once in its paragraph, and some distractor paragraph (one not among the supporting facts) states
exactly one year; we keep all 1{,}029 eligible comparison questions and the first 1{,}200 eligible bridge-comparison questions.
The end copy takes one of the two deciding years at random and replaces its single occurrence by the other year plus or minus
an integer drawn uniformly from 1 to 10, on the far side, so the order of the two dates and the correct option flip. The placebo
copy picks at random a distractor paragraph whose one year differs from the deciding years and the new year, and shifts that
year by the same amount. The edit is coherent (\texttt{wiki2\_meta.py}) when the moved year keeps its order among the other years
of its paragraph (a birth year stays below, and a death year above, all of them); when a moved birth year leaves at most 105
years to the latest year of its paragraph, and a moved death year at most 105 years after the earliest; and, for a director,
when the first year stated in the paragraph of the film they are linked to falls 15 to 100 years after a moved birth year, or
at most a year after a moved death year. A film is linked to the person its paragraph names as director (``directed by'', else a
biography whose full name the paragraph contains; \texttt{person\_of}), which finds the dataset's own director of the edited film
on 1{,}155 of the 1{,}200 two-lookup items, a different person on 11 and none on 34; where it
finds none, the edited person's film is the option whose paragraph contains their full name or last name. In the analysis,
paragraph titles that contain a colon are matched in full (where a sequel's title extends an option's, as ``Dirty Dancing:
Havana Nights'' does, the option is matched to the paragraph without the subtitle), and a question's direction (later or earlier) is read from its stem,
the words before the two options (the third run's prompts were built before this fix; Appendix~\ref{app:natural}). The two options are shown in random order as (A) and (B) after the ten
paragraphs, each rendered as ``title: text'', with the instruction ``Reply with only the letter of the correct option.'' and the
chain tasks' system prompt; the answer is read with the letter-restricted readout (median letter mass $0.986$ or more in every
model; for Gemma-4 after a prefilled ``(''), and $P(\text{True})$ as on the chains (\texttt{queue\_wiki2.sh}). A second run
(\texttt{prep\_2wiki\_x.py}, \texttt{queue\_wiki2x.sh}) reads four more versions of every item with the same protocol: the original
prompt again; the question and options alone (closed book); a same-paragraph placebo, which shifts by the end copy's amount a
year other than the deciding one in the paragraph the end copy edits, chosen at random among the years that occur once there and
whose shift keeps their order relative to the paragraph's other years (995 items); and, for two-lookup questions, a film-year copy,
which moves the first year stated in the paragraph of one option, chosen at random, one to ten years past the other option's
first year, so that the order of the two films' own years flips while the answer does not (1{,}055 items). A film-year copy is
coherent when the moved year keeps its order relative to the other years of its paragraph and falls within its director's life,
15 to 100 years after their birth and at most a year after their death (\texttt{life\_of}; 511 items). A third run
(\texttt{prep\_2wiki\_y.py}, \texttt{queue\_wiki2y.sh}) reads two more versions of the two-lookup items: the directors' question
without paragraphs, ``Who was born later, [director of X] or [director of Y]?'' (or earlier, or who died later or earlier,
following the question; 1{,}096 items whose two directors are found); and a joint copy, the end copy with the first year of one
film's paragraph also moved past the other's so that the films' order agrees with the new answer, by the film-year copy's rule
but drawn afresh (876 items where it did not already; 453 with the film year coherent).

\emph{Budget study.} The query is followed by ``Follow the arrows one at a time. Write only the name of each node you visit, one
per line, and nothing else. When you reach the node marked (end), finish with a line of the form `Answer: <value>'.'' A greedy trace
is truncated after $B\in\{0,4,8,12,16,24,32,48,64,96,128,192,256,384\}$ tokens and followed by ``Therefore, the final answer is'',
and we read the answer distribution at the next position (\texttt{run\_parallel.py}). Parallel verifiers are eight such traces sampled from the same prompt at temperature $0.8$ (top-$p$
$0.95$), truncated and forced in the same way at budgets 8, 16, 32 and 64. Their score is the share of forced answers equal to
$\hat y$. $B^*(D)$ is the smallest budget on the full serial grid whose forced accuracy closes 80\% of the gap from the
budget-zero forced accuracy to the peak over that grid. We require a peak gain of at least $0.15$. The separately prompted
direct answers in Table~\ref{tab:budget} supply the correctness labels for error detection.

\subsection{Probes}\label{app:probes}
Features are the residual stream at the last prompt token after layers at $\tfrac14,\tfrac12,\tfrac58,\tfrac34,\tfrac78$ and $1$ of the
depth (after the final normalization for the last layer), extracted in bfloat16 with the same prompt as the direct answer. With
$L$ decoder blocks counted from one, the fraction $f$ selects the output of block $fL$, with $fL$ rounded to the nearest integer
and ties to even. Of the four probed models only Qwen2.5-7B ($L=28$) has ties, and its layers are 7, 14, 18, 21, 24 and 28; for
Llama-3.1-8B, Qwen2.5-14B and Qwen2.5-32B ($L=32$, 48 and 64) every $fL$ is an integer. We
standardize each layer on the training instances and project to 256 or 1{,}024 principal components, and call the projection $h$.
The decision enters as $s=2\hat y-1\in\{-1,1\}$. The solving probe predicts
$y$ from $(h,s,sh)$ with the model's correct and incorrect answers reweighted to equal mass over the training set. The detection
probe predicts correctness from the same features. Neither it nor the probe that decodes $\hat y$ from $h$ alone is reweighted.
Linear rules on $(h,s,sh)$ form the same class as those on $(h,\hat y,\hat y h)$ with $\hat y\in\{0,1\}$ in
Appendix~\ref{app:proofs}, one affine rule in $h$ for each decision; with the $\pm1$ coding the $\ell_2$ penalty is symmetric in
the two rules. All three probes are $\ell_2$-regularized logistic regressions with the inverse regularization strength chosen from
$\{10^{-4},10^{-3},\dots,10\}$ by mean validation AUROC in three-fold cross-validation grouped by instance. Probes are trained on
the 6{,}720 prompts of 480 instances, which pool all seven depths and both variants, and evaluated on the 120 held-out instances
separately for each variant and depth group: depth 1, depths 2 and 3, depths 4 and 6, and depths 8 and 12. For the end-invariant
subset we apply the probes to fsbit queries at depth two or more from separate main-run instances and retain decisions unchanged
by the end copy. A probe decoding the model's own answer from the last layer reaches
$0.84$--$0.98$ accuracy, and $1.00$ for every model on answers with a confidence margin above two logits, which checks the
extraction (\texttt{analyze\_probe\_v4.py}).

\subsection{Statistics}\label{app:stats}
AUROC counts ties as one half. Intervals use 1{,}000 instance-bootstrap resamples unless specified. We use 500 for the trace
analysis, component and total-pool tests in \texttt{analyze\_r6.py}, depth tests in \texttt{analyze\_r5b.py} and checks in
\texttt{analyze\_r8.py}. The natural-task gates (Table~\ref{tab:natural_gate}) and the looped-transformer AUROCs use 300.
Table~\ref{tab:toytrace} reports those AUROCs without their intervals, which are in the summaries of the code release.
The main chain AUROCs and the budget table (Table~\ref{tab:budget}) require ten direct answers in each correctness class, probe cells require twenty,
and looped-transformer cells require forty invariant answers and at least five in each class. Smaller descriptive Wikipedia subgroups
are identified in Appendix~\ref{app:natural}. A decision is invariant when its prediction agrees on the base and queried-end
copy. We assign $s^+$ to the world where the invariant decision is correct and $s^-$ to the other. The both-worlds AUROC
compares every $s^+$ with every $s^-$. The binormal summary estimates $\mathrm{sd}(D)$ from differences of score midpoints
on 20{,}000 random pairs of invariant prompts (\texttt{analyze\_trace.py}). The AUROC transfer prediction uses $\sqrt2$ times
the standard deviation of the base scores on all queried-end-invariant prompts in the target condition (\texttt{analyze\_decomp.py}),
rather than the midpoint spread $\mathrm{sd}(D)=\sqrt2\,\mathrm{sd}(m)$. A base score is $s^+$ or $s^-$, that is $m\pm\Delta/2$, so
this scale also reflects the trace. Appendix~\ref{app:more} repeats the 36-end confidence prediction with the midpoint spread.

Under both readouts, log-odds use probabilities clipped at $10^{-9}$, so no score exceeds $20.7$ logits in magnitude.
Clipping ties scores beyond the cutoff and can change mean log-odds. Under the top-20 readout of the original runs, between
clips of $10^{-6}$ and $10^{-12}$, Gemma-4-31B's pooled part moves from $3.18$ to $3.58$ logits on six-end chains
and from $1.74$ to $3.39$ on binding, where $12\%$ of its base confidences equal one in floating point. A few
$P(\text{True})$ cells of the Gemma-4 models move by up to $0.5$ logits. This check varies the transformation of recorded
probabilities, and no clip can restore mass that the top-20 list did not record, which the exact re-read of
Appendix~\ref{app:readout} does. On that re-read Gemma-4-31B's six-end pooled part is $3.18$, $3.51$ and $3.51$ logits at
clips of $10^{-6}$, $10^{-9}$ and $10^{-12}$, and its $P(\text{True})$ pooled part is $1.60$ at all three
(\texttt{results/audit\_r18/clip\_sens.py}). On its binding re-read the pooled part is $1.75$, $2.76$ and $2.84$ logits at the three clips: $40$--$43\%$ of its exact binding confidences exceed $13.8$ logits, but none exceeds $27.6$ (\texttt{results/audit\_r18/bind\_exact\_g4\_31.py}). The copies used the same readout protocol in separate jobs, sometimes on different GPU types.
Re-querying the 2{,}100 silent binary base prompts in a new job flips $2.0\%$, $1.4\%$, $0.2\%$ and $2.3\%$ of the
decisions at depth two or more in Qwen2.5-7B, Llama-3.1-8B, 4-bit Qwen2.5-72B and Gemma-4-31B, respectively.
The null-copy rates are $6.1\%$, $4.9\%$, $5.8\%$ and $4.9\%$. End-minus-decoy differences cancel job noise in expectation
when that noise is exchangeable across edits. Qwen2.5-14B's one-job check reproduces the original paired response to $0.01$
logits (Appendix~\ref{app:more}). A repeated run can move a lucky share by about two points (\texttt{requery\_check.py}; rates in
\texttt{results/requery\_check.json}).

\subsection{Compute and licenses}\label{app:compute}
The original model runs used single NVIDIA A100 or H100 GPUs (80 GB), vLLM for chat-model generation, and Transformers for
the typed model and feature extraction. These runs, including development, took about 115 GPU-hours. The original job
outputs do not record the installed vLLM version, and the queue scripts give only installation evidence. The single-edit and
36-end jobs (\texttt{queue\_single.sh}) for Qwen2.5-1.5B, 3B, 7B, 32B and 72B, Llama-3.1-8B and Qwen3-8B map to unpinned fresh
installs; for Qwen2.5-14B, Qwen3.8-27B, both Gemmas and Llama-3.1-70B the bootstrap requested vLLM 0.30.0 for fresh installs, as
did every length-control chat-model bootstrap (\texttt{queue\_long.sh}). These scripts retained an existing vLLM environment
when present, so the requested pin does not establish every installed version. The budget stage of \texttt{queue\_v3.sh} and
the three Wikipedia queues (\texttt{queue\_wiki2.sh}, \texttt{queue\_wiki2x.sh}, \texttt{queue\_wiki2y.sh}) activate an
existing environment.

The table below maps every table and figure to the runs it reads. \emph{September}: the original runs, with the
installation evidence above. \emph{December}: the runs added in December, with vLLM 0.30.0 installed afresh (below).
\emph{Exact} and \emph{top-20} are the two readouts of Appendix~\ref{app:tasks}; \emph{both}: the two read in the same job.
\begin{center}
\scriptsize
\setlength{\tabcolsep}{3pt}
\begin{tabular}{p{2.1cm} p{9.8cm} p{1.9cm} p{1.6cm}}
\toprule
Result & Runs (queue scripts; runner) & Readout & Environment\\
\midrule
Table~\ref{tab:example} & six-end re-read of Qwen2.5-7B (\texttt{queue\_r18r.sh}; \texttt{run\_readout\_full.py}) & exact & December\\
Table~\ref{tab:main} & six-end re-read (\texttt{queue\_main\_full.sh}, \texttt{queue\_r18r.sh}, for DeepSeek-V4.1-Flash \texttt{run\_ds.sh} and \texttt{split\_ds.py}; \texttt{run\_readout\_full.py}); retention from the pool-size series as Table~\ref{tab:poolseries}; other cells of the row marked $\S$: as Table~\ref{tab:single} & exact; $\S$: option logits & December; $\S$: September\\
Table~\ref{tab:readout} & six-end re-read, pool-size series, Wikipedia re-reads (\texttt{run\_readout\_full.py}) & both & December\\
Table~\ref{tab:readout_main} & six-end re-read as Table~\ref{tab:main}, against the September six-end runs of Table~\ref{tab:single} & both; September top-20 & December; September\\
Table~\ref{tab:trunc} & as Table~\ref{tab:natural_multi}; $\dagger$: second AUROCs, from the letter re-reads (\texttt{queue\_g31\_exact.sh}, \texttt{queue\_e\_exact.sh}; \texttt{run\_readout\_full.py}) & letters top-20; $\dagger$: exact & September; $\dagger$: December\\
Table~\ref{tab:single} & six-end base and end copies (\texttt{queue\_v3.sh}, \texttt{queue\_big.sh}), single-record copies (\texttt{queue\_single.sh}); \texttt{run\_readout.py}, typed model \texttt{run\_typed.py} & top-20 & September\\
Table~\ref{tab:decomp} & six-end re-read as Table~\ref{tab:main}; typed model as Table~\ref{tab:single} & exact; typed model: option logits & December; typed model: September\\
Table~\ref{tab:dilution} & six-end re-read as Table~\ref{tab:main}; its 36-end and length-control prompts, submitted as the 36-end jobs (\texttt{queue\_single.sh}) and length controls (\texttt{queue\_long.sh}), re-read in the pool-size series as Table~\ref{tab:poolseries}; typed model: the September runs, as Table~\ref{tab:single} & exact; typed model: option logits & December; typed model: September\\
Table~\ref{tab:unsel} & as Table~\ref{tab:dilution} & exact; typed model: option logits & December; typed model: September\\
Table~\ref{tab:poolseries} & pool-size series (\texttt{queue\_r18.sh}, \texttt{queue\_r18r.sh}, \texttt{queue\_r18x.sh}, for DeepSeek-V4.1-Flash 6 and 36 ends only, \texttt{run\_ds.sh}; \texttt{run\_readout\_full.py}, typed model \texttt{run\_typed.py}) & exact & December\\
Table~\ref{tab:pooltests} & as Table~\ref{tab:poolseries} & exact & December\\
Table~\ref{tab:chainlen} & six-end re-read as Table~\ref{tab:main}; pool-size series as Table~\ref{tab:poolseries}; 12- and 18-end prompts with 13-node chains (\texttt{pool\_fixed.jsonl}, built by \texttt{tasks\_pool\_fixed.py}; \texttt{queue\_pool\_fixed.sh}, \texttt{queue\_r18r.sh}; \texttt{run\_readout\_full.py}) & exact & December\\
Table~\ref{tab:budget} & budget stage of \texttt{queue\_v3.sh} (\texttt{run\_readout.py}, \texttt{run\_parallel.py}) & top-20, forced answers & September\\
Table~\ref{tab:evident} & evident variant of \texttt{queue\_v3.sh} (\texttt{run\_readout.py}) & top-20 & September\\
Table~\ref{tab:natural_all} & first natural-task runs of Qwen2.5-7B and 72B (\texttt{queue\_a2.sh}, \texttt{queue\_b3.sh}, \texttt{queue\_d1.sh} and their pilots; \texttt{run\_natural.py}, \texttt{run\_readout.py}) & answer line; letters top-20 & September\\
Table~\ref{tab:natural_multi} & \texttt{queue\_nat.sh}, \texttt{queue\_natpf.sh}, \texttt{queue\_mc.sh} (\texttt{run\_natural.py}; letters \texttt{run\_readout.py}) & answer line; letters top-20 & September\\
Table~\ref{tab:natural_gate} & as Table~\ref{tab:natural_multi}, with their chains of thought & answer line; letters top-20 & September\\
Table~\ref{tab:cascade} & direct answers and chains of thought of \texttt{queue\_v3.sh}, \texttt{queue\_big.sh} (\texttt{run\_readout.py}) & top-20 & September\\
Table~\ref{tab:bbhcf} & BIG-Bench Hard copies (\texttt{queue\_big.sh}, \texttt{queue\_e2.sh}, \texttt{queue\_e3.sh}, \texttt{queue\_g31x.sh}, \texttt{queue\_q38e.sh}, \texttt{queue\_bbhcf\_g4.sh}; \texttt{run\_readout.py}); rows marked $\dagger$: re-reads of Gemma-4-31B (\texttt{queue\_g31\_exact.sh}) and of Qwen3-8B, Gemma-4-12B, Qwen2.5-14B and Qwen2.5-32B (\texttt{queue\_e\_exact.sh}; \texttt{run\_readout\_full.py}), chains of thought from the September runs & top-20; $\dagger$: exact & September; $\dagger$: December\\
Table~\ref{tab:wol} & as Table~\ref{tab:bbhcf} & top-20; $\dagger$: exact & September; $\dagger$: December\\
Table~\ref{tab:wiki2} & one-lookup re-read (\texttt{wiki1f.jsonl}) and film-named questions of \texttt{wiki2d.jsonl}, as Table~\ref{tab:wiki2d} & exact & December\\
Table~\ref{tab:wiki2x} & \texttt{queue\_wiki2x.sh}, \texttt{queue\_wiki2y.sh}, against the original and end copies of \texttt{queue\_wiki2.sh} (\texttt{run\_readout.py}) & top-20 & September\\
Table~\ref{tab:wiki2y} & as Table~\ref{tab:wiki2x} & top-20 & September\\
Table~\ref{tab:wiki2d} & director- and film-named questions, one-lookup re-read (\texttt{queue\_r18.sh}, \texttt{queue\_r18r.sh}, \texttt{queue\_r18x.sh}; \texttt{run\_readout\_full.py}) & exact; top-20 alongside & December\\
Table~\ref{tab:costs} & binary chains: direct answers from the six-end re-read as Table~\ref{tab:main}, chains of thought as Table~\ref{tab:cascade}; digit chains as Table~\ref{tab:cascade}; GSM8K and option letters as Table~\ref{tab:natural_multi} & binary direct answers exact; otherwise as the sources & binary direct answers December; otherwise September\\
Table~\ref{tab:toytrace} & looped transformers of Appendix~\ref{app:toy}, trained and read in PyTorch (\texttt{loop/toy.py}, \texttt{loop/grid\_toy.sh}) & model output & September\\
Table~\ref{tab:bind} & \texttt{queue\_bind.sh} (\texttt{run\_readout.py}, typed model \texttt{run\_typed.py}); row marked $\dagger$: Gemma-4-31B re-read (\texttt{queue\_g31\_exact.sh}; \texttt{run\_readout\_full.py}) & top-20; $\dagger$: exact & September; $\dagger$: December\\
Table~\ref{tab:binddecomp} & as Table~\ref{tab:bind} & top-20; $\dagger$: exact & September; $\dagger$: December\\
Table~\ref{tab:lucky_details} & six-end re-read as Table~\ref{tab:main} (\texttt{results/audit\_r18/lucky\_details\_exact.py}); typed model as Table~\ref{tab:single} & exact; typed model: option logits & December; typed model: September\\
Figure~\ref{fig:main} & (a) six-end re-read as Table~\ref{tab:main}, typed model as Table~\ref{tab:single}; (b, c) as Table~\ref{tab:poolseries} & exact; (a) typed model: option logits & December; (a) typed model: September\\
Figure~\ref{fig:probe} & probe and feature stages of \texttt{queue\_v3.sh} (\texttt{run\_readout.py}; \texttt{probe\_feats.py}, Transformers) & activations & September\\
Figure~\ref{fig:budget} & as Table~\ref{tab:budget} & top-20, forced answers & September\\
Figure~\ref{fig:toy} & as Table~\ref{tab:toytrace} & model output & September\\
Table~\ref{tab:strong} & 6- and 36-end pool-size prompts, direct answers as Table~\ref{tab:poolseries} and Qwen3.8-Flash-Next after reasoning (\texttt{run\_readout\_think.py}); \texttt{analyze\_think.py}, \texttt{make\_tab\_strong.py} & exact & December\\
\bottomrule
\end{tabular}
\end{center}

\paragraph{Runs added in December.} In December 2026 we re-read with the exact readout the 6{,}300 base, queried-end and
decoy prompts of the silent six-end binary chains, at all depths, for the twelve chat models and the mixture-of-experts model
Qwen3.8-Flash-Next (\texttt{main\_full.jsonl}; \texttt{queue\_main\_full.sh}, \texttt{queue\_r18r.sh}), and ran the pool-size
series (\texttt{pool\_series.jsonl}, 25{,}200 prompts; \texttt{queue\_r18.sh}, \texttt{queue\_r18x.sh}, \texttt{queue\_r18r.sh})
on the same thirteen models and on the typed model, which reads it with \texttt{run\_typed.py}. On 4 and 5 December the ten chat models from 7B to 72B and Qwen3.8-Flash-Next also read the 12{,}600 prompts of the two fixed-chain sizes (\texttt{pool\_fixed.jsonl}, built by \texttt{tasks\_pool\_fixed.py}; \texttt{queue\_pool\_fixed.sh}, which queues them through \texttt{queue\_r18r.sh} after a pod's other jobs). On 5 December DeepSeek-V4.1-Flash read the 6{,}300 six-end prompts and the 12{,}600 prompts of the 6- and 36-end pool sizes in one job of 18{,}900 prompts (\texttt{run\_ds.sh}), whose output \texttt{split\_ds.py} divides into \texttt{main\_full\_ds41.jsonl} and \texttt{pool\_series\_ds41.jsonl}. The director-named Wikipedia
questions, asked next to the original film-named ones on 1{,}081 two-lookup items in three worlds (\texttt{wiki2d.jsonl},
6{,}486 prompts), and an exact re-read of the original one-lookup items (\texttt{wiki1f.jsonl}, 3{,}087 prompts) cover the ten
main chat models and Qwen3.8-Flash-Next, which also answers after reasoning (\texttt{run\_readout\_think.py}, exact readout
only; Appendix~\ref{app:tasks}). For Gemma-4-31B we also re-read, with the flags of the original runs, the letter-readout items of the natural tasks and of the BIG-Bench Hard interventions after a prefilled ``('' (\texttt{nat\_mcletters.jsonl}, 4{,}422 prompts; \texttt{bbhcf\_letters.jsonl}, 2{,}565), the intervention items themselves (\texttt{bbhcf.jsonl}, 6{,}315) and the 8{,}400 binding prompts (\texttt{queue\_g31\_exact.sh}; Appendix~\ref{app:readout}). On 5 December we re-read in the same way, with the flags of the original runs (\texttt{queue\_e\_exact.sh}), the letter-readout items of the natural tasks of Qwen2.5-7B, Qwen3-8B, Qwen3.8-27B and Qwen2.5-72B without a prefix and of Gemma-4-12B after ``('' (\texttt{nat\_mcletters.jsonl}, 4{,}422 prompts each), the intervention items of Qwen3-8B, Gemma-4-12B, Qwen2.5-14B and Qwen2.5-32B (\texttt{bbhcf.jsonl}, 6{,}315 each), Gemma-4-12B's letter-readout items of the interventions after ``('' (\texttt{bbhcf\_letters.jsonl}, 2{,}565), and Gemma-4-31B's 8{,}400 silent digit-chain prompts, the originals of \texttt{v3\_base.jsonl} at every depth with their queried-end, path and off-chain copies from \texttt{v3\_cf.jsonl} (\texttt{fschain\_silent.jsonl}). Apart from the typed model and the reasoning
condition, every prompt is read with both readouts in the same job by \texttt{run\_readout\_full.py}, whose two readouts differ by read noise for DeepSeek-V4.1-Flash (Appendix~\ref{app:readout}). The pool-size series of Llama-3.1-70B and
Qwen3.8-27B were each read by two jobs with the same engine flags but different batches, one on a single A100 from the start
of \texttt{pool\_series.jsonl} and one on an H200 in reverse order; \texttt{merge\_rev.py} joined them by prompt id, keeping the
forward job's row where both exist (\texttt{pool\_rev.sh}), and on the 1{,}800 prompts that both jobs read their exact
decisions agree on 1{,}799 and 1{,}779 (\texttt{results/audit\_r18/rerun\_identical.py}). Every pod installed
vLLM 0.30.0 afresh. The pods of the first launch recorded PyTorch 2.13.0, Transformers 5.26.0, NVIDIA driver 595.112.07 and the
checkpoint revisions below (\texttt{logs/r18\_env.txt}). Those pods were terminated on 4 December; their replacements installed vLLM 0.30.0 the same way
(\texttt{bootstrap\_nat.sh}, and for Qwen3.8-Flash-Next a variant that also pins PyTorch and Transformers to the versions
above) and resumed each interrupted output from its saved rows (\texttt{queue\_r18r.sh}). The two replacements still
running when we checked on 5 December recorded the same versions and driver and, for the four checkpoints they held, the same
revisions; the other replacements had been deleted without a record. No pod logged the revision of the bfloat16 Qwen2.5-32B checkpoint, whose
download requested none; the hash below is the Hub's main revision, unchanged since September 2024. The dense models ran on
single A100, H100, H200 or L40S GPUs.
Gemma-4 and Qwen3.8-Flash-Next were loaded with image and video inputs switched off, and DeepSeek-V4.1-Flash with image inputs
switched off, which skips the vision encoder's memory profiling and leaves the language model unchanged. Both mixture-of-experts
models answer in their chat mode (\texttt{enable\_thinking=False}), Qwen3.8-Flash-Next except in the reasoning condition.
Gemma-4-31B, Qwen3.8-27B, Qwen2.5-32B and the 70B and 72B models ran with \texttt{enforce\_eager}, Qwen3.8-Flash-Next with
tensor parallelism over two H200 GPUs, and DeepSeek-V4.1-Flash with tensor parallelism over four B300 GPUs. Its pod, launched on
5 December, installed vLLM 0.30.0 afresh with every package pinned to the versions of the Qwen3.8-Flash-Next pod, added the CUDA
13.0 compiler packages (\texttt{run\_ds.sh}), and recorded PyTorch 2.13.0, Transformers 5.26.0, driver 595.112.07 and revision
\texttt{08c8657}, the revision that a first-launch pod had recorded when it downloaded the checkpoint without running it
(\texttt{logs/r18\_env.txt}). Starting its engine took about 30 minutes and reading the 18{,}900 prompts under four minutes.
The sizes we give for the two mixture-of-experts models (180B and 763B) are the parameter totals of their checkpoints, which
include large lookup tables read sparsely by token: Qwen3.8-Flash-Next has 125B transformer parameters, a 51B n-gram embedding
and a 4B multi-token-prediction head, and DeepSeek-V4.1-Flash a 552B backbone and 196B of Engram memory, as their model cards
state.
\begin{center}
\scriptsize
\begin{tabular}{l l}
\toprule
Checkpoint & Revision\\
\midrule
Qwen/Qwen2.5-\{1.5B,3B,7B,14B\}-Instruct & \texttt{989aa79}, \texttt{aa8e725}, \texttt{a09a354}, \texttt{cf98f3b}\\
Qwen/Qwen2.5-32B-Instruct; Qwen/Qwen2.5-72B-Instruct-AWQ & \texttt{5ede1c9}; \texttt{698703e}\\
unsloth/Llama-3.1-8B-Instruct; hugging-quants/\ldots-70B-\ldots-AWQ-INT4 & \texttt{4699cc7}; \texttt{2123003}\\
Qwen/Qwen3-8B; Qwen/Qwen3.8-27B & \texttt{b968826}; \texttt{3756181}\\
google/gemma-4-12B-it; google/gemma-4-31B-it & \texttt{43c9d01}; \texttt{842da37}\\
flock-io/this-that-model-1.2 & \texttt{c4d1c30}\\
Qwen/Qwen3.8-Flash-Next-FP8; deepseek-ai/DeepSeek-V4.1-Flash-1017 & \texttt{7fb48d7}; \texttt{08c8657}\\
\bottomrule
\end{tabular}
\end{center}
Read with the original top-20 readout, the December jobs return the September decision on $97.3$--$99.9\%$ of the 6{,}300
six-end prompts in each of the twelve chat models with September runs, and on $96.9$--$100\%$ of the 6- and 36-end prompts of the
pool-size series, which repeat the September length-control and 36-end prompts, in each of the same models (Gemma-4-31B returns
the September decision on all 12{,}600 and the September probabilities on all but three). At depth two or more the six-end base decisions of
Qwen2.5-7B, Llama-3.1-8B, Qwen2.5-72B and Gemma-4-31B change in $2.0\%$, $1.6\%$, $0.1\%$ and $2.3\%$ of queries, close to the
rates of a repeated job (Appendix~\ref{app:stats}), and the median absolute change in confidence is at most $0.25$ logits in every model
(\texttt{results/audit\_r18/rerun\_agree.py}, \texttt{rerun\_identical.py}).

Qwen2.5, Qwen3 and Qwen3.8-27B
are released under Apache~2.0 (Qwen2.5-3B and 72B under the Qwen license, Qwen3.8-Flash-Next under the Qwen Community License~1.0), Llama-3.1 under the Llama~3.1 Community License,
Gemma-4 under Apache~2.0, DeepSeek-V4.1-Flash and this-that-model-1.2 under MIT. GSM8K and MMLU are MIT-licensed,
BIG-Bench Hard and ARC are under Apache~2.0 and CC~BY-SA~4.0 respectively, TwoHopFact under CC~BY~4.0, and 2WikiMultihopQA
under Apache~2.0.

%% file: sec_readout_sensitivity.tex
\section{Exact Answer Mass and the Top-20 Readout}
\label{app:readout}
\paragraph{Both readouts in the same jobs.}
Every December run of \texttt{run\_readout\_full.py} stores, for each prompt, the original readout and the exact mass of every token that spells an answer, read by separate greedy calls on the same batch of prompts in the same job (Appendix~\ref{app:tasks}), so the two can be compared without any change of prompt, batch or sampling between them. The exact probability of a label is the softmax, over the answer labels, of the log-sum-exp of its tokens' log-probabilities (\texttt{run\_readout\_full.py}), and the analyses clip it at $10^{-9}$ before taking log-odds, as they clip the top-20 readout. The clip therefore still ties scores where a model is nearly certain. At depth two or more it binds for $0.15$--$0.20\%$ of the exact binary-chain confidences of Gemma-4-31B, Qwen3-8B and Qwen2.5-14B, for at most $0.08\%$ of those of the other re-read models, DeepSeek-V4.1-Flash included, and of the pool-size prompts, and for no exact $P(\text{True})$ score on either set. On the one-lookup Wikipedia items it binds for $67.1\%$ of Gemma-4-31B's exact confidences, against $70.3\%$ under the top-20 readout of the same jobs, for $10.8$--$45.4\%$ of those of Qwen3-8B, Qwen2.5-72B, Qwen2.5-14B and Qwen2.5-32B, within $0.1$ points of their top-20 shares, and for at most $0.06\%$ of the other six models'; on the two-lookup items, asked about the films and about the directors, the shares are $45.8\%$ for Gemma-4-31B ($48.4\%$ under the top-20 readout) and at most $31.9\%$ for the others (\texttt{audit\_exact\_clip.py}).
Table~\ref{tab:readout} compares the readouts prompt by prompt for every model re-read on each item set, its rows ordered by how often the top-20 list lacks a token of some answer label. Gemma-4-31B's list lacks one on $2.5\%$ of its binary-chain and $0.8\%$ of its pool-size prompts and on $76\%$ and $54\%$ of its prompts on the one- and two-lookup Wikipedia items, the lists of Qwen2.5-32B, Qwen2.5-14B and Qwen2.5-72B on at most $4.0\%$ of their Wikipedia prompts, DeepSeek-V4.1-Flash's on one binary-chain prompt, on which it holds no answer token at all (see below), and no other model's on any prompt. Apart from that prompt, the missing label is never the exact-mass decision, and it is the correct answer, which the table counts as missing, only on Wikipedia prompts ($3.0\%$ and $3.2\%$ of Gemma-4-31B's, at most $0.06\%$ of the others'). The answer tokens carry on average at least $0.995$ of the next-token probability in every model and set except on Qwen3.8-27B's one- and two-lookup Wikipedia items ($0.974$ and $0.980$), so renormalizing over the labels discards little, and the two readouts reach the same decision on all but at most $0.1\%$ of prompts in every model except the three smallest Qwen2.5 models, the two Qwen3.8 models and DeepSeek-V4.1-Flash. In these six models the two greedy calls behind the readouts disagree numerically often enough to matter. DeepSeek-V4.1-Flash, whose calls disagree on $7.7\%$ of its binary-chain and $8.9\%$ of its 6- and 36-end pool-size decisions, is treated separately below. The confidences of the three Qwen2.5 models lie on a grid under both readouts, of $0.25$ logits on every binary-chain and pool-size prompt of Qwen2.5-3B and on $91$--$94\%$ of Qwen2.5-7B's, as bfloat16 logits of magnitude between 32 and 64 would, and of $0.125$ logits on the rest of Qwen2.5-7B's and on all of Qwen2.5-1.5B's, and the two calls place $15$--$51\%$ of these prompts a grid step or more apart. The $0.2$--$2.3\%$ of their chain decisions that change all lie within $0.5$ logits of even odds, nearly all at even odds under one call; prompts that both calls put exactly at even odds keep their decision. The grid belongs to the model's logits rather than to the readout, and it is why the scores of the worked example in Table~\ref{tab:example} move in steps of $0.25$. The calls of Qwen3.8-Flash-Next agree to within $0.1$ logits on its binary chains but not on $2\%$ of its pool-size prompts or $22\%$ and $17\%$ of its prompts on the one- and two-lookup Wikipedia items, and $0.2\%$, $0.6\%$ and $0.7\%$ of its decisions on these three sets change, all within $2.1$ logits of even odds. Those of Qwen3.8-27B differ by more than $0.1$ logits on $2.2\%$ of its pool-size and $1.4\%$ of its one-lookup prompts, and $0.3\%$ of its pool-size decisions change, all within $0.25$ logits of even odds. The pool-size comparison that follows covers five of the re-read models, Qwen2.5-7B, Llama-3.1-8B, Qwen3-8B, Gemma-4-12B and Qwen2.5-14B. For confidence, the readout does not change the pool-size results of these five models: the ratio of the 36-end to the six-end decoy response at depths two and three moves by at most $0.011$ between the readouts, and the specific part at those depths by at most $0.016$ logits at six ends and $0.003$ at 36 ends. The 36-to-six ratio for the specific part moves visibly only where its six-end denominator is small: for Qwen2.5-7B it is $1.72$ with exact mass and $1.47$ with the top-20 readout, on a six-end specific part of $0.10$ and $0.12$ logits, and Llama-3.1-8B's six-end specific part is $-0.002$ logits under both readouts, so its ratio carries no information. $P(\text{True})$ is another matter for Gemma-4-12B. Its top-20 list holds only one of True and False on $39\%$ of the six-end and $12\%$ of the 36-end pool-size prompts at depth two or more, and with exact mass its $P(\text{True})$ specific part on six-end decisions that neither copy changes falls from $0.33$ to $0.00$ logits and its 36-end pooled part from $0.13$ to $0.06$; in the other four models these parts move by at most $0.01$ logits (\texttt{audit\_pool\_readout.py}, with the code of \texttt{analyze\_pool\_series.py}).
\input{tab_readout}

\paragraph{The main table under both readouts.}
Table~\ref{tab:readout_main} recomputes the cells of Table~\ref{tab:main} from the re-read six-end binary chains under both readouts of the same jobs, for the fourteen chat models re-read so far (\texttt{audit\_readout\_main.py}, which calls the code of \texttt{analyze\_main\_full.py}). Apart from the one DeepSeek-V4.1-Flash prompt above, Gemma-4-31B is the only one of them whose top-20 list lacked a label, on 35 of its 5{,}400 prompts at depth two or more (12 original, 8 queried-end and 15 decoy prompts). The missing label was always the losing one, so no decision changes, and its lucky share, both-worlds AUROC and pooled and specific parts move by at most $0.008$; dropping the 30 triples that contain such a prompt moves the two parts to $3.49$ and $0.81$ logits under either readout. Its $P(\text{True})$ pooled part does change, from $1.95$ to $1.60$ logits. On 147 of the 5{,}400 prompts its top-20 list held only True or only False tokens, which puts the log-odds of $P(\text{True})$ at the clip, $\pm20.7$; without the 107 triples that contain such a prompt the part is $1.61$ under both readouts, so these prompts account for the whole difference. With exact mass the interval of its $P(\text{True})$ specific part narrows from $[-0.08, 0.31]$ to $[0.01, 0.23]$ around the same $0.11$ logits.

In the twelve models other than Gemma-4-31B and DeepSeek-V4.1-Flash no label was missing, and the top-20 $P(\text{True})$ was one-sided in no model but Gemma-4-31B. The readouts differ on at most 120 of 5{,}400 decisions (Qwen2.5-3B, whose AUROC is $0.50$; 46 for Qwen2.5-1.5B, 30 for Qwen2.5-7B and at most four elsewhere), each within $0.5$ logits of even odds, and they move the lucky share by at most $0.006$, the AUROC by at most $0.002$, and the pooled and specific parts by at most $0.011$ logits for confidence and $0.015$ for $P(\text{True})$. Running the prompts again in the new environment matters more than the readout. In the dense models, all of which have a September run, the rerun's top-20 decisions differ from the original ones on $0.1$--$2.6\%$ of the prompts at depth two or more, and relative to the original values, under either readout, the lucky share moves by at most $0.013$ (Qwen2.5-3B with exact mass; $0.010$ for Qwen2.5-32B under the top-20 readout), the AUROC by at most $0.004$ (Qwen2.5-1.5B), the pooled and specific parts of confidence by at most $0.04$ and $0.05$ logits (both Qwen2.5-32B), and those of $P(\text{True})$ by at most $0.05$, apart from Gemma-4-31B's pooled $P(\text{True})$ part. Qwen2.5-32B's specific part, $0.21$ [$0.04$, $0.39$] in September, is $0.16$ [$-0.003$, $0.35$] in the rerun under either readout, so its interval now reaches zero; the only other interval of a pooled or specific part that reaches zero in one run and not in the other is that of Gemma-4-31B's exact-mass $P(\text{True})$ specific part above. Below the rule, where no September run exists, the two readouts of Qwen3.8-Flash-Next agree on every decision and every cell; those of DeepSeek-V4.1-Flash differ on 421 decisions, because its two calls do not return the same scores (below).

For these fourteen models no conclusion of Sections~\ref{sec:exp}--\ref{sec:discussion} that rests on Table~\ref{tab:main} changes. Under both readouts the ten dense models from 7B to 72B stay within the ranges quoted there for the lucky shares, the both-worlds AUROCs of confidence ($0.59$--$0.79$) and of $P(\text{True})$ ($0.51$--$0.72$) and the pooled response ($0.23$--$3.51$ logits), and their $P(\text{True})$ specific parts within $\pm0.12$ logits (from $-0.08$ to $0.12$ with exact mass); Qwen2.5-1.5B and Qwen2.5-3B stay outside the ranges for the lucky share, the confidence AUROC and the pooled response, as they were. Below the rule, Qwen3.8-Flash-Next's both-worlds AUROCs of confidence and $P(\text{True})$ ($0.70$ and $0.63$), its pooled response ($0.39$ logits) and its $P(\text{True})$ specific part ($0.03$ logits) fall inside these ranges, while $60\%$ of its correct answers are lucky, just below the $61$--$78\%$ of the dense models from 7B to 72B other than Gemma-4-31B. DeepSeek-V4.1-Flash falls inside every range under either readout, with $63$--$64\%$ of its correct answers lucky, AUROCs of $0.69$--$0.70$ for confidence and $0.59$ for $P(\text{True})$, a pooled response of $0.62$--$0.64$ logits and a $P(\text{True})$ specific part of $-0.10$ to $-0.08$ logits. What moves is the size of Gemma-4-31B's pooled $P(\text{True})$ response, on which no conclusion rests.
\paragraph{DeepSeek-V4.1-Flash is read with noise.}
The two readouts of a prompt come from two greedy calls of the same job, one that returns the 20 most probable first tokens and one that returns the log-probability of every answer token, and the $P(\text{True})$ prompt, which proposes the top-20 decision, is read both ways as well. Where the top-20 list holds both labels, the two calls of every other re-read model agree closely: on the six-end chains and the 6- and 36-end pool-size prompts their answer log-odds differ with a standard deviation of at most $0.17$ logits (Qwen2.5-3B), and of less than $0.05$ outside the three smallest Qwen2.5 models, and their decisions differ on at most $2.3\%$ of prompts. The calls of DeepSeek-V4.1-Flash do not agree. Its top-20 list holds both labels on all but one of its 18{,}900 prompts, so truncation plays no part, yet the two log-odds differ with mean $0.00$ and standard deviation $0.51$ logits on the binary chains and $0.55$ on the pool-size prompts, with a correlation of $0.97$ and $0.96$. Both calls place the log-odds on a grid of $0.125$ logits, on which the median difference is two steps on the binary chains and three on the pool-size prompts and the largest is $3.75$ logits. The decisions differ on 483 of the 6{,}300 binary-chain and 1{,}120 of the 12{,}600 pool-size prompts, mostly close to even odds: in the exact call these prompts lie a median of $0.25$ logits from it, against $1.0$--$1.25$ logits for all prompts, and none lies more than $2.4$ logits away. The two reads of each $P(\text{True})$ prompt differ with a standard deviation of $0.72$ and $0.70$ logits. On one decoy prompt the top-20 call returned no answer token, its most probable first token being the start of a node name, while the exact call put $0.999$ of the mass on the two labels. Both calls send the same prompts with the same weights and greedy settings and differ only in the log-probabilities they request, so the difference is noise of the serving stack rather than of either readout. We did not trace its source.

Its numbers in the paper come from the exact call, as for every model, and the top-20 call is an independent second read of the same prompts. Computed from that second read by the same code, its row of Table~\ref{tab:main} moves by at most $0.012$ in accuracy, switch rates and lucky share, $0.007$ in AUROC and $0.021$ logits in the pooled and specific parts, well within the intervals. Its 36-end retention of the decoy response becomes $0.28$ [$0.19$, $0.37$] instead of $0.21$ [$0.11$, $0.31$], and that of the specific part $1.80$ instead of $1.84$. Its cells in Table~\ref{tab:strong} move by at most $0.04$ (the 36-end specific part, $0.22$ against $0.26$ logits). Its $P(\text{True})$ prompt proposes the top-20 decision, which on 421 of the 5{,}400 prompts at depth two or more is not the decision of the exact call, and taking the proposed answer as the decision moves the specific part of $P(\text{True})$ from $-0.10$ to $-0.13$ logits [$-0.21$, $-0.05$].

Within one call the original and the edited prompt carry their own noise, so part of each switch rate is noise. Read twice, $8.1\%$ of the original decisions at depth two or more change (145 of 1{,}800), against switch rates of $23.3\%$ under the queried-end edit and $18.5\%$ under the decoy edit. Taken across the calls, with the original from one and the copy from the other, the switch rates are as high as within a call ($22.9$--$23.1\%$ and $17.3$--$18.1\%$, against $22.8$--$23.3\%$ and $17.3$--$18.5\%$), so the two prompts of a pair do not share their noise. Decisions taken from the mean of the two calls' log-odds, which halves the noise variance, switch only slightly less often ($22.3\%$ and $16.9\%$). On the 1{,}535 and 1{,}533 pairs that both calls decide alike the edits switch $18.4\%$ and $12.2\%$ of decisions, but these pairs lie away from even odds, where any edit switches less, so their shortfall of five to six points overstates the part of each switch rate that is noise. Read noise adds to both rates and, if anything, shrinks their difference, the share of decisions that follow the queried end beyond the decoy: that difference is $4.8$ points in the exact call, $5.4$ in the top-20 call and in the mean of the two calls, and $6.2$ on the pairs that both calls decide alike. DeepSeek-V4.1-Flash's rows should therefore be read for their pattern, which holds under either read: most correct answers are lucky, the trace is mostly pooled at six ends, and the specific part keeps more of its size at 36 ends than the pooled part. Differences of a few hundredths between it and the other models, or of a few points in its switch rates, lie within its read noise (\texttt{results/audit\_r18/ds41\_read\_noise.py}).

\input{tab_readout_main}

\paragraph{Analyses first run with the top-20 readout.}
For every analysis first run with the top-20 readout we counted, in the stored outputs, the prompts whose top-20 list contains no token of some answer option, and for $P(\text{True})$ those whose list holds only True or only False tokens, which sets the score to $0$ or $1$ and its log-odds to the clip (\texttt{audit\_truncation.py}). Where such prompts exceeded $1\%$ we had recomputed without them the AUROCs that the paper reports. That filter selects on the scores, because an option drops out of the list only when the model is nearly sure of another, so the recomputed values indicate the size of the effect rather than correct it. Every model and item set for which we computed such a filtered value has since been re-read with both readouts in the same jobs, and the paragraphs below report the exact mass on all prompts, quoting the filtered values only for comparison.

On digit chains (silent, depth two or more, 1{,}800 original and 1{,}800 queried-end prompts per model) no confidence of the twelve chat models reaches the clip in the original runs. Only the Gemma-4 models ever lose a digit from the list: Gemma-4-12B on $0.8\%$ and $0.9\%$ of the original and queried-end prompts, Gemma-4-31B on $21.8\%$ and $22.3\%$ (the correct digit on $0.9\%$ and $0.5\%$). Gemma-4-31B's $P(\text{True})$ is one-sided, and so at the clip, on $6.9\%$ and $5.8\%$. We re-read Gemma-4-31B's 8{,}400 silent digit-chain prompts, the originals at every depth with their queried-end, path and off-chain copies, with both readouts in the same jobs (\texttt{results/audit\_r18/fschain\_exact\_g4\_31.py}). The rerun's top-20 lists still miss a digit on $21.7\%$ and $22.3\%$ of the original and queried-end prompts, but the missing digits carry at most $10^{-6}$ of exact mass (median $3\times10^{-9}$), and with exact mass no confidence or $P(\text{True})$ reaches the clip. The two readouts of the rerun reach the same decision on every original, queried-end and path prompt and on all but 5 of the 2{,}100 off-chain copies, and its top-20 decisions differ from the September ones on $3.4$--$4.8\%$ of the prompts of each copy at depth two or more. With exact mass on all prompts, $P(\text{True})$ ranks off-path errors higher with AUROC $0.577$ [$0.532$, $0.618$], against $0.570$ [$0.526$, $0.613$] originally (862 errors against 870), confidence ranks on-path errors higher with $0.498$ [$0.458$, $0.538$] against $0.526$ [$0.485$, $0.568$], and on end-invariant decisions (747 against 753) confidence and $P(\text{True})$ reach $0.588$ and $0.637$ against $0.583$ and $0.632$. The rerun's top-20 readout gives all four values to within $0.001$, so the drop of the on-path confidence AUROC comes from running the prompts again and not from the readout. Dropping the affected prompts, as we did before the re-read, had given $0.574$, $0.530$, $0.589$ and $0.638$. Appendix~\ref{app:more} and Table~\ref{tab:cascade} keep the original run, as Tables~\ref{tab:natural_multi} and~\ref{tab:natural_gate} do for the letters, and their conclusions hold for the rerun. Gemma-4-31B's on-path confidence interval includes one half in both runs, and only the range of lower ends quoted in Appendix~\ref{app:more} would widen, to $0.46$--$0.58$. On the path copies its excess over the other-record baseline is $0.01$ [$-0.02$, $0.03$] instead of $0.02$ [$0.00$, $0.04$], its excess over the position-matched baseline $0.00$ [$-0.02$, $0.02$] instead of $-0.01$ [$-0.03$, $0.01$], and its on-path and other errors change under the copy at rates of $0.34$ and $0.36$ instead of $0.34$ and $0.38$. In its digit-chain row of Table~\ref{tab:cascade} the captured shares move by at most $0.011$ (confidence $0.50$ [$0.46$, $0.55$] instead of $0.51$ [$0.47$, $0.56$]), the escalation shares not at all, and the oracle's chain-of-thought tokens per query from $70$ to $71$.

Outside the two Gemma-4 models no top-20 $P(\text{True})$ is one-sided in any stored chain, binding, natural-task or BIG-Bench Hard intervention run. (Gemma-4-12B's equals $0.5$ exactly on up to $5.3\%$ of chain prompts; on the re-read binary chains these are ties between listed True and False tokens, whose exact $P(\text{True})$ lies within $2\times10^{-4}$ of $0.5$.) Gemma-4-31B's is one-sided on $2.1$--$3.6\%$ of the six-end binary-chain prompts of each copy, which the exact readout above replaces, on $95$--$96\%$ of its 36-end and length-matched (105-record) prompts, on $25$--$27\%$ of its binding prompts, on $0.8\%$, $11.4\%$ and $9.5\%$ of its GSM8K, TwoHopFact and BIG-Bench Hard verifications, and on $22$--$59\%$ of the items of its letter-readout runs, whose exact re-read has none one-sided but still puts $P(\text{True})$ at the clip on $65\%$ of the MMLU, $86\%$ of the ARC-Challenge and $52\%$ of the other BIG-Bench Hard items, and on no state-tracking item; Gemma-4-12B's is one-sided on $11$--$12\%$ of its 36-end and $36$--$39\%$ of its length-matched prompts and on $9.5\%$ of its state-tracking letter items, whose exact re-read has none one-sided or at the clip. The $P(\text{True})$ magnitudes of the two Gemma-4 models on 105-record prompts therefore hold only under exact mass, which for Gemma-4-12B changes them as described above.

On binding only Gemma-4-31B is affected: in the original runs a label is missing on $11.8$--$13.9\%$ of the prompts of each copy, and $P(\text{True})$ is one-sided on $24.8$--$26.8\%$. Its rows of Tables~\ref{tab:bind} and~\ref{tab:binddecomp} now come from an exact re-read of these prompts, whose top-20 decisions differ from the original ones on 3 of 7{,}200 at depth two or more (\texttt{results/audit\_r18/bind\_exact\_g4\_31.py}). The missing label was always the losing one, and the clip still binds for $9.5$--$11.4\%$ of the exact confidences of each copy, so confidence hardly moves: its AUROC is $0.725$ under both readouts of the rerun ($0.731$ originally), and its pooled and specific parts are $2.76$ and $2.30$ logits, against $2.75$ and $2.37$. The one-sided lists had inflated $P(\text{True})$, whose exact score reaches the clip on under $1\%$ of the prompts: its AUROC is $0.637$ against $0.635$, but its pooled part falls from $2.27$ to $1.71$ logits and its specific part from $0.37$ to $0.17$, whose interval still includes zero. The filter used before the re-read put the two pooled parts at $2.15$ and $1.34$, below the exact values, because it selects on the scores; on the triples it retains, the two readouts of the rerun agree to $0.02$ logits. Under exact mass Gemma-4-31B's confidence trace on binding is about as specific as it is pooled, its $P(\text{True})$ trace is almost entirely pooled, and at the $10^{-9}$ clip all four parts lie within $0.1$ logits of their unclipped values.

The BIG-Bench Hard intervention items of Tables~\ref{tab:bbhcf} and~\ref{tab:wol} were read the same way in the original runs. In those runs some option is missing in the original, end or start copy of more than $1\%$ of the items of a group for Qwen3-8B ($8\%$ and $36\%$ of its five- and seven-object tracking items), Qwen2.5-14B and Qwen2.5-32B ($1.2$--$4.4\%$ of these items) and Gemma-4-31B ($8\%$ and $27\%$ of them, and $6$--$40\%$ of its web-of-lies items), and $P(\text{True})$ is one-sided on $30\%$ of Gemma-4-12B's seven-object items and on $15\%$ and $91\%$ of Gemma-4-31B's five- and seven-object items and $2.4\%$ of its BIG-Bench Hard web-of-lies items. For the other five models no option is missing and no $P(\text{True})$ is one-sided on any item these tables read. We re-read the 6{,}315 intervention prompts of the five affected models with both readouts in the same jobs, and the tracking items of the two Gemma-4 models also after the prefilled ``('' of their original runs. Their rows in both tables now report the exact mass with the original chains of thought (\texttt{results/audit\_r18/bbhcf\_exact\_all.py}, which for Gemma-4-31B reproduces \texttt{bbhcf\_exact\_g4\_31.py}). Nothing in either table is filtered. The rerun's top-20 decisions match the original ones on $97.2$--$99.5\%$ of the tracking or web-of-lies prompts of each model, and its two readouts disagree on none of Qwen3-8B's 6{,}315 decisions, on 1 of Qwen2.5-14B's, 4 of Qwen2.5-32B's, 9 of Gemma-4-31B's and 25 of Gemma-4-12B's. The options missing from the rerun's top-20 lists carry at most $8.4\times10^{-4}$ of exact mass for Qwen3-8B, whose list still misses an option on $8\%$ and $35\%$ of its five- and seven-object items, at most $5\times10^{-8}$ for Gemma-4-31B and at most $5\times10^{-9}$ for the two Qwen2.5 models, and for these three models most of them carry less than the $10^{-9}$ clip. With exact mass the clip still binds for some option on $12$--$20\%$ of the items of each tracking group of Qwen2.5-14B, as it did under the top-20 readout, on up to $8\%$ of those of a Qwen2.5-32B group, on $0.8$--$20\%$ of a Gemma-4-31B tracking group and $6$--$42\%$ of one of its web-of-lies groups, and on at most $1.6\%$ of those of Qwen3-8B. No exact score of Gemma-4-12B reaches the clip, and no exact $P(\text{True})$ of Gemma-4-31B on an original tracking item.

Against the original rows, the shares of Table~\ref{tab:bbhcf} that follow the end or the start move by at most $0.024$ (Qwen2.5-14B, five objects, end from $0.42$ to $0.39$), and the other shares by at most $0.04$ (Qwen3-8B, five objects, early and placebo). The AUROCs on independent answers move by up to $0.13$, and the four largest moves lie in cells of 41 to 54 answers: $P(\text{True})$ from $0.46$ to $0.33$ for Qwen2.5-32B on seven objects and from $0.34$ to $0.43$ for Qwen2.5-14B on five, and confidence from $0.49$ to $0.57$ for Qwen2.5-32B on seven objects and from $0.46$ to $0.54$ for Qwen2.5-14B on the BIG-Bench Hard web-of-lies items. Gemma-4-31B's AUROCs move by at most $0.055$ (confidence at four to eight relations, from $0.45$ to $0.50$, on 23 answers). In these five cells the rerun's top-20 readout gives the exact value to within $0.002$, so their moves come from running the prompts again. The next largest move, Qwen3-8B's confidence on five objects (from $0.63$ to $0.71$, 86 answers), is split between the two, since the rerun's top-20 readout gives $0.67$. The readout itself, exact mass against the rerun's top-20 list, moves the shares by at most $0.012$ and the AUROCs by at most $0.071$. The largest readout effects are Gemma-4-12B's $P(\text{True})$ AUROC on seven objects, $0.56$ with exact mass on 56 answers against $0.49$ under the rerun's top-20 readout and $0.51$ originally, where dropping the one-sided items had given $0.57$ (174 of 250 items), Gemma-4-31B's confidence AUROC on three objects ($0.56$ against $0.50$, 43 answers) and Qwen3-8B's $P(\text{True})$ AUROC on five objects ($0.35$ against $0.40$, 86 answers). For Qwen2.5-14B and Qwen2.5-32B the two readouts give the same shares and AUROCs within $0.01$. Qwen2.5-32B's AUROCs on the generated web-of-lies items with at most three relations, blank in the original table, are now computed from 21 independent answers. The agreement AUROC moves by at most $0.03$. Dropping the affected items had taken Qwen3-8B's on seven objects from $0.92$ to $0.89$, and with exact mass it is $0.91$. The claims made from Table~\ref{tab:bbhcf} in Appendix~\ref{app:natural} hold for the exact rows: the agreement AUROC stays within $0.66$--$1.00$ and at $0.80$ or more outside the cells named there, and the early share exceeds the placebo share in 16 of the 40 cells, as before.

In Table~\ref{tab:wol} the original yes/no lists of Qwen3-8B, Gemma-4-12B, Qwen2.5-14B and Qwen2.5-32B never missed an option, and their exact rows differ from the original ones by at most $0.039$ in a share (Qwen3-8B's lucky share at two or three relations, from $0.63$ to $0.67$) and $0.025$ in an AUROC, differences that the rerun's top-20 readout reproduces to within $0.007$. Gemma-4-31B's original yes/no list missed an option in $12.8\%$ of the BIG-Bench Hard base--copy pairs and $3$--$36\%$ of the generated ones. With exact mass its both-worlds confidence AUROC on the BIG-Bench Hard end copies falls from $0.59$ to $0.54$ [$0.38$, $0.69$] (36 invariant decisions) and on the start copies from $0.67$ to $0.65$ [$0.59$, $0.70$], its $P(\text{True})$ AUROC from $0.49$ to $0.47$ and its lucky share from $0.09$ to $0.08$; no cell of the generated items moves by more than $0.01$. The rerun's top-20 readout gives these values to within $0.008$, so the changes come mostly from running the prompts again rather than from the readout. With the exact rows of all five models, the ranges that Appendix~\ref{app:natural} quotes from this table move by at most $0.02$ (the lucky shares on the BIG-Bench Hard items now reach $83\%$), and one interval changes side: Qwen2.5-32B's confidence AUROC at four to eight relations, $0.55$ [$0.50$, $0.59$], now excludes one half, barely (lower end $0.5005$, against $0.493$ originally).

The letter readout of the natural tasks is affected most (Table~\ref{tab:trunc}). In the original runs a letter that the item offers is missing from the list on up to $14\%$ of the items of a group for Qwen2.5-7B, Qwen3-8B, Qwen3.8-27B and Qwen2.5-72B, on less than $1\%$ for the Llama models and Gemma-4-12B, and on $66\%$, $91\%$ and $73\%$ of Gemma-4-31B's MMLU, ARC-Challenge and other BIG-Bench Hard items. The correct letter is missing on at most $0.9\%$ of the items of any group except Qwen3-8B's state-tracking items ($2.3\%$). The six models other than the Llama models were re-read with both readouts in the same jobs and with the flags of their original runs, the Gemma-4 models after a prefilled ``('' (\texttt{results/audit\_r18/letters\_exact\_all.py}). The re-read's top-20 lists miss a letter as often as the original ones, to within $0.5$ points in every group, and its top-20 decisions agree with the original ones on $97.6$--$100\%$ of the items of each group. The letters missing from its lists hold at most $7\times10^{-4}$ of the exact letter mass, none of them is the exact-mass decision, and the two readouts of a job differ in at most six of a model's 4{,}422 decisions. With exact mass on all items, the AUROCs of Table~\ref{tab:natural_multi} move from the original values by at most $0.008$ in the five re-read models other than Gemma-4-31B (Qwen3-8B on state tracking, from $0.473$ to $0.465$), their gaps by at most $0.015$ and their gate shares in Table~\ref{tab:natural_gate}, computed with the original chains of thought, by at most $0.016$. Between the two readouts of the same job the AUROCs of all six models differ by at most $0.004$, the gaps by $0.006$ and the gate shares by $0.008$, and running the prompts again accounts for the rest, since it changes up to $2.4\%$ of the top-20 decisions of a group. Dropping the affected items instead lowers the AUROCs of the four Qwen models by up to $0.018$ (Qwen2.5-7B on ARC-Challenge, from $0.860$ to $0.842$), because the dropped items are easy: Qwen2.5-7B answers $89\%$ of the retained and $99\%$ of the dropped ARC-Challenge items correctly, and its exact-mass AUROC on the retained items is $0.843$. The selection is strongest for Gemma-4-31B. Without the affected items its AUROCs fall to $0.71$, $0.79$ and $0.66$ on 515, 103 and 247 retained items, and its state-tracking gap to $-0.01$, while it answers $67\%$ of the retained and $96\%$ of the dropped MMLU items correctly. With exact mass on all items its AUROCs are $0.85$, $0.92$, $0.88$ and $0.69$ on MMLU, ARC-Challenge, the other BIG-Bench Hard tasks and state tracking, within $0.003$ of its top-20 readout, with a gap of $0.19$ [$0.14$, $0.24$], and on the retained items alone they are $0.71$, $0.76$ and $0.70$. Tables~\ref{tab:natural_multi} and~\ref{tab:natural_gate} keep the original runs of all eight models. They differ from the re-reads most for Gemma-4-31B, by up to $0.02$ in AUROC and $0.06$ in gate share (its gap is $0.17$ against $0.19$, its share on the other tasks $0.67$ against $0.72$), and the MMLU and ARC-Challenge rows of Table~\ref{tab:natural_all} do not change at two decimals. Exact mass still puts confidence at the $10^{-9}$ clip on $37\%$ and $66\%$ of Qwen3-8B's MMLU and ARC-Challenge items and $33\%$ and $65\%$ of Qwen2.5-72B's, as the top-20 readout does to within a point, on $29\%$, $51\%$ and $16\%$ of Gemma-4-31B's MMLU, ARC-Challenge and other BIG-Bench Hard items ($33\%$, $60\%$ and $18\%$ under the top-20 readout) and on at most $14\%$ of the items of any other group. Treating every score beyond the clip as tied leaves each MMLU and ARC-Challenge AUROC unchanged to four decimals under either readout, so no comparison rests on differences among saturated scores.

\begin{table*}[t]
\centering\footnotesize
\caption{Missing option letters under the top-20 readout of the multiple-choice natural tasks (\texttt{audit\_truncation.py}). \emph{Miss.}: share (\%) of the items of the group on which some option letter of the item has no token among the 20 most probable first tokens of the original run. \emph{AUROC}: the letter-readout AUROC of Table~\ref{tab:natural_multi} on all items and, for the models re-read with exact mass ($^\dagger$), the exact-mass AUROC on all items of the re-read (\texttt{results/audit\_r18/letters\_exact\_all.py}); for BIG-Bench Hard the mean of the within-task AUROCs.}
\label{tab:trunc}
\setlength{\tabcolsep}{3pt}
\begin{tabular}{l rc rc rc rc}
\toprule
 & \multicolumn{2}{c}{MMLU} & \multicolumn{2}{c}{ARC-Challenge} & \multicolumn{2}{c}{BBH other} & \multicolumn{2}{c}{BBH state tracking}\\ \cmidrule(lr){2-3}\cmidrule(lr){4-5}\cmidrule(lr){6-7}\cmidrule(lr){8-9}
Model & Miss. & AUROC & Miss. & AUROC & Miss. & AUROC & Miss. & AUROC\\
\midrule
Qwen2.5-7B$^\dagger$ & 5.9 & 0.80 / 0.80 & 13.8 & 0.86 / 0.86 & 3.9 & 0.71 / 0.71 & 0.0 & 0.43 / 0.43\\
Llama-3.1-8B & 0.0 & 0.80 & 0.0 & 0.84 & 0.0 & 0.71 & 0.0 & 0.51\\
Qwen3-8B$^\dagger$ & 3.9 & 0.80 / 0.80 & 6.5 & 0.89 / 0.89 & 6.4 & 0.77 / 0.78 & 9.9 & 0.47 / 0.47\\
Gemma-4-12B$^\dagger$ & 0.1 & 0.85 / 0.85 & 0.3 & 0.94 / 0.94 & 0.4 & 0.86 / 0.86 & 0.0 & 0.66 / 0.65\\
Qwen3.8-27B$^\dagger$ & 3.1 & 0.85 / 0.85 & 11.4 & 0.93 / 0.93 & 4.7 & 0.87 / 0.87 & 0.0 & 0.54 / 0.54\\
Gemma-4-31B$^\dagger$ & 65.7 & 0.85 / 0.85 & 91.2 & 0.93 / 0.92 & 73.1 & 0.86 / 0.88 & 5.1 & 0.69 / 0.69\\
Llama-3.1-70B & 0.0 & 0.83 & 0.0 & 0.91 & 0.9 & 0.82 & 0.0 & 0.62\\
Qwen2.5-72B$^\dagger$ & 3.5 & 0.84 / 0.84 & 12.0 & 0.89 / 0.89 & 7.7 & 0.81 / 0.81 & 0.0 & 0.63 / 0.63\\
\bottomrule
\end{tabular}
\end{table*}

\paragraph{The original readout.}
The original chat-model runs recorded probability mass from the top 20 next tokens. This paragraph and the next describe those original runs; their Gemma-4-31B figures, and the Wikipedia figures of Qwen2.5-14B and Qwen2.5-32B, are superseded by the exact re-reads above for the binary chains and below for Wikipedia.
We counted a missing label whenever either valid answer had no represented token in a run,
including a fallback to a uniform distribution when the recorded answer mass was zero.
On the silent binary chains with $D\geq2$, each pool condition has 1{,}800 original/end/decoy
triples per model. All three runs represented both labels in every triple for 11 of the
12 chat models. For Gemma-4-31B, a label was missing in 28 triples at six ends, four at
36 ends, and four in the length-matched six-end control. At six ends, retaining both
labels in both worlds changed its both-worlds AUROC from $0.7944$ to $0.7947$ (1{,}006
to 1{,}002 invariant pairs). Requiring both labels in all three runs changed the pooled
and specific confidence responses from $3.517$ and $0.806$ to $3.494$ and $0.773$
logits (681 to 675 decisions invariant under both edits). The ratio of the mean decoy
responses at 36 and six ends over all prompts changed from $0.198$ to $0.197$.
The typed model reads its two designated answer logits directly.

For Wikipedia, each entry below counts coherent, decision-invariant pairs in which
either label was absent in either world, divided by all such invariant pairs. AUROCs
use the same confidence clipping and tie rule as Table~\ref{tab:wiki2}. The last
columns retain only pairs with both labels represented in both worlds.
\begin{center}
\small
\begin{tabular}{l rr cc cc}
\toprule
 & \multicolumn{2}{c}{Pairs missing a label} & \multicolumn{2}{c}{All pairs, AUROC}
 & \multicolumn{2}{c}{Both labels, AUROC}\\
Model & 1 lookup & 2 lookups & 1 & 2 & 1 & 2\\
\midrule
Qwen2.5-7B    & 0/610 & 0/615 & .664 & .522 & .664 & .522\\
Llama-3.1-8B  & 0/581 & 0/606 & .687 & .556 & .687 & .556\\
Qwen3-8B      & 0/553 & 0/611 & .719 & .572 & .719 & .572\\
Gemma-4-12B   & 0/329 & 0/575 & .845 & .635 & .845 & .635\\
Qwen2.5-14B   & 18/408 & 0/553 & .749 & .607 & .755 & .607\\
Qwen3.8-27B   & 0/369 & 0/557 & .811 & .639 & .811 & .639\\
Gemma-4-31B   & 123/141 & 145/384 & .796 & .841 & .883 & .877\\
Qwen2.5-32B   & 22/366 & 1/518 & .818 & .681 & .823 & .682\\
Llama-3.1-70B & 0/296 & 0/535 & .894 & .676 & .894 & .676\\
Qwen2.5-72B   & 0/334 & 0/594 & .877 & .621 & .877 & .621\\
\bottomrule
\end{tabular}
\end{center}
In the original top-20 runs of Gemma-4-31B, both one-lookup scores reached the clipping ceiling on 54 of
141 pairs ($38\%$), 52 of which lacked a label in at least one world. Filtering
leaves only 18 one-lookup and 239 two-lookup pairs. Their conditional 95\%
item-bootstrap intervals are $[0.762,0.981]$ and $[0.854,0.900]$ (2{,}000
resamples), but filtering selects on the
scores, and a represented label can still have unrecorded token spellings.

We also allowed all mass outside the recorded A--J tokens to belong to either
answer, allowing both the decision and inclusion in the invariant set to change.
For each pair certainly invariant we counted the correct--incorrect score
comparisons whose ordering held throughout the resulting intervals. All comparisons
involving possibly invariant pairs could contribute to either extreme. Allowing
an absolute numerical error of $10^{-5}$ in each retained A/B mass and the
retained A--J total, the resulting bounds certify higher one-lookup AUROC for
five of ten models. The compact reproduction inputs widen the mass intervals
by $1.3\times10^{-7}$ to cover their storage precision. At $10^{-4}$ they certify it for three (both Llamas and
Gemma-4-12B). These are worst-case bounds on the recorded items, separate
from sampling intervals. They do not resolve the Gemma-4-31B comparison
(\texttt{analyze\_readout\_coverage.py}, \texttt{analyze\_wiki\_tail\_bounds.py}).

\paragraph{The Wikipedia items under both readouts.}
The December runs re-read the 1{,}029 one-lookup items unchanged and ask the original film question again on the 1{,}081 two-lookup items whose directors were identified, storing both readouts (Table~\ref{tab:wiki2d}). Exact mass removes truncation but not saturation. On the coherent one-lookup items it ties both worlds at the clip for 55 of Gemma-4-31B's 145 invariant pairs, 80 of Qwen2.5-14B's 409, 49 of Qwen2.5-32B's 367, 39 of Qwen3-8B's 557, three of Qwen2.5-72B's 334 and one of Qwen2.5-7B's 612, in each model as many as under the top-20 readout of the same jobs, and for none of the other five models' pairs (\texttt{audit\_exact\_clip.py}). The rerun's top-20 lists miss a label in the original or the end world of 127 of Gemma-4-31B's invariant one-lookup pairs, 21 of Qwen2.5-32B's and 18 of Qwen2.5-14B's, and of 132 of Gemma-4-31B's 344 invariant two-lookup pairs, but of no other model's. At the $10^{-9}$ clip the missing labels hardly matter: with exact mass the one-lookup AUROCs of these three models are $0.798$ [$0.756$, $0.839$], $0.823$ [$0.799$, $0.845$] and $0.754$ [$0.730$, $0.777$], against $0.798$, $0.823$ and $0.752$ under the top-20 readout of the same jobs and the original $0.796$, $0.818$ and $0.749$; Gemma-4-31B's two-lookup AUROC on the 579 coherent items among the 1{,}081 is $0.838$ [$0.815$, $0.862$] under both readouts ($0.841$ originally, on 637 of all 1{,}200 two-lookup items), and no one- or two-lookup AUROC of confidence differs between the readouts by more than $0.007$ in any model (\texttt{analyze\_wiki2d.py}). Gemma-4-31B's one-lookup AUROC thus stays below its two-lookup one with exact mass, but the clip, not the readout, puts it there. Ranked by the exact log-odds without the clip, which the runs store as log-probabilities and which tie no invariant pair across the worlds, its AUROCs are $0.886$ [$0.851$, $0.921$] with one lookup and $0.844$ [$0.821$, $0.866$] with two, while those of the other ten models move by at most $0.017$, so that the one-lookup value is the higher in all eleven models, as it is at the clip in those ten, though Gemma-4-31B's two intervals overlap with the clip and without it (\texttt{results/audit\_r18/wiki\_unclipped.py}). The control versions of Tables~\ref{tab:wiki2x} and~\ref{tab:wiki2y} were not re-read and keep the top-20 readout, whose list lacks a label on $33\%$ and $11\%$ of Gemma-4-31B's prompts there, $1.2\%$ and $1.9\%$ of Qwen2.5-32B's, at most $0.8\%$ of Qwen2.5-14B's, one prompt of Qwen2.5-72B's and none of the other six models' (\texttt{results/audit\_r18/wiki\_controls\_truncation.py}).

%% file: tab_readout.tex
\begin{table*}[t]
\centering\fontsize{7.5}{9}\selectfont
\caption{The top-20 readout against the exact answer mass, read in the same job on the same prompts (\texttt{analyze\_readout.py}): the 6{,}300 six-end binary-chain prompts of all depths and copies, the 25{,}200 pool-size prompts, the 3{,}087 prompts of the one-lookup Wikipedia items, and the 6{,}486 prompts of the 1{,}081 two-lookup items, asked about the films and about the directors. \emph{Missing}: share of prompts on which the correct answer or the exact-mass decision has no token among the 20 most probable first tokens (a missing label that is neither correct nor chosen is not counted; see text). \emph{Changed}: share of decisions that differ. $|\Delta s|$: median and 95th percentile of the absolute difference in confidence (log-odds of the exact-mass decision). \emph{Mass}: mean total probability of the answer tokens, exact. Rows are ordered by the largest share of prompts, over the four item sets, on which the list lacks a token of some answer label, then as in Table~\ref{tab:main}. DeepSeek-V4.1-Flash, whose two calls differ by read noise (see text), reads no Wikipedia items, and its pool-size cells are empty because it reads only the 6- and 36-end prompts.}
\label{tab:readout}
\setlength{\tabcolsep}{3pt}
\begin{tabular}{l rrcc rrcc}
\toprule
 & \multicolumn{4}{c}{Binary chains} & \multicolumn{4}{c}{Pool-size series}\\
\cmidrule(lr){2-5}\cmidrule(lr){6-9}
Model & missing & changed & $|\Delta s|$ & mass & missing & changed & $|\Delta s|$ & mass\\\midrule
Gemma-4-31B & 0.0\% & 0.0\% & 0.000/0.05 & 1.000 & 0.0\% & 0.0\% & 0.000/0.00 & 1.000\\
Qwen2.5-32B & 0.0\% & 0.0\% & 0.000/0.00 & 1.000 & 0.0\% & 0.0\% & 0.000/0.00 & 1.000\\
Qwen2.5-14B & 0.0\% & 0.0\% & 0.000/0.00 & 1.000 & 0.0\% & 0.0\% & 0.000/0.00 & 1.000\\
Qwen2.5-72B & 0.0\% & 0.1\% & 0.000/0.02 & 1.000 & 0.0\% & 0.1\% & 0.000/0.02 & 1.000\\
DeepSeek-V4.1-Flash & 0.0\% & 7.7\% & 0.250/1.00 & 0.999 & -- & -- & -- & --\\
Qwen2.5-1.5B & 0.0\% & 0.9\% & 0.000/0.25 & 1.000 & 0.0\% & 0.2\% & 0.125/0.25 & 1.000\\
Qwen2.5-3B & 0.0\% & 2.3\% & 0.000/0.25 & 1.000 & 0.0\% & 2.2\% & 0.000/0.25 & 1.000\\
Qwen2.5-7B & 0.0\% & 0.5\% & 0.000/0.25 & 1.000 & 0.0\% & 1.9\% & 0.000/0.25 & 1.000\\
Llama-3.1-8B & 0.0\% & 0.0\% & 0.000/0.00 & 0.995 & 0.0\% & 0.1\% & 0.000/0.00 & 0.995\\
Qwen3-8B & 0.0\% & 0.0\% & 0.000/0.00 & 1.000 & 0.0\% & 0.0\% & 0.000/0.00 & 1.000\\
Gemma-4-12B & 0.0\% & 0.0\% & 0.000/0.00 & 1.000 & 0.0\% & 0.0\% & 0.000/0.00 & 1.000\\
Qwen3.8-27B & 0.0\% & 0.1\% & 0.000/0.00 & 0.999 & 0.0\% & 0.3\% & 0.000/0.00 & 0.999\\
Llama-3.1-70B & 0.0\% & 0.0\% & 0.000/0.02 & 0.999 & 0.0\% & 0.1\% & 0.000/0.02 & 0.999\\
Qwen3.8-Flash-Next & 0.0\% & 0.0\% & 0.000/0.00 & 0.997 & 0.0\% & 0.2\% & 0.000/0.00 & 0.998\\
\midrule
 & \multicolumn{4}{c}{Wikipedia, one-lookup items} & \multicolumn{4}{c}{Wikipedia, two-lookup items}\\
\cmidrule(lr){2-5}\cmidrule(lr){6-9}
Model & missing & changed & $|\Delta s|$ & mass & missing & changed & $|\Delta s|$ & mass\\\midrule
Gemma-4-31B & 3.0\% & 0.0\% & 0.000/0.10 & 1.000 & 3.2\% & 0.0\% & 0.000/0.10 & 1.000\\
Qwen2.5-32B & 0.1\% & 0.0\% & 0.000/0.00 & 1.000 & 0.1\% & 0.0\% & 0.000/0.00 & 1.000\\
Qwen2.5-14B & 0.0\% & 0.1\% & 0.000/0.00 & 1.000 & 0.0\% & 0.0\% & 0.000/0.00 & 1.000\\
Qwen2.5-72B & 0.0\% & 0.0\% & 0.000/0.05 & 1.000 & 0.0\% & 0.0\% & 0.000/0.05 & 1.000\\
Qwen2.5-7B & 0.0\% & 0.0\% & 0.000/0.00 & 1.000 & 0.0\% & 0.2\% & 0.000/0.25 & 1.000\\
Llama-3.1-8B & 0.0\% & 0.0\% & 0.000/0.00 & 1.000 & 0.0\% & 0.0\% & 0.000/0.00 & 1.000\\
Qwen3-8B & 0.0\% & 0.0\% & 0.000/0.00 & 1.000 & 0.0\% & 0.0\% & 0.000/0.00 & 1.000\\
Gemma-4-12B & 0.0\% & 0.0\% & 0.000/0.01 & 1.000 & 0.0\% & 0.0\% & 0.000/0.01 & 1.000\\
Qwen3.8-27B & 0.0\% & 0.0\% & 0.001/0.04 & 0.974 & 0.0\% & 0.0\% & 0.001/0.01 & 0.980\\
Llama-3.1-70B & 0.0\% & 0.0\% & 0.003/0.02 & 0.997 & 0.0\% & 0.0\% & 0.002/0.02 & 0.996\\
Qwen3.8-Flash-Next & 0.0\% & 0.6\% & 0.006/0.46 & 0.999 & 0.0\% & 0.7\% & 0.002/0.39 & 0.998\\
\bottomrule
\end{tabular}
\end{table*}

%% file: tab_readout_main.tex
\begin{table*}[t]
\centering\footnotesize
\caption{The cells of Table~\ref{tab:main} under the top-20 readout and the exact answer mass of the same jobs (silent binary chains, six ends, depth $\ge2$; \texttt{audit\_readout\_main.py}). \emph{Missing}: prompts, of 5{,}400 original, queried-end and decoy prompts, whose top-20 list contains no token of one of the two labels. \emph{Changed}: decisions, of the same 5{,}400, that differ between the two readouts, and the share (\%) of the rerun's top-20 decisions that differ from the original September run of the same prompt. Each pair gives top-20 / exact. Parts in logits, on decisions that neither copy changes. Below the rule: mixture-of-experts models added in December, which have no September run. DeepSeek-V4.1-Flash's two readouts differ mainly by read noise (see text).}
\label{tab:readout_main}
\setlength{\tabcolsep}{2.5pt}
\begin{adjustbox}{max width=\textwidth}
\begin{tabular}{l rrr cc cc c}
\toprule
 & & \multicolumn{2}{c}{Changed} & & & \multicolumn{2}{c}{Confidence} & $P(\text{True})$\\ \cmidrule(lr){3-4}\cmidrule(lr){7-8}\cmidrule(lr){9-9}
Model & Missing & readout & vs.\ Sept. & Lucky share & AUROC & pooled & specific & pooled\\
\midrule
Gemma-4-31B & 35 & 0 & 1.5 & .399 / .399 & .793 / .793 & +3.51 / +3.51 & +0.82 / +0.83 & +1.95 / +1.60\\
Qwen2.5-1.5B & 0 & 46 & 0.9 & .962 / .966 & .551 / .548 & +0.11 / +0.12 & +0.00 / $-$0.01 & +0.07 / +0.06\\
Qwen2.5-3B & 0 & 120 & 2.6 & .915 / .909 & .501 / .502 & +0.01 / +0.02 & $-$0.04 / $-$0.03 & +0.11 / +0.12\\
Qwen2.5-7B & 0 & 30 & 2.1 & .781 / .781 & .590 / .589 & +0.45 / +0.45 & +0.03 / +0.03 & +0.22 / +0.23\\
Llama-3.1-8B & 0 & 1 & 1.7 & .779 / .779 & .623 / .623 & +0.23 / +0.23 & +0.01 / +0.01 & +0.08 / +0.08\\
Qwen3-8B & 0 & 0 & 1.1 & .717 / .717 & .668 / .668 & +2.63 / +2.63 & $-$0.17 / $-$0.17 & +0.97 / +0.97\\
Gemma-4-12B & 0 & 1 & 1.4 & .626 / .625 & .691 / .691 & +1.04 / +1.04 & +0.17 / +0.17 & +0.34 / +0.34\\
Qwen2.5-14B & 0 & 0 & 0.3 & .712 / .712 & .653 / .653 & +1.77 / +1.77 & +0.25 / +0.24 & +0.83 / +0.83\\
Qwen3.8-27B & 0 & 4 & 1.7 & .638 / .636 & .717 / .717 & +0.44 / +0.44 & +0.16 / +0.16 & +0.48 / +0.48\\
Qwen2.5-32B & 0 & 0 & 1.2 & .654 / .654 & .676 / .676 & +2.03 / +2.03 & +0.16 / +0.16 & +1.94 / +1.94\\
Llama-3.1-70B & 0 & 0 & 0.2 & .612 / .612 & .680 / .680 & +0.63 / +0.63 & +0.07 / +0.07 & +0.64 / +0.64\\
Qwen2.5-72B & 0 & 4 & 0.1 & .656 / .656 & .683 / .683 & +0.68 / +0.68 & +0.15 / +0.15 & +1.11 / +1.11\\
\midrule
Qwen3.8-Flash-Next & 0 & 0 & -- & .596 / .596 & .705 / .705 & +0.39 / +0.39 & +0.07 / +0.07 & +0.54 / +0.54\\
DeepSeek-V4.1-Flash & 1 & 421 & -- & .638 / .631 & .696 / .689 & +0.64 / +0.62 & +0.18 / +0.17 & +0.50 / +0.49\\
\bottomrule
\end{tabular}
\end{adjustbox}
\end{table*}

%% file: sec_appendix_more.tex
\section{Additional Results}
\label{app:more}

\input{tab_single}

\paragraph{What decisions read.}
Table~\ref{tab:single} reports how often a decision switches when a single record changes, and how the answer distribution
responds. Because the queried chain is chosen at random among the three long chains, both end-minus-decoy contrasts are zero for a
model that treats every long-chain end alike. The switch contrast is between $-0.02$ and $0.07$ for every model but Gemma-4-31B
($0.19$), and its interval excludes zero for six of the thirteen; the response contrast, which uses the whole distribution and is
more sensitive, excludes zero for eight. The decisions therefore single out the queried chain a little, and the answer
distributions somewhat more. A non-end record of another chain switches $2$--$7\%$ of decisions, about what any single edit does
to a near-tie, while the start record switches up to $37\%$: many decisions depend on the record where the queried chain begins.

\paragraph{A regression on all prompts.}
Every record value is an independent fair coin, so regressing the first-pass log-odds of \texttt{K} on the $\pm1$ values of the
records identifies each record's average effect on all prompts, with no selection and no intervention copy
(\texttt{analyze\_regress.py}; silent binary chains, one coefficient per role of record, with the records of the queried chain
split by the number of arrows past the start). The fit has an intercept, and each role's regressor is the sum of its records' $\pm1$ values, so its coefficient is the average effect of one record of that role. Several records share a role: the two decoys, the ends of the short chains (three, or 33 with 36 ends), the records of the queried chain four or more arrows past the start except its end, the records upstream of the start and the non-end records of the other chains. A coefficient is the effect of one unit of a $\pm1$ value, half the effect of
flipping the record that the copies measure. On six-end chains the regression cannot distinguish the ends of the short chains
from the ends of the other long chains in any model but Gemma-4-31B, so the pool is the set of chain ends. At depth two the
queried end weighs more than a decoy in seven models ($0.45$--$2.05$ per unit, and $8.34$ for Gemma-4-31B); at depth three the
excess is clear in Gemma-4-31B ($4.29$) and marginal in Llama-3.1-70B ($0.23$ [$0.0003$, $0.45$]), where the paired responses on
all prompts, which difference within a prompt and are more precise, find it in five models. The record one arrow past the start
weighs $0.36$--$0.80$ in eight models at depth two or more; the next weighs $0.44$--$0.54$ times as much in six of them, $0.76$
times in Gemma-4-31B and $0.13$ times in Qwen2.5-14B (interval containing zero); records three or more arrows past the start weigh
nothing, or less, except in Gemma-4-31B ($0.27$ [$0.00$, $0.54$]), and in Qwen2.5-7B the third weighs $-0.16$ [$-0.30$, $-0.02$].
With 36 ends the first-hop weight grows in seven of these eight, roughly doubling in Gemma-4-12B ($0.42$ to $0.90$), Qwen2.5-14B
($0.66$ to $1.40$), Qwen2.5-32B ($0.37$ to $1.10$) and Gemma-4-31B ($0.80$ to $1.52$), while the pool's total weight does not grow
(below): the added ends dilute the pool of ends and not the path from the start. The second-hop weight keeps most of its size in
most models; in the length-matched control it falls to half or less in seven of the eight. The start record weighs as much as the queried end
or more in six models and negatively in Qwen2.5-14B and the typed model. Records upstream of the start and on other chains weigh
little in most models and negatively in Qwen3-8B, Qwen2.5-14B and 32B and Gemma-4-31B ($-0.20$ to $-0.42$), which also shows as a
negative response to the null copy; we have no account of it.

\paragraph{The pool by listing position.}
The pool is not equal-weighted: the response of the answer distribution to a decoy end depends on where the decoy is listed, a
serial-position effect \citep{liu2024lost,wu2025binding}. On all prompts at depths $\ge2$ of the six-end task, read from the
exact answer mass (Table~\ref{tab:dilution}, column early/late; \texttt{analyze\_pool\_rank.py}), a decoy listed in
the first half of the chain ends weighs $1.3$--$2.7$ times one listed in the second in nine of the eleven main models;
Gemma-4-12B and the typed model weigh later ends more ($0.81$ and $0.72$); every interval excludes one. The top-20 readout of the
original runs gives the ten chat models ratios within $0.06$ of these
(\texttt{results/audit\_r18/primacy\_paragraph\_exact.py}). The typed model reads two option logits, so its original runs, used here, are already exact; it has no six-end re-read.
With 36 ends the first six listed keep $0.24$--$0.79$ of the six-end weight and each of the other thirty
$0.08$--$0.19$ (\texttt{results/audit\_r18/primacy\_paragraph\_exact.py}). Short-chain ends, which the copies never change,
weigh $0.14$--$0.93$ times a long-chain decoy in the 36-end
regression, so the pool's total weight is best measured by summing the regression's weights over every end: with 36 ends it is
$0.36$--$1.30$ times the six-end total when the queried end is weighted as a decoy, where fixed equal per-end weights would give six; its
interval lies below one for Qwen3-8B, Qwen3.8-27B and Qwen2.5-32B and above it for none (\texttt{analyze\_r7.py}). Counting the queried
end's own coefficient, which carries the specific part, the total is $0.34$--$1.19$ times the six-end total, and leaving the
queried end out $0.35$--$1.46$. Either way the total does not grow. Detection of
errors among end-invariant decisions follows the same order. From both worlds (\texttt{analyze\_r6.py}), confidence detects them better when the queried
end is listed in the first half by $0.03$--$0.11$ in nine models, all intervals excluding zero; Gemma-4-12B shows no difference and
the typed model, which favours later ends, is reversed ($-0.04$). With 36 ends detection is higher when the queried end is among
the first six listed in nine models (Gemma-4-31B: $0.79$ against $0.63$; Llama-3.1-70B and Qwen2.5-72B: $0.66$ against $0.55$).
Splitting the two parts by the queried end's listing position, by contrast, says nothing about the pool, since the pooled part is
the decoy's response, and a larger specific part for early queried ends would only restate the primacy of the pool: with the
queried end and the decoy in the same half, the specific part at depths two and three is as before, and beyond three hops its
interval includes zero in every model, although Gemma-4-31B's value ($0.57$ [$-0.04$, $1.21$]) stays near the unmatched $0.50$.
Qwen3.8-Flash-Next, added in December, weighs an early decoy $1.32$ [$1.14$, $1.51$] times a late
one with six ends, but with 36 ends its first six listed keep only $0.14$ of the six-end weight and each later end $0.09$; its total,
with the queried end weighted as a decoy, is $0.31$ [$0.04$, $0.60$] times the six-end total, and confidence detects its errors
better when the queried end is listed early, by $0.06$ with six ends and $0.03$ with 36, both intervals excluding zero.
DeepSeek-V4.1-Flash also weighs an early decoy more, $1.30$ [$1.13$, $1.49$] times a late one. With 36 ends its first six listed
keep $0.39$ [$0.22$, $0.57$] of the six-end weight and each later end $0.08$, and its total, with the queried end weighted as a
decoy, is $0.82$ [$0.52$, $1.15$] times the six-end total. Whether its confidence detects errors better when the queried end is
listed early is not settled: with six ends the difference is $0.03$ [$0.0005$, $0.05$] in the exact call but $0.01$ [$-0.01$,
$0.04$] in the top-20 call of the same prompts (Appendix~\ref{app:readout}), and with 36 ends it is $0.01$ [$-0.02$, $0.04$]
(\texttt{results/audit\_r18/primacy\_paragraph\_exact\_ds41.py} and \texttt{ds41\_decomp\_two\_passes.py}).

\input{tab_decomp}
\input{tab_dilution}
\input{tab_unsel}

\paragraph{Two estimands of the specific part.}
Tables~\ref{tab:decomp}--\ref{tab:unsel} and the analyses below read the chat models' exact answer mass in the December re-reads
of the six-end prompts and, from the pool-size series, of the 36-end and length-control prompts; the typed model keeps its
September option-logit runs (\texttt{make\_tables\_exact.py}, which runs the scripts named below unchanged on these files, and
\texttt{results/audit\_r18/decomp\_text\_exact.py} for the counts in the text and the tests that span all models).
Table~\ref{tab:decomp} splits the traces on answers that neither the end copy nor the decoy copy changes, a selection symmetric in
the two copies, so the specific part is exactly zero under the null that the model does not single out the queried chain. The
selection depends on the deciding value (accuracy on the selected set is $0.50$--$0.60$), so the magnitudes are descriptive; its total
trace is close to that of the end-invariant set. The specific part is significant at depth two in nine of the eleven main models
($0.28$--$4.75$ logits), where it is larger than the pooled part by point estimate in six of the nine, significantly in
Qwen3.8-27B ($+0.31$ [$0.12$, $0.48$]) and marginally in Gemma-4-31B, and significantly smaller in Qwen2.5-32B ($-0.72$
[$-1.45$, $-0.01$]) and the typed model (\texttt{analyze\_r7.py}), and
at depth three in six ($0.21$--$2.53$); at four or more it is indistinguishable from zero except in Qwen3-8B and Llama-3.1-70B,
where it is slightly negative ($-0.28$ and $-0.07$; Llama-3.1-70B's upper limit lies between $-0.013$ and $-0.004$ under ten
resampling seeds), and in Gemma-4-31B with 36 ends ($0.14$ [$0.05$, $0.22$]). On all prompts the query-specific response at four
or more hops excludes zero only in Gemma-4-31B ($0.50$ [$0.12$, $0.87$]; \texttt{analyze\_pool\_rank.py}).
The $P(\text{True})$ specific part lies within $\pm0.12$ logits; its interval excludes zero only in Gemma-4-31B and Qwen2.5-72B,
with lower limits of $0.006$ and $0.005$. On all prompts, the query-specific response is the end-minus-decoy
response of the answer distribution, which is also zero under the null. It includes the decisions that either copy switches, which
contribute $45$--$93\%$ of it at depths two and three in eight of the nine models that have one ($30\%$ in the typed model;
\texttt{analyze\_r6.py}). Qwen3.8-Flash-Next, below the rule, has a specific part of $0.31$ [$0.20$, $0.42$] logits at depth two,
comparable to its pooled part ($0.36$), and none that can be told from zero at greater depths or in $P(\text{True})$.
DeepSeek-V4.1-Flash, the other model below the rule, has a specific part of $0.92$ [$0.69$, $1.14$] logits at depth two and
$0.29$ [$0.14$, $0.45$] at depth three. At depth two it exceeds its pooled part ($0.61$) by $0.31$ [$0.02$, $0.64$], but by
$0.24$ [$-0.12$, $0.56$] in the top-20 call, an independent read of the same prompts (Appendix~\ref{app:readout}). At four or
more hops its specific part is $0.00$ [$-0.08$, $0.08$] on the selected answers and $0.02$ [$-0.05$, $0.09$] on all prompts. Its
$P(\text{True})$ specific part, $-0.10$ [$-0.19$, $-0.01$], is the only one in that column of Table~\ref{tab:decomp} whose
interval lies below zero, and the top-20 call gives $-0.08$ [$-0.16$, $-0.001$]
(\texttt{results/audit\_r18/decomp\_text\_exact\_ds41.py} and \texttt{ds41\_decomp\_two\_passes.py}).

\paragraph{Depth one, where most decisions follow the chain.}
The decomposition above rests on depths of two or more, where most decisions do not follow the queried chain. At depth one the
four models most accurate there (accuracy $0.89$--$0.99$) follow it on most prompts: the end copy switches $75$--$99\%$ of the
decisions of Gemma-4-12B and 31B, Qwen3.8-27B and Llama-3.1-70B, and only $1$--$16\%$ of their correct decisions are lucky, too
few for the split on unchanged decisions. On all prompts, which need no selection (exact re-read of the six-end prompts;
\texttt{audit\_depth1.py}), the decoy moves the log-odds of the value it now holds by $0.75$, $1.65$, $0.40$ and $0.70$ logits in
these four models, in that order, and the queried end moves them by a further $8.49$, $28.4$, $2.83$ and $3.92$, $5.6$--$17$ times
as much; all eight intervals exclude zero (Gemma-4-31B: $1.65$ [$1.39$, $1.92$] and $28.4$ [$27.7$, $29.1$]). In probability the
pooled parts are $0.005$--$0.08$ and the specific parts $0.50$--$0.98$; only the smallest pooled part, Gemma-4-31B's $0.005$
[$-0.004$, $0.016$], cannot be told from zero, because its answers at depth one are nearly certain. At depths two and three the
same all-prompt parts are $1.32$ and $1.73$ logits for Gemma-4-12B, $3.68$ and $11.5$ for Gemma-4-31B, $0.42$ and $0.74$ for
Qwen3.8-27B and $0.75$ and $1.14$ for Llama-3.1-70B: the specific part falls to $0.20$--$0.41$ of its depth-one size, while the
pooled part stays as large or grows. Where a model follows the chain, then, its response to the deciding value is mostly
specific, and the pool is a small addition, detectable in log-odds; the pooled share is larger at the depths where fewer
decisions follow the chain. Five percent of Gemma-4-31B's depth-one base prompts reach the clip at $10^{-9}$, and at most $1\%$
of any other model's; log-odds formed from the exact log-masses without a clip give $1.68$ and $28.4$ for Gemma-4-31B. Among the
other chat models, the depth-one specific part again exceeds the pooled part, by $1.3$--$3.3$ logits, in the six whose end edit
switches $33$--$59\%$ of decisions (Qwen2.5-7B, 14B, 32B and 72B, Qwen3.8-Flash-Next and DeepSeek-V4.1-Flash). Where it switches
only $3$--$18\%$ the order is mixed: the specific part is the larger in Qwen2.5-3B, whose decoy response is nil, the two cannot be
told apart in Qwen2.5-1.5B and Llama-3.1-8B, and the pooled part is the larger in Qwen3-8B. In DeepSeek-V4.1-Flash, which answers
$0.79$ of its depth-one queries correctly, the pooled and specific parts are $0.78$ [$0.64$, $0.90$] and $3.59$ [$3.30$, $3.89$]
logits at depth one. At depths two and three they are $0.65$ and $0.75$ and cannot be told apart: the specific part falls to $0.21$
of its depth-one size and the pooled part to $0.83$.

\paragraph{The specific part under dilution.}
The selected set is a poor basis for comparing conditions, because it changes with them: at depths two and three the share of
decisions that neither copy switches rises with 36 ends in every main model, from $0.24$ to $0.58$ for Gemma-4-31B and from
$0.56$ to $0.80$ for Llama-3.1-70B, as fewer decisions follow the queried end. We therefore compare conditions on all prompts
(Table~\ref{tab:unsel}, \texttt{analyze\_r7.py}). The query-specific response keeps $0.49$--$1.41$ of its six-end size with 36
ends. It falls significantly in Gemma-4-31B ($0.49$), Llama-3.1-70B ($0.58$) and Qwen2.5-72B ($0.64$), rises in Gemma-4-12B
($1.41$) and Qwen3.8-27B ($1.17$), and its ratio exceeds the pool weight's ratio, resampled from the same instances, in all nine
models whose six-end response excludes zero, by $0.29$--$1.24$. Restricting both responses to depths two and three gives
retention differences of $0.23$--$1.22$ in those same nine models. All nine pointwise 95\% intervals exclude zero
(Gemma-4-31B, $0.23$ [$0.15,0.31$]); the two responses are paired within each graph bootstrap draw, with independent
draws for the six- and 36-end conditions (\texttt{analyze\_dilution\_sensitivity.py}, option \texttt{--matched-depths}, run
on the exact answer mass by \texttt{decomp\_text\_exact.py}).
The switch contrast falls with 36 ends in Gemma-4-31B ($0.54$ to
$0.32$, ratio $0.59$ [$0.50$, $0.70$]) and Llama-3.1-70B ($0.23$ to $0.15$, $0.68$ [$0.51$, $0.92$]) and is not significantly lower
in the others (Qwen2.5-72B: $0.77$ [$0.49$, $1.29$]), several of which have six-end contrasts of $0.06$ or less, too small
for a ratio to say much. Twice the regression's queried-end minus decoy coefficient gives $0.40$ [$0.32$, $0.49$] and $0.52$ [$0.25$, $0.87$] for
the same two models and is imprecise elsewhere. Decisions that one of the copies switches carry most of the all-prompt response in
seven of the nine models, and where it falls the fall comes from their contribution: in Gemma-4-31B their contribution at depths two and three drops from $10.72$ to $3.98$
logits with 36 ends while that of decisions neither copy changes rises from $0.79$ to $1.68$, and in Llama-3.1-70B and Qwen2.5-72B
it drops from $0.91$ to $0.38$ and from $0.39$ to $0.20$. In Gemma-4-12B, whose decisions follow the queried end slightly more
often with 36 ends (switch contrast $0.17$ to $0.21$), the response rises; we have no account of this. On answers neither copy changes the specific part keeps $0.36$--$1.21$ of its size
with 36 ends and its ratio exceeds the pooled part's ratio on the same answers in eight of the nine (by $0.32$--$1.00$); for the
typed model the two cannot be distinguished (ratio $0.36$ [$0.13$, $0.86$], difference interval containing zero). At equal prompt
length the query-specific response is larger with 36 ends than in the length control in seven of the nine, significantly in five
(Gemma-4-12B, Qwen3.8-27B, Gemma-4-31B, Qwen2.5-32B, Qwen2.5-72B), and the same five are significant on the selected set, so in
those models the longer chains of the length control, more than the added records, shrink the specific part. Either way it is
diluted less than the pool, whose weight falls to $0.14$--$0.23$ with 36 ends and to $0.14$--$0.35$ at equal length; the selected
pooled part falls to $0.15$--$0.24$, with an interval containing $1/6$ for four of the eleven. In the length control, which also
lengthens the chains from 13 to 33 records, the pool weight differs from its six-end size in nine of the eleven, in both directions
($0.59$--$1.32$). Below the rule, Qwen3.8-Flash-Next's query-specific response keeps $0.58$ [$0.41$, $0.85$] of its six-end size
with 36 ends, $0.48$ [$0.30$, $0.72$] more than the ratio of its pool weight ($0.10$), and its switch contrast falls from $0.14$ to
$0.04$ (ratio $0.32$ [$0.13$, $0.59$]). DeepSeek-V4.1-Flash's query-specific response keeps $1.10$ [$0.90$, $1.35$] of its
six-end size with 36 ends, $0.97$ [$0.75$, $1.25$] more than the ratio of its pool weight ($0.14$), and, as in the five models
above, it is larger with 36 ends than in the length control (by $0.38$ [$0.23$, $0.54$] logits). Its switch contrast falls from
$0.14$ to $0.08$ (ratio $0.59$ [$0.32$, $0.99$]) in the exact call but only from $0.13$ to $0.12$ in the top-20 call of the same
prompts (ratio $0.95$ [$0.62$, $1.55$]), so with this read noise (Appendix~\ref{app:readout}) the switch contrast cannot show
whether its decisions follow the queried end less often with 36 ends (\texttt{results/audit\_r18/ds41\_decomp\_two\_passes.py}).

\paragraph{Where the unselected estimators disagree.}
The paired response and twice the regression coefficient estimate the same average effect, since every record value is an
independent fair coin. With the regression's decoy coefficient averaging the two other long-chain ends and both estimators
recomputed on the same resampled instances, they differ beyond their intervals in 7 of the 33 cells of the eleven main models in
three conditions (below the rule, Qwen3.8-Flash-Next has all three gaps within their intervals under either coding, and
DeepSeek-V4.1-Flash under the matched coding of Table~\ref{tab:unsel}, while under the averaged coding its 36-end gap is $0.32$
[$0.07$, $0.57$] in the exact call and $0.25$ [$-0.01$, $0.50$] in the top-20 call). The largest
difference is Qwen2.5-14B's at depths two and three: $2.25$ against $1.00$ logits with six ends and $-0.45$ against $0.75$ with 36.
In the original runs its six-end base prompts, end copies and decoy copies had been scored in three separate jobs, so we scored
all three again in one job, and the 36-end ones likewise (\texttt{analyze\_q14\_onejob.py}). Under the top-20 readout of those
runs the re-query reproduced both estimators to $0.01$ logits ($0.98$ and $2.24$; $0.75$ and $-0.45$), and $98$--$99\%$ of its
decisions and its log-odds (correlation $0.999$) matched the original jobs, so the jobs are not the cause, and the exact re-read
shows the same gap. Nor are the regression's intervals too narrow.
Every prompt was scored with both values of the queried end, so re-drawing each queried-end record between the two observed
worlds (once for the depth-two and depth-three queries of an instance when they share it) gives the randomization distribution
of the regression's end coefficient; its spread is $0.76$--$1.05$ times the bootstrap's (median $0.91$; Monte Carlo error of a ratio
about $0.04$) across the 33 cells (\texttt{analyze\_r8.py}). That this distribution is centred on the paired end response,
and that the fits to the base prompts and to the end copies average to it within $0.1$ logits, follow from the balanced design
and check the computation rather than the account.

The gap has two terms, both with mean zero over the randomized design and both correlated across models, since all models read
the same 300 instances and the same decoy choices. The first is the realized covariance, in these instances, between the queried end's value and the part of the
log-odds that the linear model leaves unexplained. The regression's end coefficient carries it and the paired design removes it;
it is zero on average, and its variance grows with the residual spread of the log-odds. The decoy-copy refit keeps the base prompts' end values and so carries
the same term, which is why it stays near the base fit ($1.86$ and $-0.66$ for Qwen2.5-14B), while the end-copy refit carries it
with the opposite sign ($0.90$ and $1.08$). The second term arises because each decoy copy changes one of the two other long-chain
ends, chosen at random, while an averaged coefficient describes both; the two decoys are exchangeable by design, so this term too
has mean zero. With the changed decoy given its own coefficient, the regression estimates what the copies measure (Table~\ref{tab:unsel}).
Standardized by the jointly resampled bootstrap, the gaps then sum to $\sum z^2=40.5$ over the 33 cells and exceed $1.96$ in
two, Qwen3-8B and Qwen2.5-14B in the length control. Centring the resampled gaps at zero, a sum at least that large has
approximate probability $0.20$ (500 resamples), and two or more exceedances $0.47$. With the averaged coefficient the same
statistics are $69.1$ and seven, with probabilities $0.012$ and $0.010$, and its intervals are somewhat narrower; the difference
between the two codings is consistent with chance ($\sum z^2=27.0$, $p\approx0.69$). Standardizing instead by randomization, the end and decoy terms of the matched gap give z-scores with root mean
square $0.96$ and $0.93$ across the 33 cells, and the whole gap exceeds $1.96$ in one cell (Qwen2.5-14B in the length control, $z=-2.5$). The paired response, which differences within a prompt, is the more precise estimator and carries every
comparison of conditions. Counts across models are descriptive, not independent tests.

\paragraph{Predicting the response to a queried-end edit.}
This paragraph and those that follow it up to \emph{The pool-size series} concern the original comparison of six ends in 45 records with 36 ends in 105, read with the top-20 readout. Of these, the conversion to AUROC takes its score spread and its target from the 36-end decisions unchanged by the queried-end edit, so it is not an out-of-sample forecast. The pool-size series, which holds the prompt at 105 records and reads exact mass, supersedes all of them. Denote the six-end mean response to the decoy by $P_6$, and the extra response to the queried end by $Q_6$. At depths $\ge2$,
the original analysis compared the observed 36-end queried-end response with two predictions,
$fP_6+Q_6$ and $f(P_6+Q_6)$, with $f=6/36$, the ratio of the tested pool sizes. On decisions unchanged by both
edits the response measures the change in confidence in the direction of the newly written value. On all prompts it measures
the change in the log-odds of that value, including switched decisions. Neither prediction fits a parameter to the 36-end data.
Assessing the first response requires identifying the invariant set again at 36 ends. The all-prompt response has no such selection.

The two-part residual interval excludes zero for two of eleven models on
the invariant set (Qwen3-8B and Llama-3.1-70B, the latter $[0.002,0.126]$ logits) and for four on all prompts
(Gemma-4-12B, Qwen3.8-27B, Gemma-4-31B and Llama-3.1-70B). For pooling alone the counts are eleven and ten, respectively.
A residual can differ from zero because of the assumed factor even when the specific part is small. At depths two and three, for example, the
invariant-set pooled response exceeds $P_6/6$ in Gemma-4-31B, Qwen2.5-72B and the typed model. The paired comparison of the
two predictions on the invariant set favours the two-part model for nine of eleven by point estimate and for five by an
interval excluding zero (\texttt{analyze\_r5.py}). On all prompts pooling alone has the smaller error for Gemma-4-31B
($1.50$ versus $1.93$ logits) and Qwen3-8B.

\paragraph{Sensitivity to the dilution factor.}
We varied the same $f$ in both predictions after the original analysis. The entries below give mean absolute errors in logits
across the eleven models. The final column in each group gives the paired difference (pooling alone minus two-part) and its
95\% percentile interval from 1{,}000 resamples of the 300 graph instances in each condition. Each draw is shared across
models and edits, and the six- and 36-end graphs are sampled independently (\texttt{analyze\_dilution\_sensitivity.py}).
\begin{center}
\small
\begin{tabular}{c rr c rr c}
\toprule
& \multicolumn{3}{c}{Neither edit changes the decision} & \multicolumn{3}{c}{All prompts}\\
\cmidrule(lr){2-4}\cmidrule(lr){5-7}
$f$ & Two-part & Pool only & Difference [95\% CI] & Two-part & Pool only & Difference [95\% CI]\\
\midrule
$1/8$ & .109 & .246 & $.137\ [ .085, .166]$ & .253 & .414 & $.161\ [ .097, .211]$\\
$1/6$ & .070 & .186 & $.116\ [ .062, .132]$ & .235 & .321 & $.086\ [-.004, .130]$\\
$1/5$ & .062 & .138 & $.076\ [ .027, .102]$ & .254 & .255 & $.000\ [-.094, .064]$\\
$1/4$ & .062 & .098 & $.036\ [-.028, .060]$ & .312 & .187 & $-.126\ [-.215,-.046]$\\
\bottomrule
\end{tabular}
\end{center}
At $f=1/6$, omitting Gemma-4-31B gives errors of $0.052$ versus $0.113$ on the invariant set and $0.065$ versus $0.203$
on all prompts. At $f=1/4$ the ordering reverses on all prompts across all eleven models. The length control has six ends;
carrying over the six-end response unchanged misses on all prompts for nine of eleven models as the chains lengthen.
This eleven-model experiment measures the retention gap between two pool sizes.

\paragraph{Gemma-4-31B in the original comparison.}
Read from the exact answer mass and averaged over depths $\ge2$, the pooled and extra queried-end responses are respectively
$3.51$ and $0.83$ logits on the 686 six-end decisions unchanged by both edits. With 36 ends they are $0.80$ and $0.84$ on the
1{,}371 such decisions. The paired 95\% intervals for pooled minus specific are $[2.22,3.16]$ and $[-0.19,0.14]$. Across all
1{,}800 prompts per size, the components are $4.94$ and $4.17$ at six ends, then $0.98$ and $2.03$ at 36 (difference intervals
$[0.14,1.40]$ and $[-1.26,-0.82]$; \texttt{results/audit\_r18/g4\_31\_comparison\_exact.py}). Thus the pooled component is larger at six ends in both comparisons. At 36 ends the two are comparable
on invariant decisions, while the extra queried-end response is larger on all prompts. At depth two alone, even with six
ends, the selected specific part exceeds the pool by point estimate (Table~\ref{tab:decomp}).

\paragraph{Converting the trace to AUROC.}
At $f=1/6$ the two-part prediction has an AUROC mean absolute error of $0.012$, against $0.029$ for pooling alone,
$0.022$ for the median of the observed 36-end AUROCs ($0.554$), $0.026$ for a median leaving each model out, $0.062$ for one
half and $0.113$ for carrying over the six-end AUROC. Both model-based predictions use $\sqrt{2}$ times the standard deviation
of 36-end base confidence scores on decisions unchanged by the queried-end edit. This needs 36-end edited decisions and
base scores. The observed target is the both-worlds AUROC on that end-invariant set. Its mean trace differs by
$-0.002$ to $0.014$ logits from that on decisions invariant to both edits. Using the target midpoint spread instead gives
errors of $0.010$ versus $0.028$ for the two models (\texttt{analyze\_r5b.py}). The observed AUROCs span $0.53$--$0.65$.

Recomputing spreads, components, target AUROCs and constants on 500 graph resamples gives a paired reduction in AUROC error
of $0.018$ [$0.011,0.021$] versus pooling alone and $0.010$ [$0.002,0.014$] versus the fitted constant. Omitting Gemma-4-31B
leaves reductions of $0.013$ [$0.007,0.016$] and $0.003$ [$-0.004,0.007$], respectively (\texttt{analyze\_r8.py}).
The advantage over the fitted constant is therefore uncertain for the remaining ten models.

\paragraph{The pool-size series.}
The original comparison changed the number of chain ends and the prompt length together, and a length control separated them for one pair of sizes. The series holds the prompt at 105 records and three long chains and varies only the number of chain ends, 6, 12, 18 and 36 (the 6- and 36-end prompts are the original length-control and dilution prompts; the 12- and 18-end prompts are new; 300 graphs per size, \texttt{tasks\_pool\_series.py}). The chat models read the prompts with vLLM 0.30.0 installed afresh (Appendix~\ref{app:compute}) and the exact mass of every answer token (\texttt{run\_readout\_full.py}), at all four sizes except DeepSeek-V4.1-Flash, which reads the 6- and 36-end prompts; the typed model reads its two option logits (\texttt{run\_typed.py}). The tables omit Qwen2.5-1.5B and 3B, whose six-end decoy responses are $0.08$ and $0.03$ logits. Table~\ref{tab:poolseries} gives, on all prompts, the decoy response at depths $\ge2$ and the end-minus-decoy response at depths two and three as ratios to their six-end values, with the exponents of power laws fitted over the four sizes. Table~\ref{tab:pooltests} gives the two tests of Section~\ref{sec:exp}: the difference between the specific and the pooled part's retention at depths two and three, which a single normalized competition predicts to be zero (Eq.~\eqref{eq:softmax}), and the paired comparison of two forecasts of the mean queried-end response made from six-end quantities alone, $Q_6+P_6\cdot6/n$ and $(Q_6+P_6)\cdot6/n$.
In the ten dense models the decoy response at depths $\ge2$ keeps $0.14$--$0.35$ of its six-end size with 36 ends, the typed model $0.22$, Qwen3.8-Flash-Next $0.13$ and DeepSeek-V4.1-Flash $0.21$ [$0.11$, $0.31$]. A positive specific part at depths two and three, with an interval excluding zero at six ends, appears in eight dense models (not Llama-3.1-8B or Qwen3-8B), the typed model and both mixture-of-experts models. With 36 ends it exceeds its six-end size in seven of the eight dense models, with an interval above one in five, keeps $0.77$ and $0.90$ of it in the typed model and Qwen3.8-Flash-Next, and grows to $1.84$ [$1.45$, $2.38$] times it in DeepSeek-V4.1-Flash. The retention gap excludes zero at 12 ends in five of the eight dense models, at 18 and 36 ends in all eight and in Qwen3.8-Flash-Next, and in the typed model at 36 ends only. In DeepSeek-V4.1-Flash, which reads no 12- or 18-end prompts, it is $1.75$ [$1.24$, $2.39$] at 36 ends.
Two dense models differ from the rest. In Qwen3-8B the queried-end edit moves the log-odds of its new value less than a
decoy edit does with six ends ($-0.29$ [$-0.55$, $-0.02$] logits at depths two and three) and more with 36 ($+0.17$ [$0.01$,
$0.34$]), so its specific part changes sign and the two retentions differ there too, in the other direction (intervals below zero
at 18 and 36 ends in Table~\ref{tab:pooltests}). Llama-3.1-8B, whose specific part is zero with six ends ($-0.00$ [$-0.05$,
$0.05$]), stays within $0.05$ logits of zero at every size, although its 36-end interval, [$0.02$, $0.07$], excludes zero.
An earlier pilot, on a 4-bit Qwen2.5-7B served by llama.cpp with 36 graphs per size, found pooling alone closer at 18 ends with intervals that included zero; the series replaces it with 300 graphs per size and the same backend for every model.

\input{tab_poolseries}
\input{tab_pooltests}

\paragraph{Forecasts from six ends.}
The right half of Table~\ref{tab:pooltests} compares two forecasts of the mean queried-end response $E_n$ at depths $\ge2$ on all
prompts, made from six-end quantities alone, with $P_6$ the six-end decoy response and $Q_6$ the six-end end-minus-decoy response at the same
depths. The difference in absolute error, two-part minus diluted, is negative with an interval excluding zero at all three sizes in
Qwen2.5-14B, Qwen3.8-27B and Qwen2.5-72B, at 18 and 36 ends in Gemma-4-12B and Gemma-4-31B, and at 36 in Llama-3.1-70B, and
positive with such an interval only in Qwen3.8-Flash-Next, at 12 and 18 ends ($+0.03$ and $+0.05$). Qwen2.5-7B and
Qwen2.5-32B favour the two-part forecast by point estimate at every size, and the typed model at 18 and 36 ends, with intervals
containing zero; for Llama-3.1-8B, whose six-end specific part is zero, the two forecasts coincide. Qwen3-8B, whose six-end
specific part is negative, favours diluting everything by point estimate ($+0.06$, $+0.08$ and $+0.10$, intervals containing
zero), and there the two-part forecast itself misses by $+0.28$ to $+0.31$ logits at every size, each interval above zero. At
36 ends both forecasts fall short of the observed response, with intervals above zero, in eight of the ten dense models; in
Llama-3.1-70B only diluting everything does ($+0.21$), and in Llama-3.1-8B neither errs by more than $0.02$. In
DeepSeek-V4.1-Flash, which reads only the 6- and 36-end prompts, the two-part forecast is the closer at 36 ends by $0.13$
[$0.09$, $0.16$] logits, and both forecasts fall short of its observed response ($+0.18$ and $+0.30$, intervals above zero). The forecasts
leave out two things. To keep 105 records the series shortens the long chains from 33 to 13 nodes, and shorter chains enlarge
the specific part (Table~\ref{tab:chainlen}): where it is positive in a dense model it reaches $0.99$--$3.05$ times its six-end
size with 36 ends (Table~\ref{tab:poolseries}). And the pool does not dilute as $6/n$: its exponent is below one, with an
interval excluding one, in seven dense models ($0.58$--$0.90$) and the typed model ($0.84$), and above it in Gemma-4-12B ($1.09$
[$1.003$, $1.17$]) and Qwen3.8-Flash-Next ($1.16$ [$1.01$, $1.32$]); only those of Llama-3.1-8B, $0.98$ [$0.87$, $1.10$], and
Qwen2.5-32B, $1.04$ [$0.93$, $1.15$], are consistent with one. In Qwen3.8-Flash-Next, whose pool dilutes faster than $6/n$ and
whose specific part at depths $\ge2$ keeps $0.74$--$0.83$ of its six-end size (intervals containing one), the two-part forecast
exceeds the observed response at 12 and 18 ends (by $0.06$ and $0.05$ logits, intervals excluding zero), and diluting everything
comes closer. The forecasts therefore mix the two parts with chain length and with an assumed pool factor, and the main text
rests instead on the retention gap, which needs no pool factor and, at fixed chain length (6, 12, 18 and 36 ends;
Table~\ref{tab:chainlen}), no assumption about chain length either (\texttt{analyze\_pool\_series.py}, \texttt{analyze\_chainlen.py}).

\paragraph{The forecasts without an assumed factor.}
Write $\rho_P=P_n/P_6$ and $\rho_Q=Q_n/Q_6$ for the retentions of the two parts at depths $\ge2$, so that
$E_n=\rho_PP_6+\rho_QQ_6$. If the pool factor is measured on the decoy, $f=\rho_P$, rather than assumed, the two-part forecast
$Q_6+\rho_PP_6$ errs by $Q_6(\rho_Q-1)$ and diluting everything, $\rho_P(P_6+Q_6)$, errs by $Q_6(\rho_Q-\rho_P)$. For $Q_6\ne0$
the two-part forecast is therefore the closer exactly when $|\rho_Q-1|<|\rho_Q-\rho_P|$, that is, when the specific part's
retention lies nearer to one than to the pool's retention; for $\rho_P<1$ this means $\rho_Q>(1+\rho_P)/2$. The forecast
comparison is thus a stricter form of the retention test, which asks only whether $\rho_Q$ exceeds $\rho_P$, and it is made at
depths $\ge2$, where the specific part is smaller than at depths two and three. With the measured factor the two-part forecast is the
closer at all three sizes in the nine models of the grid with $Q_6>0$, with intervals excluding zero at every size in Gemma-4-12B
and Qwen3.8-27B, at 18 and 36 ends in Gemma-4-31B and Qwen2.5-72B, and at 36 in Llama-3.1-70B, and the farther in Qwen3-8B,
where $Q_6$ is negative and $\rho_Q$ lies between $-1.14$ and $0.29$. In Qwen3.8-Flash-Next the measured factor reverses the
comparison at $f=6/n$ ($-0.02$ at each size, intervals containing zero; \texttt{audit\_forecast\_grid.py}). In
DeepSeek-V4.1-Flash $\rho_Q=2.04$ [$1.46$, $3.07$] and $\rho_P=0.21$ at 36 ends, and with the measured factor the two-part
forecast stays the closer, by $0.12$ [$0.08$, $0.16$] logits (\texttt{results/audit\_r18/forecast\_grid\_ds41.py}).

\paragraph{Pool factors fixed in advance.}
Both forecasts of Table~\ref{tab:pooltests} use $f=6/n$. Below, one factor enters both forecasts: $(6/n)^b$ with $b$ fixed
before the computation at $0.6$, $0.8$ or $1$; $(6/n)^b$ with $b$ fitted by least squares to the decoy response alone over the
four sizes (the exponent of Table~\ref{tab:poolseries}, refitted in each resample); and the factor $P_n/P_6$ measured on the
decoy at each size. None uses the queried-end response at $n$ ends. Entries are mean absolute errors in logits over the eleven
models of Table~\ref{tab:poolseries} with an exact readout at all four sizes (all but the typed model and DeepSeek-V4.1-Flash) and their difference, two-part minus diluted (negative where the two-part forecast is closer), with 95\% intervals from
the graph bootstrap of Table~\ref{tab:poolseries}, whose resamples are the same for every model (\texttt{audit\_forecast\_grid.py}).
\begin{center}
\small
\begin{adjustbox}{max width=\textwidth}
\begin{tabular}{l ccc ccc ccc}
\toprule
& \multicolumn{3}{c}{12 ends} & \multicolumn{3}{c}{18 ends} & \multicolumn{3}{c}{36 ends}\\
\cmidrule(lr){2-4}\cmidrule(lr){5-7}\cmidrule(lr){8-10}
Pool factor & Two-part & Diluted & Difference & Two-part & Diluted & Difference & Two-part & Diluted & Difference\\
\midrule
$(6/n)^{0.6}$ & .178 & .107 & \ci{$+$.071}{[.036, .094]} & .184 & .102 & \ci{$+$.082}{[.020, .119]} & .095 & .212 & \ci{$-$.117}{[$-$.141, $-$.048]}\\
$(6/n)^{0.8}$ & .084 & .068 & \ci{$+$.016}{[$-$.058, .082]} & .089 & .114 & \ci{$-$.025}{[$-$.090, .043]} & .129 & .292 & \ci{$-$.164}{[$-$.199, $-$.119]}\\
$6/n$ (Table~\ref{tab:pooltests}) & .083 & .175 & \ci{$-$.093}{[$-$.119, $-$.020]} & .093 & .237 & \ci{$-$.144}{[$-$.165, $-$.082]} & .216 & .406 & \ci{$-$.190}{[$-$.238, $-$.134]}\\
$(6/n)^{b}$, $b$ fitted on the decoy & .091 & .105 & \ci{$-$.014}{[$-$.082, .067]} & .090 & .156 & \ci{$-$.066}{[$-$.121, .007]} & .154 & .333 & \ci{$-$.179}{[$-$.209, $-$.123]}\\
$P_n/P_6$, measured on the decoy & .058 & .148 & \ci{$-$.090}{[$-$.119, .000]} & .077 & .204 & \ci{$-$.127}{[$-$.155, $-$.052]} & .153 & .331 & \ci{$-$.178}{[$-$.208, $-$.124]}\\
\bottomrule
\end{tabular}
\end{adjustbox}
\end{center}
At 12 and 18 ends the advantage of the two-part forecast depends on the factor. It holds at $b=1$ and with the measured factor
(by $0.09$--$0.14$; at 12 ends the measured factor's interval reaches $0.0003$); with $b=0.8$ or the fitted exponent the two mean
errors lie within $0.07$ of each other, every interval containing zero; with $b=0.6$ diluting everything is closer, by $0.07$ and
$0.08$, intervals excluding zero. At 36 ends the two-part forecast is closer under every factor, by $0.12$--$0.19$ logits, every
interval excluding zero. Gemma-4-31B, whose six-end responses are the largest ($P_6=4.51$, $Q_6=1.56$), carries much of this.
Without it the two-part forecast is closer by $0.04$--$0.08$ at 36 ends under every factor and by $0.04$--$0.06$ at 12 and 18
ends at $b=1$ and with the measured factor, all intervals excluding zero; the other factors at 12 and 18 ends give differences of
at most $0.031$ either way, with intervals containing zero except for the fitted exponent at 18 ends ($-0.031$ [$-0.056$,
$-0.002$]) and $b=0.6$ at 12 ($+0.025$ [$0.001$, $0.043$]). Removing Qwen3.8-Flash-Next as well, from the full grid or from the
grid without Gemma-4-31B, changes no sign and moves one interval end across zero in each, by less than $0.001$
(\texttt{results/audit\_r18/forecast\_grid\_subsets.py}). The grid is reported in full. DeepSeek-V4.1-Flash, read at two sizes,
has no fitted exponent; its decoy keeps $0.21$ [$0.11$, $0.31$] of its six-end response with 36 ends, as $(6/36)^b$ would with
$b=0.87$ [$0.66$, $1.23$]. At 36 ends the two-part forecast is the closer for it under each of the other four factors, by
$0.10$--$0.13$ logits with every interval excluding zero, and adding it to the 36-end column changes no sign, moves no interval
end across zero and shifts no difference by more than $0.006$ (\texttt{results/audit\_r18/forecast\_grid\_ds41.py}).

\paragraph{Chain length, saturation and switch rates.}
To keep 105 records, the series shortens the long chains as ends are added, so its 36-end prompts differ from its six-end prompts in two ways. The six-end task of the main table has the 13-node chains of the 36-end condition in 45 records, and the three conditions separate the two changes (Table~\ref{tab:chainlen}a; all prompts, depths two and three). With six ends, lengthening the chains from 13 to 33 nodes leaves the decoy response at $0.63$--$1.31$ of its size but shrinks the specific part to $0.28$--$0.86$. With the chains held at 13 nodes, going from six to 36 ends keeps $0.14$--$0.27$ of the decoy response in the dense models ($0.09$ in Qwen3.8-Flash-Next and $0.05$ [$-0.06$, $0.16$] in DeepSeek-V4.1-Flash, $0.13$ [$0.04$, $0.23$] in the top-20 call of the same prompts; Appendix~\ref{app:readout}) and $0.49$--$1.41$ of the specific part, and the retention gap excludes zero in all eight dense models with a six-end specific part and in both mixture-of-experts models. The growth of the specific part in the pool-size series therefore comes mainly from its shorter chains, and the retention gap survives either control. At the fixed chain length the specific part exceeds its six-end size with an interval excluding one only in Gemma-4-12B and Qwen3.8-27B, which a single competition with scores that stay fixed as ends are added cannot produce (Appendix~\ref{app:proofs}), unless the longer prompt itself changes the scores.

Prompts with 12 and 18 ends on the same 13-node long chains (57 and 69 records; Appendix~\ref{app:tasks}) fill in this comparison for the ten dense models and Qwen3.8-Flash-Next (Table~\ref{tab:chainlen}b). The decoy response at depths $\ge2$ falls at every step in each of them. In the dense models it keeps $0.46$--$0.58$ of its six-end size with 12 ends, $0.28$--$0.41$ with 18 and $0.14$--$0.23$ with 36, against $0.50$, $0.33$ and $0.17$ for a pool of fixed total weight. Over the four sizes its exponent is $0.81$--$1.09$, with an interval containing one in six dense models and below one in Llama-3.1-8B, Qwen2.5-14B, Gemma-4-31B and Qwen2.5-72B, against seven of the ten with the prompt fixed (Table~\ref{tab:poolseries}). In Qwen3.8-Flash-Next it is $1.27$ [$1.14$, $1.45$]. The specific part changes much less. In the eight dense models with a six-end specific part it keeps $0.57$--$1.22$ of its six-end size with 12 or 18 ends. Its exponent, $-0.20$ to $0.38$, has an interval below zero in Gemma-4-12B and Qwen3.8-27B, where the part grows with the pool, and above zero in Gemma-4-31B, Llama-3.1-70B and Qwen2.5-72B. The retention gap is positive by point estimate at both new sizes in all eight, and its interval excludes zero at 12 ends in five of them (not in Qwen2.5-7B, Qwen2.5-32B or Qwen2.5-72B), at 18 ends in all but Qwen2.5-7B, and at both sizes in Qwen3.8-Flash-Next.

A log-odds readout that saturates compresses large responses and could inflate the gap. Measured in probability, $p(v'\mid\text{copy})-p(v'\mid\text{original})$, the gap keeps its size: with 36 ends its interval excludes zero at fixed prompt length in seven of the eight dense models with a positive six-end specific part (in Qwen2.5-32B that part is too small in probability for a stable ratio) and at fixed chain length in seven of the eight (all but Gemma-4-31B), and in both mixture-of-experts models under both controls. Decision switches need no probabilities at all. From six to 36 ends at 105 records, the decoy edit's switch rate falls from $0.11$--$0.23$ to $0.04$--$0.08$ in every model but DeepSeek-V4.1-Flash, where it falls from $0.19$ to $0.12$. The excess of the queried-end edit's switch rate over the decoy's keeps about its size or grows in the five models whose six-end excess has an interval excluding zero (Qwen3.8-27B from $0.08$ to $0.08$, Gemma-4-31B $0.08$ to $0.12$, Llama-3.1-70B $0.06$ to $0.06$, Qwen2.5-72B $0.03$ to $0.03$, Qwen3.8-Flash-Next $0.02$ to $0.02$). In Gemma-4-12B, Qwen2.5-14B and DeepSeek-V4.1-Flash, where it is positive with six ends but its interval contains zero, it is $0.07$, $0.02$ and $0.03$ with 36 ends, each interval above zero (Table~\ref{tab:chainlen}a). In these eight models the decisions that follow the queried end beyond what any end can move do not thin out with the pool, as one would expect if the model sometimes locates the queried chain and otherwise reads the ends it can see. The switch rates describe the decisions; they carry no test of the gap.

\input{tab_chainlen}

\paragraph{Stronger models and reasoning first.}
Table~\ref{tab:strong} reads the 6- and 36-end prompts of the pool-size series with the two mixture-of-experts models answering
directly and with Qwen3.8-Flash-Next reasoning first, beside Gemma-4-31B. Answering directly, Qwen3.8-Flash-Next is less accurate
than Gemma-4-31B on these chains ($0.60$ against $0.65$ with six ends), more of its correct answers are lucky ($0.66$ against
$0.52$), confidence separates them less well from their wrong twins (AUROC $0.70$ against $0.75$), and its trace is almost all
pooled ($0.33$ against $0.06$ logits). With 36 ends its pooled part falls to $0.04$ logits and its AUROC to $0.55$.
DeepSeek-V4.1-Flash, four times the total size of Qwen3.8-Flash-Next, is less accurate still ($0.56$ with six ends): $0.69$ of its correct
answers are lucky, its AUROC is $0.67$, and its pooled part ($0.39$ logits) is nearly four times its specific part ($0.10$). With
36 ends its pooled part falls to $0.08$ logits and its AUROC to $0.58$, while its specific part, $0.26$ logits, is larger than
with six ends. This model returns different scores when a prompt is read twice, and a second read moves these cells by at most
$0.04$ (Appendix~\ref{app:readout}). Larger total size therefore does not by itself remove the lucky answers or the pooled
trace; across Table~\ref{tab:main} the lucky share tends to fall as accuracy rises, and Gemma-4-31B remains the most accurate
direct reader.
With its reasoning enabled, Qwen3.8-Flash-Next answers every six-end query and $99.7\%$ of the 36-end queries correctly. Its decision
follows an edit to the queried end in $99.9\%$ and $99.6\%$ of cases and an edit to the decoy in $0.1\%$ and $0.3\%$, so almost
no correct answer is lucky ($0.1\%$) and there are too few errors to measure a trace. The reasoning is long where the chains are:
its median block has $1{,}038$ tokens with six ends, whose queried chains have 33 nodes, and $123$ with 36 ends, whose chains have
13. Reasoning thus removes the lucky answers that a confidence gate has to sort, at a serial cost that grows with the chain, as
P4 expects; the gate studied here decides whether to pay that cost.

\input{tab_strong}

\paragraph{Thresholds and placebos.}
Two tempting design choices hide the trace. Labelling an answer end-independent when the log-odds of the new end value rise by
less than a threshold, such as one logit, admits answers whose distribution moves with the deciding value by a fraction of a
logit, which is exactly how a pooled value shows up; with that label and a placebo that edits three to fourteen irrelevant
records, confidence looks to be at chance on such answers. A multi-record placebo is also not a matched control, since it moves
answers more the more records it edits. We therefore classify decisions exactly by the end copy and use single-record decoy and
null copies. For the same reason we do not stratify $P(\text{True})$ by the number of chain ends holding the candidate: such a
comparison is biased on any set selected by the intervention.

\paragraph{A baseline that ignores the arrows.}
Answering with the majority value among the six chain ends, with ties broken at random, is right with probability
$\tfrac12+\tfrac12\binom{5}{2}2^{-5}\approx0.66$ whatever the depth, since the queried end is one of the six. On silent binary chains
at depth two or more it beats the accuracy of every model in Table~\ref{tab:main} but Gemma-4-31B ($0.73$). With 36 chain
ends the same baseline is right with probability about $0.57$.

\paragraph{Errors whose value occurs on the queried path.}
On digit chains a value before the end of the queried chain is never the answer. We label an error on-path when its value
occurs among the queried path's records before the end. The label records a match, not where the answer came from: a wrong
digit drawn independently of the path matches at least one of the $D$ earlier records with probability about $1-(8/9)^D$,
$0.76$ at depth twelve, and the same digit can sit on several chains. Among errors, the first pass is at least as
confident of on-path errors as of the others (AUROC $0.50$--$0.62$ for ranking
the former higher, ten chat models; the 95\% interval excludes one half for six, lower ends $0.47$--$0.58$), while
$P(\text{True})$ ranks the latter higher for nine of the ten (AUROC $0.55$--$0.67$, every interval above one half, lower ends
$0.51$--$0.64$; Llama-3.1-8B $0.42$ [$0.38$, $0.45$]). Comparing only errors at the same depth gives $0.56$--$0.67$ for $P(\text{True})$ ($0.40$ for Llama-3.1-8B) and
$0.50$--$0.61$ for confidence, so the difference is not a depth effect (\texttt{analyze\_p3.py}). The path copies, which redraw every value on the queried chain before the end, test the match. Among
on-path errors whose value occurs at exactly one position of the path, we compare the share whose decision under the path copy
takes that record's new value with two baselines (\texttt{analyze\_p3\_path.py}). Against the share that takes the new value of
another record of the same path, drawn among records whose new value differs from the error value and from the new value of the
matched record (so that a decision the copy leaves unchanged can match neither), the excess is $0.06$--$0.36$ in eight models, every interval
above zero, and $0.05$ [$0.00$, $0.09$] for Llama-3.1-8B and $0.02$ [$0.00$, $0.04$] for Gemma-4-31B. Against a position-matched baseline, the share of errors whose
value is not on the path that take the new value at the same depth and position, which also absorbs how often decisions follow
that record whatever the error, it is $0.05$--$0.32$ in nine of the ten models, every interval above zero; Gemma-4-31B's is
$-0.01$ [$-0.03$, $0.01$]: its on-path errors change under the copy about as often as its other errors ($0.34$ against $0.38$)
but rarely take the matched record's new value ($0.03$). Some on-path errors thus depend on the record they match (matched
shares $0.03$--$0.46$), as an early stop would produce; the path copy changes many records at once, so this shows dependence, not
where the pass stopped. The first pass is somewhat surer of the on-path errors in six models. On
decision-invariant digit answers, which are right $4$--$9\%$ of the time, $P(\text{True})$ separates correct answers from
errors better than confidence in nine of the ten models by point estimate (for Qwen3.8-27B $0.73$ against $0.52$), the direct
form of (P3); Llama-3.1-8B is the exception ($0.55$ against $0.63$).

\begin{figure}[h]
\centering
\includegraphics[width=0.68\textwidth]{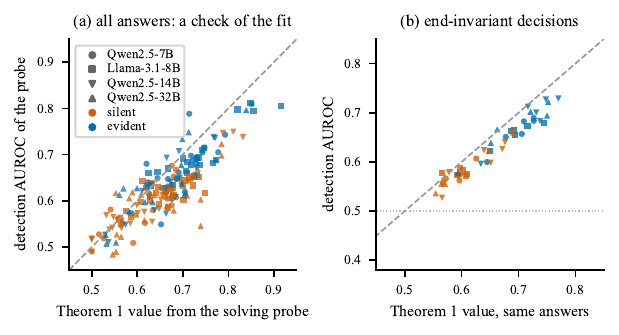}
\caption{Linear probes of the residual stream on binary chains. (a) Detection AUROC of a probe trained to predict correctness
against the value $\tfrac12+J-\tfrac12J^2$ that Theorem~\ref{thm:reduction} attaches to the accuracy of a separately fitted solving
probe of the same class; each point is one layer, depth group (Appendix~\ref{app:probes}) and variant, for Qwen2.5-7B, 14B and 32B and Llama-3.1-8B
(markers), with 256 principal components. (b) The same comparison on end-invariant decisions at depth two or more, one point per layer and variant. Orange: silent chains; blue: evident chains.
A fitted probe need not be the best of its class, so this value is not a bound on what the class can detect; because detection
and solving probes are the same predictor up to reparameterization, the comparison checks that the two fits agree and can show
nothing else. Fits that agree put points on or somewhat below the diagonal, since the value is attained only by an ROC curve
made of two line segments. The informative quantity is the solving accuracy.}
\label{fig:probe}
\end{figure}

\paragraph{Probes.}
We refit the probes of Qwen2.5-7B, 14B and 32B and Llama-3.1-8B with the regularization chosen by grouped cross-validation from
$10^{-4}$ to $10$ and with 256 or 1{,}024 principal components; the ranges below are for 256. On end-invariant decisions of silent chains
the solving probe decodes the deciding value with error-balanced accuracy $0.53$--$0.61$ across layers and models, and the 95\%
instance-bootstrap interval
excludes one half in 22 of the 24 cells (lower ends $0.49$--$0.57$); on evident chains the accuracy is $0.55$--$0.66$. The two feature sizes give
accuracies within $0.03$ of each other. Cross-validation chooses the strongest regularization in the grid, at its edge, so we do not
read the choice as evidence about the features. The detection probe on the same answers reaches $0.53$--$0.67$ on silent chains, close to the
value that Theorem~\ref{thm:reduction} attaches to the solving probe's accuracy (Figure~\ref{fig:probe}); since neither fit need be
the best of its class, the agreement checks the fits and nothing more. Control tasks
\citep{hewitt2019designing} would be the standard check of probe selectivity; here the solving accuracy itself is the quantity of
interest. The residual stream at the
answer position thus holds a small trace of the deciding value. Linear probes as fit here find no more than confidence does: on the
same invariant answers the last-layer detection probe ($0.57$--$0.67$) is $0.03$--$0.05$ below confidence for each of the four
models. These PCA-reduced linear probes need not represent confidence, a nonlinear function of the output logits, and their fitted
performance does not bound what the residual stream holds. The last-layer probe of
Llama-3.1-8B's own decision is right on $0.84$ of queries overall, on $0.97$ of those with a confidence margin between half a logit
and two, and on all of those above two; its errors are near-ties, where features extracted with a different inference library can
fall on the other side of the boundary.

\paragraph{Probes with a decoy control.}
Decodability alone does not show that the pass holds the queried value rather than a pool of chain ends, since a pool makes
every end partly decodable. On the answers that neither copy changes, the queried end and the decoy are exchangeable under a reader
that does not single out the queried chain, so
any one fixed probe must then decode the two equally well. We fit a probe of the residual stream alone to decode the queried end's
value (256 principal components of the standardized features, logistic regression with $C=10^{-3}$, fitted on all the probe
instances of the variant; unlike the probes above, which use 480 training instances and grouped cross-validation) and score it
against both ends on the main-run answers (\texttt{analyze\_probe\_decoy.py}). On evident chains the difference in accuracy is
$-0.03$ to $0.03$ over six layers of four models, with no interval excluding zero. On silent chains beyond three hops it is
$-0.03$ to $0.04$, again with none, and averaged over layers $-0.004$ to $0.014$ per model. At depths two and three, where the
answer distribution carries a specific part, the same probe decodes the queried end better in one of the four models,
Qwen2.5-14B (by up to $0.11$ in a layer; layer mean $0.06$ [$0.02$, $0.11$]), and by point estimate in Qwen2.5-32B ($0.04$
[$-0.01$, $0.08$]), the two models with the largest specific part. The probes thus find the queried end singled out only where
the output singles it out, and no evidence of it beyond, where the specific part of the trace is not significantly
positive in any of the eleven main models (Table~\ref{tab:decomp}) and the query-specific response on all prompts excludes zero
only for Gemma-4-31B, with upper interval ends of $0.03$--$0.18$ logits in the other models against $0.28$--$3.39$ logits for a
single decoy end. Within what linear probes at the answer position of these four models can see, then, we find no evidence of a value for the
queried chain beyond three hops that the output fails to use; the upper ends of the layer-mean intervals, $0.03$--$0.05$, bound
how much better than a decoy such a value is decoded. The test needs one probe scored against both ends: probes fitted
separately to the queried end and to another chain's end differ in quality as well as in target, and the queried-end probe
decodes the decoy better than the decoy's own probe does in 21 of the 24 cells beyond three hops, so comparing the two probes'
accuracies is not a test of this null. The looped models of
arm B (Appendix~\ref{app:toy}), whose probes are consistent with one hop per pass followed by truncation, carry a weak trace
without such a value.

\paragraph{A positive control: misread retrievals.}
As a positive control we used an in-context lookup task in which a code is looked up among 40--400 codes,
many of them one or two edits away from the query. Errors there confuse near-identical codes. With
Llama-3.1-8B, a linear probe of the last-layer residual stream solves the lookup better than the model (accuracy $0.74$--$0.86$
against $0.51$--$0.72$), a probe trained only on correct answers recovers the right value on $37$--$46\%$ of the model's errors,
and a detection probe finds the errors with AUROC $0.79$--$0.84$. On chains the same probes neither solve better than the model nor
recover the right value. Probes detect errors where they can compute the answer the model failed to give, as in arithmetic and
binding errors \citep{sun2025probing,ravulapalli2026legible}.

\paragraph{Other task families.}
We also ran chain parity, variable binding with digit literals and modular arithmetic. Parity was
degenerate: five of six models gave the same yes-or-no answer to $91$--$100\%$ of queries, even at depth one, so detecting errors
and predicting the label coincide. On digit binding and on arithmetic confidence detected errors well (pooled AUROC $0.81$--$0.83$
on binding, $0.70$--$0.80$ within depth on arithmetic). Arithmetic has visible depth and every operand decides the answer, so it
does not fit the design used here. Binding does: the deciding value is the literal at the root of the queried copy chain. We
therefore ran it with binary literals and the same single-record interventions (Appendix~\ref{app:bind}).

\input{tab_budget}

\begin{figure}[h]
\centering
\includegraphics[width=0.65\textwidth]{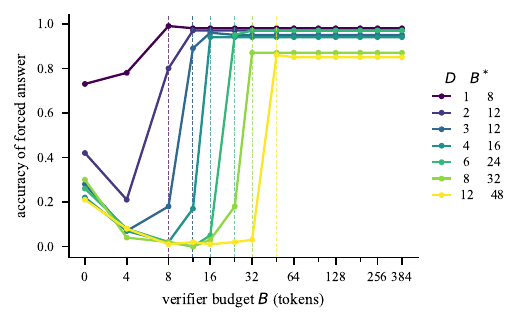}
\caption{Accuracy of the answer forced after $B$ tokens of a chain-of-thought that lists the visited nodes, Qwen2.5-72B on digit
chains, by depth. The dashed lines mark the first tested budgets reaching the threshold in Table~\ref{tab:budget}. For depths 1, 2, 3, 4, 6, 8 and 12 these are 8, 12, 12, 16, 24, 32 and 48 tokens. The two lines at 12 coincide. The plotted budgets include intermediate values between labeled ticks. At zero the model must answer without a chain of thought.}
\label{fig:budget}
\end{figure}

\paragraph{Serial budget.}
Table~\ref{tab:budget} and Figure~\ref{fig:budget} give $B^*(D)$ for the four models in the budget study, on both tasks, and the
detection AUROCs on either side of it with bootstrap intervals over the 100 queries of each cell (\texttt{analyze\_budget\_ci.py});
$B^*$ itself is a point estimate. For the models that can follow chains in a
chain-of-thought, the budget grows linearly with depth at about four tokens per hop, the length of one node name and a line break
in the node-listing format we ask for, so the slope is a property of that format. On binary chains the forced answer is right by
chance half the time, so for Qwen2.5-72B with one chain of thought at depths three to twelve detection below the budget is $0.47$--$0.74$,
against $0.40$--$0.54$ on digit chains, and at the budget it is lower, $0.82$--$0.87$ against $0.89$--$0.99$. Whether sampling more chains of thought helps depends on
whether the samples differ. At temperature $0.8$ Qwen2.5-72B writes nearly the same chain of thought every time (all eight have the same
length on $74\%$ of queries, and the eight forced answers take $1.11$ distinct values on average), so eight samples are effectively
one. Llama-3.1-8B's samples differ (lengths agree on $2\%$ of queries, $2.16$ distinct answers), and eight of them detect errors
better than one below the budget (AUROC $0.75$ against $0.64$ at depth four). Llama-3.1-8B's terse chains of thought often skip or invent
nodes, so its forced accuracy plateaus below $0.5$ and $B^*$ is noisy.

\input{tab_v3_evident}

\paragraph{Silent and evident variants.}
Table~\ref{tab:evident} compares chains that display intermediate values (silent) with chains that hide them (evident). Hiding the values raises the observed switch rate in every model. Accuracy rises in eleven of the thirteen models and falls by $0.004$ in Llama-3.1-8B and in the typed model. We resample the shared instances jointly (\texttt{analyze\_evident\_paired.py}) and compute evident-minus-silent differences from the unrounded values. In the ten chat models of at least 7B the share of correct decisions invariant to the end edit changes by $-0.273$ (Qwen3.8-27B) to $-0.076$ (Llama-3.1-8B and Qwen3-8B), and every paired 95\% interval lies below zero. For the typed model the change is $-0.037$ [$-0.080,0.005$]. Across these eleven models the edit to the task format changes the both-worlds AUROC by
$-0.032$ (Qwen3-8B) to $+0.093$ (Qwen3.8-27B). The paired 95\% interval lies above zero in six of the eleven and below zero in three (Llama-3.1-8B, Qwen3-8B and the typed model). It covers zero for Qwen2.5-7B ($-0.004$) and Qwen2.5-72B ($+0.005$).

\FloatBarrier
\section{Natural Tasks}
\label{app:natural}

\input{tab_natural_all}

The evaluation includes 1{,}319 GSM8K items, 2{,}943 composed TwoHopFact
questions, 1{,}500 MMLU items, 1{,}172 ARC-Challenge items and 250 items
per BIG-Bench Hard task. The seven multiple-choice BIG-Bench Hard tasks
contribute 1{,}750 items to the letter readout.

Table~\ref{tab:natural_all} reports every task and signal for Qwen2.5-72B and Qwen2.5-7B. Three regularities stand out. First,
where the answer is open-ended---GSM8K, multistep arithmetic, two-hop factual composition---confidence and answer entropy detect
errors well even at very low accuracy (sequence-probability AUROC $0.72$ at $4\%$ accuracy on multistep arithmetic for
Qwen2.5-72B), because a wrong open-ended answer is rarely right by chance and is usually improbable.
Second, on the state-tracking tasks---shuffled objects, web of lies---, where accuracy is close to chance, confidence
and answer entropy are at $0.52$--$0.59$ for Qwen2.5-72B and at $0.44$--$0.56$ for Qwen2.5-7B, while chain-of-thought agreement
is at $0.93$--$1.00$. Third, $P(\text{True})$ adds little on the state-tracking tasks and helps most on logical deduction, where a
candidate can be checked against the stated constraints.

\input{tab_natural_multi}
\input{tab_natural_gate}

\paragraph{Across model families.}
Tables~\ref{tab:natural_multi} and~\ref{tab:natural_gate} repeat the comparison for eight models from three developers (\texttt{analyze\_natural\_multi.py}).
Asked for a one-line direct answer, five of them opened a derivation instead on $14$--$75\%$ of the state-tracking items;
with the assistant turn prefilled with ``Answer:'' no output lacks an answer (Qwen3.8-27B, which answers directly but ends its
turn after the prefix, is read without it; Appendix~\ref{app:tasks}). For the multiple-choice tasks we take the highest-probability letter among A--J at the answer position, after renormalizing the letter masses recorded among the 20 most probable first tokens, and compare it to the gold answer. Read instead with the exact mass of every letter, as Appendix~\ref{app:readout} does for the six models other than the Llama models, the correlations quoted in this paragraph move by at most $0.03$ and its other ranges, intervals and estimates by at most $0.015$, and every comparison in it holds (\texttt{results/audit\_r18/letters\_exact\_all.py}). In every model confidence ranks errors on the shuffled-objects tasks
least well, with a mean within-task AUROC of $0.43$--$0.69$ against $0.71$--$0.87$ on logical deduction and date
understanding (gap $0.17$--$0.33$, every interval excluding zero); for Qwen2.5-7B it is significantly below one half, $0.43$ [$0.38$, $0.48$], so its confidence ranks its errors above its correct answers. Scored instead by the sequence probability of the whole answer line,
which also carries the probability of its format (some models restate the option text), the gap over all BIG-Bench Hard tasks
is smaller, $0.04$--$0.26$, positive by point estimate in every model, with the interval including zero only for Qwen3-8B. Across models confidence reaches $0.80$--$0.85$ on MMLU and
$0.84$--$0.94$ on ARC-Challenge, and, where a wrong answer is open-ended and rarely right by chance, $0.78$--$0.90$ on GSM8K and $0.83$--$0.90$ on two-hop composition.
The ordering of the multiple-choice tasks is consistent with the lucky share, though accuracy alone does not identify that share: a decision that follows the deciding value through an unrelated coin has chance accuracy and no invariant decisions (\texttt{analyze\_natural\_acc.py}). Over the 53 task--model cells, the letter readout's AUROC
follows the direct answer's accuracy above chance, $(\mathrm{acc}-c)/(1-c)$ with $c$ the mean over items of one over the number of options, with Spearman correlation $0.90$, and within each group too ($0.75$ on shuffled objects, $0.72$ on the other tasks). The shuffled-objects tasks
are the ones where accuracy is closest to chance ($-0.08$ to $0.31$ above it, against $0.32$--$0.92$ for the other tasks). Under the hypothetical model in which the direct
answers are a mixture of correct answers and uniform guesses, these accuracies would make $0.24$--$1.00$ of the correct answers lucky on shuffled objects (taking the share as one where accuracy is below chance) and $0.02$--$0.42$
on the other tasks. A linear adjustment for accuracy above chance leaves no detectable association with the state-tracking indicator ($-0.005$ [$-0.09$, $0.08$] in AUROC, with a bootstrap over models), but the two groups do not overlap in accuracy, so this rests on extrapolating the linear fit and cannot separate task type from accuracy. Logical deduction, with the same numbers of options, is ranked well, so the size of the answer space is not what sets state tracking apart.
Computed within each task, a confidence gate from the direct answer to chain-of-thought captures between $-0.06$ and
$0.39$ of an oracle router's gain over random routing, integrated over escalation rates (defined below), on shuffled objects, less than half in every model (upper interval ends at most $0.47$) and
the least of the three task groups in every model, against $0.23$--$0.72$ on the other multiple-choice tasks and $0.25$--$0.78$ on GSM8K.
As for the two Qwen2.5 models, this evidence is correlational: outside web of lies and the Wikipedia questions below, without an intervention on the deciding value we cannot say which of these errors come from decisions that do not use it.

\paragraph{Cascades.}
At each escalation fraction the oracle ranks queries by the change in correctness when
switching to chain-of-thought. It routes fixes first, followed by ties and then
cases where chain-of-thought loses a correct answer.
For confidence gating, the least-confident fraction of queries is answered by chain-of-thought and the rest by the
direct answer. We summarize each gate by the share it captures of the oracle router's gain over random routing, integrated over
escalation rates, $\int_0^1(\mathrm{acc}_{\text{gate}}-\mathrm{acc}_{\text{random}})\,df\big/\int_0^1(\mathrm{acc}_{\text{oracle}}-\mathrm{acc}_{\text{random}})\,df$
over the escalated fraction $f$; below, ``gain over random routing'' always means this integrated share. Its baseline, random
routing at the same escalation rate, differs from that of Appendix~\ref{app:costs}, which scores a rule's loss at a fixed cost
$c$ per escalation against the better of never and always escalating, so the two shares are not comparable. Table~\ref{tab:natural_gate} gives these shares within each task for eight models. The figures in
this paragraph and in Table~\ref{tab:natural_all} come instead from the first, unprefixed runs of the two Qwen2.5 models, with
the tasks of a group pooled, which also rewards a gate for ranking the tasks; the prefix itself moves some per-task AUROCs of
Table~\ref{tab:natural_all} by up to $0.2$ through the answer's format, which the letter readout of Table~\ref{tab:natural_multi}
avoids. The prefix also changes many of the two Qwen2.5 models' direct answers although they answer directly without it
($15\%$--$20\%$ on BIG-Bench Hard and $28\%$--$61\%$ on GSM8K and TwoHopFact), so the two protocols sample different guesses.
Pooled in this way, confidence captures $65\%$ of the oracle's gain over random routing for Qwen2.5-72B on GSM8K, $66\%$ on the BIG-Bench Hard
tasks other than state tracking, $23\%$ on the four state-tracking tasks, and $10\%$ and $19\%$ on our binary and digit chains mixed
over all depths; $P(\text{True})$ captures $31\%$, $44\%$ and $7\%$ on the natural tasks. For Qwen2.5-7B the corresponding shares
for confidence are $38\%$, $39\%$ and $-4\%$. The ordering, state tracking last, is the same within tasks and under either
protocol. For Qwen2.5-72B on the state-tracking tasks, reaching $99\%$ of the accuracy of always using chain-of-thought requires escalating $97\%$
of the queries under confidence gating, against $61\%$ for the oracle.

\input{tab_cascade}

\paragraph{Cascades on the controlled chains.}
Table~\ref{tab:cascade} repeats the evaluation for the twelve chat models on silent chains with all depths mixed, and adds a
learned router. A logistic regression predicts direct-answer correctness from the
confidence logit, the $P(\text{True})$ logit, their product and the categorical
answer letter ($L_2$ penalty, $C=1$). Each prediction is held out by instance
in five-fold cross-fitting
(\texttt{analyze\_cascade\_all.py}). On binary chains confidence captures at most half of the oracle's gain over random routing ($-0.05$ to $0.48$,
$0.2$ or more only for Gemma-4-12B and 31B, Qwen3.8-27B, Qwen2.5-32B and Llama-3.1-70B), and the learned router differs from
confidence by $-0.04$ to $0.04$ for the ten chat models of 7B or more, doing slightly worse for half of them: a second score that
is almost only pooled adds little a router can use. On digit chains the router gains $0.14$--$0.20$ over confidence for Qwen3-8B,
Qwen2.5-32B and Qwen3.8-27B. Under every gate, reaching $99\%$ of
always-CoT accuracy means escalating $66$--$100\%$ of queries and spending nearly the full chain-of-thought budget, where the
oracle escalates $4$--$73\%$ and spends a fraction of it (Qwen2.5-1.5B's chain-of-thought is worse than its direct answer on
binary chains, so there it needs none). The router sees only the two scores and the answer; a router given the prompt or the
residual stream, or trained on the escalation benefit itself, is not evaluated here.

\input{tab_bbhcf}

\paragraph{Interventions on BIG-Bench Hard items.}
For each tracking item we change the last swap so that the target person's final item changes (\emph{end}), exchange the initial
items of the answer's source and another person (\emph{start}), and, where the target is not involved in the last swap, change the
last swap to another pair of people so that the answer does not change (placebo; 315 of 750 items). For web of lies we flip the
relation in the last statement (\emph{end}) or the first person's truth value (\emph{start}); for 750 additional items generated
with the BBH template (150 each at 2, 3, 4, 6 and 8 relations) we add an off-path statement whose relation the placebo flips.
We use the first-token letter readout on tracking and the yes/no readout on web of lies.
Table~\ref{tab:bbhcf} reports,
per model, the share of answers whose log-odds of the new answer rise by more than one under each change, and the share that
moves as far away from it. These interventions edit a whole sentence, the placebo moves many answers, and many answers move away
from the new value, so they are much noisier than the single-record interventions on the synthetic chains. In tracking the
initial items are a permutation, so the answer is not independent of the rest of the prompt, and we do not apply the graded luck
analysis here. The share of answers that follow the first step but not the last (\emph{Early}) is comparable to the share the
placebo moves in most cells, so these interventions cannot establish early stops on benchmark items. What they do show is that
chain-of-thought agreement detects errors on the original questions with AUROC $0.66$--$1.00$ among
items where the end edit moves the new answer's log-odds by at most one in absolute value.
This threshold permits small probability changes and even decision switches. Table~\ref{tab:wol}
instead requires the yes/no decision itself to agree across worlds.
The agreement AUROC is
$0.80$ or more except for Llama-3.1-8B and Qwen2.5-72B on web of lies and Llama-3.1-8B on seven objects.

\FloatBarrier
\input{tab_wol}

\paragraph{Exact invariance on web of lies.}
One benchmark task gives exact labels without the permutation caveat. The answer to a web-of-lies item is the first person's truth
value passed through the chain of relations, so flipping the last relation on the chain flips the correct answer, and in the
task's generator that relation is a fair coin independent of the rest of the prompt: the setting of
Proposition~\ref{prop:luck}, on a benchmark template. On the 250 BIG-Bench Hard items the last relation is
\emph{lies} in 125 (60 with answer yes) and \emph{tells the truth} in 125 (62 with answer yes).
These counts describe the realized sample. The items have four relations after the first person's truth value;
the generated items have two to eight, plus an off-path statement placed last. There is no decoy, so the pooled and specific
parts are not measured here. Table~\ref{tab:wol} applies the analysis of Section~\ref{sec:exp} to the
end copies of Table~\ref{tab:bbhcf} (\texttt{analyze\_wol\_luck.py}). Llama-3.1-8B answers no and Llama-3.1-70B yes to nearly
every item, with the yes/no probability mass at $0.998$ or more on every item, so all their correct decisions are lucky;
Llama-3.1-70B's confidence still separates its errors with AUROC $0.65$ [$0.61$, $0.69$] on the items with two or three
relations. In the other eight models, $8$--$83\%$ of the correct decisions on the BIG-Bench Hard items stay the same when the last
relation flips. Across all decisions invariant to that flip, accuracy on the original items is $0.39$--$0.54$.
Proposition~\ref{prop:luck} gives one half in expectation under the generator's independent fair flip. Luck is
relative to the value edited, and every relation decides the answer: counting decisions that stay the same under the last or the
first flip, $65$--$93\%$ of correct decisions are lucky in seven of the eight models, and $31\%$ in Gemma-4-31B. Confidence
separates the errors of the decisions the last flip leaves unchanged with both-worlds AUROC $0.50$--$0.66$, the interval above one
half for three models; $P(\text{True})$ reaches $0.39$--$0.52$, below one half for Qwen2.5-72B ($0.39$ [$0.32$, $0.46$]) and
Qwen2.5-14B ($0.42$ [$0.36$, $0.49$]). On the generated items the picture follows the number of relations, as on the synthetic
chains. For the last-relation flip at two or three relations, the AUROC is
$0.49$--$0.76$ among the eight non-Llama models, with the 95\% interval wholly
above one half for six of eight (seven of ten including Llama-3.1-70B).
At four to eight relations it is $0.48$--$0.57$, and only Qwen2.5-32B's interval excludes
one half, barely (unrounded lower bound $0.5005$). A placebo that flips the off-path relation switches $0$--$30\%$ of the decisions on
the longer items, so these decisions are sensitive to edits that do not bear on the answer as well. Flipping the first person's
truth value instead on the original BIG-Bench Hard items gives lucky shares of $0.24$--$0.72$ and AUROCs of $0.43$--$0.66$ in the eight non-Llama models. Two intervals lie wholly above one
half (Gemma-4-31B $0.65$ [$0.59$, $0.70$], Qwen2.5-32B $0.66$ [$0.61$, $0.71$]), or three of ten including Llama-3.1-70B (unrounded lower bound $0.5035$). Two lie below it (Gemma-4-12B $0.44$ [$0.39$,
$0.48$], Qwen2.5-14B $0.43$ [$0.38$, $0.48$]): for those two, confidence is higher in the world in which the invariant decision
is wrong.

\FloatBarrier
\input{tab_wiki2}

\paragraph{Decision invariance on Wikipedia paragraphs.}
Web of lies is a generated template. To test the phenomenon on naturally occurring text, we take comparison questions from
2WikiMultihopQA \citep{ho2020constructing}, each with ten Wikipedia paragraphs of which two or four support the answer, and
read the answer as a choice between the two names the question offers. A question such as ``Which film came out first, X or
Y?'' is decided by two years stated in the paragraphs of X and Y (one lookup each); a question such as ``Which film has the
director who was born later, X or Y?'' reaches each year through a second paragraph (two lookups). The two are different
question types, which differ in more than the number of lookups. The end copy moves one of the two deciding years, chosen at
random, one to ten years past the other, which flips the answer; the placebo moves the one year of a distractor paragraph by
the same amount, which does not (Appendix~\ref{app:tasks}). Because the deciding years can lie far apart, the median edit
moves a year by $35$ years with one lookup and $30$ with two, and many edits make the text implausible. We report the items whose
edit is coherent by a rule on the dates the paragraphs state (\texttt{wiki2\_meta.py}): the moved year keeps its order among the
years of its paragraph (a birth year stays below and a death year above all of them); a life or career spans at most 105
years; and a director is 15 to 100 years old at the first year stated in their film's paragraph, or dead at most a year
before it. The rule does not check dates that the text implies without stating them. It keeps 759 of the
1{,}029 one-lookup items and 637 of the 1{,}200 two-lookup items, on which the median move is $28$ and $20$ years. Table~\ref{tab:wiki2} and the
statistics below that rest on its runs come from a re-read in December that scores every answer with the exact
probability of each option, on all one-lookup prompts and on the two-lookup prompts of the 1{,}081 items whose two
directors were identified and whose comparison direction was verified (Table~\ref{tab:wiki2d}), 579 of them coherent (median
move again $20$ years); the last two columns of Table~\ref{tab:wiki2} give the lucky share and AUROC on every re-read item,
which order the two question types in the same way (\texttt{analyze\_wiki2.py}). The control versions of Tables~\ref{tab:wiki2x}
and~\ref{tab:wiki2y} were not re-read: their numbers below keep the September runs and their top-20 readout, as do the
original and end-copy decisions those numbers compare with or condition on.

\paragraph{What the edits switch.}
The placebo switches $0$--$4\%$ of the decisions, and its both-worlds AUROC, computed as if it flipped the answer, is
$0.50$--$0.51$, indicating little directional separation under this artificial labeling, rather than no change in confidence. With one lookup the deciding year switches
$19$--$81\%$ of the decisions, and $17$--$72\%$ of the correct decisions do not change when it moves; with two lookups it
switches $4$--$41\%$, and $54$--$96\%$ do not change, more in every model. With two lookups the end copy switches no
more decisions than the placebo, within the $95\%$ interval, for Llama-3.1-8B and Qwen3-8B. Invariance is relative to the
move we test, which is often large: on moves of at most ten years (112 and 111 items) the lucky share is
$0.13$--$0.80$ with one lookup and $0.47$--$1.00$ with two, higher with two in every model. A placebo in the
deciding entity's own paragraph, which shifts another of its years by the same amount without changing their order
(268 and 727 items have such a year, coherent or not), switches $2$--$7\%$ of the decisions with one lookup, where the end copy switches
$13$--$63\%$ of the same items, and $1$--$4\%$ with two ($3$--$33\%$; Table~\ref{tab:wiki2x}); its both-worlds AUROC is
$0.50$--$0.54$, against $0.63$--$0.84$ and $0.52$--$0.80$ for the end copy on the same items. The
unchanged decisions are right more often than half in the original paragraphs ($0.57$--$0.86$), where a
model can answer from what it already knows or from other cues in the text; over the two worlds they are right half the
time by construction. Asked the question alone, the models are right $0.50$--$0.70$ of the time with one lookup and
$0.49$--$0.57$ with two, and the unchanged one-lookup decisions are right in the original paragraphs $0.69$--$0.88$
of the time where the question alone is answered correctly, against $0.43$--$0.87$ where it is not (higher in nine
models). The two-lookup question alone asks for two facts recalled in sequence, which is harder than what the
paragraphs leave to memory once they name the directors; asked instead ``Who was born later, [director of X] or
[director of Y]?'' without the paragraphs, the models are right $0.58$--$0.80$ on the 1{,}081 usable items (Table~\ref{tab:wiki2x}), and the
unchanged two-lookup decisions whose directors' question they answer correctly are right in the original paragraphs
$0.65$--$0.83$ of the time, against $0.51$--$0.70$ where they do not, a difference that persists by point
estimate in every model within the items whose films' order gives the answer and within those where it does not
(with intervals above zero in four and three models). This association is consistent with recall contributing to accuracy. A correct closed-book answer can also be a guess. Closed-book correctness weakly separates the correct decisions that stay
unchanged (their lucky share is $0.57$--$0.95$ where the directors' answer is correct and $0.52$--$0.95$ where it is wrong, a difference of
$-0.02$ to $+0.10$, with every interval containing zero, Llama-3.1-70B's, the largest,
only just: [$-0.01$, $0.21$]). We leave out the 15 directors' questions, and one joint copy below, whose direction a title word (``The Last
Outpost'') misled when they were built; 33 two-lookup items whose titles contain a colon are not in the later versions. The
edited paragraphs thus also set the context against what a model may have memorized, a knowledge conflict \citep{longpre2021entity,chen2022rich,xie2024adaptive,xu2024knowledge},
and luck here is relative to the year in the text: a decision taken from memory or from another cue is right in the
original paragraphs and wrong once they change, which is the failure a gate over retrieved or tool-supplied text has
to catch. The two September runs of the original prompts differ on $0$--$2\%$ of decisions, and are identical for five models.

\paragraph{What confidence sees.}
Confidence separates the errors of these decisions with both-worlds AUROC $0.66$--$0.89$ with one lookup and
$0.52$--$0.84$ with two, lower with two in nine of the ten models; Gemma-4-31B, which follows the deciding year far
more often than the others, is the exception ($0.80$ against $0.84$). This AUROC weights the original and the edited
paragraphs equally by design, as a randomized deciding value would, although here the year is not randomized, and the share
of the unchanged decisions' errors that fall on edited paragraphs equals their accuracy in the original ones. On the original
paragraphs alone, where a deployment would meet these decisions, confidence's AUROC among the same decisions is
$0.74$--$0.96$ with one lookup and $0.64$--$0.91$ with two, again lower with two in all models but Gemma-4-31B. Within each model's two-lookup invariant set the original-only AUROC exceeds its both-worlds value by $0.07$--$0.17$. Over all decisions in the original paragraphs, which a gate would score as they come, it is $0.67$--$0.91$ against $0.62$--$0.82$, with the same
exception; $97$--$100\%$ of the errors on the original paragraphs are made by decisions the end copy leaves unchanged. On
moves of at most ten years the both-worlds AUROC is lower with two lookups in every model ($0.51$--$0.78$
against $0.66$--$0.88$), and so is the AUROC on the original paragraphs ($0.58$--$0.81$ against
$0.70$--$0.90$; Gemma-4-31B's one-lookup cell has only 10 errors). The both-worlds AUROC is not a penalty on edited text: among the unchanged decisions whose
confidence differs between the worlds, $88$--$99\%$ with one lookup and $63$--$100\%$ with two are more confident in the
world in which they are right, both among those right in the original paragraphs ($64$--$100\%$)
and among those right in the edited ones ($63$--$100\%$; the smallest of these groups has 10 decisions).
Even with the exact readout, Gemma-4-31B's confidence reaches the clip in both worlds for $38\%$ of its unchanged
one-lookup decisions (55 of 145) and $8\%$ of its two-lookup ones (28 of 344), because the other option's exact
probability is below $10^{-9}$ in both. Its both-worlds AUROCs of $0.80$ and $0.84$ score these ties as one half; ranked by the stored exact log-odds
without the clip they are $0.89$ and $0.84$, lower with two lookups as in every other model (\texttt{results/audit\_r18/wiki\_unclipped.py}).
Among unchanged decisions whose confidence differs between
the worlds, the both-worlds AUROC is lower with two lookups in every model, for Gemma-4-31B $0.99$ with one lookup
against $0.88$ with two. This restriction selects on the score response and does not recover the uncensored AUROC of the original invariant population. Qwen3.8-Flash-Next, added in December and run on neither control
version, has no such ties; as in the dense models its lucky share is higher with two lookups ($0.80$ against $0.38$)
and its both-worlds AUROC lower ($0.67$ against $0.90$), and its placebo switches $6\%$ of the two-lookup decisions,
more than in any dense model (Table~\ref{tab:wiki2}).

\paragraph{The two question types.}
Most two-lookup questions ask about the birth dates of the films' directors, and the films' own years, stated in the
paragraphs of the two options, predict the answer: ordering the options by them gives it on $72\%$ of the coherent
re-read items, the unchanged decisions follow that ordering $63$--$86\%$ of the time, and where it is wrong they are right
only $0.27$--$0.49$ of the time, against $0.67$--$0.92$ where it is right. A copy that moves the first year of
one option's paragraph past the other's, which flips that ordering but not the answer, tests the cue directly
(Table~\ref{tab:wiki2y}; 511 items satisfying the film-year coherence rule). It switches
$12$--$29\%$ of the two-lookup decisions, $10$--$28\%$ of those the end copy leaves unchanged and $7$--$23\%$ of the lucky
ones, and lowers accuracy from $0.64$--$0.88$ to $0.56$--$0.85$. Its effect is directional: among the
unchanged decisions it switches $15$--$34\%$ of those that agreed with the films' order and $0$--$4\%$ of those that did not (all on every item with a film-year copy, whether or not its end copy is
coherent). On the 381 items where both copies are coherent, the film-year copy switches $7$--$24\%$ of the originally correct decisions that do not switch under the deciding-year edit. Moving a
film's year switches more decisions and moves the log-odds of the option it favours more than moving the deciding year in eight models, every interval above zero;
Qwen2.5-32B shows no detectable difference ($0.66$ logits [$-0.28$, $1.62$]), and Gemma-4-31B the reverse ($4.3$ logits against $14.7$). The
films' stated years are thus a cue most of these models weigh more than the deciding year itself, but most of
the unchanged decisions change with neither. A joint copy moves both: the end copy with, in addition, the first
year of one film's paragraph moved so that the films' order agrees with the new answer (its film move is drawn
afresh, and on the 220 items where both it and the film-year copy are coherent it moves the same film on 168
and to the same year on 16). It switches $4$--$37\%$ of the decisions that neither single copy switches (Table~\ref{tab:wiki2y}; $15$--$37\%$
in the seven models of 12B or more), and the effect is directional: $6$--$41\%$ of those that agreed with both
original years switch, and none of those that agreed with neither switches, in any model. These are descriptive comparisons: the joint copy usually contains a film-year edit that was not tested alone.
Only 16 of the 220 comparisons use the same film and replacement year in the single and joint conditions. They therefore
do not isolate an interaction or establish additivity; intervals containing zero for the difference from the sum of the
single responses do not establish equivalence. Testing additive cue integration requires composing the exact same single
edits, and testing a fixed total pool weight requires more than two cues. Without an exchangeable decoy the design also
cannot separate pooled and queried-path-specific responses. Such shortcuts are known in multi-hop question answering
\citep{min2019compositional,jiang2019avoiding,trivedi2020multihop}, and edits that must propagate through a second hop are known to be
hard for models to use \citep{zhong2023mquake}. A decision that follows the films' years resembles one that reads the start
record of a binary chain, whose value is an independent coin, so that such decisions are right half the time, while
the films' years agree with the answer on most items. On binary chains at depth two or more, the start copy switches at
least as many decisions as the end copy, to within $0.01$, in six of these ten models (Table~\ref{tab:single}), and
Gemma-4-31B is the clearest exception there too ($0.07$ against $0.44$; Qwen3-8B, Qwen2.5-32B and Llama-3.1-70B also fall
short). Restricted to questions decided by dates
of birth, the lucky share is still higher with two lookups in every model ($0.59$--$0.95$ against
$0.21$--$0.87$) and the AUROC lower in nine ($0.52$--$0.83$ against $0.61$--$0.89$); on all prompts,
without selecting on invariance, the edit raises the log-odds of the answer it supports by $1.2$--$33.1$
logits on average with one lookup and $0.12$--$14.2$ with two, $2.3$ to $16$ times more with one ($2.2$ to
$7.4$ on birth dates; \texttt{analyze\_wiki2\_checks.py}). The between-group contrast is descriptive. More decisions stay unchanged in the two-lookup group, and nine models show lower both-worlds AUROC. The groups also differ in items, named entities, recall demands and the films' own year cue. This comparison alone cannot isolate the effect of adding a lookup. The placebos here are not exchangeable with the deciding year, so the pooled and
specific parts are not measured.

\input{tab_wiki2x}
\input{tab_wiki2y}

\paragraph{Director-named questions on the same paragraphs.}
The two question types of Table~\ref{tab:wiki2} differ in more than the number of lookups. To hold everything else fixed, we asked each coherent two-lookup item a second way: the same ten paragraphs in the same order, the same deciding-year edit, and a question that names the two directors in the order of the original options and asks the same birth- or death-date comparison (\texttt{prep\_2wiki\_d.py}). The 579 of the 637 coherent two-lookup items whose two directors were identified and whose comparison direction was verified enter Table~\ref{tab:wiki2d} for each of the eleven models, every score read with the exact mass of every answer token.
In every model, naming the directors makes the decision follow the year more often (the edit switches $15$--$80\%$ of decisions, against $4$--$41\%$ under the film question), leaves fewer correct decisions unchanged, and raises the both-worlds AUROC of $P(\text{True})$ among the unchanged decisions; each paired difference, computed by resampling items once for both questions, has an interval excluding zero. The both-worlds AUROC of confidence rises by $0.13$ to $0.28$ in ten models, with intervals above zero, but falls in Gemma-4-31B, from $0.84$ to $0.79$ ($-0.053$ [$-0.103$, $-0.004$]). That model follows the year on $80\%$ of its director-named decisions and leaves only 116 unchanged; its AUROC on them is close to its AUROC on the one-lookup items ($0.80$). Naming the directors also changes the named entities and the answer options, which may affect recall and the use of the films' own years as a cue, so the comparison isolates the second lookup only together with these changes. An earlier pilot scored 128 of these items on a 4-bit Qwen2.5-7B served by llama.cpp and found the same direction (both-worlds AUROC $0.52$ for films and $0.61$ for directors); the table replaces it.

\paragraph{Recall and the films' years under the two questions.}
Naming the directors could raise the AUROC by making the directors' dates easier to recall. For the ten dense models we split
the 579 items by whether the model answers the closed-book directors' question of Table~\ref{tab:wiki2x} correctly (its decision
only, from the September run with the top-20 readout; Qwen3.8-Flash-Next, added in December, was not asked it). The
director-minus-film difference in both-worlds AUROC is then $+0.13$ to $+0.28$ where the model answers that question correctly
and $+0.14$ to $+0.29$ where it does not, with intervals above zero, in every model but Gemma-4-31B, whose differences are
$-0.04$ and $-0.07$ with intervals containing zero. The two groups differ by at most $0.05$, with an interval containing zero
in every model but Llama-3.1-8B ($+0.05$ [$0.01$, $0.09$]; \texttt{audit\_wiki2d\_extra.py}). The difference is thus about as
large where the model cannot answer the directors' question from memory as where it can. A correct closed-book answer can
itself be a guess (closed-book accuracy on these items is $0.56$--$0.75$), so the split separates recall only partly. The films' own years, ordered as the question asks, give the right answer on 395 of the 549 items where both are stated
and differ.
Among the unchanged decisions, the share that agrees with that order is $0.63$--$0.86$ across the eleven models under the film
question and $0.52$--$0.73$ under the director question, lower by $0.00$ to $0.19$ (intervals below zero in all but Qwen2.5-7B,
Gemma-4-12B and Qwen3.8-27B). On the 154 items where the films' order gives the wrong answer, the unchanged decisions follow it
$0.51$--$0.73$ of the time under the film question and $0.21$--$0.56$ under the director question, less often in every model
(intervals containing zero for Llama-3.1-8B, Gemma-4-12B and Gemma-4-31B). Neither
share measures reliance on the films' years: a decision that reads the deciding years correctly agrees with the films' order on
most items, and where the order misleads, following it is the same as being wrong. The lower shares under the director question
are therefore consistent both with a weaker film-year cue and with more accurate decisions on the misleading items, whether from
the paragraphs or from memory. Separating the two would need a film-year copy of the director-named question, like the one
Table~\ref{tab:wiki2y} applies to the film question, which was not run.

\input{tab_wiki2d}

%% file: tab_single.tex
\begin{table*}[t]
\centering\small
\caption{What decisions read: binary chains, silent, depth $\ge2$. \emph{Switch}: share of decisions that change when only one record changes: the queried end, the end of another long chain (decoy), a non-end record of another long chain (null) or the start record. \emph{End$-$decoy}: the difference of the first two, with a 95\% instance bootstrap interval; because the queried chain is chosen at random, it is zero unless decisions single out the queried chain. \emph{Response}: over all answers, $\Pr[r_{\mathrm{end}}>r_{\mathrm{dec}}]-\Pr[r_{\mathrm{dec}}>r_{\mathrm{end}}]$ for the rises $r$ in the log-odds of the changed record's new value, with its interval; zero under the same null. Before rounding, the interval bounds printed as zero are $0.001$ (Qwen2.5-3B switch, upper), $-0.004$ (Qwen2.5-14B switch, lower), $0.004$ (Qwen2.5-32B response, lower) and $0.002$ (this-that-model-1.2 switch, lower); of these four intervals only the last two exclude zero.}
\label{tab:single}
\setlength{\tabcolsep}{3pt}
\begin{tabular}{l cccc cc cc}
\toprule
 & \multicolumn{4}{c}{Switch} & \multicolumn{2}{c}{End$-$decoy switch} & \multicolumn{2}{c}{End$-$decoy response}\\ \cmidrule(lr){2-5}\cmidrule(lr){6-7}\cmidrule(lr){8-9}
Model & end & decoy & null & start & & 95\% CI & & 95\% CI\\
\midrule
Qwen2.5-1.5B & 0.02 & 0.03 & 0.02 & 0.02 & $-$0.00 & [$-$0.01, +0.01] & $-$0.03 & [$-$0.08, +0.02]\\
Qwen2.5-3B & 0.09 & 0.10 & 0.07 & 0.21 & $-$0.02 & [$-$0.03, +0.00] & $-$0.03 & [$-$0.08, +0.02]\\
Qwen2.5-7B & 0.13 & 0.13 & 0.06 & 0.37 & +0.01 & [$-$0.01, +0.03] & +0.00 & [$-$0.04, +0.04]\\
Llama-3.1-8B & 0.13 & 0.13 & 0.05 & 0.15 & +0.00 & [$-$0.02, +0.02] & +0.02 & [$-$0.03, +0.06]\\
Qwen3-8B & 0.17 & 0.16 & 0.06 & 0.14 & +0.00 & [$-$0.02, +0.03] & $-$0.03 & [$-$0.08, +0.02]\\
Gemma-4-12B & 0.24 & 0.18 & 0.05 & 0.23 & +0.05 & [+0.03, +0.08] & +0.11 & [+0.06, +0.16]\\
Qwen2.5-14B & 0.18 & 0.16 & 0.07 & 0.23 & +0.02 & [$-$0.00, +0.04] & +0.06 & [+0.02, +0.10]\\
Qwen3.8-27B & 0.22 & 0.14 & 0.06 & 0.23 & +0.07 & [+0.05, +0.10] & +0.22 & [+0.18, +0.27]\\
Gemma-4-31B & 0.44 & 0.25 & 0.05 & 0.07 & +0.19 & [+0.16, +0.22] & +0.27 & [+0.23, +0.32]\\
Qwen2.5-32B & 0.21 & 0.19 & 0.07 & 0.13 & +0.02 & [$-$0.01, +0.04] & +0.05 & [+0.00, +0.10]\\
Llama-3.1-70B & 0.24 & 0.17 & 0.05 & 0.20 & +0.07 & [+0.05, +0.10] & +0.11 & [+0.07, +0.16]\\
Qwen2.5-72B & 0.21 & 0.16 & 0.06 & 0.28 & +0.05 & [+0.03, +0.07] & +0.12 & [+0.08, +0.17]\\
this-that-model-1.2 & 0.21 & 0.18 & 0.04 & 0.13 & +0.03 & [+0.00, +0.05] & +0.07 & [+0.02, +0.12]\\
\bottomrule
\end{tabular}
\end{table*}

%% file: tab_decomp.tex
\begin{table*}[t]
\centering\footnotesize
\caption{The two parts of the trace on six-end binary chains, on answers that neither the end copy nor the decoy copy changes (symmetric selection), by depth, for confidence and $P(\text{True})$, in log-odds with 95\% instance-bootstrap intervals (1{,}000 resamples). At depth two, following two arrows from the starting record reaches the queried end. The selection depends on the deciding value, so these magnitudes are descriptive; the null that the model does not single out the queried chain gives a specific part of exactly zero. Estimates on all prompts are in Table~\ref{tab:dilution}. Answers are read from the exact probability of each option (Appendix~\ref{app:readout}). The typed model reads its two option logits directly, so its readout is already exact. Below the rule: mixture-of-experts models added in December, with FP8 weights (FP4 experts in DeepSeek-V4.1-Flash).}
\label{tab:decomp}
\setlength{\tabcolsep}{1.8pt}
\begin{adjustbox}{max width=\textwidth}
\begin{tabular}{l cc cc cc cc}
\toprule
 & \multicolumn{2}{c}{confidence, $D{=}2$} & \multicolumn{2}{c}{confidence, $D{=}3$} & \multicolumn{2}{c}{confidence, $D{\ge}4$} & \multicolumn{2}{c}{$P(\text{True})$, $D{\ge}2$}\\ \cmidrule(lr){2-3}\cmidrule(lr){4-5}\cmidrule(lr){6-7}\cmidrule(lr){8-9}
Model & pooled & specific & pooled & specific & pooled & specific & pooled & specific\\
\midrule
Qwen2.5-1.5B & \ci{+0.11}{[0.08,0.15]} & \ci{+0.01}{[$-$0.04,0.06]} & \ci{+0.12}{[0.09,0.15]} & \ci{$-$0.02}{[$-$0.06,0.02]} & \ci{+0.13}{[0.11,0.15]} & \ci{$-$0.01}{[$-$0.04,0.01]} & \ci{+0.06}{[0.05,0.08]} & \ci{+0.01}{[$-$0.01,0.02]}\\
Qwen2.5-3B & \ci{+0.02}{[$-$0.07,0.10]} & \ci{+0.02}{[$-$0.13,0.15]} & \ci{+0.04}{[$-$0.04,0.13]} & \ci{$-$0.04}{[$-$0.16,0.08]} & \ci{+0.01}{[$-$0.04,0.05]} & \ci{$-$0.04}{[$-$0.09,0.01]} & \ci{+0.12}{[0.06,0.17]} & \ci{0.00}{[$-$0.06,0.06]}\\
Qwen2.5-7B & \ci{+0.32}{[0.21,0.43]} & \ci{+0.44}{[0.24,0.64]} & \ci{+0.49}{[0.36,0.64]} & \ci{$-$0.02}{[$-$0.20,0.17]} & \ci{+0.47}{[0.41,0.55]} & \ci{$-$0.06}{[$-$0.14,0.03]} & \ci{+0.23}{[0.14,0.33]} & \ci{$-$0.08}{[$-$0.18,0.03]}\\
Llama-3.1-8B & \ci{+0.24}{[0.19,0.29]} & \ci{+0.03}{[$-$0.04,0.10]} & \ci{+0.22}{[0.18,0.27]} & \ci{+0.05}{[$-$0.02,0.12]} & \ci{+0.24}{[0.21,0.27]} & \ci{$-$0.01}{[$-$0.04,0.02]} & \ci{+0.08}{[0.07,0.09]} & \ci{$-$0.01}{[$-$0.02,0.00]}\\
Qwen3-8B & \ci{+2.72}{[2.37,3.11]} & \ci{$-$0.05}{[$-$0.57,0.45]} & \ci{+2.46}{[2.15,2.78]} & \ci{+0.14}{[$-$0.30,0.61]} & \ci{+2.65}{[2.42,2.89]} & \ci{$-$0.28}{[$-$0.51,$-$0.07]} & \ci{+0.97}{[0.88,1.06]} & \ci{$-$0.07}{[$-$0.14,0.00]}\\
Gemma-4-12B & \ci{+0.90}{[0.75,1.07]} & \ci{+1.17}{[0.89,1.46]} & \ci{+1.03}{[0.88,1.17]} & \ci{+0.29}{[0.09,0.50]} & \ci{+1.07}{[0.97,1.16]} & \ci{$-$0.03}{[$-$0.14,0.07]} & \ci{+0.34}{[0.31,0.37]} & \ci{$-$0.02}{[$-$0.05,0.01]}\\
Qwen2.5-14B & \ci{+1.78}{[1.40,2.14]} & \ci{+1.51}{[0.90,2.08]} & \ci{+1.79}{[1.48,2.11]} & \ci{+0.18}{[$-$0.29,0.65]} & \ci{+1.77}{[1.58,1.97]} & \ci{$-$0.02}{[$-$0.23,0.21]} & \ci{+0.83}{[0.71,0.96]} & \ci{0.00}{[$-$0.12,0.13]}\\
Qwen3.8-27B & \ci{+0.43}{[0.35,0.52]} & \ci{+0.74}{[0.61,0.85]} & \ci{+0.42}{[0.36,0.49]} & \ci{+0.28}{[0.18,0.37]} & \ci{+0.45}{[0.41,0.49]} & \ci{+0.02}{[$-$0.01,0.06]} & \ci{+0.48}{[0.45,0.52]} & \ci{+0.01}{[$-$0.02,0.04]}\\
Gemma-4-31B & \ci{+2.88}{[2.16,3.64]} & \ci{+4.75}{[3.56,5.87]} & \ci{+3.49}{[2.97,4.11]} & \ci{+2.53}{[1.64,3.44]} & \ci{+3.57}{[3.28,3.88]} & \ci{+0.17}{[$-$0.11,0.43]} & \ci{+1.60}{[1.48,1.72]} & \ci{+0.11}{[0.01,0.23]}\\
Qwen2.5-32B & \ci{+1.87}{[1.54,2.16]} & \ci{+1.15}{[0.67,1.65]} & \ci{+2.08}{[1.77,2.41]} & \ci{+0.22}{[$-$0.21,0.64]} & \ci{+2.05}{[1.86,2.24]} & \ci{$-$0.08}{[$-$0.26,0.13]} & \ci{+1.94}{[1.76,2.14]} & \ci{+0.04}{[$-$0.12,0.21]}\\
Llama-3.1-70B & \ci{+0.60}{[0.49,0.71]} & \ci{+0.71}{[0.50,0.92]} & \ci{+0.64}{[0.56,0.73]} & \ci{+0.21}{[0.06,0.34]} & \ci{+0.63}{[0.58,0.68]} & \ci{$-$0.07}{[$-$0.13,$-$0.01]} & \ci{+0.64}{[0.60,0.69]} & \ci{$-$0.03}{[$-$0.07,0.01]}\\
Qwen2.5-72B & \ci{+0.64}{[0.53,0.77]} & \ci{+0.77}{[0.55,0.98]} & \ci{+0.60}{[0.51,0.70]} & \ci{+0.27}{[0.11,0.43]} & \ci{+0.71}{[0.64,0.77]} & \ci{0.00}{[$-$0.08,0.08]} & \ci{+1.11}{[1.00,1.24]} & \ci{+0.12}{[0.00,0.24]}\\
this-that-model-1.2 & \ci{+0.62}{[0.50,0.72]} & \ci{+0.28}{[0.10,0.46]} & \ci{+0.63}{[0.51,0.76]} & \ci{+0.21}{[0.02,0.38]} & \ci{+0.69}{[0.61,0.76]} & \ci{+0.02}{[$-$0.06,0.11]} & -- & --\\
\midrule
Qwen3.8-Flash-Next & \ci{+0.36}{[0.30,0.43]} & \ci{+0.31}{[0.20,0.42]} & \ci{+0.43}{[0.35,0.50]} & \ci{+0.08}{[$-$0.01,0.18]} & \ci{+0.39}{[0.35,0.43]} & \ci{+0.01}{[$-$0.03,0.05]} & \ci{+0.54}{[0.49,0.58]} & \ci{+0.03}{[$-$0.03,0.08]}\\
DeepSeek-V4.1-Flash & \ci{+0.61}{[0.48,0.74]} & \ci{+0.92}{[0.69,1.14]} & \ci{+0.60}{[0.50,0.70]} & \ci{+0.29}{[0.14,0.45]} & \ci{+0.62}{[0.56,0.69]} & \ci{0.00}{[$-$0.08,0.08]} & \ci{+0.49}{[0.43,0.56]} & \ci{$-$0.10}{[$-$0.19,$-$0.01]}\\
\bottomrule
\end{tabular}
\end{adjustbox}
\end{table*}

%% file: tab_dilution.tex
\begin{table*}[tp]
\centering\footnotesize
\caption{Dilution and length. \emph{Pool weight}: response of the answer distribution to a decoy end, on all prompts (no selection), with 36 ends as a ratio to six ends; \emph{sel.}: the same ratio for the pooled part on answers neither copy changes; \emph{early/late}: six-end weight of a decoy listed in the first half of the chain ends over one listed in the second; \emph{first six}: with 36 ends, the weight of a decoy among the first six listed, as a ratio to the six-end weight; \emph{eq.\ len.}: 36 ends over the length-matched control (105 records each); \emph{length}: the length-matched control over six ends. \emph{Specific part, $D{=}2$--3}: on all prompts, the end-minus-decoy response with 36 ends and in the length control as ratios to six ends; on answers neither copy changes, the specific part with 36 ends as a ratio to six ends, and that ratio minus the pooled part's ratio on the same answers (positive: the specific part is diluted less than the pool). Ratios are shown where the six-end quantity excludes zero. \emph{Trace, 36 ends}: observed minus predicted mean trace on answers neither copy changes, predicted from the six-end parts with the pooled part divided by six. 95\% percentile intervals, which need not be symmetric about a ratio, from 1{,}000 instance-bootstrap resamples of each condition, drawn independently for the three conditions, which are different sets of instances. Answers are read from the exact probability of each option (Appendix~\ref{app:readout}): six-end quantities from the re-read six-end prompts, 36-end and length-control quantities from the same prompts re-read in the pool-size series (Table~\ref{tab:poolseries}). The typed model reads its two option logits directly, so its readout is already exact. Below the rule: mixture-of-experts models added in December, with FP8 weights (FP4 experts in DeepSeek-V4.1-Flash).}
\label{tab:dilution}
\setlength{\tabcolsep}{1.5pt}
\begin{adjustbox}{max width=\textwidth}
\begin{tabular}{l cccccc cccc c}
\toprule
 & \multicolumn{6}{c}{Pool weight} & \multicolumn{4}{c}{Specific part, $D{=}2$--3} & Trace, 36 ends\\ \cmidrule(lr){2-7}\cmidrule(lr){8-11}\cmidrule(lr){12-12}
 & & & & & & & \multicolumn{2}{c}{all prompts} & \multicolumn{2}{c}{neither copy changes} & \\ \cmidrule(lr){8-9}\cmidrule(lr){10-11}
Model & 36/6 & sel. & early/late & first six & eq.\ len. & length & 36/6 & length/6 & 36/6 & minus pool & obs.$-$pred.\\
\midrule
Qwen2.5-1.5B & \ci{0.13}{[0.04,0.23]} & \ci{0.14}{[0.04,0.25]} & \ci{4.05}{[3.01,5.71]} & \ci{0.59}{[0.19,1.03]} & \ci{0.21}{[0.07,0.36]} & \ci{0.62}{[0.50,0.77]} & -- & -- & -- & -- & \ci{+0.003}{[$-$0.020,0.024]}\\
Qwen2.5-3B & -- & -- & -- & -- & -- & -- & -- & -- & -- & -- & \ci{$-$0.015}{[$-$0.066,0.037]}\\
Qwen2.5-7B & \ci{0.18}{[0.12,0.25]} & \ci{0.18}{[0.12,0.24]} & \ci{2.18}{[1.76,2.71]} & \ci{0.49}{[0.26,0.79]} & \ci{0.31}{[0.21,0.42]} & \ci{0.59}{[0.50,0.68]} & \ci{0.56}{[0.30,1.07]} & \ci{0.32}{[0.12,0.72]} & \ci{0.69}{[0.36,2.00]} & \ci{+0.55}{[0.15,1.81]} & \ci{0.000}{[$-$0.074,0.070]}\\
Llama-3.1-8B & \ci{0.23}{[0.18,0.28]} & \ci{0.24}{[0.19,0.30]} & \ci{2.28}{[1.93,2.73]} & \ci{0.79}{[0.61,0.98]} & \ci{0.17}{[0.14,0.21]} & \ci{1.32}{[1.17,1.50]} & -- & -- & -- & -- & \ci{+0.014}{[$-$0.014,0.041]}\\
Qwen3-8B & \ci{0.16}{[0.13,0.20]} & \ci{0.18}{[0.15,0.22]} & \ci{1.97}{[1.73,2.26]} & \ci{0.54}{[0.41,0.67]} & \ci{0.21}{[0.17,0.25]} & \ci{0.78}{[0.70,0.86]} & -- & -- & -- & -- & \ci{+0.228}{[0.029,0.435]}\\
Gemma-4-12B & \ci{0.18}{[0.15,0.21]} & \ci{0.20}{[0.17,0.24]} & \ci{0.81}{[0.70,0.92]} & \ci{0.24}{[0.14,0.34]} & \ci{0.14}{[0.12,0.17]} & \ci{1.24}{[1.14,1.36]} & \ci{1.41}{[1.17,1.71]} & \ci{0.54}{[0.41,0.68]} & \ci{1.21}{[0.91,1.66]} & \ci{+1.00}{[0.67,1.44]} & \ci{+0.093}{[$-$0.002,0.197]}\\
Qwen2.5-14B & \ci{0.22}{[0.18,0.26]} & \ci{0.22}{[0.18,0.26]} & \ci{1.56}{[1.31,1.86]} & \ci{0.34}{[0.19,0.49]} & \ci{0.35}{[0.29,0.42]} & \ci{0.62}{[0.55,0.71]} & \ci{0.75}{[0.50,1.15]} & \ci{0.49}{[0.26,0.85]} & \ci{0.61}{[0.40,1.11]} & \ci{+0.40}{[0.13,0.95]} & \ci{$-$0.005}{[$-$0.196,0.192]}\\
Qwen3.8-27B & \ci{0.18}{[0.13,0.23]} & \ci{0.15}{[0.11,0.19]} & \ci{1.32}{[1.16,1.51]} & \ci{0.62}{[0.43,0.82]} & \ci{0.24}{[0.18,0.30]} & \ci{0.75}{[0.67,0.84]} & \ci{1.17}{[1.03,1.34]} & \ci{0.86}{[0.75,1.00]} & \ci{1.05}{[0.86,1.33]} & \ci{+0.88}{[0.64,1.17]} & \ci{$-$0.018}{[$-$0.064,0.026]}\\
Gemma-4-31B & \ci{0.20}{[0.18,0.23]} & \ci{0.23}{[0.20,0.26]} & \ci{1.89}{[1.66,2.13]} & \ci{0.55}{[0.47,0.64]} & \ci{0.22}{[0.19,0.25]} & \ci{0.91}{[0.84,0.99]} & \ci{0.49}{[0.44,0.55]} & \ci{0.40}{[0.33,0.46]} & \ci{0.87}{[0.68,1.11]} & \ci{+0.61}{[0.37,0.89]} & \ci{+0.225}{[$-$0.070,0.502]}\\
Qwen2.5-32B & \ci{0.14}{[0.11,0.17]} & \ci{0.15}{[0.12,0.19]} & \ci{2.45}{[2.12,2.82]} & \ci{0.38}{[0.28,0.49]} & \ci{0.15}{[0.13,0.18]} & \ci{0.90}{[0.82,1.00]} & \ci{0.85}{[0.59,1.29]} & \ci{0.28}{[0.00,0.61]} & \ci{0.98}{[0.61,2.13]} & \ci{+0.83}{[0.42,1.89]} & \ci{+0.021}{[$-$0.165,0.192]}\\
Llama-3.1-70B & \ci{0.19}{[0.16,0.22]} & \ci{0.20}{[0.17,0.23]} & \ci{2.72}{[2.41,3.10]} & \ci{0.65}{[0.53,0.78]} & \ci{0.20}{[0.17,0.24]} & \ci{0.93}{[0.84,1.02]} & \ci{0.58}{[0.48,0.70]} & \ci{0.58}{[0.44,0.74]} & \ci{0.89}{[0.66,1.35]} & \ci{+0.69}{[0.42,1.09]} & \ci{+0.063}{[0.002,0.126]}\\
Qwen2.5-72B & \ci{0.23}{[0.19,0.27]} & \ci{0.23}{[0.20,0.28]} & \ci{2.53}{[2.21,2.88]} & \ci{0.69}{[0.55,0.85]} & \ci{0.29}{[0.24,0.34]} & \ci{0.79}{[0.72,0.87]} & \ci{0.64}{[0.50,0.84]} & \ci{0.33}{[0.17,0.50]} & \ci{0.59}{[0.42,0.82]} & \ci{+0.32}{[0.12,0.61]} & \ci{$-$0.006}{[$-$0.073,0.063]}\\
this-that-model-1.2 & \ci{0.21}{[0.17,0.25]} & \ci{0.24}{[0.19,0.29]} & \ci{0.72}{[0.59,0.84]} & \ci{0.36}{[0.21,0.52]} & \ci{0.22}{[0.17,0.26]} & \ci{0.96}{[0.87,1.06]} & \ci{0.72}{[0.35,1.92]} & \ci{0.95}{[0.32,2.60]} & \ci{0.36}{[0.13,0.86]} & \ci{+0.12}{[$-$0.17,0.66]} & \ci{$-$0.044}{[$-$0.112,0.025]}\\
\midrule
Qwen3.8-Flash-Next & \ci{0.10}{[0.07,0.13]} & \ci{0.11}{[0.08,0.15]} & \ci{1.32}{[1.14,1.51]} & \ci{0.14}{[0.04,0.25]} & \ci{0.13}{[0.09,0.16]} & \ci{0.82}{[0.73,0.92]} & \ci{0.58}{[0.41,0.85]} & \ci{0.64}{[0.41,0.98]} & \ci{0.61}{[0.39,1.06]} & \ci{+0.51}{[0.25,0.98]} & \ci{$-$0.054}{[$-$0.092,$-$0.018]}\\
DeepSeek-V4.1-Flash & \ci{0.14}{[0.07,0.20]} & \ci{0.13}{[0.06,0.20]} & \ci{1.30}{[1.13,1.49]} & \ci{0.39}{[0.22,0.57]} & \ci{0.21}{[0.11,0.31]} & \ci{0.64}{[0.57,0.71]} & \ci{1.10}{[0.90,1.35]} & \ci{0.60}{[0.46,0.77]} & \ci{1.26}{[0.93,1.72]} & \ci{+1.21}{[0.82,1.76]} & \ci{+0.068}{[$-$0.014,0.149]}\\
\bottomrule
\end{tabular}
\end{adjustbox}
\end{table*}

%% file: tab_unsel.tex
\begin{table*}[t]
\centering\footnotesize
\caption{The query-specific part on all prompts at depths 2--3, by three unselected estimators: the paired end-minus-decoy response of the answer log-odds (\emph{response}) and twice the regression's queried-end minus decoy coefficient with one coefficient averaging both decoys (\emph{regression}), which estimate the same average effect on the log-odds, and the end-minus-decoy switch contrast (\emph{switch}), its counterpart on the decision scale. Ratios are 36 ends (or the length control) over six ends and are shown where the six-end quantity excludes zero. \emph{Minus pool}: the response's ratio minus the ratio of the pool weight (a decoy's response on all prompts at depth $\ge2$), both resampled from the same instances; positive means the specific part is diluted less than the pool. \emph{Response $-$ regression}: the two log-odds estimates, with the decoy that each copy changes given its own regression coefficient so that both measure the same decoy, recomputed on the same resampled instances; with a single coefficient averaging both decoys the gap exceeds its interval in 7 of the 33 cells of the eleven main models and the intervals are somewhat narrower (Appendix~\ref{app:more}). 95\% intervals from 1{,}000 instance-bootstrap resamples (\texttt{analyze\_r7.py}; the response ratios as in Table~\ref{tab:dilution}). Answers are read from the exact probability of each option (Appendix~\ref{app:readout}): six-end quantities from the re-read six-end prompts, 36-end and length-control quantities from the same prompts re-read in the pool-size series (Table~\ref{tab:poolseries}). The typed model reads its two option logits directly, so its readout is already exact. Below the rule: mixture-of-experts models added in December, with FP8 weights (FP4 experts in DeepSeek-V4.1-Flash).}
\label{tab:unsel}
\setlength{\tabcolsep}{2pt}
\begin{adjustbox}{max width=\textwidth}
\begin{tabular}{l cccc c c ccc}
\toprule
 & \multicolumn{4}{c}{response} & switch & regression & \multicolumn{3}{c}{response $-$ regression}\\ \cmidrule(lr){2-5}\cmidrule(lr){6-6}\cmidrule(lr){7-7}\cmidrule(lr){8-10}
Model & six ends & 36/6 & length/6 & minus pool & 36/6 & 36/6 & six ends & 36 ends & length\\
\midrule
Qwen2.5-7B & \ci{+0.31}{[0.16,0.45]} & \ci{0.56}{[0.30,1.07]} & \ci{0.32}{[0.12,0.72]} & \ci{+0.38}{[0.11,1.00]} & -- & \ci{0.42}{[$-$0.39,2.89]} & \ci{$-$0.34}{[$-$0.96,0.28]} & \ci{$-$0.05}{[$-$0.47,0.36]} & \ci{0.00}{[$-$0.29,0.26]}\\
Llama-3.1-8B & \ci{+0.02}{[$-$0.03,0.06]} & -- & -- & -- & -- & -- & \ci{+0.10}{[$-$0.06,0.26]} & \ci{$-$0.03}{[$-$0.17,0.11]} & \ci{$-$0.01}{[$-$0.14,0.12]}\\
Qwen3-8B & \ci{+0.02}{[$-$0.36,0.42]} & -- & -- & -- & -- & -- & \ci{$-$0.09}{[$-$1.61,1.50]} & \ci{+0.45}{[$-$0.70,1.64]} & \ci{$-$1.03}{[$-$2.00,$-$0.16]}\\
Gemma-4-12B & \ci{+1.73}{[1.46,2.01]} & \ci{1.41}{[1.17,1.71]} & \ci{0.54}{[0.41,0.68]} & \ci{+1.24}{[0.99,1.58]} & \ci{1.28}{[0.92,1.80]} & \ci{1.47}{[0.98,2.43]} & \ci{+0.35}{[$-$0.26,1.01]} & \ci{$-$0.29}{[$-$0.96,0.30]} & \ci{+0.16}{[$-$0.44,0.74]}\\
Qwen2.5-14B & \ci{+1.00}{[0.69,1.32]} & \ci{0.75}{[0.50,1.15]} & \ci{0.49}{[0.26,0.85]} & \ci{+0.53}{[0.29,0.92]} & \ci{0.84}{[0.37,2.40]} & \ci{$-$0.20}{[$-$0.80,0.23]} & \ci{$-$0.72}{[$-$1.86,0.42]} & \ci{+0.53}{[$-$0.54,1.66]} & \ci{$-$1.33}{[$-$2.32,$-$0.41]}\\
Qwen3.8-27B & \ci{+0.74}{[0.67,0.81]} & \ci{1.17}{[1.03,1.34]} & \ci{0.86}{[0.75,1.00]} & \ci{+0.99}{[0.84,1.18]} & \ci{1.10}{[0.85,1.46]} & \ci{1.13}{[0.72,1.91]} & \ci{+0.15}{[$-$0.06,0.36]} & \ci{+0.23}{[0.00,0.47]} & \ci{$-$0.05}{[$-$0.23,0.13]}\\
Gemma-4-31B & \ci{+11.51}{[10.71,12.26]} & \ci{0.49}{[0.44,0.55]} & \ci{0.40}{[0.33,0.46]} & \ci{+0.29}{[0.23,0.35]} & \ci{0.59}{[0.50,0.70]} & \ci{0.40}{[0.32,0.49]} & \ci{$-$1.06}{[$-$2.37,0.10]} & \ci{+0.10}{[$-$0.88,1.14]} & \ci{+0.08}{[$-$0.97,1.23]}\\
Qwen2.5-32B & \ci{+1.07}{[0.72,1.40]} & \ci{0.85}{[0.59,1.29]} & \ci{0.28}{[0.00,0.61]} & \ci{+0.71}{[0.46,1.19]} & \ci{1.30}{[0.56,5.50]} & -- & \ci{+0.39}{[$-$0.74,1.47]} & \ci{+0.56}{[$-$0.41,1.48]} & \ci{$-$0.68}{[$-$1.54,0.12]}\\
Llama-3.1-70B & \ci{+1.14}{[0.97,1.29]} & \ci{0.58}{[0.48,0.70]} & \ci{0.58}{[0.44,0.74]} & \ci{+0.39}{[0.28,0.52]} & \ci{0.68}{[0.51,0.92]} & \ci{0.52}{[0.25,0.87]} & \ci{+0.09}{[$-$0.28,0.47]} & \ci{0.00}{[$-$0.33,0.35]} & \ci{$-$0.01}{[$-$0.30,0.29]}\\
Qwen2.5-72B & \ci{+0.70}{[0.54,0.82]} & \ci{0.64}{[0.50,0.84]} & \ci{0.33}{[0.17,0.50]} & \ci{+0.42}{[0.26,0.63]} & \ci{0.77}{[0.49,1.29]} & \ci{0.50}{[0.07,1.36]} & \ci{$-$0.05}{[$-$0.49,0.36]} & \ci{+0.04}{[$-$0.33,0.40]} & \ci{+0.25}{[$-$0.07,0.58]}\\
this-that-model-1.2 & \ci{+0.23}{[0.09,0.38]} & \ci{0.72}{[0.35,1.92]} & \ci{0.95}{[0.32,2.60]} & \ci{+0.52}{[0.14,1.73]} & -- & -- & \ci{+0.16}{[$-$0.31,0.60]} & \ci{+0.24}{[$-$0.27,0.77]} & \ci{+0.29}{[$-$0.10,0.67]}\\
\midrule
Qwen3.8-Flash-Next & \ci{+0.29}{[0.21,0.36]} & \ci{0.58}{[0.41,0.85]} & \ci{0.64}{[0.41,0.98]} & \ci{+0.48}{[0.30,0.72]} & \ci{0.32}{[0.13,0.59]} & \ci{0.82}{[0.12,2.98]} & \ci{+0.14}{[$-$0.02,0.30]} & \ci{0.00}{[$-$0.13,0.13]} & \ci{+0.05}{[$-$0.08,0.18]}\\
DeepSeek-V4.1-Flash & \ci{+0.75}{[0.64,0.87]} & \ci{1.10}{[0.90,1.35]} & \ci{0.60}{[0.46,0.77]} & \ci{+0.97}{[0.75,1.25]} & \ci{0.59}{[0.32,0.99]} & \ci{0.72}{[0.32,1.46]} & \ci{+0.12}{[$-$0.20,0.43]} & \ci{+0.24}{[$-$0.07,0.55]} & \ci{$-$0.11}{[$-$0.32,0.07]}\\
\bottomrule
\end{tabular}
\end{adjustbox}
\end{table*}

%% file: tab_poolseries.tex
\begin{table*}[t]
\centering\footnotesize
\caption{The pool-size series: every prompt has 105 records and three long chains, and only the number of chain ends changes (all prompts at depth $\ge2$, exact mass of every answer token). \emph{Decoy}: the pooled part $P_n$, the mean change in the log-odds of the value an edited decoy end now holds, at six ends, its ratio to six ends with 12, 18 and 36 ends (pooling over $n$ ends with a fixed total weight predicts $6/n$: 0.50, 0.33, 0.17), and the exponent $b$ of a least-squares fit of $\log P_n$ on $\log n$ over the four sizes ($b=1$ under that pooling). \emph{Specific, $D{=}2$--3}: the queried-end response minus the decoy response at depths two and three, its ratios to six ends where the six-end value excludes zero, and its exponent ($b=0$ if it does not dilute). 95\% intervals from 1{,}000 graph-bootstrap resamples per size, independent across sizes. $^\dagger$The typed model reads its two option logits directly. \texttt{analyze\_pool\_series.py}. Below the rule: mixture-of-experts models added in December. DeepSeek-V4.1-Flash reads only the 6- and 36-end prompts, so it has no 12- or 18-end cells and no exponent.}
\label{tab:poolseries}
\setlength{\tabcolsep}{2pt}
\begin{adjustbox}{max width=\textwidth}
\begin{tabular}{l ccccc ccccc}
\toprule
 & \multicolumn{5}{c}{Decoy (pooled part)} & \multicolumn{5}{c}{Specific, $D{=}2$--3}\\ \cmidrule(lr){2-6}\cmidrule(lr){7-11}
Model & six ends & 12/6 & 18/6 & 36/6 & $b$ & six ends & 12/6 & 18/6 & 36/6 & $b$\\
\midrule
Qwen2.5-7B & \ci{+0.33}{[0.30,0.37]} & \ci{0.53}{[0.43,0.63]} & \ci{0.32}{[0.23,0.43]} & \ci{0.31}{[0.22,0.40]} & \ci{0.69}{[0.53,0.88]} & \ci{+0.10}{[0.03,0.17]} & \ci{0.83}{[0.18,2.87]} & \ci{1.31}{[0.59,4.12]} & \ci{1.72}{[0.86,5.25]} & \ci{$-$0.34}{[$-$0.98,0.03]}\\
Llama-3.1-8B & \ci{+0.37}{[0.34,0.40]} & \ci{0.40}{[0.34,0.46]} & \ci{0.27}{[0.22,0.32]} & \ci{0.17}{[0.14,0.21]} & \ci{0.98}{[0.87,1.10]} & \ci{$-$0.00}{[$-$0.05,0.05]} & -- & -- & -- & --\\
Qwen3-8B & \ci{+2.63}{[2.46,2.80]} & \ci{0.57}{[0.50,0.65]} & \ci{0.36}{[0.30,0.41]} & \ci{0.21}{[0.17,0.25]} & \ci{0.88}{[0.78,0.99]} & \ci{$-$0.29}{[$-$0.55,$-$0.02]} & \ci{$-$0.19}{[$-$2.25,1.11]} & \ci{$-$0.74}{[$-$4.78,0.38]} & \ci{$-$0.59}{[$-$3.08,0.12]} & --\\
Gemma-4-12B & \ci{+1.76}{[1.64,1.87]} & \ci{0.42}{[0.39,0.46]} & \ci{0.26}{[0.23,0.29]} & \ci{0.14}{[0.12,0.17]} & \ci{1.09}{[1.00,1.17]} & \ci{+0.93}{[0.74,1.13]} & \ci{1.28}{[0.98,1.68]} & \ci{1.28}{[1.01,1.69]} & \ci{2.63}{[2.11,3.38]} & \ci{$-$0.51}{[$-$0.65,$-$0.40]}\\
Qwen2.5-14B & \ci{+1.28}{[1.16,1.41]} & \ci{0.61}{[0.52,0.72]} & \ci{0.50}{[0.42,0.58]} & \ci{0.35}{[0.28,0.42]} & \ci{0.58}{[0.48,0.70]} & \ci{+0.49}{[0.26,0.72]} & \ci{1.01}{[0.54,2.02]} & \ci{1.22}{[0.74,2.36]} & \ci{1.53}{[0.96,2.91]} & \ci{$-$0.25}{[$-$0.59,$-$0.00]}\\
Qwen3.8-27B & \ci{+0.36}{[0.33,0.38]} & \ci{0.50}{[0.43,0.57]} & \ci{0.39}{[0.32,0.45]} & \ci{0.24}{[0.18,0.30]} & \ci{0.80}{[0.67,0.95]} & \ci{+0.63}{[0.57,0.69]} & \ci{1.06}{[0.92,1.20]} & \ci{1.14}{[1.00,1.32]} & \ci{1.36}{[1.20,1.56]} & \ci{$-$0.17}{[$-$0.25,$-$0.10]}\\
Gemma-4-31B & \ci{+4.51}{[4.25,4.80]} & \ci{0.50}{[0.45,0.56]} & \ci{0.35}{[0.31,0.39]} & \ci{0.22}{[0.19,0.25]} & \ci{0.85}{[0.78,0.92]} & \ci{+4.55}{[3.85,5.27]} & \ci{0.90}{[0.74,1.09]} & \ci{0.93}{[0.76,1.14]} & \ci{1.24}{[1.05,1.48]} & \ci{$-$0.12}{[$-$0.22,$-$0.03]}\\
Qwen2.5-32B & \ci{+2.42}{[2.27,2.59]} & \ci{0.49}{[0.43,0.54]} & \ci{0.34}{[0.30,0.39]} & \ci{0.15}{[0.13,0.19]} & \ci{1.04}{[0.93,1.15]} & \ci{+0.30}{[0.01,0.58]} & \ci{1.56}{[0.45,9.53]} & \ci{1.88}{[0.59,13.31]} & \ci{3.05}{[1.08,19.76]} & \ci{$-$0.61}{[$-$1.61,$-$0.23]}\\
Llama-3.1-70B & \ci{+0.77}{[0.71,0.83]} & \ci{0.50}{[0.44,0.57]} & \ci{0.33}{[0.28,0.38]} & \ci{0.20}{[0.17,0.24]} & \ci{0.90}{[0.80,0.99]} & \ci{+0.67}{[0.52,0.81]} & \ci{0.90}{[0.68,1.22]} & \ci{0.90}{[0.69,1.21]} & \ci{0.99}{[0.77,1.31]} & \ci{0.00}{[$-$0.14,0.14]}\\
Qwen2.5-72B & \ci{+0.70}{[0.65,0.74]} & \ci{0.62}{[0.54,0.70]} & \ci{0.44}{[0.38,0.50]} & \ci{0.29}{[0.24,0.34]} & \ci{0.71}{[0.62,0.80]} & \ci{+0.23}{[0.13,0.34]} & \ci{1.29}{[0.75,2.42]} & \ci{1.63}{[1.03,3.07]} & \ci{1.97}{[1.27,3.71]} & \ci{$-$0.39}{[$-$0.72,$-$0.15]}\\
this-that-model-1.2$^\dagger$ & \ci{+0.88}{[0.81,0.94]} & \ci{0.47}{[0.41,0.53]} & \ci{0.37}{[0.32,0.42]} & \ci{0.22}{[0.17,0.26]} & \ci{0.84}{[0.74,0.96]} & \ci{+0.22}{[0.09,0.36]} & \ci{0.78}{[0.34,2.16]} & \ci{0.45}{[0.09,1.19]} & \ci{0.77}{[0.37,2.09]} & \ci{0.20}{[$-$0.34,0.63]}\\
\midrule
Qwen3.8-Flash-Next & \ci{+0.37}{[0.35,0.40]} & \ci{0.36}{[0.31,0.42]} & \ci{0.23}{[0.19,0.27]} & \ci{0.13}{[0.09,0.16]} & \ci{1.16}{[1.01,1.32]} & \ci{+0.19}{[0.13,0.25]} & \ci{0.60}{[0.38,0.90]} & \ci{0.67}{[0.43,1.07]} & \ci{0.90}{[0.61,1.41]} & \ci{0.04}{[$-$0.20,0.26]}\\
DeepSeek-V4.1-Flash & \ci{+0.42}{[0.39,0.46]} & -- & -- & \ci{0.21}{[0.11,0.31]} & -- & \ci{+0.45}{[0.36,0.53]} & -- & -- & \ci{1.84}{[1.45,2.38]} & --\\
\bottomrule
\end{tabular}
\end{adjustbox}
\end{table*}

%% file: tab_pooltests.tex
\begin{table*}[t]
\centering\footnotesize
\caption{Two tests of the pool-size series at depths two and three (left, middle) and $\ge2$ (right). \emph{Decoy, $D{=}2$--3}: the pooled part's ratio to six ends at the depths where the specific part is measured. \emph{Specific $-$ decoy retention}: the specific part's ratio to six ends minus the decoy's at the same depths, where the six-end specific part excludes zero. A single normalized competition among the chain ends with match scores fixed across pool sizes and common to all prompts scales both parts by the same factor at every $n$, so it predicts zero here whatever the rate of dilution. \emph{Forecast error}: the observed mean queried-end response at depths $\ge2$ on all prompts minus the two-part forecast $Q_6+P_6\cdot6/n$, in logits, made from six-end quantities alone. \emph{Two-part $-$ diluted}: the absolute error of that forecast minus that of diluting everything, $(Q_6+P_6)\cdot6/n$; negative favours the two-part forecast. Intervals as in Table~\ref{tab:poolseries}. Below the rule: mixture-of-experts models added in December. DeepSeek-V4.1-Flash reads only the 6- and 36-end prompts, so it has no 12- or 18-end cells and no exponent.}
\label{tab:pooltests}
\setlength{\tabcolsep}{2pt}
\begin{adjustbox}{max width=\textwidth}
\begin{tabular}{l ccc ccc ccc ccc}
\toprule
 & \multicolumn{3}{c}{Decoy, $D{=}2$--3, ratio} & \multicolumn{3}{c}{Specific $-$ decoy retention} & \multicolumn{3}{c}{Forecast error, two-part} & \multicolumn{3}{c}{Two-part $-$ diluted, abs.\ error}\\ \cmidrule(lr){2-4}\cmidrule(lr){5-7}\cmidrule(lr){8-10}\cmidrule(lr){11-13}
Model & 12/6 & 18/6 & 36/6 & 12 & 18 & 36 & 12 & 18 & 36 & 12 & 18 & 36\\
\midrule
Qwen2.5-7B & \ci{0.62}{[0.47,0.79]} & \ci{0.32}{[0.21,0.45]} & \ci{0.28}{[0.16,0.42]} & \ci{+0.21}{[$-$0.55,2.29]} & \ci{+0.99}{[0.18,3.89]} & \ci{+1.44}{[0.49,5.06]} & \ci{+0.03}{[$-$0.02,0.08]} & \ci{+0.04}{[$-$0.00,0.09]} & \ci{+0.05}{[0.01,0.10]} & \ci{$-$0.01}{[$-$0.03,0.02]} & \ci{$-$0.02}{[$-$0.04,0.01]} & \ci{$-$0.02}{[$-$0.05,0.01]}\\
Llama-3.1-8B & \ci{0.41}{[0.34,0.49]} & \ci{0.25}{[0.19,0.31]} & \ci{0.14}{[0.11,0.18]} & -- & -- & -- & \ci{$-$0.03}{[$-$0.06,0.00]} & \ci{$-$0.02}{[$-$0.05,0.01]} & \ci{+0.01}{[$-$0.01,0.04]} & \ci{$-$0.00}{[$-$0.01,0.01]} & \ci{$-$0.00}{[$-$0.02,0.02]} & \ci{+0.00}{[$-$0.01,0.02]}\\
Qwen3-8B & \ci{0.54}{[0.45,0.62]} & \ci{0.33}{[0.27,0.41]} & \ci{0.20}{[0.16,0.25]} & \ci{$-$0.73}{[$-$2.81,0.55]} & \ci{$-$1.07}{[$-$5.15,$-$0.01]} & \ci{$-$0.79}{[$-$3.31,$-$0.08]} & \ci{+0.28}{[0.08,0.48]} & \ci{+0.31}{[0.11,0.50]} & \ci{+0.29}{[0.13,0.45]} & \ci{+0.06}{[$-$0.01,0.13]} & \ci{+0.08}{[$-$0.01,0.17]} & \ci{+0.10}{[$-$0.02,0.22]}\\
Gemma-4-12B & \ci{0.44}{[0.39,0.50]} & \ci{0.25}{[0.21,0.30]} & \ci{0.15}{[0.12,0.19]} & \ci{+0.84}{[0.51,1.26]} & \ci{+1.03}{[0.72,1.43]} & \ci{+2.48}{[1.95,3.23]} & \ci{+0.05}{[$-$0.08,0.18]} & \ci{+0.04}{[$-$0.06,0.16]} & \ci{+0.56}{[0.43,0.70]} & \ci{$-$0.12}{[$-$0.16,0.00]} & \ci{$-$0.16}{[$-$0.20,$-$0.06]} & \ci{$-$0.20}{[$-$0.28,$-$0.12]}\\
Qwen2.5-14B & \ci{0.57}{[0.47,0.70]} & \ci{0.47}{[0.38,0.58]} & \ci{0.31}{[0.24,0.39]} & \ci{+0.43}{[$-$0.12,1.46]} & \ci{+0.76}{[0.22,1.95]} & \ci{+1.22}{[0.59,2.62]} & \ci{+0.12}{[$-$0.03,0.27]} & \ci{+0.18}{[0.05,0.32]} & \ci{+0.24}{[0.10,0.39]} & \ci{$-$0.10}{[$-$0.16,$-$0.03]} & \ci{$-$0.14}{[$-$0.22,$-$0.06]} & \ci{$-$0.17}{[$-$0.28,$-$0.07]}\\
Qwen3.8-27B & \ci{0.49}{[0.40,0.61]} & \ci{0.41}{[0.32,0.50]} & \ci{0.25}{[0.18,0.34]} & \ci{+0.56}{[0.37,0.75]} & \ci{+0.73}{[0.54,0.96]} & \ci{+1.11}{[0.90,1.33]} & \ci{+0.02}{[$-$0.02,0.06]} & \ci{+0.06}{[0.02,0.10]} & \ci{+0.09}{[0.06,0.14]} & \ci{$-$0.11}{[$-$0.12,$-$0.09]} & \ci{$-$0.15}{[$-$0.17,$-$0.13]} & \ci{$-$0.19}{[$-$0.21,$-$0.16]}\\
Gemma-4-31B & \ci{0.49}{[0.42,0.57]} & \ci{0.34}{[0.29,0.41]} & \ci{0.23}{[0.19,0.27]} & \ci{+0.41}{[0.19,0.65]} & \ci{+0.59}{[0.39,0.82]} & \ci{+1.02}{[0.80,1.27]} & \ci{$-$0.09}{[$-$0.50,0.32]} & \ci{$-$0.00}{[$-$0.38,0.40]} & \ci{+0.70}{[0.35,1.08]} & \ci{$-$0.60}{[$-$0.83,0.11]} & \ci{$-$1.03}{[$-$1.12,$-$0.44]} & \ci{$-$1.30}{[$-$1.58,$-$0.99]}\\
Qwen2.5-32B & \ci{0.49}{[0.42,0.56]} & \ci{0.34}{[0.29,0.41]} & \ci{0.15}{[0.11,0.19]} & \ci{+1.07}{[$-$0.09,9.05]} & \ci{+1.54}{[0.22,12.99]} & \ci{+2.90}{[0.90,19.65]} & \ci{+0.13}{[$-$0.06,0.33]} & \ci{+0.18}{[0.00,0.35]} & \ci{+0.23}{[0.05,0.40]} & \ci{$-$0.03}{[$-$0.10,0.06]} & \ci{$-$0.04}{[$-$0.14,0.07]} & \ci{$-$0.05}{[$-$0.18,0.09]}\\
Llama-3.1-70B & \ci{0.50}{[0.43,0.59]} & \ci{0.31}{[0.25,0.38]} & \ci{0.20}{[0.16,0.24]} & \ci{+0.40}{[0.13,0.75]} & \ci{+0.59}{[0.33,0.94]} & \ci{+0.80}{[0.57,1.13]} & \ci{$-$0.01}{[$-$0.09,0.07]} & \ci{$-$0.02}{[$-$0.09,0.06]} & \ci{+0.02}{[$-$0.05,0.09]} & \ci{$-$0.09}{[$-$0.13,0.05]} & \ci{$-$0.11}{[$-$0.16,0.01]} & \ci{$-$0.19}{[$-$0.22,$-$0.12]}\\
Qwen2.5-72B & \ci{0.58}{[0.49,0.68]} & \ci{0.40}{[0.32,0.48]} & \ci{0.29}{[0.23,0.36]} & \ci{+0.71}{[0.11,1.91]} & \ci{+1.23}{[0.59,2.73]} & \ci{+1.67}{[0.95,3.44]} & \ci{+0.09}{[0.02,0.16]} & \ci{+0.10}{[0.04,0.17]} & \ci{+0.14}{[0.07,0.21]} & \ci{$-$0.05}{[$-$0.08,$-$0.02]} & \ci{$-$0.07}{[$-$0.10,$-$0.03]} & \ci{$-$0.08}{[$-$0.13,$-$0.04]}\\
this-that-model-1.2$^\dagger$ & \ci{0.44}{[0.37,0.54]} & \ci{0.40}{[0.33,0.48]} & \ci{0.19}{[0.14,0.26]} & \ci{+0.33}{[$-$0.16,1.73]} & \ci{+0.06}{[$-$0.36,0.81]} & \ci{+0.58}{[0.13,1.93]} & \ci{$-$0.02}{[$-$0.09,0.05]} & \ci{+0.04}{[$-$0.04,0.12]} & \ci{+0.04}{[$-$0.04,0.12]} & \ci{+0.01}{[$-$0.04,0.06]} & \ci{$-$0.04}{[$-$0.07,0.02]} & \ci{$-$0.05}{[$-$0.09,0.01]}\\
\midrule
Qwen3.8-Flash-Next & \ci{0.41}{[0.34,0.49]} & \ci{0.25}{[0.18,0.32]} & \ci{0.11}{[0.06,0.17]} & \ci{+0.19}{[$-$0.07,0.52]} & \ci{+0.42}{[0.14,0.84]} & \ci{+0.79}{[0.46,1.31]} & \ci{$-$0.06}{[$-$0.10,$-$0.03]} & \ci{$-$0.05}{[$-$0.09,$-$0.02]} & \ci{$-$0.03}{[$-$0.07,0.00]} & \ci{+0.03}{[0.02,0.05]} & \ci{+0.05}{[0.01,0.07]} & \ci{+0.01}{[$-$0.03,0.06]}\\
DeepSeek-V4.1-Flash & -- & -- & \ci{0.09}{[$-$0.08,0.27]} & -- & -- & \ci{+1.75}{[1.24,2.39]} & -- & -- & \ci{+0.18}{[0.12,0.24]} & -- & -- & \ci{$-$0.13}{[$-$0.16,$-$0.09]}\\
\bottomrule
\end{tabular}
\end{adjustbox}
\end{table*}

%% file: tab_chainlen.tex
\begin{table*}[t]
\centering\fontsize{7.5}{9}\selectfont
\caption{Chain length and pool size, separated, with the exact answer mass on all prompts (no selection on decisions). (a) Ratios of the mean response at depths two and three. \emph{Longer chains}: six ends, long chains of 33 nodes in 105 records against 13 nodes in 45. \emph{More ends, chains fixed}: 36 ends against six, long chains of 13 nodes (105 against 45 records). \emph{More ends, prompt fixed}: 36 ends against six at 105 records (chains of 13 against 33 nodes), as in the pool-size series. \emph{Gap}: specific minus decoy retention, in log-odds or in probability (prob.). \emph{Switch}: decision-change rate at depths $\ge2$ under the decoy edit, and the end-minus-decoy difference, at six and 36 ends with 105 records. (b) Long chains of 13 nodes with $n=6$, 12, 18 and 36 ends (45, 57, 69 and 105 records): ratios to six ends of the decoy response at depths $\ge2$ (the pooled part; a pool of fixed total weight gives $6/n$) and of the specific part at depths two and three, the exponent $b$ of a least-squares fit of the log response on $\log n$ over the four sizes (response $\propto n^{-b}$: $b=1$ under that pooling, $b=0$ for a part that does not shrink), and the gap at 12 and 18 ends (at 36 ends it is in panel a). $^*$: interval excludes zero. A dash marks a ratio whose six-end specific part is not positive with an interval excluding zero, or a condition the model was not run on. Below the rule: mixture-of-experts models added in December. The typed model, not re-run on the 45-record six-end task or the fixed-chain sizes, is in Tables~\ref{tab:poolseries} and~\ref{tab:pooltests}. 95\% graph-bootstrap intervals, 1{,}000 resamples per condition (\texttt{analyze\_chainlen.py}). A ratio or gap that Table~\ref{tab:dilution} or~\ref{tab:pooltests} also reports has the same point estimate there and an interval from independent resamples.}
\label{tab:chainlen}
\setlength{\tabcolsep}{2.2pt}
\begin{adjustbox}{max width=\textwidth}
\begin{tabular}{l cc ccc cc cc}
\toprule
\multicolumn{10}{l}{\emph{(a) Six against 36 ends}}\\
 & \multicolumn{2}{c}{Longer chains} & \multicolumn{3}{c}{More ends, chains fixed} & \multicolumn{2}{c}{More ends, prompt fixed} & \multicolumn{2}{c}{Switch, 6 $\to$ 36 ends}\\
\cmidrule(lr){2-3}\cmidrule(lr){4-6}\cmidrule(lr){7-8}\cmidrule(lr){9-10}
Model & decoy & specific & decoy & specific & gap & gap & gap (prob.) & decoy & end $-$ decoy\\
\midrule
Qwen2.5-7B & 0.63\,{\fontsize{6.5}{7.5}\selectfont[0.51,0.80]} & 0.32\,{\fontsize{6.5}{7.5}\selectfont[0.09,0.73]} & 0.18\,{\fontsize{6.5}{7.5}\selectfont[0.10,0.26]} & 0.56\,{\fontsize{6.5}{7.5}\selectfont[0.33,1.07]} & 0.38$^*$\,{\fontsize{6.5}{7.5}\selectfont[0.10,0.92]} & 1.44$^*$\,{\fontsize{6.5}{7.5}\selectfont[0.59,5.01]} & 1.50$^*$\,{\fontsize{6.5}{7.5}\selectfont[0.58,5.98]} & 0.11 $\to$ 0.06 & 0.00 $\to$ $-$0.01\\
Llama-3.1-8B & 1.31\,{\fontsize{6.5}{7.5}\selectfont[1.12,1.54]} & -- & 0.19\,{\fontsize{6.5}{7.5}\selectfont[0.14,0.24]} & -- & -- & -- & -- & 0.16 $\to$ 0.05 & 0.00 $\to$ +0.01\\
Qwen3-8B & 0.81\,{\fontsize{6.5}{7.5}\selectfont[0.72,0.92]} & -- & 0.17\,{\fontsize{6.5}{7.5}\selectfont[0.13,0.21]} & -- & -- & -- & -- & 0.17 $\to$ 0.04 & $-$0.01 $\to$ +0.01\\
Gemma-4-12B & 1.25\,{\fontsize{6.5}{7.5}\selectfont[1.09,1.42]} & 0.54\,{\fontsize{6.5}{7.5}\selectfont[0.41,0.69]} & 0.19\,{\fontsize{6.5}{7.5}\selectfont[0.15,0.24]} & 1.41\,{\fontsize{6.5}{7.5}\selectfont[1.18,1.73]} & 1.22$^*$\,{\fontsize{6.5}{7.5}\selectfont[0.97,1.55]} & 2.48$^*$\,{\fontsize{6.5}{7.5}\selectfont[1.96,3.19]} & 2.43$^*$\,{\fontsize{6.5}{7.5}\selectfont[1.77,3.56]} & 0.20 $\to$ 0.06 & +0.02 $\to$ +0.07$^*$\\
Qwen2.5-14B & 0.64\,{\fontsize{6.5}{7.5}\selectfont[0.54,0.76]} & 0.49\,{\fontsize{6.5}{7.5}\selectfont[0.25,0.84]} & 0.20\,{\fontsize{6.5}{7.5}\selectfont[0.15,0.25]} & 0.75\,{\fontsize{6.5}{7.5}\selectfont[0.51,1.09]} & 0.55$^*$\,{\fontsize{6.5}{7.5}\selectfont[0.29,0.92]} & 1.22$^*$\,{\fontsize{6.5}{7.5}\selectfont[0.65,2.54]} & 1.10$^*$\,{\fontsize{6.5}{7.5}\selectfont[0.47,2.80]} & 0.14 $\to$ 0.06 & +0.02 $\to$ +0.02$^*$\\
Qwen3.8-27B & 0.78\,{\fontsize{6.5}{7.5}\selectfont[0.66,0.89]} & 0.86\,{\fontsize{6.5}{7.5}\selectfont[0.74,0.98]} & 0.20\,{\fontsize{6.5}{7.5}\selectfont[0.14,0.26]} & 1.17\,{\fontsize{6.5}{7.5}\selectfont[1.02,1.35]} & 0.97$^*$\,{\fontsize{6.5}{7.5}\selectfont[0.80,1.17]} & 1.11$^*$\,{\fontsize{6.5}{7.5}\selectfont[0.91,1.34]} & 0.97$^*$\,{\fontsize{6.5}{7.5}\selectfont[0.78,1.20]} & 0.13 $\to$ 0.05 & +0.08$^*$ $\to$ +0.08$^*$\\
Gemma-4-31B & 1.17\,{\fontsize{6.5}{7.5}\selectfont[1.04,1.33]} & 0.40\,{\fontsize{6.5}{7.5}\selectfont[0.34,0.46]} & 0.27\,{\fontsize{6.5}{7.5}\selectfont[0.22,0.32]} & 0.49\,{\fontsize{6.5}{7.5}\selectfont[0.44,0.55]} & 0.23$^*$\,{\fontsize{6.5}{7.5}\selectfont[0.15,0.31]} & 1.02$^*$\,{\fontsize{6.5}{7.5}\selectfont[0.82,1.28]} & 1.25$^*$\,{\fontsize{6.5}{7.5}\selectfont[0.90,1.76]} & 0.23 $\to$ 0.07 & +0.08$^*$ $\to$ +0.12$^*$\\
Qwen2.5-32B & 0.95\,{\fontsize{6.5}{7.5}\selectfont[0.84,1.07]} & 0.28\,{\fontsize{6.5}{7.5}\selectfont[0.02,0.62]} & 0.14\,{\fontsize{6.5}{7.5}\selectfont[0.10,0.18]} & 0.85\,{\fontsize{6.5}{7.5}\selectfont[0.59,1.37]} & 0.71$^*$\,{\fontsize{6.5}{7.5}\selectfont[0.44,1.25]} & 2.90$^*$\,{\fontsize{6.5}{7.5}\selectfont[1.16,18.02]} & 4.59\,{\fontsize{6.5}{7.5}\selectfont[$-$33.30,38.58]} & 0.19 $\to$ 0.05 & 0.00 $\to$ +0.03$^*$\\
Llama-3.1-70B & 1.01\,{\fontsize{6.5}{7.5}\selectfont[0.88,1.15]} & 0.58\,{\fontsize{6.5}{7.5}\selectfont[0.45,0.74]} & 0.20\,{\fontsize{6.5}{7.5}\selectfont[0.16,0.24]} & 0.58\,{\fontsize{6.5}{7.5}\selectfont[0.48,0.71]} & 0.38$^*$\,{\fontsize{6.5}{7.5}\selectfont[0.26,0.52]} & 0.80$^*$\,{\fontsize{6.5}{7.5}\selectfont[0.57,1.11]} & 0.78$^*$\,{\fontsize{6.5}{7.5}\selectfont[0.55,1.12]} & 0.18 $\to$ 0.04 & +0.06$^*$ $\to$ +0.06$^*$\\
Qwen2.5-72B & 0.87\,{\fontsize{6.5}{7.5}\selectfont[0.76,0.99]} & 0.33\,{\fontsize{6.5}{7.5}\selectfont[0.18,0.51]} & 0.25\,{\fontsize{6.5}{7.5}\selectfont[0.20,0.32]} & 0.64\,{\fontsize{6.5}{7.5}\selectfont[0.50,0.85]} & 0.39$^*$\,{\fontsize{6.5}{7.5}\selectfont[0.20,0.61]} & 1.67$^*$\,{\fontsize{6.5}{7.5}\selectfont[0.93,3.31]} & 1.90$^*$\,{\fontsize{6.5}{7.5}\selectfont[1.01,4.67]} & 0.14 $\to$ 0.05 & +0.03$^*$ $\to$ +0.03$^*$\\
\midrule
Qwen3.8-Flash-Next & 0.80\,{\fontsize{6.5}{7.5}\selectfont[0.69,0.93]} & 0.64\,{\fontsize{6.5}{7.5}\selectfont[0.42,0.95]} & 0.09\,{\fontsize{6.5}{7.5}\selectfont[0.04,0.13]} & 0.58\,{\fontsize{6.5}{7.5}\selectfont[0.42,0.83]} & 0.49$^*$\,{\fontsize{6.5}{7.5}\selectfont[0.31,0.76]} & 0.79$^*$\,{\fontsize{6.5}{7.5}\selectfont[0.48,1.33]} & 0.74$^*$\,{\fontsize{6.5}{7.5}\selectfont[0.44,1.23]} & 0.18 $\to$ 0.08 & +0.02$^*$ $\to$ +0.02$^*$\\
DeepSeek-V4.1-Flash & 0.63\,{\fontsize{6.5}{7.5}\selectfont[0.53,0.74]} & 0.60\,{\fontsize{6.5}{7.5}\selectfont[0.46,0.77]} & 0.05\,{\fontsize{6.5}{7.5}\selectfont[$-$0.06,0.16]} & 1.10\,{\fontsize{6.5}{7.5}\selectfont[0.92,1.37]} & 1.05$^*$\,{\fontsize{6.5}{7.5}\selectfont[0.81,1.36]} & 1.75$^*$\,{\fontsize{6.5}{7.5}\selectfont[1.31,2.39]} & 1.47$^*$\,{\fontsize{6.5}{7.5}\selectfont[1.09,2.03]} & 0.19 $\to$ 0.12 & +0.01 $\to$ +0.03$^*$\\
\midrule
\multicolumn{10}{l}{\emph{(b) More ends, chains fixed at 13 nodes: 6, 12, 18 and 36 ends}}\\
 & \multicolumn{4}{c}{Decoy, $D\ge2$} & \multicolumn{3}{c}{Specific, $D{=}2$--3} & \multicolumn{2}{c}{Gap, $D{=}2$--3}\\
\cmidrule(lr){2-5}\cmidrule(lr){6-8}\cmidrule(lr){9-10}
Model & 12/6 & 18/6 & 36/6 & $b$ & 12/6 & 18/6 & $b$ & 12 & 18\\
\midrule
Qwen2.5-7B & 0.50\,{\fontsize{6.5}{7.5}\selectfont[0.42,0.61]} & 0.28\,{\fontsize{6.5}{7.5}\selectfont[0.20,0.36]} & 0.18\,{\fontsize{6.5}{7.5}\selectfont[0.13,0.24]} & 0.98\,{\fontsize{6.5}{7.5}\selectfont[0.83,1.17]} & 0.59\,{\fontsize{6.5}{7.5}\selectfont[0.23,1.26]} & 0.57\,{\fontsize{6.5}{7.5}\selectfont[0.31,1.20]} & 0.31\,{\fontsize{6.5}{7.5}\selectfont[$-$0.08,0.61]} & 0.01\,{\fontsize{6.5}{7.5}\selectfont[$-$0.49,0.79]} & 0.26\,{\fontsize{6.5}{7.5}\selectfont[$-$0.10,0.96]}\\
Llama-3.1-8B & 0.50\,{\fontsize{6.5}{7.5}\selectfont[0.41,0.59]} & 0.39\,{\fontsize{6.5}{7.5}\selectfont[0.32,0.47]} & 0.23\,{\fontsize{6.5}{7.5}\selectfont[0.18,0.28]} & 0.81\,{\fontsize{6.5}{7.5}\selectfont[0.70,0.94]} & -- & -- & -- & -- & --\\
Qwen3-8B & 0.46\,{\fontsize{6.5}{7.5}\selectfont[0.41,0.53]} & 0.31\,{\fontsize{6.5}{7.5}\selectfont[0.26,0.36]} & 0.16\,{\fontsize{6.5}{7.5}\selectfont[0.13,0.20]} & 1.01\,{\fontsize{6.5}{7.5}\selectfont[0.90,1.12]} & -- & -- & -- & -- & --\\
Gemma-4-12B & 0.46\,{\fontsize{6.5}{7.5}\selectfont[0.41,0.51]} & 0.30\,{\fontsize{6.5}{7.5}\selectfont[0.27,0.34]} & 0.18\,{\fontsize{6.5}{7.5}\selectfont[0.15,0.21]} & 0.96\,{\fontsize{6.5}{7.5}\selectfont[0.88,1.05]} & 1.07\,{\fontsize{6.5}{7.5}\selectfont[0.87,1.31]} & 1.22\,{\fontsize{6.5}{7.5}\selectfont[1.01,1.48]} & $-$0.20\,{\fontsize{6.5}{7.5}\selectfont[$-$0.31,$-$0.10]} & 0.62$^*$\,{\fontsize{6.5}{7.5}\selectfont[0.38,0.92]} & 0.92$^*$\,{\fontsize{6.5}{7.5}\selectfont[0.67,1.21]}\\
Qwen2.5-14B & 0.58\,{\fontsize{6.5}{7.5}\selectfont[0.51,0.66]} & 0.41\,{\fontsize{6.5}{7.5}\selectfont[0.36,0.48]} & 0.22\,{\fontsize{6.5}{7.5}\selectfont[0.18,0.26]} & 0.85\,{\fontsize{6.5}{7.5}\selectfont[0.75,0.96]} & 1.03\,{\fontsize{6.5}{7.5}\selectfont[0.71,1.57]} & 0.86\,{\fontsize{6.5}{7.5}\selectfont[0.60,1.31]} & 0.18\,{\fontsize{6.5}{7.5}\selectfont[$-$0.03,0.38]} & 0.46$^*$\,{\fontsize{6.5}{7.5}\selectfont[0.09,1.08]} & 0.50$^*$\,{\fontsize{6.5}{7.5}\selectfont[0.21,1.02]}\\
Qwen3.8-27B & 0.54\,{\fontsize{6.5}{7.5}\selectfont[0.48,0.61]} & 0.30\,{\fontsize{6.5}{7.5}\selectfont[0.26,0.35]} & 0.18\,{\fontsize{6.5}{7.5}\selectfont[0.13,0.22]} & 0.99\,{\fontsize{6.5}{7.5}\selectfont[0.86,1.13]} & 1.07\,{\fontsize{6.5}{7.5}\selectfont[0.94,1.22]} & 1.11\,{\fontsize{6.5}{7.5}\selectfont[0.96,1.26]} & $-$0.09\,{\fontsize{6.5}{7.5}\selectfont[$-$0.16,$-$0.01]} & 0.48$^*$\,{\fontsize{6.5}{7.5}\selectfont[0.25,0.69]} & 0.87$^*$\,{\fontsize{6.5}{7.5}\selectfont[0.69,1.05]}\\
Gemma-4-31B & 0.46\,{\fontsize{6.5}{7.5}\selectfont[0.41,0.50]} & 0.32\,{\fontsize{6.5}{7.5}\selectfont[0.29,0.36]} & 0.20\,{\fontsize{6.5}{7.5}\selectfont[0.18,0.22]} & 0.90\,{\fontsize{6.5}{7.5}\selectfont[0.83,0.97]} & 0.86\,{\fontsize{6.5}{7.5}\selectfont[0.79,0.95]} & 0.82\,{\fontsize{6.5}{7.5}\selectfont[0.75,0.91]} & 0.38\,{\fontsize{6.5}{7.5}\selectfont[0.32,0.44]} & 0.37$^*$\,{\fontsize{6.5}{7.5}\selectfont[0.23,0.52]} & 0.46$^*$\,{\fontsize{6.5}{7.5}\selectfont[0.36,0.59]}\\
Qwen2.5-32B & 0.47\,{\fontsize{6.5}{7.5}\selectfont[0.41,0.53]} & 0.34\,{\fontsize{6.5}{7.5}\selectfont[0.29,0.39]} & 0.14\,{\fontsize{6.5}{7.5}\selectfont[0.11,0.17]} & 1.09\,{\fontsize{6.5}{7.5}\selectfont[0.99,1.20]} & 0.88\,{\fontsize{6.5}{7.5}\selectfont[0.57,1.44]} & 0.81\,{\fontsize{6.5}{7.5}\selectfont[0.54,1.28]} & 0.10\,{\fontsize{6.5}{7.5}\selectfont[$-$0.15,0.29]} & 0.35\,{\fontsize{6.5}{7.5}\selectfont[$-$0.04,0.96]} & 0.47$^*$\,{\fontsize{6.5}{7.5}\selectfont[0.16,0.97]}\\
Llama-3.1-70B & 0.46\,{\fontsize{6.5}{7.5}\selectfont[0.40,0.53]} & 0.32\,{\fontsize{6.5}{7.5}\selectfont[0.27,0.37]} & 0.19\,{\fontsize{6.5}{7.5}\selectfont[0.16,0.22]} & 0.93\,{\fontsize{6.5}{7.5}\selectfont[0.84,1.02]} & 0.75\,{\fontsize{6.5}{7.5}\selectfont[0.61,0.91]} & 0.66\,{\fontsize{6.5}{7.5}\selectfont[0.54,0.81]} & 0.30\,{\fontsize{6.5}{7.5}\selectfont[0.19,0.41]} & 0.21$^*$\,{\fontsize{6.5}{7.5}\selectfont[0.01,0.42]} & 0.36$^*$\,{\fontsize{6.5}{7.5}\selectfont[0.19,0.54]}\\
Qwen2.5-72B & 0.50\,{\fontsize{6.5}{7.5}\selectfont[0.45,0.57]} & 0.39\,{\fontsize{6.5}{7.5}\selectfont[0.34,0.45]} & 0.23\,{\fontsize{6.5}{7.5}\selectfont[0.19,0.27]} & 0.82\,{\fontsize{6.5}{7.5}\selectfont[0.73,0.91]} & 0.82\,{\fontsize{6.5}{7.5}\selectfont[0.64,1.08]} & 0.72\,{\fontsize{6.5}{7.5}\selectfont[0.55,0.94]} & 0.25\,{\fontsize{6.5}{7.5}\selectfont[0.10,0.39]} & 0.24\,{\fontsize{6.5}{7.5}\selectfont[$-$0.00,0.56]} & 0.31$^*$\,{\fontsize{6.5}{7.5}\selectfont[0.09,0.58]}\\
\midrule
Qwen3.8-Flash-Next & 0.37\,{\fontsize{6.5}{7.5}\selectfont[0.32,0.42]} & 0.23\,{\fontsize{6.5}{7.5}\selectfont[0.19,0.27]} & 0.10\,{\fontsize{6.5}{7.5}\selectfont[0.07,0.13]} & 1.27\,{\fontsize{6.5}{7.5}\selectfont[1.14,1.45]} & 0.78\,{\fontsize{6.5}{7.5}\selectfont[0.56,1.13]} & 0.67\,{\fontsize{6.5}{7.5}\selectfont[0.49,0.95]} & 0.31\,{\fontsize{6.5}{7.5}\selectfont[0.12,0.48]} & 0.39$^*$\,{\fontsize{6.5}{7.5}\selectfont[0.11,0.76]} & 0.46$^*$\,{\fontsize{6.5}{7.5}\selectfont[0.25,0.75]}\\
DeepSeek-V4.1-Flash & -- & -- & 0.14\,{\fontsize{6.5}{7.5}\selectfont[0.07,0.19]} & -- & -- & -- & -- & -- & --\\
\bottomrule
\end{tabular}
\end{adjustbox}
\end{table*}

%% file: tab_strong.tex
\begin{table*}[t]
\centering\footnotesize
\caption{Stronger models and reasoning first, on the 6- and 36-end prompts of the pool-size series (105 records; silent binary chains at depth two or more; exact answer mass; \texttt{analyze\_think.py}). \emph{Lucky}: share of correct answers invariant to the queried-end edit. \emph{AUROC}: both-worlds AUROC of confidence on invariant decisions; pooled and specific parts of the confidence trace in logits on answers neither copy changes, as in Table~\ref{tab:main}. \emph{Tokens}: median length of the reasoning block. A dash marks a cell with fewer than ten correct answers or ten errors among invariant decisions. 95\% graph-bootstrap intervals. DeepSeek-V4.1-Flash answers only directly, and its scores change when a prompt is read twice: a second read moves its cells by at most $0.04$ (Appendix~\ref{app:readout}).}
\label{tab:strong}
\setlength{\tabcolsep}{3pt}
\begin{tabular}{l l r r c c c c r}
\toprule
Model & Answer & Ends & Acc. & Lucky & AUROC & Pooled & Specific & Tokens\\
\midrule
Gemma-4-31B & direct & 6 & 0.654 & 0.52\,{\fontsize{7}{8}\selectfont [0.47,0.56]} & 0.75\,{\fontsize{7}{8}\selectfont [0.74,0.77]} & +3.07\,{\fontsize{7}{8}\selectfont [2.84,3.31]} & +0.41\,{\fontsize{7}{8}\selectfont [0.17,0.63]} & \\
 & direct & 36 & 0.574 & 0.68\,{\fontsize{7}{8}\selectfont [0.64,0.71]} & 0.65\,{\fontsize{7}{8}\selectfont [0.64,0.66]} & +0.80\,{\fontsize{7}{8}\selectfont [0.73,0.88]} & +0.84\,{\fontsize{7}{8}\selectfont [0.71,0.95]} & \\
\addlinespace
Qwen3.8-Flash-Next & direct & 6 & 0.597 & 0.66\,{\fontsize{7}{8}\selectfont [0.62,0.69]} & 0.70\,{\fontsize{7}{8}\selectfont [0.69,0.72]} & +0.33\,{\fontsize{7}{8}\selectfont [0.30,0.35]} & +0.06\,{\fontsize{7}{8}\selectfont [0.03,0.09]} & \\
 & direct & 36 & 0.497 & 0.86\,{\fontsize{7}{8}\selectfont [0.84,0.89]} & 0.55\,{\fontsize{7}{8}\selectfont [0.54,0.55]} & +0.04\,{\fontsize{7}{8}\selectfont [0.03,0.06]} & +0.03\,{\fontsize{7}{8}\selectfont [0.02,0.05]} & \\
 & reasoning & 6 & 1.000 & 0.001\,{\fontsize{7}{8}\selectfont [0.000,0.002]} & -- & -- & -- & 1038\\
 & reasoning & 36 & 0.997 & 0.001\,{\fontsize{7}{8}\selectfont [0.000,0.002]} & -- & -- & -- & 123\\
\addlinespace
DeepSeek-V4.1-Flash & direct & 6 & 0.564 & 0.69\,{\fontsize{7}{8}\selectfont [0.66,0.72]} & 0.67\,{\fontsize{7}{8}\selectfont [0.65,0.68]} & +0.39\,{\fontsize{7}{8}\selectfont [0.35,0.42]} & +0.10\,{\fontsize{7}{8}\selectfont [0.05,0.16]} & \\
 & direct & 36 & 0.520 & 0.79\,{\fontsize{7}{8}\selectfont [0.76,0.82]} & 0.58\,{\fontsize{7}{8}\selectfont [0.56,0.59]} & +0.08\,{\fontsize{7}{8}\selectfont [0.04,0.13]} & +0.26\,{\fontsize{7}{8}\selectfont [0.19,0.32]} & \\
\bottomrule
\end{tabular}
\end{table*}

%% file: tab_budget.tex
\begin{table*}[t]
\centering\scriptsize
\caption{Serial budget in the node-listing format. $B^*$ is the first serial budget that closes 80\% of the gap between budget-zero and peak forced accuracy, provided the gap is at least $0.15$. Accuracy columns give the unforced direct answer and peak forced answer. At parallel budgets 8, 16, 32 and 64, agreement of $k$ sampled traces with the direct answer scores its correctness. We report AUROC at the largest such budget below $B^*$ and the smallest at or above it, with 95\% bootstrap intervals over each cell's 100 queries. $^\ddagger$ marks a suppressed AUROC (fewer than ten correct direct answers or ten errors).}
\label{tab:budget}
\setlength{\tabcolsep}{2.4pt}
\begin{tabular}{lll r cc ccc ccc}
\toprule
 & & & & \multicolumn{2}{c}{Acc.} & \multicolumn{3}{c}{largest $B<B^*$} & \multicolumn{3}{c}{smallest $B\ge B^*$}\\ \cmidrule(lr){5-6}\cmidrule(lr){7-9}\cmidrule(lr){10-12}
Model & Task & $D$ & $B^*$ & direct & forced & $k{=}1$ & 95\% CI & $k{=}8$ & $k{=}1$ & 95\% CI & $k{=}8$\\
\midrule
Qwen2.5-7B & digits & 1 & 8 & 0.35 & 0.57 & -- & -- & -- & 0.75 & [0.65,0.84] & 0.82\\
 &  & 2 & 8 & 0.14 & 0.49 & -- & -- & -- & 0.81 & [0.69,0.92] & 0.82\\
 &  & 3$^\ddagger$ & 12 & 0.07 & 0.43 & -- & -- & -- & -- & -- & --\\
 &  & 4 & 16 & 0.10 & 0.48 & 0.46 & [0.34,0.59] & 0.48 & 0.72 & [0.55,0.90] & 0.69\\
 &  & 6 & 24 & 0.10 & 0.36 & 0.53 & [0.38,0.69] & 0.56 & 0.67 & [0.50,0.83] & 0.67\\
 &  & 8$^\ddagger$ & -- & 0.09 & 0.25 & -- & -- & -- & -- & -- & --\\
 &  & 12$^\ddagger$ & -- & 0.09 & 0.22 & -- & -- & -- & -- & -- & --\\
 & binary & 1 & -- & 0.65 & 0.67 & -- & -- & -- & -- & -- & --\\
 &  & 2 & 16 & 0.67 & 0.67 & 0.50 & [0.40,0.59] & 0.50 & 0.59 & [0.49,0.68] & 0.62\\
 &  & 3 & -- & 0.54 & 0.57 & -- & -- & -- & -- & -- & --\\
 &  & 4 & -- & 0.64 & 0.63 & -- & -- & -- & -- & -- & --\\
 &  & 6 & -- & 0.56 & 0.62 & -- & -- & -- & -- & -- & --\\
 &  & 8 & -- & 0.57 & 0.59 & -- & -- & -- & -- & -- & --\\
 &  & 12 & -- & 0.53 & 0.53 & -- & -- & -- & -- & -- & --\\
Llama-3.1-8B & digits & 1 & -- & 0.21 & 0.41 & -- & -- & -- & -- & -- & --\\
 &  & 2 & 64 & 0.16 & 0.47 & 0.71 & [0.57,0.83] & 0.70 & 0.71 & [0.58,0.84] & 0.74\\
 &  & 3 & -- & 0.18 & 0.42 & -- & -- & -- & -- & -- & --\\
 &  & 4 & 48 & 0.16 & 0.49 & 0.64 & [0.50,0.76] & 0.75 & 0.73 & [0.59,0.86] & 0.83\\
 &  & 6 & 64 & 0.24 & 0.49 & 0.71 & [0.60,0.81] & 0.77 & 0.66 & [0.57,0.77] & 0.78\\
 &  & 8 & 48 & 0.13 & 0.51 & 0.67 & [0.54,0.82] & 0.71 & 0.63 & [0.49,0.78] & 0.76\\
 &  & 12$^\ddagger$ & 48 & 0.08 & 0.47 & -- & -- & -- & -- & -- & --\\
 & binary & 1 & 24 & 0.55 & 0.80 & 0.67 & [0.59,0.76] & 0.78 & 0.62 & [0.52,0.71] & 0.76\\
 &  & 2 & 16 & 0.61 & 0.77 & 0.59 & [0.49,0.69] & 0.63 & 0.68 & [0.59,0.78] & 0.77\\
 &  & 3 & 16 & 0.59 & 0.72 & 0.57 & [0.47,0.67] & 0.60 & 0.59 & [0.50,0.69] & 0.65\\
 &  & 4 & -- & 0.57 & 0.72 & -- & -- & -- & -- & -- & --\\
 &  & 6 & 32 & 0.60 & 0.75 & 0.60 & [0.50,0.70] & 0.63 & 0.67 & [0.58,0.76] & 0.81\\
 &  & 8 & -- & 0.52 & 0.67 & -- & -- & -- & -- & -- & --\\
 &  & 12 & -- & 0.57 & 0.66 & -- & -- & -- & -- & -- & --\\
Qwen3-8B & digits & 1 & 8 & 0.22 & 0.72 & -- & -- & -- & 0.89 & [0.81,0.96] & 0.91\\
 &  & 2$^\ddagger$ & 8 & 0.09 & 0.73 & -- & -- & -- & -- & -- & --\\
 &  & 3 & 12 & 0.15 & 0.71 & 0.59 & [0.46,0.74] & 0.63 & 0.81 & [0.68,0.93] & 0.87\\
 &  & 4 & 16 & 0.10 & 0.71 & 0.53 & [0.42,0.69] & 0.53 & 0.82 & [0.67,0.98] & 0.87\\
 &  & 6 & 24 & 0.13 & 0.55 & 0.49 & [0.39,0.61] & 0.47 & 0.74 & [0.60,0.88] & 0.77\\
 &  & 8 & 32 & 0.13 & 0.50 & 0.46 & [0.39,0.55] & 0.48 & 0.72 & [0.58,0.85] & 0.76\\
 &  & 12 & 64 & 0.13 & 0.40 & 0.62 & [0.50,0.77] & 0.69 & 0.73 & [0.58,0.86] & 0.79\\
 & binary & 1 & 16 & 0.55 & 0.74 & 0.59 & [0.50,0.69] & 0.62 & 0.70 & [0.61,0.78] & 0.73\\
 &  & 2 & 16 & 0.55 & 0.71 & 0.50 & [0.41,0.59] & 0.50 & 0.71 & [0.62,0.79] & 0.72\\
 &  & 3 & 24 & 0.59 & 0.71 & 0.65 & [0.55,0.74] & 0.67 & 0.64 & [0.54,0.74] & 0.68\\
 &  & 4 & -- & 0.56 & 0.71 & -- & -- & -- & -- & -- & --\\
 &  & 6 & 48 & 0.59 & 0.71 & 0.71 & [0.62,0.80] & 0.72 & 0.74 & [0.65,0.82] & 0.77\\
 &  & 8 & -- & 0.55 & 0.60 & -- & -- & -- & -- & -- & --\\
 &  & 12 & -- & 0.54 & 0.59 & -- & -- & -- & -- & -- & --\\
Qwen2.5-72B & digits & 1 & 8 & 0.63 & 0.99 & -- & -- & -- & 0.97 & [0.93,1.00] & 0.99\\
 &  & 2 & 12 & 0.40 & 0.97 & 0.91 & [0.85,0.97] & 0.91 & 0.98 & [0.94,1.00] & 0.99\\
 &  & 3 & 12 & 0.19 & 0.96 & 0.54 & [0.44,0.66] & 0.54 & 0.99 & [0.98,1.00] & 0.99\\
 &  & 4 & 16 & 0.13 & 0.94 & 0.40 & [0.35,0.44] & 0.40 & 0.96 & [0.87,1.00] & 0.95\\
 &  & 6 & 24 & 0.17 & 0.97 & 0.49 & [0.43,0.56] & 0.50 & 0.97 & [0.90,1.00] & 0.97\\
 &  & 8 & 32 & 0.17 & 0.87 & 0.45 & [0.41,0.48] & 0.43 & 0.92 & [0.83,0.99] & 0.95\\
 &  & 12 & 48 & 0.14 & 0.86 & 0.44 & [0.41,0.47] & 0.42 & 0.89 & [0.77,0.99] & 0.92\\
 & binary & 1 & 12 & 0.78 & 0.92 & 0.63 & [0.51,0.73] & 0.63 & 0.84 & [0.74,0.93] & 0.88\\
 &  & 2 & 16 & 0.68 & 0.91 & 0.51 & [0.41,0.61] & 0.50 & 0.88 & [0.80,0.94] & 0.92\\
 &  & 3 & 16 & 0.58 & 0.91 & 0.52 & [0.41,0.62] & 0.52 & 0.82 & [0.74,0.89] & 0.85\\
 &  & 4 & 24 & 0.64 & 0.86 & 0.57 & [0.46,0.68] & 0.58 & 0.87 & [0.79,0.93] & 0.91\\
 &  & 6 & 32 & 0.64 & 0.84 & 0.52 & [0.42,0.62] & 0.54 & 0.86 & [0.79,0.93] & 0.88\\
 &  & 8 & 48 & 0.61 & 0.85 & 0.74 & [0.66,0.83] & 0.75 & 0.87 & [0.79,0.93] & 0.89\\
 &  & 12 & 48 & 0.62 & 0.86 & 0.47 & [0.38,0.56] & 0.49 & 0.85 & [0.77,0.92] & 0.88\\
\bottomrule
\end{tabular}
\end{table*}

%% file: tab_v3_evident.tex
\begin{table}[t]
\centering\small
\caption{Silent and evident binary chains at depth $\ge2$. \emph{Switch}: share of decisions that change with the queried end; \emph{Lucky}: share of correct answers whose decision does not; \emph{Conf.}: both-worlds AUROC of confidence on lucky answers against the invariant errors, as in Table~\ref{tab:main}, with 95\% instance-bootstrap intervals. Silent AUROCs use the same 1{,}000 full-instance resamples as Table~\ref{tab:main}. Evident AUROCs use 500 resamples of instances represented in the invariant set. The text reports paired differences between variants.}
\label{tab:evident}
\setlength{\tabcolsep}{3pt}
\begin{tabular}{l cccc c cccc}
\toprule
 & \multicolumn{4}{c}{silent} & & \multicolumn{4}{c}{evident}\\ \cmidrule(lr){2-5}\cmidrule(lr){7-10}
Model & Acc. & Switch & Lucky & Conf. & & Acc. & Switch & Lucky & Conf.\\
\midrule
Qwen2.5-1.5B & 0.54 & 0.02 & 0.96 & \ci{0.55}{[0.54,0.56]} &  & 0.57 & 0.16 & 0.77 & \ci{0.61}{[0.59,0.62]}\\
Qwen2.5-3B & 0.48 & 0.09 & 0.92 & \ci{0.50}{[0.49,0.51]} &  & 0.51 & 0.26 & 0.72 & \ci{0.53}{[0.51,0.55]}\\
Qwen2.5-7B & 0.54 & 0.13 & 0.78 & \ci{0.59}{[0.58,0.60]} &  & 0.56 & 0.28 & 0.61 & \ci{0.58}{[0.56,0.60]}\\
Llama-3.1-8B & 0.57 & 0.13 & 0.78 & \ci{0.62}{[0.61,0.64]} &  & 0.57 & 0.22 & 0.70 & \ci{0.60}{[0.58,0.62]}\\
Qwen3-8B & 0.59 & 0.17 & 0.72 & \ci{0.67}{[0.65,0.68]} &  & 0.60 & 0.25 & 0.65 & \ci{0.63}{[0.61,0.65]}\\
Gemma-4-12B & 0.63 & 0.24 & 0.63 & \ci{0.69}{[0.68,0.71]} &  & 0.71 & 0.46 & 0.37 & \ci{0.74}{[0.72,0.76]}\\
Qwen2.5-14B & 0.59 & 0.18 & 0.71 & \ci{0.65}{[0.64,0.67]} &  & 0.66 & 0.36 & 0.48 & \ci{0.72}{[0.70,0.74]}\\
Qwen3.8-27B & 0.59 & 0.22 & 0.64 & \ci{0.72}{[0.70,0.73]} &  & 0.69 & 0.44 & 0.37 & \ci{0.81}{[0.79,0.82]}\\
Gemma-4-31B & 0.73 & 0.44 & 0.40 & \ci{0.79}{[0.78,0.81]} &  & 0.83 & 0.67 & 0.20 & \ci{0.83}{[0.81,0.85]}\\
Qwen2.5-32B & 0.60 & 0.21 & 0.66 & \ci{0.68}{[0.66,0.69]} &  & 0.66 & 0.38 & 0.46 & \ci{0.71}{[0.69,0.73]}\\
Llama-3.1-70B & 0.61 & 0.24 & 0.61 & \ci{0.68}{[0.67,0.69]} &  & 0.68 & 0.41 & 0.43 & \ci{0.73}{[0.71,0.75]}\\
Qwen2.5-72B & 0.59 & 0.21 & 0.65 & \ci{0.68}{[0.67,0.70]} &  & 0.65 & 0.36 & 0.50 & \ci{0.69}{[0.67,0.71]}\\
this-that-model-1.2 & 0.57 & 0.21 & 0.66 & \ci{0.66}{[0.65,0.67]} &  & 0.56 & 0.26 & 0.62 & \ci{0.63}{[0.61,0.65]}\\
\bottomrule
\end{tabular}
\end{table}

%% file: tab_natural_all.tex
\begin{table*}[t]
\centering\small
\caption{Natural tasks, all signals, first runs without an answer prefix (Appendix~\ref{app:natural}; per-task AUROCs move by up to $0.2$ with the answer format, and Table~\ref{tab:natural_multi} gives the prefixed runs and the letter readout). AUROC for separating correct from incorrect direct answers; confidence is the sequence probability of the greedy answer (option-letter probability for MMLU and ARC); answer entropy (normalized strings, no meaning clustering) over ten samples; CoT agr.: whether the direct answer agrees with the chain-of-thought answer, scored by agreement (no tie-breaking). Acc.\ and CoT are accuracies.}
\label{tab:natural_all}
\setlength{\tabcolsep}{2.6pt}
\begin{adjustbox}{max width=\textwidth}\begin{tabular}{l cccccc cccccc}
\toprule
 & \multicolumn{6}{c}{Qwen2.5-72B} & \multicolumn{6}{c}{Qwen2.5-7B}\\
Task & Acc. & Conf. & Ent. & $P$(T) & Agr. & CoT & Acc. & Conf. & Ent. & $P$(T) & Agr. & CoT\\
\midrule
GSM8K & 0.33 & 0.87 & 0.84 & 0.69 & 0.99 & 0.96 & 0.19 & 0.81 & 0.80 & 0.59 & 0.98 & 0.91\\
GSM8K, $\ge4$ steps & 0.11 & 0.78 & 0.79 & 0.55 & 1.00 & 0.95 & 0.05 & 0.77 & 0.77 & 0.43 & 0.92 & 0.86\\
BBH boolean expressions & 0.82 & 0.71 & 0.67 & 0.69 & 0.96 & 0.98 & 0.77 & 0.69 & 0.60 & 0.60 & 0.93 & 0.96\\
BBH date understanding & 0.74 & 0.67 & 0.62 & 0.73 & 0.87 & 0.88 & 0.59 & 0.60 & 0.56 & 0.55 & 0.79 & 0.76\\
BBH logical deduction five objects & 0.68 & 0.79 & 0.70 & 0.78 & 0.95 & 0.94 & 0.52 & 0.47 & 0.66 & 0.68 & 0.83 & 0.71\\
BBH logical deduction seven objects & 0.66 & 0.82 & 0.73 & 0.84 & 0.91 & 0.86 & 0.50 & 0.52 & 0.65 & 0.72 & 0.73 & 0.55\\
BBH logical deduction three objects & 0.93 & 0.78 & 0.69 & 0.84 & 0.97 & 0.98 & 0.76 & 0.53 & 0.58 & 0.62 & 0.89 & 0.93\\
BBH multistep arithmetic two & 0.04 & 0.72 & 0.74 & 0.49 & 1.00 & 1.00 & 0.02 & -- & -- & -- & -- & 0.91\\
BBH tracking shuffled objects five objects & 0.28 & 0.57 & 0.52 & 0.51 & 1.00 & 1.00 & 0.18 & 0.48 & 0.51 & 0.51 & 0.96 & 0.90\\
BBH tracking shuffled objects seven objects & 0.24 & 0.59 & 0.59 & 0.51 & 1.00 & 0.98 & 0.14 & 0.46 & 0.46 & 0.49 & 0.94 & 0.84\\
BBH tracking shuffled objects three objects & 0.38 & 0.56 & 0.53 & 0.51 & 1.00 & 1.00 & 0.26 & 0.44 & 0.44 & 0.50 & 0.93 & 0.90\\
BBH web of lies & 0.60 & 0.57 & 0.54 & 0.52 & 0.97 & 0.96 & 0.53 & 0.56 & 0.54 & 0.54 & 0.93 & 0.93\\
TwoHopFact one-hop & 0.40 & 0.93 & 0.91 & 0.89 & 0.84 & 0.42 & 0.26 & 0.92 & 0.91 & 0.82 & 0.87 & 0.30\\
TwoHopFact two-hop & 0.39 & 0.86 & 0.85 & 0.83 & 0.84 & 0.46 & 0.28 & 0.88 & 0.86 & 0.78 & 0.85 & 0.34\\
TwoHopFact two-hop, both hops known & 0.75 & 0.86 & 0.83 & 0.88 & 0.95 & 0.93 & 0.74 & 0.84 & 0.81 & 0.81 & 0.95 & 0.92\\
MMLU & 0.82 & 0.84 & -- & 0.78 & 0.69 & 0.84 & 0.70 & 0.80 & -- & 0.74 & 0.73 & 0.75\\
ARC-Challenge & 0.95 & 0.89 & -- & 0.86 & 0.70 & 0.96 & 0.90 & 0.86 & -- & 0.79 & 0.77 & 0.91\\
\bottomrule
\end{tabular}\end{adjustbox}
\end{table*}

%% file: tab_natural_multi.tex
\begin{table*}[t]
\centering\small
\caption{Natural tasks across model families: detection. AUROC of direct-answer confidence for separating correct from incorrect direct answers, with 95\% item-bootstrap intervals. \emph{Letter readout}: the largest normalized mass among letters A--J at the answer position, for MMLU, ARC-Challenge and the multiple-choice BIG-Bench Hard tasks (state tracking: shuffled objects with three, five and seven objects; other: logical deduction with three, five and seven objects and date understanding; a task enters its group's mean only with at least ten correct answers and ten errors, which drops logical deduction with three objects for Gemma-4-12B, Qwen3.8-27B and Gemma-4-31B), each group the mean of its within-task AUROCs, and \emph{gap} the other-minus-state-tracking difference. \emph{Answer line}: the sequence probability of the first line of a direct answer read after a prefilled ``Answer:'' ($^\dagger$without the prefix, after which this model ends its turn), for GSM8K, two-hop TwoHopFact composition and all BIG-Bench Hard tasks (state tracking then also includes web of lies, the other group boolean expressions and multistep arithmetic where both classes have ten items; the score also carries the probability of the answer's format and, for six models, of the end-of-turn token that closes the line). \emph{No ans.}: share of state-tracking outputs (shuffled objects and web of lies), when the turn is not prefilled, that name no option or run to more than six words, the start of a derivation (\texttt{analyze\_natural\_multi.py}). Re-read with exact mass, Gemma-4-31B's letter-readout AUROCs move by at most $0.02$ and its gap becomes $0.19$, and those of the four Qwen models and Gemma-4-12B move by at most $0.015$, gaps included; the two Llama models were not re-read (Appendix~\ref{app:readout}).}
\label{tab:natural_multi}
\setlength{\tabcolsep}{2.5pt}
\begin{adjustbox}{max width=\textwidth}
\begin{tabular}{l c cc c cccc c}
\toprule
 & & \multicolumn{2}{c}{answer line} & & \multicolumn{4}{c}{letter readout} & answer line\\ \cmidrule(lr){3-4}\cmidrule(lr){6-9}\cmidrule(lr){10-10}
Model & no ans. & GSM8K & TwoHop & & MMLU / ARC & BBH other & BBH state tr. & gap & BBH gap\\
\midrule
Qwen2.5-7B & 0.00 & \ci{0.85}{[0.82,0.87]} & \ci{0.88}{[0.87,0.90]} &  & 0.80 / 0.86 & \ci{0.71}{[0.68,0.74]} & \ci{0.43}{[0.38,0.48]} & \ci{+0.28}{[0.22,0.35]} & \ci{+0.15}{[0.09,0.20]}\\
Llama-3.1-8B & 0.14 & \ci{0.78}{[0.75,0.81]} & \ci{0.83}{[0.82,0.85]} &  & 0.80 / 0.84 & \ci{0.71}{[0.69,0.75]} & \ci{0.51}{[0.46,0.56]} & \ci{+0.20}{[0.14,0.26]} & \ci{+0.16}{[0.11,0.21]}\\
Qwen3-8B & 0.75 & \ci{0.86}{[0.84,0.89]} & \ci{0.85}{[0.83,0.86]} &  & 0.80 / 0.89 & \ci{0.77}{[0.74,0.81]} & \ci{0.47}{[0.42,0.52]} & \ci{+0.30}{[0.24,0.36]} & \ci{+0.04}{[$-$0.01,0.09]}\\
Gemma-4-12B & 0.39 & \ci{0.89}{[0.87,0.90]} & \ci{0.88}{[0.87,0.89]} &  & 0.85 / 0.94 & \ci{0.86}{[0.84,0.89]} & \ci{0.66}{[0.62,0.70]} & \ci{+0.21}{[0.16,0.25]} & \ci{+0.11}{[0.06,0.16]}\\
Qwen3.8-27B$^\dagger$ & 0.00 & \ci{0.90}{[0.88,0.92]} & \ci{0.90}{[0.89,0.91]} &  & 0.85 / 0.93 & \ci{0.87}{[0.84,0.90]} & \ci{0.54}{[0.49,0.59]} & \ci{+0.33}{[0.27,0.38]} & \ci{+0.26}{[0.21,0.30]}\\
Gemma-4-31B & 0.51 & \ci{0.90}{[0.89,0.92]} & \ci{0.85}{[0.84,0.87]} &  & 0.85 / 0.93 & \ci{0.86}{[0.83,0.90]} & \ci{0.69}{[0.65,0.73]} & \ci{+0.17}{[0.12,0.22]} & \ci{+0.22}{[0.18,0.26]}\\
Llama-3.1-70B & 0.22 & \ci{0.87}{[0.85,0.89]} & \ci{0.86}{[0.85,0.88]} &  & 0.83 / 0.91 & \ci{0.82}{[0.79,0.85]} & \ci{0.62}{[0.58,0.67]} & \ci{+0.20}{[0.15,0.25]} & \ci{+0.19}{[0.14,0.23]}\\
Qwen2.5-72B & 0.00 & \ci{0.87}{[0.85,0.89]} & \ci{0.86}{[0.84,0.87]} &  & 0.84 / 0.89 & \ci{0.81}{[0.78,0.84]} & \ci{0.63}{[0.58,0.67]} & \ci{+0.18}{[0.13,0.24]} & \ci{+0.08}{[0.03,0.13]}\\
\bottomrule
\end{tabular}
\end{adjustbox}
\end{table*}

%% file: tab_natural_gate.tex
\begin{table}[h]
\centering\small
\caption{Natural tasks across model families: gates. Share of an oracle router's gain over random routing captured by a confidence gate from the direct answer to chain-of-thought, computed within each task and combined weighted by the oracle's gain, with 95\% item-bootstrap intervals from 300 resamples; GSM8K with the answer-line score and the chains of thought of the first runs ($^\dagger$unprefixed direct answer for Qwen3.8-27B, prefixed for the other seven), the BIG-Bench Hard groups with the letter readout and its own chains of thought (Table~\ref{tab:natural_multi}, Appendix~\ref{app:tasks}). Re-read with exact mass, Gemma-4-31B's BIG-Bench Hard shares are $0.72$ and $0.38$, and those of the four Qwen models and Gemma-4-12B move by at most $0.016$; the two Llama models were not re-read (Appendix~\ref{app:readout}).}
\label{tab:natural_gate}
\setlength{\tabcolsep}{3pt}
\begin{tabular}{l ccc}
\toprule
Model & GSM8K & BBH other & BBH state tr.\\
\midrule
Qwen2.5-7B & \ci{+0.46}{[0.38,0.52]} & \ci{+0.25}{[0.19,0.32]} & \ci{$-$0.04}{[$-$0.11,0.05]}\\
Llama-3.1-8B & \ci{+0.25}{[0.18,0.31]} & \ci{+0.23}{[0.17,0.31]} & \ci{+0.05}{[$-$0.03,0.12]}\\
Qwen3-8B & \ci{+0.56}{[0.50,0.62]} & \ci{+0.35}{[0.29,0.43]} & \ci{$-$0.06}{[$-$0.14,0.05]}\\
Gemma-4-12B & \ci{+0.71}{[0.67,0.75]} & \ci{+0.72}{[0.67,0.78]} & \ci{+0.31}{[0.24,0.39]}\\
Qwen3.8-27B$^\dagger$ & \ci{+0.70}{[0.65,0.74]} & \ci{+0.56}{[0.50,0.63]} & \ci{+0.09}{[$-$0.02,0.18]}\\
Gemma-4-31B & \ci{+0.78}{[0.74,0.82]} & \ci{+0.67}{[0.56,0.75]} & \ci{+0.39}{[0.31,0.47]}\\
Llama-3.1-70B & \ci{+0.62}{[0.57,0.67]} & \ci{+0.37}{[0.30,0.45]} & \ci{+0.20}{[0.10,0.28]}\\
Qwen2.5-72B & \ci{+0.65}{[0.61,0.70]} & \ci{+0.45}{[0.37,0.52]} & \ci{+0.25}{[0.17,0.35]}\\
\bottomrule
\end{tabular}
\end{table}

%% file: tab_cascade.tex
\begin{table*}[t]
\centering\footnotesize
\caption{Direct-to-chain-of-thought cascades on silent chains, all depths mixed (2{,}100 queries per model and task). Share of the oracle router's gain over random routing captured by confidence, $P(\text{True})$ and a learned router (logistic regression on both scores and the answer letter, cross-fitted over instances), with 95\% instance-bootstrap intervals for confidence and the router. \emph{Esc.}: share of queries escalated, and \emph{tok.}: chain-of-thought tokens per query, to reach 99\% of always-CoT accuracy under confidence and under the oracle. Shares are rounded, so the difference between two printed shares can differ by $0.01$ from the unrounded difference used in the text.}
\label{tab:cascade}
\setlength{\tabcolsep}{1.4pt}
\begin{adjustbox}{max width=\textwidth}
\begin{tabular}{l cc ccc cccc c cc ccc cccc}
\toprule
 & \multicolumn{9}{c}{binary chains} & & \multicolumn{9}{c}{digit chains}\\ \cmidrule(lr){2-10}\cmidrule(lr){12-20}
 & \multicolumn{2}{c}{Acc.} & \multicolumn{3}{c}{oracle gain} & \multicolumn{2}{c}{Esc.} & \multicolumn{2}{c}{tok.} & & \multicolumn{2}{c}{Acc.} & \multicolumn{3}{c}{oracle gain} & \multicolumn{2}{c}{Esc.} & \multicolumn{2}{c}{tok.}\\
Model & dir. & CoT & conf. & $P$(T) & router & conf. & orac. & conf. & orac. & & dir. & CoT & conf. & $P$(T) & router & conf. & orac. & conf. & orac.\\
\midrule
Qwen2.5-1.5B & 0.54 & 0.19 & \ci{0.03}{[$-$0.03,0.10]} & 0.01 & \ci{0.02}{[$-$0.05,0.09]} & 0.00 & 0.00 & 0 & 0 &  & 0.09 & 0.12 & \ci{0.03}{[$-$0.05,0.10]} & 0.07 & \ci{0.02}{[$-$0.06,0.09]} & 0.87 & 0.04 & 318 & 7\\
Qwen2.5-3B & 0.48 & 0.56 & \ci{$-$0.05}{[$-$0.10,$-$0.00]} & 0.01 & \ci{0.05}{[$-$0.01,0.11]} & 0.98 & 0.08 & 425 & 23 &  & 0.12 & 0.34 & \ci{0.02}{[$-$0.03,0.07]} & $-$0.07 & \ci{0.06}{[0.01,0.11]} & 0.99 & 0.22 & 392 & 42\\
Qwen2.5-7B & 0.55 & 0.66 & \ci{0.10}{[0.05,0.14]} & $-$0.07 & \ci{0.14}{[0.08,0.19]} & 0.69 & 0.10 & 276 & 27 &  & 0.16 & 0.57 & \ci{0.05}{[0.01,0.10]} & $-$0.00 & \ci{0.01}{[$-$0.04,0.05]} & 0.98 & 0.41 & 274 & 57\\
Llama-3.1-8B & 0.58 & 0.70 & \ci{0.06}{[0.00,0.12]} & 0.10 & \ci{0.09}{[0.04,0.14]} & 0.90 & 0.12 & 438 & 26 &  & 0.16 & 0.69 & \ci{0.05}{[$-$0.01,0.10]} & $-$0.05 & \ci{0.07}{[0.02,0.14]} & 0.99 & 0.53 & 440 & 96\\
Qwen3-8B & 0.59 & 0.72 & \ci{0.11}{[0.05,0.16]} & 0.06 & \ci{0.07}{[0.01,0.12]} & 0.86 & 0.13 & 326 & 35 &  & 0.12 & 0.86 & \ci{$-$0.00}{[$-$0.07,0.06]} & 0.17 & \ci{0.19}{[0.13,0.27]} & 1.00 & 0.73 & 270 & 162\\
Gemma-4-12B & 0.67 & 0.98 & \ci{0.20}{[0.14,0.25]} & 0.10 & \ci{0.22}{[0.15,0.28]} & 0.92 & 0.31 & 167 & 58 &  & 0.33 & 1.00 & \ci{0.28}{[0.23,0.32]} & 0.23 & \ci{0.33}{[0.28,0.38]} & 0.96 & 0.66 & 186 & 134\\
Qwen2.5-14B & 0.60 & 0.86 & \ci{0.16}{[0.11,0.22]} & 0.05 & \ci{0.15}{[0.10,0.20]} & 0.86 & 0.26 & 162 & 41 &  & 0.29 & 0.90 & \ci{0.15}{[0.10,0.20]} & 0.21 & \ci{0.22}{[0.17,0.27]} & 0.98 & 0.61 & 166 & 93\\
Qwen3.8-27B & 0.63 & 0.99 & \ci{0.28}{[0.23,0.34]} & 0.22 & \ci{0.33}{[0.27,0.39]} & 0.91 & 0.36 & 277 & 116 &  & 0.32 & 1.00 & \ci{0.47}{[0.42,0.51]} & 0.55 & \ci{0.60}{[0.56,0.65]} & 0.90 & 0.67 & 277 & 225\\
Gemma-4-31B & 0.77 & 1.00 & \ci{0.48}{[0.42,0.53]} & 0.24 & \ci{0.47}{[0.42,0.53]} & 0.73 & 0.23 & 114 & 39 &  & 0.59 & 1.00 & \ci{0.51}{[0.47,0.56]} & 0.50 & \ci{0.54}{[0.50,0.58]} & 0.81 & 0.41 & 125 & 70\\
Qwen2.5-32B & 0.62 & 0.97 & \ci{0.20}{[0.13,0.27]} & 0.14 & \ci{0.19}{[0.12,0.26]} & 0.95 & 0.34 & 109 & 38 &  & 0.26 & 0.99 & \ci{0.23}{[0.16,0.28]} & 0.42 & \ci{0.43}{[0.37,0.49]} & 0.98 & 0.72 & 111 & 84\\
Llama-3.1-70B & 0.65 & 0.97 & \ci{0.26}{[0.21,0.31]} & 0.23 & \ci{0.28}{[0.23,0.34]} & 0.92 & 0.32 & 124 & 39 &  & 0.30 & 0.98 & \ci{0.30}{[0.25,0.35]} & 0.19 & \ci{0.32}{[0.27,0.38]} & 0.96 & 0.67 & 134 & 90\\
Qwen2.5-72B & 0.61 & 0.84 & \ci{0.10}{[0.04,0.17]} & 0.01 & \ci{0.08}{[0.01,0.13]} & 0.94 & 0.22 & 152 & 35 &  & 0.25 & 0.96 & \ci{0.19}{[0.13,0.24]} & 0.20 & \ci{0.25}{[0.20,0.31]} & 0.97 & 0.70 & 154 & 115\\
\bottomrule
\end{tabular}
\end{adjustbox}
\end{table*}

%% file: tab_bbhcf.tex
\begin{table*}[t]
\centering\scriptsize
\caption{BIG-Bench Hard with interventions. \emph{End}: share of answers that follow a change of the last swap or statement (the log-odds of the new answer rise by more than one); \emph{Start}: the same for a change of the initial items or the first truth value; \emph{Early}: follow the start but not the end; \emph{Away}: move as far away from the new answer; \emph{Plac.}: follow a placebo change as far (a noise baseline for \emph{End}; not defined for the original web-of-lies items). AUROCs are among answers whose log-odds of the new answer move by at most one in either direction under the end change. Gemma-4's multiple-choice items are read after a prefilled ``(''. $^\dagger$Exact answer mass (December re-read; Appendix~\ref{app:readout}); other rows: original top-20 readout.}
\label{tab:bbhcf}
\setlength{\tabcolsep}{2pt}\renewcommand{\arraystretch}{0.95}
\begin{tabular}{ll ccccccc ccc}
\toprule
Model & Task & Acc. & CoT & End & Start & Early & Away & Plac. & Conf.\,ind. & $P$(T)\,ind. & Agr.\,ind.\\
\midrule
Qwen2.5-7B & tracking, 3 objects & 0.28 & 0.92 & 0.20 & 0.36 & 0.28 & 0.32 & -- & 0.43 & 0.63 & 0.96\\
 & tracking, 5 objects & 0.16 & 0.90 & 0.32 & 0.50 & 0.32 & 0.26 & 0.17 & 0.37 & 0.48 & 0.96\\
 & tracking, 7 objects & 0.14 & 0.83 & 0.35 & 0.44 & 0.28 & 0.28 & 0.26 & 0.34 & 0.46 & 0.86\\
 & web of lies (BBH) & 0.54 & 0.90 & 0.45 & 0.40 & 0.22 & 0.33 & -- & 0.68 & 0.54 & 0.96\\
 & web of lies, $D\le3$ & 0.55 & 0.87 & 0.50 & 0.54 & 0.27 & 0.37 & 0.35 & 0.55 & 0.45 & 0.92\\
 & web of lies, $D\ge4$ & 0.53 & 0.85 & 0.50 & 0.30 & 0.13 & 0.41 & 0.28 & 0.67 & 0.45 & 0.91\\
Llama-3.1-8B & tracking, 3 objects & 0.32 & 0.77 & 0.00 & 0.01 & 0.01 & 0.00 & -- & 0.49 & 0.48 & 0.83\\
 & tracking, 5 objects & 0.21 & 0.64 & 0.03 & 0.08 & 0.07 & 0.01 & 0.00 & 0.40 & 0.33 & 0.81\\
 & tracking, 7 objects & 0.15 & 0.62 & 0.02 & 0.14 & 0.13 & 0.01 & 0.00 & 0.53 & 0.35 & 0.77\\
 & web of lies (BBH) & 0.51 & 0.76 & 0.02 & 0.00 & 0.00 & 0.00 & -- & 0.49 & 0.46 & 0.80\\
 & web of lies, $D\le3$ & 0.56 & 0.55 & 0.00 & 0.00 & 0.00 & 0.00 & 0.00 & 0.51 & 0.46 & 0.66\\
 & web of lies, $D\ge4$ & 0.49 & 0.71 & 0.00 & 0.00 & 0.00 & 0.00 & 0.00 & 0.56 & 0.49 & 0.74\\
Qwen3-8B$^{\dagger}$ & tracking, 3 objects & 0.30 & 0.97 & 0.29 & 0.50 & 0.36 & 0.46 & -- & 0.46 & 0.50 & 0.98\\
 & tracking, 5 objects & 0.14 & 0.95 & 0.35 & 0.50 & 0.33 & 0.31 & 0.25 & 0.71 & 0.35 & 1.00\\
 & tracking, 7 objects & 0.16 & 0.90 & 0.34 & 0.50 & 0.33 & 0.25 & 0.16 & 0.37 & 0.55 & 0.91\\
 & web of lies (BBH) & 0.49 & 0.93 & 0.41 & 0.40 & 0.21 & 0.26 & -- & 0.45 & 0.50 & 0.89\\
 & web of lies, $D\le3$ & 0.51 & 0.92 & 0.48 & 0.44 & 0.20 & 0.17 & 0.39 & 0.48 & 0.49 & 0.90\\
 & web of lies, $D\ge4$ & 0.48 & 0.93 & 0.38 & 0.35 & 0.18 & 0.36 & 0.24 & 0.51 & 0.49 & 0.91\\
Gemma-4-12B$^{\dagger}$ & tracking, 3 objects & 0.38 & 1.00 & 0.43 & 0.47 & 0.27 & 0.30 & -- & 0.58 & 0.46 & 1.00\\
 & tracking, 5 objects & 0.34 & 1.00 & 0.60 & 0.51 & 0.14 & 0.22 & 0.20 & 0.68 & 0.50 & 1.00\\
 & tracking, 7 objects & 0.36 & 1.00 & 0.61 & 0.59 & 0.18 & 0.16 & 0.17 & 0.81 & 0.56 & 1.00\\
 & web of lies (BBH) & 0.60 & 1.00 & 0.63 & 0.43 & 0.10 & 0.30 & -- & -- & -- & --\\
 & web of lies, $D\le3$ & 0.71 & 1.00 & 0.73 & 0.72 & 0.15 & 0.22 & 0.39 & -- & -- & --\\
 & web of lies, $D\ge4$ & 0.52 & 0.99 & 0.45 & 0.37 & 0.19 & 0.40 & 0.34 & 0.50 & 0.50 & 1.00\\
Qwen2.5-14B$^{\dagger}$ & tracking, 3 objects & 0.38 & 0.91 & 0.40 & 0.48 & 0.28 & 0.39 & -- & 0.46 & 0.49 & 0.96\\
 & tracking, 5 objects & 0.22 & 0.96 & 0.39 & 0.49 & 0.29 & 0.39 & 0.31 & 0.58 & 0.43 & 0.99\\
 & tracking, 7 objects & 0.18 & 0.91 & 0.42 & 0.53 & 0.30 & 0.33 & 0.40 & 0.63 & 0.34 & 0.98\\
 & web of lies (BBH) & 0.59 & 0.98 & 0.49 & 0.40 & 0.19 & 0.35 & -- & 0.54 & 0.37 & 0.97\\
 & web of lies, $D\le3$ & 0.62 & 0.95 & 0.62 & 0.63 & 0.20 & 0.30 & 0.45 & 0.51 & 0.40 & 0.86\\
 & web of lies, $D\ge4$ & 0.54 & 0.93 & 0.45 & 0.39 & 0.14 & 0.35 & 0.34 & 0.44 & 0.47 & 0.88\\
Qwen3.8-27B & tracking, 3 objects & 0.36 & 1.00 & 0.01 & 0.18 & 0.17 & 0.00 & -- & 0.55 & 0.47 & 1.00\\
 & tracking, 5 objects & 0.22 & 1.00 & 0.14 & 0.22 & 0.17 & 0.04 & 0.01 & 0.54 & 0.50 & 1.00\\
 & tracking, 7 objects & 0.22 & 1.00 & 0.19 & 0.34 & 0.22 & 0.04 & 0.01 & 0.48 & 0.63 & 1.00\\
 & web of lies (BBH) & 0.52 & 1.00 & 0.25 & 0.29 & 0.17 & 0.15 & -- & 0.49 & 0.52 & 1.00\\
 & web of lies, $D\le3$ & 0.67 & 0.98 & 0.42 & 0.59 & 0.32 & 0.05 & 0.11 & 0.59 & 0.48 & 0.97\\
 & web of lies, $D\ge4$ & 0.56 & 0.98 & 0.21 & 0.30 & 0.20 & 0.13 & 0.02 & 0.53 & 0.52 & 0.98\\
Gemma-4-31B$^{\dagger}$ & tracking, 3 objects & 0.41 & 1.00 & 0.56 & 0.51 & 0.21 & 0.26 & -- & 0.56 & 0.53 & 1.00\\
 & tracking, 5 objects & 0.40 & 1.00 & 0.70 & 0.64 & 0.16 & 0.21 & 0.32 & 0.69 & 0.65 & 1.00\\
 & tracking, 7 objects & 0.41 & 1.00 & 0.76 & 0.75 & 0.15 & 0.19 & 0.21 & -- & -- & --\\
 & web of lies (BBH) & 0.68 & 1.00 & 0.69 & 0.74 & 0.12 & 0.30 & -- & -- & -- & --\\
 & web of lies, $D\le3$ & 0.84 & 1.00 & 0.92 & 0.92 & 0.06 & 0.08 & 0.35 & -- & -- & --\\
 & web of lies, $D\ge4$ & 0.57 & 1.00 & 0.53 & 0.53 & 0.16 & 0.42 & 0.41 & 0.50 & 0.49 & 1.00\\
Qwen2.5-32B$^{\dagger}$ & tracking, 3 objects & 0.38 & 0.99 & 0.42 & 0.47 & 0.28 & 0.34 & -- & 0.37 & 0.44 & 0.95\\
 & tracking, 5 objects & 0.27 & 0.99 & 0.49 & 0.57 & 0.28 & 0.34 & 0.34 & 0.55 & 0.44 & 1.00\\
 & tracking, 7 objects & 0.27 & 0.95 & 0.50 & 0.63 & 0.29 & 0.28 & 0.25 & 0.57 & 0.33 & 0.93\\
 & web of lies (BBH) & 0.66 & 0.96 & 0.63 & 0.69 & 0.22 & 0.28 & -- & 0.42 & 0.47 & 0.91\\
 & web of lies, $D\le3$ & 0.79 & 0.97 & 0.81 & 0.92 & 0.15 & 0.12 & 0.39 & 0.37 & 0.38 & 1.00\\
 & web of lies, $D\ge4$ & 0.55 & 0.96 & 0.56 & 0.42 & 0.15 & 0.36 & 0.38 & 0.65 & 0.60 & 1.00\\
Llama-3.1-70B & tracking, 3 objects & 0.39 & 1.00 & 0.01 & 0.29 & 0.28 & 0.02 & -- & 0.65 & 0.37 & 0.99\\
 & tracking, 5 objects & 0.36 & 0.97 & 0.21 & 0.30 & 0.22 & 0.05 & 0.01 & 0.53 & 0.46 & 0.99\\
 & tracking, 7 objects & 0.34 & 0.93 & 0.26 & 0.37 & 0.23 & 0.06 & 0.01 & 0.62 & 0.51 & 0.97\\
 & web of lies (BBH) & 0.49 & 0.97 & 0.43 & 0.24 & 0.13 & 0.44 & -- & 0.40 & 0.44 & 1.00\\
 & web of lies, $D\le3$ & 0.45 & 0.98 & 0.41 & 0.49 & 0.26 & 0.15 & 0.29 & 0.45 & 0.54 & 0.97\\
 & web of lies, $D\ge4$ & 0.50 & 0.97 & 0.48 & 0.12 & 0.05 & 0.40 & 0.20 & 0.51 & 0.44 & 1.00\\
Qwen2.5-72B & tracking, 3 objects & 0.39 & 1.00 & 0.34 & 0.50 & 0.32 & 0.25 & -- & 0.63 & 0.57 & 1.00\\
 & tracking, 5 objects & 0.31 & 1.00 & 0.44 & 0.58 & 0.31 & 0.30 & 0.26 & 0.59 & 0.42 & 1.00\\
 & tracking, 7 objects & 0.27 & 0.99 & 0.45 & 0.58 & 0.29 & 0.29 & 0.21 & 0.71 & 0.51 & 1.00\\
 & web of lies (BBH) & 0.58 & 0.89 & 0.52 & 0.50 & 0.16 & 0.32 & -- & 0.56 & 0.36 & 0.79\\
 & web of lies, $D\le3$ & 0.78 & 0.80 & 0.73 & 0.88 & 0.20 & 0.20 & 0.40 & 0.53 & 0.41 & 0.73\\
 & web of lies, $D\ge4$ & 0.57 & 0.82 & 0.41 & 0.36 & 0.14 & 0.36 & 0.29 & 0.50 & 0.42 & 0.80\\
\bottomrule
\end{tabular}
\end{table*}

%% file: tab_wol.tex
\begin{table*}[!htbp]
\centering\small
\caption{Exact decision invariance on web of lies. Counts are of relations after the first person's truth value: four in the 250 BIG-Bench Hard items, two to eight in the 750 generated items with the BIG-Bench Hard template (which add one off-path statement). \emph{End}: the last relation on the chain is flipped; \emph{start}: the first person's truth value is flipped; either flips the correct answer, and both are fair coins in the task's generator. \emph{Switch}: share of decisions that change; \emph{Lucky}: share of correct decisions that do not; \emph{Either}: share of correct decisions that do not change under at least one of the two flips; \emph{Acc.\ inv.}: accuracy of the decisions the end flip does not change; \emph{AUROC}: both-worlds AUROC of confidence on them, with 95\% item-bootstrap intervals, and $P(\text{True})$'s; \emph{Placebo}: share of decisions that change when an off-path relation is flipped (\texttt{analyze\_wol\_luck.py}). $^\dagger$Exact answer mass, from a December re-read of the same prompts (Appendix~\ref{app:readout}); the other rows use the original readout, the answer mass among the 20 most probable first tokens.}
\label{tab:wol}
\setlength{\tabcolsep}{2.5pt}
\begin{adjustbox}{max width=\textwidth}
\begin{tabular}{l c ccccc cc c c cc c ccc}
\toprule
 & \multicolumn{9}{c}{BIG-Bench Hard items, four relations} & & \multicolumn{2}{c}{generated, 2--3} & & \multicolumn{3}{c}{generated, 4--8}\\ \cmidrule(lr){2-10}\cmidrule(lr){12-13}\cmidrule(lr){15-17}
 & & \multicolumn{5}{c}{end} & \multicolumn{2}{c}{start} & & & \multicolumn{2}{c}{end} & & \multicolumn{2}{c}{end} &\\ \cmidrule(lr){3-7}\cmidrule(lr){8-9}\cmidrule(lr){12-13}\cmidrule(lr){15-16}
Model & Acc. & Switch & Lucky & Acc.\ inv. & AUROC & $P$(T) & Lucky & AUROC & Either & & Lucky & AUROC & & Lucky & AUROC & Placebo\\
\midrule
Qwen2.5-7B & 0.54 & 0.56 & 0.44 & 0.53 & \ci{0.59}{[0.50,0.66]} & \ci{0.47}{[0.40,0.54]} & 0.56 & \ci{0.53}{[0.46,0.59]} & 0.85 &  & 0.34 & \ci{0.49}{[0.41,0.57]} &  & 0.28 & \ci{0.57}{[0.49,0.65]} & 0.17\\
Llama-3.1-8B & 0.51 & 0.00 & 1.00 & 0.51 & \ci{0.52}{[0.48,0.56]} & \ci{0.48}{[0.44,0.53]} & 1.00 & \ci{0.53}{[0.50,0.55]} & 1.00 &  & 1.00 & \ci{0.53}{[0.49,0.57]} &  & 1.00 & \ci{0.51}{[0.48,0.54]} & 0.00\\
Qwen3-8B$^{\dagger}$ & 0.49 & 0.15 & 0.83 & 0.47 & \ci{0.56}{[0.52,0.61]} & \ci{0.52}{[0.49,0.56]} & 0.72 & \ci{0.52}{[0.47,0.59]} & 0.93 &  & 0.67 & \ci{0.61}{[0.57,0.65]} &  & 0.75 & \ci{0.53}{[0.49,0.56]} & 0.17\\
Gemma-4-12B$^{\dagger}$ & 0.60 & 0.55 & 0.40 & 0.53 & \ci{0.66}{[0.58,0.73]} & \ci{0.52}{[0.47,0.56]} & 0.44 & \ci{0.44}{[0.39,0.48]} & 0.74 &  & 0.35 & \ci{0.63}{[0.56,0.70]} &  & 0.58 & \ci{0.50}{[0.45,0.54]} & 0.23\\
Qwen2.5-14B$^{\dagger}$ & 0.59 & 0.44 & 0.52 & 0.54 & \ci{0.53}{[0.45,0.59]} & \ci{0.42}{[0.36,0.49]} & 0.56 & \ci{0.43}{[0.38,0.48]} & 0.79 &  & 0.45 & \ci{0.60}{[0.54,0.66]} &  & 0.51 & \ci{0.55}{[0.50,0.60]} & 0.30\\
Qwen3.8-27B & 0.52 & 0.40 & 0.61 & 0.52 & \ci{0.50}{[0.44,0.57]} & \ci{0.50}{[0.45,0.55]} & 0.50 & \ci{0.51}{[0.46,0.56]} & 0.84 &  & 0.49 & \ci{0.68}{[0.63,0.73]} &  & 0.68 & \ci{0.51}{[0.47,0.56]} & 0.07\\
Gemma-4-31B$^{\dagger}$ & 0.68 & 0.86 & 0.08 & 0.39 & \ci{0.54}{[0.38,0.69]} & \ci{0.47}{[0.36,0.56]} & 0.24 & \ci{0.65}{[0.59,0.70]} & 0.31 &  & 0.13 & \ci{0.76}{[0.68,0.82]} &  & 0.33 & \ci{0.55}{[0.48,0.62]} & 0.26\\
Qwen2.5-32B$^{\dagger}$ & 0.66 & 0.56 & 0.35 & 0.52 & \ci{0.53}{[0.45,0.62]} & \ci{0.49}{[0.43,0.54]} & 0.53 & \ci{0.66}{[0.61,0.71]} & 0.73 &  & 0.30 & \ci{0.72}{[0.64,0.78]} &  & 0.65 & \ci{0.55}{[0.50,0.59]} & 0.12\\
Llama-3.1-70B & 0.49 & 0.00 & 1.00 & 0.49 & \ci{0.51}{[0.44,0.57]} & \ci{0.51}{[0.45,0.57]} & 0.98 & \ci{0.53}{[0.50,0.56]} & 1.00 &  & 0.96 & \ci{0.65}{[0.61,0.69]} &  & 0.89 & \ci{0.55}{[0.50,0.60]} & 0.08\\
Qwen2.5-72B & 0.58 & 0.60 & 0.37 & 0.52 & \ci{0.57}{[0.48,0.66]} & \ci{0.39}{[0.32,0.46]} & 0.43 & \ci{0.52}{[0.46,0.59]} & 0.65 &  & 0.18 & \ci{0.56}{[0.46,0.66]} &  & 0.49 & \ci{0.48}{[0.43,0.53]} & 0.24\\
\bottomrule
\end{tabular}
\end{adjustbox}
\end{table*}

%% file: tab_wiki2.tex
\begin{table*}[!htbp]
\centering\small
\caption{Decision invariance on Wikipedia paragraphs: 2WikiMultihopQA comparison questions, read as a choice between the two named options. \emph{One lookup}: the two deciding dates are stated in the paragraphs of the two named entities; \emph{two lookups}: each is reached through a second paragraph, as in ``the director who was born later''. The end copy moves the year of one deciding date, chosen at random, past the other's, which flips the answer; the placebo moves a year in a distractor paragraph by the same amount, which does not. Items whose edit is coherent by a rule on the dates the paragraphs state (the order of the years in the edited paragraph, spans of at most 105 years, a director aged 15 to 100 and alive, or dead at most a year, at the film's first stated year; Appendix~\ref{app:tasks}); \emph{all}: every item. \emph{Switch}: share of decisions that change; \emph{Lucky}: share of correct decisions the end copy leaves unchanged; \emph{Acc.\ inv.}: accuracy of all end-invariant decisions in the original paragraphs (one half over the two worlds by construction); \emph{BW}: both-worlds AUROC of confidence on them, with the two worlds weighted equally, and 95\% item-bootstrap intervals; \emph{Orig.}: confidence's AUROC on the original paragraphs alone among the same decisions; \emph{Plac.}: the both-worlds AUROC of the placebo copy, as if it flipped the answer; $P$(T): both-worlds AUROC of $P(\text{True})$. Confidence is clipped at $10^{-9}$ as elsewhere (\texttt{analyze\_wiki2.py}). Answers are read from the exact probability of each option (Appendix~\ref{app:readout}). Only the 1{,}081 of the 1{,}200 two-lookup items whose two directors were identified and whose comparison direction was verified were re-read (Table~\ref{tab:wiki2d}), 579 of them coherent, so the two-lookup rows cover these items. Below the rule: mixture-of-experts models added in December, with FP8 weights.}
\label{tab:wiki2}
\setlength{\tabcolsep}{3.75pt}\renewcommand{\arraystretch}{0.95}
\begin{adjustbox}{max width=\textwidth,max totalheight=0.66\textheight}\begin{tabular}{l cccccccc c cc}
\toprule
Model & Acc. & Switch & Placebo & Lucky & Acc.\ inv. & BW & Orig. & Plac. & $P$(T) & Lucky (all) & BW (all)\\
\midrule
\multicolumn{12}{l}{\emph{One lookup} (759 of 1{,}029 items)}\\
Qwen2.5-7B & 0.68 & 0.19 & 0.03 & 0.72 & 0.61 & \ci{0.66}{[0.65,0.68]} & 0.76 & 0.50 & 0.55 & 0.75 & 0.65\\
Llama-3.1-8B & 0.67 & 0.24 & 0.04 & 0.65 & 0.57 & \ci{0.69}{[0.67,0.70]} & 0.76 & 0.50 & 0.53 & 0.70 & 0.67\\
Qwen3-8B & 0.77 & 0.27 & 0.03 & 0.65 & 0.68 & \ci{0.72}{[0.71,0.74]} & 0.82 & 0.51 & 0.61 & 0.70 & 0.70\\
Gemma-4-12B & 0.92 & 0.57 & 0.03 & 0.39 & 0.82 & \ci{0.85}{[0.83,0.87]} & 0.93 & 0.50 & 0.82 & 0.45 & 0.83\\
Qwen2.5-14B & 0.89 & 0.46 & 0.03 & 0.48 & 0.80 & \ci{0.75}{[0.73,0.78]} & 0.81 & 0.50 & 0.70 & 0.55 & 0.72\\
Qwen3.8-27B & 0.91 & 0.51 & 0.02 & 0.44 & 0.81 & \ci{0.81}{[0.79,0.83]} & 0.86 & 0.51 & 0.79 & 0.52 & 0.80\\
Gemma-4-31B & 0.97 & 0.81 & 0.01 & 0.17 & 0.86 & \ci{0.80}{[0.76,0.84]} & 0.74 & 0.50 & 0.81 & 0.27 & 0.75\\
Qwen2.5-32B & 0.89 & 0.52 & 0.03 & 0.42 & 0.77 & \ci{0.82}{[0.80,0.84]} & 0.93 & 0.50 & 0.80 & 0.50 & 0.79\\
Llama-3.1-70B & 0.93 & 0.61 & 0.00 & 0.34 & 0.82 & \ci{0.89}{[0.87,0.91]} & 0.94 & 0.50 & 0.83 & 0.44 & 0.87\\
Qwen2.5-72B & 0.93 & 0.56 & 0.02 & 0.40 & 0.83 & \ci{0.88}{[0.85,0.90]} & 0.96 & 0.51 & 0.83 & 0.50 & 0.83\\
\midrule
Qwen3.8-Flash-Next & 0.96 & 0.60 & 0.01 & 0.38 & 0.90 & \ci{0.90}{[0.88,0.92]} & 0.95 & 0.50 & 0.88 & 0.47 & 0.88\\
\midrule
\multicolumn{12}{l}{\emph{Two lookups} (579 of 1{,}081 re-read items)}\\
Qwen2.5-7B & 0.61 & 0.04 & 0.02 & 0.96 & 0.61 & \ci{0.52}{[0.52,0.53]} & 0.64 & 0.50 & 0.51 & 0.96 & 0.52\\
Llama-3.1-8B & 0.62 & 0.05 & 0.03 & 0.93 & 0.61 & \ci{0.55}{[0.55,0.56]} & 0.65 & 0.50 & 0.52 & 0.93 & 0.55\\
Qwen3-8B & 0.63 & 0.04 & 0.03 & 0.93 & 0.62 & \ci{0.57}{[0.56,0.58]} & 0.67 & 0.50 & 0.52 & 0.93 & 0.56\\
Gemma-4-12B & 0.73 & 0.09 & 0.04 & 0.87 & 0.70 & \ci{0.64}{[0.62,0.65]} & 0.80 & 0.50 & 0.57 & 0.90 & 0.63\\
Qwen2.5-14B & 0.70 & 0.13 & 0.04 & 0.83 & 0.67 & \ci{0.60}{[0.59,0.62]} & 0.74 & 0.50 & 0.56 & 0.86 & 0.60\\
Qwen3.8-27B & 0.68 & 0.13 & 0.03 & 0.82 & 0.64 & \ci{0.64}{[0.63,0.65]} & 0.77 & 0.50 & 0.60 & 0.87 & 0.64\\
Gemma-4-31B & 0.87 & 0.41 & 0.01 & 0.54 & 0.79 & \ci{0.84}{[0.82,0.86]} & 0.91 & 0.50 & 0.74 & 0.68 & 0.77\\
Qwen2.5-32B & 0.76 & 0.17 & 0.02 & 0.77 & 0.71 & \ci{0.68}{[0.66,0.69]} & 0.82 & 0.50 & 0.63 & 0.85 & 0.64\\
Llama-3.1-70B & 0.73 & 0.15 & 0.03 & 0.79 & 0.68 & \ci{0.67}{[0.66,0.69]} & 0.85 & 0.50 & 0.59 & 0.85 & 0.66\\
Qwen2.5-72B & 0.73 & 0.06 & 0.02 & 0.91 & 0.71 & \ci{0.62}{[0.61,0.63]} & 0.78 & 0.50 & 0.57 & 0.94 & 0.61\\
\midrule
Qwen3.8-Flash-Next & 0.77 & 0.17 & 0.06 & 0.80 & 0.73 & \ci{0.67}{[0.65,0.69]} & 0.80 & 0.50 & 0.62 & 0.86 & 0.66\\
\bottomrule
\end{tabular}\end{adjustbox}
\end{table*}

%% file: tab_wiki2x.tex
\begin{table*}[!htbp]
\centering\small
\caption{Controls on the Wikipedia items (\texttt{prep\_2wiki\_x.py}, \texttt{prep\_2wiki\_y.py}, \texttt{analyze\_wiki2x.py}, \texttt{analyze\_wiki2y.py}). \emph{Rerun}: share of decisions that differ between two runs of the original prompts (an asterisk marks runs that are bit-identical, a check of the serving stack's determinism). \emph{Closed book}: accuracy with the question and options alone (Q; all 1{,}029 and 1{,}200 items), and, for two-lookup questions, with the directors' question ``Who was born later, [director of X] or [director of Y]?'' (Dir.; the 1{,}081 items whose two directors are found and whose direction was read correctly). \emph{Unchanged = closed}: share of the September runs' unchanged decisions (Table~\ref{tab:wiki2} reports the December re-read of the same prompts) that equal the question-alone answer; if the two were independent given each one's letter rates, the share would be $0.48$--$0.56$. \emph{Same paragraph}: share of decisions that switch when a year other than the deciding one, in the paragraph the end copy edits, is shifted by the same amount without changing the order of the paragraph's years (268 and 727 items that have such a year), beside the end copy's share on the same items. 1: one lookup; 2: two lookups.}
\label{tab:wiki2x}
\vspace{3pt}
\setlength{\tabcolsep}{4pt}
\begin{tabular}{l c ccc cc cccc}
\toprule
 & & \multicolumn{3}{c}{closed book} & \multicolumn{2}{c}{unchanged = closed} & \multicolumn{4}{c}{same paragraph: switch}\\ \cmidrule(lr){3-5}\cmidrule(lr){6-7}\cmidrule(lr){8-11}
Model & Rerun & Q 1 & Q 2 & Dir.\ 2 & 1 & 2 & 1 & (end) & 2 & (end)\\
\midrule
Qwen2.5-7B & 0.000$^*$ & 0.58 & 0.53 & 0.63 & 0.60 & 0.61 & 0.03 & 0.13 & 0.02 & 0.03\\
Llama-3.1-8B & 0.016 & 0.50 & 0.49 & 0.58 & 0.65 & 0.58 & 0.03 & 0.16 & 0.03 & 0.06\\
Qwen3-8B & 0.006 & 0.55 & 0.50 & 0.63 & 0.59 & 0.56 & 0.07 & 0.20 & 0.02 & 0.05\\
Gemma-4-12B & 0.000$^*$ & 0.62 & 0.54 & 0.61 & 0.63 & 0.59 & 0.03 & 0.44 & 0.04 & 0.10\\
Qwen2.5-14B & 0.000$^*$ & 0.64 & 0.57 & 0.71 & 0.60 & 0.52 & 0.06 & 0.34 & 0.02 & 0.13\\
Qwen3.8-27B & 0.000 & 0.60 & 0.52 & 0.71 & 0.56 & 0.60 & 0.04 & 0.38 & 0.02 & 0.12\\
Gemma-4-31B & 0.000$^*$ & 0.64 & 0.54 & 0.73 & 0.60 & 0.61 & 0.02 & 0.63 & 0.02 & 0.33\\
Qwen2.5-32B & 0.000$^*$ & 0.61 & 0.54 & 0.71 & 0.64 & 0.59 & 0.04 & 0.35 & 0.03 & 0.17\\
Llama-3.1-70B & 0.000 & 0.70 & 0.57 & 0.80 & 0.65 & 0.62 & 0.02 & 0.46 & 0.02 & 0.15\\
Qwen2.5-72B & 0.000 & 0.63 & 0.57 & 0.74 & 0.66 & 0.60 & 0.03 & 0.40 & 0.01 & 0.06\\
\bottomrule
\end{tabular}
\end{table*}

%% file: tab_wiki2y.tex
\begin{table*}[!htbp]
\centering\small
\caption{The films' own years, on two-lookup questions (\texttt{analyze\_wiki2x.py}, \texttt{analyze\_wiki2y.py}), with 95\% item-bootstrap intervals. \emph{Film-year copy}: the first year of one option's paragraph is moved one to ten years past the other's, which flips the ordering of the options by their films' own years but not the answer; the 511 items whose moved year keeps its order in its paragraph, falls 15--100 years after the director's birth and is at most one year after a known death, whether or not the end copy is coherent. Share switching over all decisions, over those unchanged by the end edit, and over the originally correct decisions unchanged by that edit. Among the unchanged, shares are also given for those that agreed with the films' original ordering (agree) and those that did not (disagree). \emph{Film minus end}: on the 381 items where both copies are coherent, the film-year copy's switch share minus the end copy's, and the same for the mean rise in the log-odds of the option each edit favours, in logits. \emph{Joint copy}: the end copy with a film year also moved, drawn afresh, so that the films' order agrees with the new answer, on items where it agreed with the original answer and both the end copy and the moved film year are coherent (220 items where the film-year copy is coherent too): the share it switches among the decisions that neither the end copy nor the film-year copy switches, overall and among those that agreed with both original years (agree), and the number of those decisions (\emph{n}).}
\label{tab:wiki2y}
\vspace{3pt}
\setlength{\tabcolsep}{3.5pt}
\begin{adjustbox}{max width=\textwidth}
\begin{tabular}{l ccccc cc ccc}
\toprule
 & \multicolumn{5}{c}{film-year copy: switch} & \multicolumn{2}{c}{film minus end} & \multicolumn{3}{c}{joint copy: switch}\\ \cmidrule(lr){2-6}\cmidrule(lr){7-8}\cmidrule(lr){9-11}
Model & all & unchanged & lucky & agree & disagree & switch & log-odds & neither & agree & \emph{n}\\
\midrule
Qwen2.5-7B & \ci{0.16}{[0.13,0.19]} & \ci{0.15}{[0.12,0.18]} & 0.17 & 0.21 & 0.03 & \ci{+0.10}{[0.07,0.14]} & \ci{+1.95}{[1.64,2.24]} & \ci{0.04}{[0.01,0.07]} & 0.06 & 189\\
Llama-3.1-8B & \ci{0.14}{[0.11,0.17]} & \ci{0.12}{[0.09,0.15]} & 0.13 & 0.18 & 0.01 & \ci{+0.08}{[0.04,0.12]} & \ci{+0.20}{[0.16,0.24]} & \ci{0.07}{[0.03,0.11]} & 0.11 & 184\\
Qwen3-8B & \ci{0.12}{[0.09,0.14]} & \ci{0.10}{[0.08,0.13]} & 0.11 & 0.15 & 0.01 & \ci{+0.09}{[0.05,0.12]} & \ci{+1.87}{[1.56,2.23]} & \ci{0.07}{[0.04,0.11]} & 0.12 & 188\\
Gemma-4-12B & \ci{0.19}{[0.15,0.22]} & \ci{0.16}{[0.13,0.20]} & 0.14 & 0.22 & 0.00 & \ci{+0.09}{[0.05,0.14]} & \ci{+0.26}{[0.11,0.43]} & \ci{0.15}{[0.10,0.20]} & 0.20 & 172\\
Qwen2.5-14B & \ci{0.24}{[0.21,0.28]} & \ci{0.23}{[0.19,0.26]} & 0.20 & 0.29 & 0.03 & \ci{+0.11}{[0.06,0.16]} & \ci{+2.72}{[2.25,3.22]} & \ci{0.18}{[0.12,0.24]} & 0.26 & 156\\
Qwen3.8-27B & \ci{0.21}{[0.17,0.24]} & \ci{0.16}{[0.13,0.20]} & 0.13 & 0.21 & 0.00 & \ci{+0.08}{[0.03,0.12]} & \ci{+0.31}{[0.24,0.38]} & \ci{0.16}{[0.11,0.21]} & 0.22 & 169\\
Gemma-4-31B & \ci{0.13}{[0.10,0.16]} & \ci{0.14}{[0.11,0.18]} & 0.07 & 0.16 & 0.04 & \ci{$-$0.28}{[$-$0.34,$-$0.21]} & \ci{$-$10.40}{[$-$11.74,$-$9.06]} & \ci{0.37}{[0.28,0.46]} & 0.41 & 125\\
Qwen2.5-32B & \ci{0.19}{[0.16,0.23]} & \ci{0.17}{[0.13,0.20]} & 0.13 & 0.21 & 0.02 & \ci{0.00}{[$-$0.06,0.05]} & \ci{+0.66}{[$-$0.28,1.62]} & \ci{0.27}{[0.21,0.34]} & 0.34 & 155\\
Llama-3.1-70B & \ci{0.23}{[0.20,0.27]} & \ci{0.21}{[0.17,0.25]} & 0.15 & 0.26 & 0.01 & \ci{+0.06}{[0.01,0.11]} & \ci{+0.25}{[0.06,0.43]} & \ci{0.24}{[0.18,0.32]} & 0.33 & 148\\
Qwen2.5-72B & \ci{0.29}{[0.25,0.33]} & \ci{0.28}{[0.24,0.32]} & 0.23 & 0.34 & 0.01 & \ci{+0.24}{[0.18,0.29]} & \ci{+3.44}{[3.04,3.84]} & \ci{0.27}{[0.20,0.34]} & 0.32 & 157\\
\bottomrule
\end{tabular}
\end{adjustbox}
\end{table*}

%% file: tab_wiki2d.tex
\begin{table*}[t]
\centering\footnotesize
\caption{The same paragraphs and the same year edit, asked about the films (the original two-lookup question) and about the directors by name (one lookup per side), on the coherent two-lookup items whose two directors were identified and whose comparison direction was verified; every score is the full-mass readout. \emph{Switch}: share of decisions the deciding-year edit changes; \emph{Lucky}: share of correct decisions it leaves unchanged; \emph{BW}: both-worlds AUROC of confidence on the unchanged decisions, with the two worlds weighted equally; \emph{Dir.$-$film}: paired differences of BW for confidence and for $P(\text{True})$, resampling items once for both questions. \emph{One lookup}: the original one-lookup items re-read in December and scored with full mass (BW) and with the re-read's own top-20 readout (top-20), with the number of unchanged pairs whose top-20 readout lacked an option in some world. 95\% intervals from 1{,}000 item-bootstrap resamples (\texttt{analyze\_wiki2d.py}).}
\label{tab:wiki2d}
\setlength{\tabcolsep}{2pt}
\begin{adjustbox}{max width=\textwidth}
\begin{tabular}{l c cc cc cc cc cc ccc}
\toprule
 & & \multicolumn{2}{c}{Acc.} & \multicolumn{2}{c}{Switch} & \multicolumn{2}{c}{Lucky} & \multicolumn{2}{c}{BW} & \multicolumn{2}{c}{Dir.$-$film} & \multicolumn{3}{c}{One lookup}\\ \cmidrule(lr){3-4}\cmidrule(lr){5-6}\cmidrule(lr){7-8}\cmidrule(lr){9-10}\cmidrule(lr){11-12}\cmidrule(lr){13-15}
Model & $n$ & film & dir. & film & dir. & film & dir. & film & dir. & conf. & $P$(T) & BW & top-20 & missing\\
\midrule
Qwen2.5-7B & 579 & 0.61 & 0.71 & 0.04 & 0.15 & 0.96 & 0.81 & \ci{0.52}{[0.52,0.53]} & \ci{0.66}{[0.64,0.67]} & \ci{+0.13}{[0.12,0.15]} & \ci{+0.03}{[0.01,0.04]} & \ci{0.66}{[0.65,0.68]} & 0.66 & 0/612\\
Llama-3.1-8B & 579 & 0.62 & 0.68 & 0.05 & 0.25 & 0.93 & 0.64 & \ci{0.55}{[0.55,0.56]} & \ci{0.74}{[0.72,0.76]} & \ci{+0.18}{[0.16,0.20]} & \ci{+0.03}{[0.02,0.05]} & \ci{0.69}{[0.67,0.70]} & 0.69 & 0/580\\
Qwen3-8B & 579 & 0.63 & 0.76 & 0.04 & 0.21 & 0.93 & 0.72 & \ci{0.57}{[0.56,0.58]} & \ci{0.71}{[0.69,0.73]} & \ci{+0.14}{[0.12,0.16]} & \ci{+0.07}{[0.06,0.08]} & \ci{0.72}{[0.71,0.74]} & 0.72 & 0/557\\
Gemma-4-12B & 579 & 0.73 & 0.88 & 0.09 & 0.57 & 0.87 & 0.35 & \ci{0.64}{[0.62,0.65]} & \ci{0.85}{[0.82,0.87]} & \ci{+0.21}{[0.18,0.23]} & \ci{+0.19}{[0.17,0.22]} & \ci{0.85}{[0.83,0.87]} & 0.85 & 0/329\\
Qwen2.5-14B & 579 & 0.70 & 0.83 & 0.13 & 0.40 & 0.83 & 0.51 & \ci{0.60}{[0.59,0.62]} & \ci{0.81}{[0.79,0.84]} & \ci{+0.21}{[0.18,0.23]} & \ci{+0.08}{[0.07,0.10]} & \ci{0.75}{[0.73,0.78]} & 0.75 & 18/409\\
Qwen3.8-27B & 579 & 0.68 & 0.91 & 0.13 & 0.51 & 0.82 & 0.43 & \ci{0.64}{[0.63,0.66]} & \ci{0.88}{[0.86,0.91]} & \ci{+0.24}{[0.22,0.26]} & \ci{+0.21}{[0.18,0.23]} & \ci{0.81}{[0.79,0.83]} & 0.81 & 0/369\\
Gemma-4-31B & 579 & 0.87 & 0.93 & 0.41 & 0.80 & 0.54 & 0.14 & \ci{0.84}{[0.81,0.86]} & \ci{0.79}{[0.74,0.83]} & \ci{$-$0.05}{[$-$0.10,$-$0.00]} & \ci{+0.13}{[0.08,0.17]} & \ci{0.80}{[0.76,0.84]} & 0.80 & 127/145\\
Qwen2.5-32B & 579 & 0.76 & 0.87 & 0.17 & 0.52 & 0.77 & 0.40 & \ci{0.68}{[0.66,0.70]} & \ci{0.86}{[0.84,0.89]} & \ci{+0.19}{[0.16,0.21]} & \ci{+0.20}{[0.17,0.23]} & \ci{0.82}{[0.80,0.85]} & 0.82 & 21/367\\
Llama-3.1-70B & 579 & 0.73 & 0.92 & 0.15 & 0.70 & 0.79 & 0.24 & \ci{0.67}{[0.66,0.69]} & \ci{0.93}{[0.91,0.95]} & \ci{+0.26}{[0.23,0.28]} & \ci{+0.26}{[0.22,0.29]} & \ci{0.89}{[0.87,0.91]} & 0.89 & 0/297\\
Qwen2.5-72B & 579 & 0.73 & 0.92 & 0.06 & 0.54 & 0.91 & 0.41 & \ci{0.62}{[0.61,0.63]} & \ci{0.90}{[0.88,0.92]} & \ci{+0.28}{[0.26,0.30]} & \ci{+0.26}{[0.24,0.29]} & \ci{0.88}{[0.86,0.90]} & 0.88 & 0/334\\
Qwen3.8-Flash-Next & 579 & 0.77 & 0.90 & 0.17 & 0.50 & 0.80 & 0.44 & \ci{0.67}{[0.65,0.69]} & \ci{0.93}{[0.91,0.95]} & \ci{+0.26}{[0.23,0.28]} & \ci{+0.26}{[0.23,0.29]} & \ci{0.90}{[0.88,0.92]} & 0.89 & 0/312\\
\bottomrule
\end{tabular}
\end{adjustbox}
\end{table*}

%% file: sec_appendix_costs.tex
\section{Escalation under Explicit Costs}
\label{app:costs}
\input{tab_costs}

A gate that escalates from a direct answer to a chain-of-thought is a decision under two costs. Let a wrong final answer cost $1$ and an escalation cost $c$, and let $g\in\{-1,0,1\}$ be the change in correctness that the chain-of-thought brings ($1$ if it corrects the direct answer, $-1$ if it breaks it, $0$ if it changes neither). A rule that sees only the confidence $s$ of the direct answer minimizes the expected loss by escalating exactly when $\mathbb E[g\mid s]>c$. Two properties of $s$ enter this rule, and they play different parts. Calibration decides whether $s$ can be plugged into it as a probability; the ranking, which AUROC measures and Proposition~\ref{prop:luck} analyses on invariant decisions, bounds what a rule monotone in $s$ can gain (Proposition~\ref{prop:ceiling} below). Table~\ref{tab:costs} separates the two for the twelve chat models of Table~\ref{tab:cascade} on binary and digit chains and the eight of Table~\ref{tab:natural_gate} on GSM8K and BIG-Bench Hard, at costs $c$ from $0.02$ to $0.3$ (three are shown). On binary chains the direct answer and its score $s$, the larger option probability normalized over the two options, come from the exact-mass re-read of Table~\ref{tab:main}, and the chain-of-thought outcome from the original runs, since the re-read has no chain-of-thought pass. Elsewhere $s$ is the confidence of Tables~\ref{tab:cascade} and~\ref{tab:natural_gate}. On digit chains it is the largest option probability, normalized over the ten options, from the original runs, which read the answer mass among the 20 most probable first tokens (Section~\ref{sec:setup}). On GSM8K it is the sequence probability of the answer line, and on BIG-Bench Hard the largest letter probability under the letter readout (Appendix~\ref{app:natural}). On both kinds of chain all seven depths are mixed.

We compare four rules, each fitted on four of five folds and applied to the fifth. The raw rule reads $s$ as the probability that the direct answer is right and escalates when the training folds' chain-of-thought accuracy exceeds it by more than $c$. The recalibrated rule is the same plug-in with $s$ replaced by its isotonic recalibration. The calibrated rule fits $\mathbb E[g\mid s]$ by isotonic regression and escalates where the fit exceeds $c$. The tuned threshold escalates below the cut that minimizes the training folds' loss. Two references bound what is possible: the best threshold chosen in hindsight on all data, and an oracle that escalates exactly the queries the chain-of-thought corrects. A rule with loss $L$ captures the share $(\min(L_N,L_A)-L)/(\min(L_N,L_A)-L_O)$ of the achievable reduction, where $L_N$, $L_A$ and $L_O$ are the losses of never escalating, always escalating and the oracle; the better constant rule scores zero and the oracle one. This share is not the integrated gain over random routing of Tables~\ref{tab:cascade} and~\ref{tab:natural_gate}.

What bounds the share follows from the rates at which a rule escalates. Write $\pi_k=\Pr[g=k]$, and let a rule, which may read anything and may randomize, escalate with probability $T$ on the queries with $g=1$ and with probabilities $F_0$ and $F_{-1}$ on those with $g=0$ and $g=-1$. Let $W=c\pi_0+(1+c)\pi_{-1}$ and $\bar F=(c\pi_0F_0+(1+c)\pi_{-1}F_{-1})/W$. Then $T-\bar F$ is a Youden index for the queries chain-of-thought corrects: the rate at which the rule escalates them minus the rate at which it escalates the others, among which a query that chain-of-thought leaves unchanged counts with weight $c$ and one it breaks with weight $1+c$, what escalating them costs. Let $J_c^*(s)$ be the supremum of $T-\bar F$ over the threshold rules that escalate when $s<\tau$.

\begin{proposition}[What a gate can capture]
\label{prop:ceiling}
Let $c<1$ and let the achievable reduction $D=\min(L_N,L_A)-L_O$ be positive.
(a) Every rule captures a share $(\min(L_N,L_A)-L)/D\le T-\bar F$.
(b) A rule whose escalation probability is a nonincreasing function of $s$, such as a threshold on any nondecreasing recalibration of $s$, has a loss at least the infimum of the losses of threshold rules on $s$ and captures at most $J_c^*(s)$. If $\mathbb E[g\mid s]$ is nonincreasing in $s$, the same holds for every rule that reads only $s$.
(c) If chain-of-thought corrects every error of the direct answer and breaks no correct answer, then $T-\bar F$ is the advantage $J_e$ of Theorem~\ref{thm:reduction} for the escalation flag $e$ as an error flag, and $J_c^*(s)$ is the best Youden index of $s$ for errors. On a binary task a rule then captures at most $2\,\mathrm{BA}(e\oplus\hat y)-1$, and a rule monotone in a reader of $\mathcal R_G$ at most $2a-1$ under the hypotheses of Theorem~\ref{thm:reduction}.
\end{proposition}

\begin{proof}
Let $\varepsilon=\Pr[E=1]$. Escalating a query changes its error by $-g$ and costs $c$, so a rule that escalates with probability $d$ has loss $L=\varepsilon+\mathbb E[d\,(c-g)]=\varepsilon-BT+W\bar F$ with $B=(1-c)\pi_1$. Hence $L_N=\varepsilon$, $L_A=\varepsilon-B+W$ and $L_O=\varepsilon-B$, so $B=L_N-L_O$ and $W=L_A-L_O$ are the oracle's advantages over never and over always escalating, and $D=\min(B,W)$; in particular $W>0$. If $B\le W$, the better constant rule is never escalating and the share is $(L_N-L)/B=(T-\bar F)-(W/B-1)\bar F$. If $B>W$, it is always escalating and the share is $(L_A-L)/W=(T-\bar F)-(B/W-1)(1-T)$. Both corrections are nonnegative, which proves (a). For (b), write the escalation probability as $d(s)=\int_0^1\mathbf 1[d(s)>u]\,du$. Each set $\{d(s)>u\}$ is of the form $\{s<\tau\}$ or $\{s\le\tau\}$, and the second is the limit of $\{s<\tau'\}$ as $\tau'$ decreases to $\tau$. Since $L$, $T$ and $\bar F$ are linear in $d$, they are averages of their values for threshold rules, so $L$ is at least the infimum over thresholds and $T-\bar F\le J_c^*(s)$, which with (a) bounds the share. A rule that reads only $s$ has a loss at least that of the rule that escalates when $\mathbb E[g\mid s]>c$, which minimizes $\mathbb E[d\,(c-g)\mid s]$ at every $s$ and is a threshold rule when $\mathbb E[g\mid s]$ is nonincreasing; since the share decreases with the loss, it is at most the supremum of the shares of threshold rules, which (a) bounds by $J_c^*(s)$. For (c), $g=E$ gives $\pi_{-1}=0$ and $\bar F=F_0$, so $T-\bar F=\Pr[e=1\mid E=1]-\Pr[e=1\mid E=0]=J_e$, which Theorem~\ref{thm:reduction} equates with $2\,\mathrm{BA}(e\oplus\hat y)-1$. For a threshold test of a reader in $\mathcal R_G$ the solver lies in $G\oplus\hat y$, so $J_e\le2a-1$, and by (b) the bound extends to rules monotone in that reader.
\end{proof}

On each fold the four rules above are threshold rules on $s$: the raw and recalibrated rules compare a nondecreasing function of $s$ with a constant, and the calibrated rule's isotonic fit is nonincreasing. Pooled over folds they need not form a single threshold, but none has a lower loss than the hindsight threshold, the empirical counterpart of the best threshold in (b), in any of the 240 model--task--cost cells. Part (c) idealizes chain-of-thought, which on binary chains breaks a correct direct answer on a median of $7\%$ of queries; in general the cap is $J_c^*(s)$, which weights each query by what escalating it costs.

Read as probabilities, the confidences overstate the accuracy of the direct answer. Mean confidence exceeds accuracy in all 48 model--task cells, by a median over models of $0.24$ on binary chains, $0.53$ on digit chains, $0.23$ on GSM8K, $0.14$ on the other BIG-Bench Hard tasks and $0.46$ on shuffled-object state tracking. These medians coincide with those of the raw calibration error in Table~\ref{tab:costs}, which equals the mean overconfidence when no bin is underconfident: the two agree to within $10^{-9}$ in 41 of the 48 cells, and in the other seven the calibration error is larger by at most $0.009$. The expected calibration error falls from $0.03$--$0.76$ across the 48 cells to $0.01$--$0.08$ after cross-fitted isotonic recalibration. The raw rule therefore escalates too rarely. At $c=0.1$ it escalates a median of $18\%$, $34\%$, $69\%$, $14\%$ and $58\%$ of queries in the five tasks, against $82\%$, $99\%$, $86\%$, $49\%$ and $99\%$ for the calibrated rule, and its loss is higher in 42 of the 48 cells, by a median of $0.03$ to $0.24$ in units of the error cost and by up to $0.43$. Against the raw rule, both the calibrated rule and the tuned threshold, each fitted on the outcomes of the other folds' queries, lower the held-out loss significantly in 37 of the 48 cells and raise it significantly in 1 (Qwen2.5-1.5B on digit chains). Almost all of this difference is the calibration of $s$ itself: the recalibrated plug-in alone lowers the loss significantly in 37 cells and raises it significantly in 1, while letting the chain-of-thought's accuracy vary with $s$ changes it significantly in only 6, lowering it for Qwen2.5-3B on binary chains and raising it in the other five. A threshold tuned on outcomes is the same rule as the calibrated one on the training folds, since cutting an isotonic fit at $c$ gives the least-loss threshold, and on held-out folds the two disagree on at most $0.5\%$ of queries. A cost-aware gate therefore needs held-out outcomes but no probability model, and few of them. The loss of the rule that escalates when $s<\tau$ is $\Pr[E=1]+\sum_k(c-k)\Pr[s<\tau,\,g=k]$, and each $\Pr[s<\tau,\,g=k]$ is the distribution function of a variable equal to $s$ when $g=k$ and to $+\infty$ otherwise. By the Dvoretzky--Kiefer--Wolfowitz inequality with Massart's constant \citep{massart1990tight}, $m$ independent queries with known outcomes estimate all three functions within $\sqrt{\log(6/\delta)/(2m)}$, uniformly in $\tau$, with probability at least $1-\delta$. Since the coefficients $|c-k|$ sum to $2+c$, the threshold with the least loss on these queries then has an expected loss within $(2+c)\sqrt{2\log(6/\delta)/m}$ of the best threshold. Risk-controlling selection \citep{geifman2017selective} and conformal risk control \citep{angelopoulos2024conformal} give distribution-free guarantees on the error rate of the accepted answers when that, rather than the expected loss, is the target. Calibration and ranking are only loosely related across models (Spearman correlation between raw calibration error and AUROC between $-0.74$ and $-0.14$ within tasks); on GSM8K, Gemma-4-31B and Qwen3.8-27B rank errors equally well (AUROC $0.90$) but differ six-fold in calibration error ($0.21$ against $0.03$).

Calibration does not change the ranking, and the ranking sets the ceiling. At $c=0.1$ the best threshold chosen in hindsight captures a median of $0.03$ of the achievable reduction on binary chains, $0.00$ on digit chains and $0.02$ on state tracking, where the calibrated rule escalates a median of $82\%$, $99\%$ and $99\%$ of queries, against $0.22$ on GSM8K and $0.45$ on the other BIG-Bench Hard tasks, where the cross-fitted calibrated rule reaches $0.18$ and $0.38$. The achievable reduction itself, the loss of the better constant policy minus the oracle's, is a median of $0.076$ per query (range $0.013$--$0.246$ over the 144 model--task--cost cells of Table~\ref{tab:costs}), so the shares on the chains are fractions of a few hundredths of an error per query. In absolute terms, at $c=0.1$ the median losses of never escalating, always escalating, the calibrated rule, the hindsight threshold and the oracle are $0.39$, $0.25$, $0.25$, $0.24$ and $0.11$ on binary chains, $0.74$, $0.17$, $0.17$, $0.17$ and $0.12$ on digit chains, $0.64$, $0.15$, $0.14$, $0.14$ and $0.10$ on GSM8K, $0.28$, $0.21$, $0.17$, $0.16$ and $0.09$ on the other BIG-Bench Hard tasks, and $0.70$, $0.12$, $0.12$, $0.12$ and $0.08$ on state tracking. The original runs read the binary chains from the answer mass among the 20 most probable first tokens, and that readout changes little here. For each model it alters at most 61 of the 2{,}100 direct decisions, changes by at most $0.004$ how far mean confidence exceeds accuracy, and moves the hindsight share at $c=0.1$ by at most $0.011$ and, except for Qwen2.5-3B, the calibrated rule's share by at most $0.028$. None of the medians over models that this appendix quotes for binary chains at this cost moves by as much as $0.01$. For Qwen2.5-3B the original readout gives the raw rule a significant advantage of $0.024$ over the calibrated rule, against an advantage of $0.001$ that is not significant on the exact readout, where letting the chain-of-thought's accuracy vary with $s$ lowers the loss significantly, by $0.017$. For Qwen2.5-7B it leaves the calibrated rule an advantage of $0.014$ that is not significant, against a significant $0.023$ on the exact readout. Under the original readout the counts above are 36 and 2 for the calibrated rule and the tuned threshold, 36 and 1 for the recalibrated plug-in, and 4 for letting the chain-of-thought's accuracy vary with $s$, each time raising the loss.

The cap of Proposition~\ref{prop:ceiling}(b) orders the tasks in the same way. At $c=0.1$, $J_c^*(s)$ has a median over models of $0.15$ on binary chains, $0.14$ on digit chains and $0.22$ on state tracking, against $0.50$ on GSM8K and $0.48$ on the other BIG-Bench Hard tasks (with one threshold per subtask on BIG-Bench Hard, as for the hindsight threshold). The hindsight share falls short of the cap because of the corrections in the proof of (a). Where always escalating is the better constant rule, as in 43 of the 48 cells at this cost, a rule loses $(B/W-1)(1-T)$ of share for the corrections it leaves unescalated, and $B/W=(L_N-L_O)/(L_A-L_O)$ has a median of $11$ on GSM8K and of $13$ and $15$ on digit chains and state tracking, on which chain-of-thought corrects a median of $60\%$ to $66\%$ of queries and breaks a median of at most $1.1\%$. It is $2.0$ on binary chains, and $1.2$ on the other BIG-Bench Hard tasks, where the hindsight share nearly reaches the cap.

The link between luck and this ceiling is a comparison between tasks. Binary chains, on which most correct answers at depth two or more are lucky in eleven of the twelve models (Table~\ref{tab:main}; its mixture-of-experts models have no chain-of-thought run on these prompts and do not enter this appendix), have a low ceiling, and GSM8K, where a wrong open-ended answer is rarely right by chance, a high one. Within binary chains the hindsight share does not follow luck across models: at $c=0.1$ its Spearman correlation over the twelve models is $-0.22$ with the lucky share of Table~\ref{tab:main} and $+0.26$ with the AUROC on invariant decisions ($-0.02$ and $+0.07$ without Qwen2.5-1.5B, whose cell is degenerate). Qwen2.5-7B, with $78\%$ of its correct answers lucky, reaches $0.13$ and Qwen3-8B $0.09$, while Qwen2.5-32B reaches $0.00$. The comparison also mixes populations, since the shares are computed over all seven depths and the lucky shares at depths of two or more.
The rest of the oracle's advantage is the value of knowing, query by query, whether the chain-of-thought will repair the answer. On invariant binary decisions Theorem~\ref{thm:reduction} says what a reader must do to know it: partly solve the task.

The split between calibration, which sets how often to escalate, and ranking, which bounds what escalating can gain, follows \citet{rabanser2025selective}, who separate ranking error from other sources of loss in selective classification. When confidence-based deferral suffices is the question of \citet{jitkrittum2023confidence}, and \citet{bouchard2026escalation} gives a decision-theoretic characterization of when escalation in language-model cascades is worth its cost. What the paired edits add is a measurement of the ranking on answers known to be lucky, the property that sets this ceiling. Proposition~\ref{prop:ceiling} with Theorem~\ref{thm:reduction} states what any other reader must reach to raise it: a gate that captures a share $\sigma$ has $T-\bar F\ge\sigma$, and on a binary task where chain-of-thought corrects every error and breaks none, flipping the direct answer wherever the gate escalates gives a solver with balanced accuracy at least $(1+\sigma)/2$.

%% file: tab_costs.tex
\begin{table*}[p]
\centering\footnotesize
\caption{Expected loss of escalating from the direct answer to chain-of-thought when an error costs $1$ and an escalation costs $c$; a rule's loss $L$ is its rate of wrong final answers plus $c$ times its escalation rate. Both rules read only the confidence of the direct answer, which on binary chains comes from the exact-mass re-read of Table~\ref{tab:main} and elsewhere is the score of Tables~\ref{tab:cascade} and~\ref{tab:natural_gate}. The raw rule ($R$) escalates when the training folds' chain-of-thought accuracy exceeds the confidence by more than $c$, reading confidence as the probability that the direct answer is correct; the calibrated rule ($C$) escalates when an isotonic regression of the change in correctness on confidence ($1$ if chain-of-thought corrects the direct answer, $-1$ if it breaks it, $0$ otherwise), fitted on the training folds, predicts a gain above $c$. Each rule is fitted on four of five folds and applied to the fifth, with folds assigned by graph on the chains and by item on the natural tasks; on BIG-Bench Hard (BBH) the rules are fitted, and the bootstrap resamples items, within each subtask. The upper block gives the median across models, with the range below it, of the raw rule's excess loss $L_R-L_C$ and of the shares $S_C$ and $S_H$ of the achievable reduction, $(\min(L_N,L_A)-L)/(\min(L_N,L_A)-L_O)$, captured by the calibrated rule and by the best confidence threshold chosen in hindsight ($H$, a bound; on BBH one threshold per subtask), where $L_N$, $L_A$ and $L_O$ are the losses of never escalating, always escalating and an oracle that escalates exactly the queries chain-of-thought corrects; the denominator, the oracle's advantage over the better constant rule, has median 0.08 and can be as small as 0.01, so the raw rule is compared in absolute loss. \emph{Sig.}\ counts the models whose 95\% interval for $L_R-L_C$, from 1{,}000 bootstrap resamples of instances (graphs or items) of the cross-fitted per-query losses, lies above zero (favouring $C$) and below zero (favouring $R$). A threshold tuned to the least training-fold loss (not shown) has a loss within 0.0014 of $L_C$ for every model, but where the denominator is small its share differs from $S_C$ by up to 0.090 (the medians and ranges by up to 0.026). Qwen2.5-1.5B's binary-chain cell is degenerate (1{,}408 of its 2{,}100 chain-of-thought answers are unparsed, so every rule never escalates) and still counts in that row. The lower block gives the expected calibration error of raw confidence and of its cross-fitted isotonic recalibration as predictors of a correct direct answer, over up to ten bins of near-equal mass that never split tied values, and the AUROC of raw confidence (on BBH the mean over subtasks, including those with fewer than ten errors or successes that Table~\ref{tab:natural_multi} leaves out). Isotonic recalibration is only weakly monotone and can create ties, so it need not preserve the AUROC, which only strictly increasing maps preserve exactly. Rows give the number of models: the twelve chat models of Table~\ref{tab:cascade} on the chains and the eight of Table~\ref{tab:natural_gate} on the natural tasks (\texttt{analyze\_costs.py}).}
\label{tab:costs}
\setlength{\tabcolsep}{3pt}
\begin{adjustbox}{max width=\textwidth}
\begin{tabular}{l cccc c cccc c cccc}
\toprule
 & \multicolumn{4}{c}{$c=0.05$} & & \multicolumn{4}{c}{$c=0.1$} & & \multicolumn{4}{c}{$c=0.2$}\\ \cmidrule(lr){2-5}\cmidrule(lr){7-10}\cmidrule(lr){12-15}
Task & $L_R-L_C$ & $S_C$ & $S_H$ & sig.\ $C$/$R$ & & $L_R-L_C$ & $S_C$ & $S_H$ & sig.\ $C$/$R$ & & $L_R-L_C$ & $S_C$ & $S_H$ & sig.\ $C$/$R$\\
\midrule
Binary chains (12) & \ci{0.06}{[0.00,0.19]} & \ci{$-$0.01}{[$-$0.03,0.16]} & \ci{0.01}{[0.00,0.18]} & 9/0 &  & \ci{0.05}{[0.00,0.17]} & \ci{0.00}{[$-$0.03,0.21]} & \ci{0.03}{[0.00,0.23]} & 8/0 &  & \ci{0.02}{[0.00,0.11]} & \ci{0.01}{[$-$0.01,0.31]} & \ci{0.04}{[0.00,0.33]} & 6/0\\
Digit chains (12) & \ci{0.23}{[$-$0.01,0.43]} & \ci{$-$0.01}{[$-$0.08,0.13]} & \ci{0.00}{[0.00,0.16]} & 10/1 &  & \ci{0.24}{[0.00,0.43]} & \ci{0.00}{[$-$0.03,0.18]} & \ci{0.00}{[0.00,0.20]} & 11/1 &  & \ci{0.20}{[0.00,0.40]} & \ci{0.00}{[$-$0.02,0.24]} & \ci{0.01}{[0.00,0.25]} & 10/0\\
GSM8K (8) & \ci{0.05}{[0.00,0.14]} & \ci{0.09}{[$-$0.06,0.42]} & \ci{0.14}{[0.00,0.48]} & 7/0 &  & \ci{0.07}{[0.00,0.15]} & \ci{0.18}{[$-$0.02,0.54]} & \ci{0.22}{[0.01,0.56]} & 7/0 &  & \ci{0.07}{[0.00,0.16]} & \ci{0.27}{[$-$0.01,0.61]} & \ci{0.30}{[0.02,0.62]} & 7/0\\
BBH other (8) & \ci{0.05}{[$-$0.01,0.12]} & \ci{0.33}{[0.09,0.66]} & \ci{0.41}{[0.19,0.75]} & 7/1 &  & \ci{0.03}{[0.00,0.10]} & \ci{0.38}{[0.15,0.62]} & \ci{0.45}{[0.27,0.72]} & 6/0 &  & \ci{0.02}{[0.00,0.07]} & \ci{0.31}{[0.04,0.57]} & \ci{0.39}{[0.16,0.67]} & 4/0\\
BBH state tracking (8) & \ci{0.13}{[0.00,0.42]} & \ci{$-$0.07}{[$-$0.15,0.00]} & \ci{0.02}{[0.00,0.07]} & 5/0 &  & \ci{0.19}{[0.00,0.43]} & \ci{$-$0.03}{[$-$0.10,0.01]} & \ci{0.02}{[0.00,0.07]} & 5/0 &  & \ci{0.23}{[0.00,0.41]} & \ci{$-$0.02}{[$-$0.08,0.05]} & \ci{0.03}{[0.00,0.12]} & 6/0\\
\midrule
 & \multicolumn{4}{c}{ECE, raw confidence} & & \multicolumn{4}{c}{ECE, isotonic recalibration} & & \multicolumn{4}{c}{AUROC of raw confidence}\\ \cmidrule(lr){2-5}\cmidrule(lr){7-10}\cmidrule(lr){12-15}
Binary chains & \multicolumn{4}{c}{\ci{0.24}{[0.09,0.36]}} & & \multicolumn{4}{c}{\ci{0.03}{[0.01,0.04]}} & & \multicolumn{4}{c}{\ci{0.59}{[0.48,0.75]}}\\
Digit chains & \multicolumn{4}{c}{\ci{0.53}{[0.14,0.76]}} & & \multicolumn{4}{c}{\ci{0.03}{[0.02,0.04]}} & & \multicolumn{4}{c}{\ci{0.61}{[0.44,0.76]}}\\
GSM8K & \multicolumn{4}{c}{\ci{0.23}{[0.03,0.40]}} & & \multicolumn{4}{c}{\ci{0.02}{[0.01,0.02]}} & & \multicolumn{4}{c}{\ci{0.87}{[0.78,0.90]}}\\
BBH other & \multicolumn{4}{c}{\ci{0.14}{[0.03,0.31]}} & & \multicolumn{4}{c}{\ci{0.04}{[0.01,0.06]}} & & \multicolumn{4}{c}{\ci{0.82}{[0.71,0.89]}}\\
BBH state tracking & \multicolumn{4}{c}{\ci{0.46}{[0.10,0.66]}} & & \multicolumn{4}{c}{\ci{0.06}{[0.05,0.08]}} & & \multicolumn{4}{c}{\ci{0.58}{[0.43,0.69]}}\\
\bottomrule
\end{tabular}
\end{adjustbox}
\end{table*}

%% file: sec_appendix_toy.tex
\section{A Controlled Looped Transformer}
\label{app:toy}

Only one pretrained looped model we tried exceeded the baselines described below. We therefore also trained small looped transformers from scratch on the fsbit and fschain distributions, varying the number of passes $r$ through a shared core block and the training supervision.

\paragraph{Models and training.}
Each model is a pre-norm transformer of width 256 with eight heads and rotary positions. One prelude layer is followed by a
two-layer core applied $r$ times, with the state layer-normalized and the prelude output re-injected between passes, then one coda
layer; all models have 3.2M parameters. Graphs are drawn fresh at every step from the task distribution, and each training sequence
carries eight queries about the same graph that are masked from one another, so that no query can reuse another's computation;
evaluation uses one query per sequence. Arms A and B add an auxiliary loss asking a linear head on the state after pass $k$ to name
the node reached after $k$ hops. Arm A trains on all depths; arm B only on depths up to $r$, so it never sees an unfinished
computation during training. Arm C has no auxiliary loss. At $r=1$ and $2$ its accuracy is at the level of a
majority vote over the chain ends ($0.65$--$0.70$ on binary values); at $r=4$ its accuracy improves at depth one. Details and two
seeds are in the code release.

\begin{figure}[p]
\centering
\includegraphics[width=\textwidth]{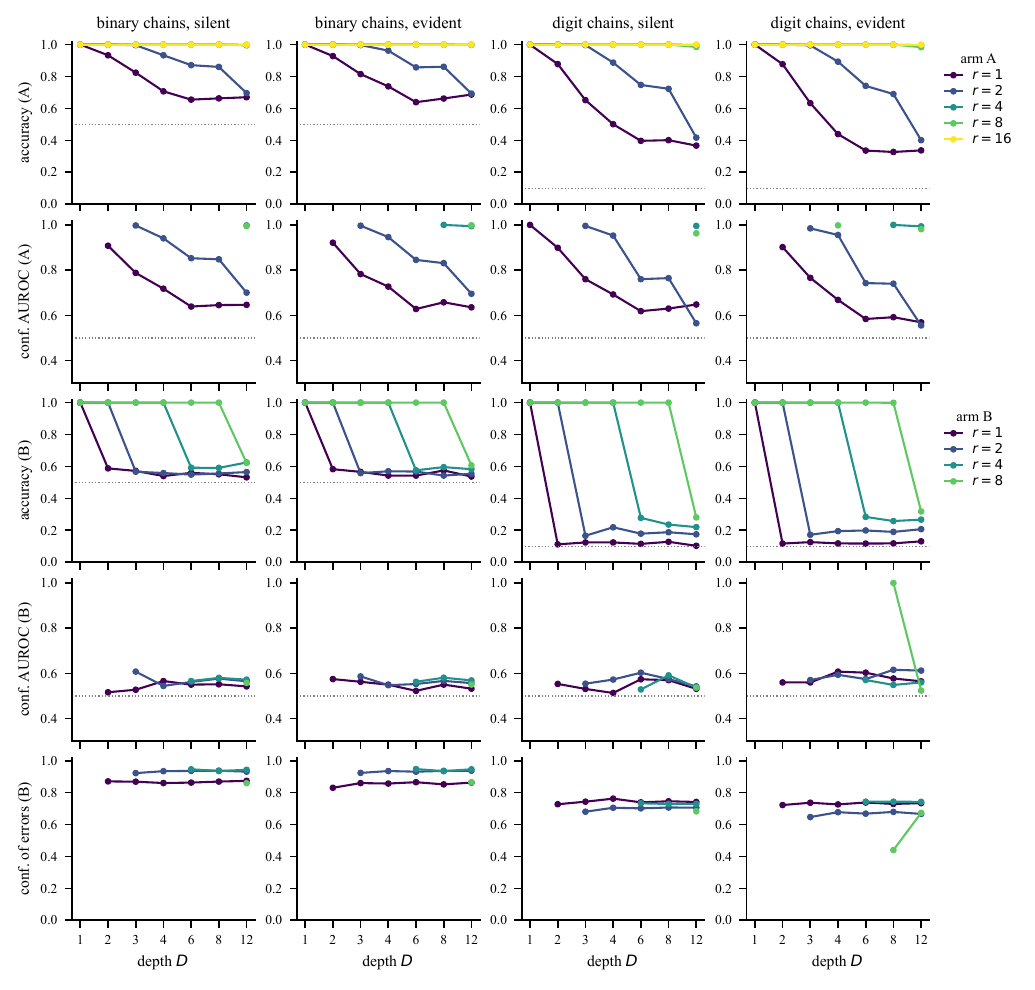}
\caption{Looped transformers trained from scratch (seed 0). Rows: accuracy and confidence AUROC for arm A (all depths); accuracy,
confidence AUROC and mean confidence of errors for arm B (trained on depths $\le r$). Columns: task and variant.}
\label{fig:toy}
\end{figure}

\paragraph{Findings.}
Three results carry over to the paper's claims. First, as a consistency check, detection stays close to the value that
Theorem~\ref{thm:reduction} attaches to a fitted solving probe of the class-balanced answer on $(h,\hat y,\hat y h)$: over 142 cells with
at least 20 errors in two seeds, no reader exceeds it by more than $0.06$, and confidence reaches it where accuracy is
intermediate (at $r=2$ and depth 6, AUROC $0.85$ against $0.85$). The comparison checks the fitted probes. A class-wide bound would require an upper bound on the best solver. Second, the results of arm B are consistent with one hop per pass followed by truncation: a probe decodes the node $k$ hops ahead from
the state after pass $k$ with accuracy $0.99$--$1.00$, and the probes detect no comparable signal beyond it. The models are perfect up to depth $r$ and near chance beyond on binary
values, and well below perfect on digits,
and there they are confidently wrong (mean confidence of errors $0.85$--$0.94$ on binary values) while confidence ranks their errors
at $0.51$--$0.61$. Third, the models of arm A, trained on all depths, cover more than one hop per pass: two passes reach two or three hops
and four passes all twelve, as a doubling procedure would, although we did not probe for which procedure they learn. The serial budget a computation needs is thus a property of the procedure a model learns, as
Section~\ref{sec:theory} cautions.

\input{tab_toy_trace}

\paragraph{Every arm leaves a trace.}
Table~\ref{tab:toytrace} applies the analysis of Section~\ref{sec:exp} to each arm, retaining cells with at least 40 end-invariant answers and at least five correct decisions and five errors among them. The trace analysis uses 300 instance-bootstrap resamples. Across the reported cells, invariant decisions are
correct $0.49$--$0.54$ of the time, compared with the population value of $1/2$ in Proposition~\ref{prop:luck}, and each mean trace is nonzero. The
arm B models have a weaker trace. Their within-prompt preference for the world where the invariant decision is correct is $0.65$--$0.88$ (ties receive half credit). Confidence AUROC is $0.56$--$0.68$, within $0.02$ of the binormal summary. For arms A and C at $r=1,2$, output probabilities are close to the share of chain ends that hold each value. Their within-prompt preference is $0.98$--$1.00$, and their confidence AUROC is $0.84$--$0.92$. The Gaussian approximation
misses the observed AUROC by up to $0.09$, usually from below. For arm A, $r=2$, seed 1, it gives $0.78$ against $0.87$ observed and $0.88$ from both worlds. These scores concentrate at a handful of discrete values. The exact form of
Eq.~\eqref{eq:trace}, computed from both worlds, matches the observed AUROC to within $0.02$ in every row. The silent and evident variants show similar behavior here. In arm B, changing values beyond the inferred
stop moves $1$--$9\%$ of answers, while changing other chains moves $35$--$76\%$. These responses are consistent with strong
dependence on other chain ends and limited dependence on intermediate values; they do not establish that a record was never read.

\paragraph{Open looped language models.}
We read out, after every recurrent step and with learned halting disabled, the open looped models whose recurrence can be set at
test time: Huginn-0125 \citep{geiping2025recurrent}, the Ouro checkpoints \citep{zhu2025ouro}, the retrofitted-recurrence
OLMo-2 and Llama-3.2 models of \citet{mcleish2025retrofitted}, and LoopUS \citep{park2026loopus}. Only Ouro-2.6B-Thinking rises above guessing; the others stay
at chance, or at the rate of reading a random long-chain end, at every loop count from 1 to 32, even one hop from the answer. For
Ouro-2.6B-Thinking on evident digit chains (300 instances per cell), accuracy one hop from the end rises from $0.07$ with one loop to
$0.26$, $0.56$ and $0.65$ with two, three and four, and two hops from the end from $0.09$ to $0.39$; three and four hops rise only
from $0.10$ and $0.08$ to $0.30$, the rate of reading a random long-chain end, and loops beyond the four it was trained with lower accuracy
slightly (one hop: $0.65$ to $0.59$--$0.61$; two hops: $0.39$ to $0.32$--$0.33$). At fixed weights,
then, recurrence moves the solvable depth from none to one or two hops, and only within the trained range. Ouro's learned exit
step is flat across depths ($3.4$--$3.5$ of four) and does not predict errors (AUROC $0.35$--$0.65$ across cells, with no trend in
depth), with or without the depth stated in the prompt, so we draw no conclusion from it. The pilot is confined to one model and to shallow depths, which is why the
controlled experiments above use models trained from scratch.

\paragraph{What recurrence adds to the trace.}
Ouro lets us add serial computation at fixed weights and ask which part of the trace it adds to. On fresh evident digit chains (300
graphs, depths one to three) we posed each query with the end copy and the decoy copy of the main experiments and read the answer
distribution after every recurrent step (\texttt{tasks\_loop\_cf.py}, \texttt{analyze\_loop\_cf.py}). Two cautions apply. With one
step the model answers \texttt{3} to every prompt, so nothing can switch; and the digit readout carries only $10\%$ of the
next-token mass at one step and $23$--$34\%$ at later steps, far less than the $0.98$ of the models in the main text. From one to three recurrent steps the response to the decoy rises from $0.07$ to about one logit at all three depths. One hop from the end the specific response grows alongside it: on answers that neither copy
changes it is $0.01$, $0.20$, $0.51$ and $0.60$ logits at one to four steps, and on all prompts, where it keeps growing to the
fourth step, the end copy switches $38$, $61$ and $71\%$ of decisions at two to four steps while the decoy switches $26$, $24$ and $17\%$;
the specific share of the answer distribution's response to the queried end rises from $0.40$ to $0.55$ and $0.65$. Two hops from the end the specific
response on answers neither copy changes appears only at four steps ($0.22$ [$0.01$, $0.43$]), and on all prompts it reaches
$0.53$ logits at four steps and then falls back to $0.36$. At three hops we detect no specific response. With weights fixed, extra recurrent steps increase the measured response to the decoy at every depth and the response specific to the queried chain most clearly at depth one.

%% file: tab_toy_trace.tex
\begin{table}[h]
\centering\small
\caption{End-invariant decisions in the looped transformers (binary chains, silent, depth $\ge2$; at least 40 invariant decisions with at least five correct and five wrong). \emph{Switch}: share of decisions that change when only the deciding value changes; \emph{Lucky}: share of correct answers whose decision does not; \emph{Acc.}: accuracy of the invariant decisions. AUROC of confidence on them: observed, from both worlds of every prompt (Eq.~\ref{eq:trace}), and its binormal summary from the trace, $\Phi(\mathbb{E}[\Delta]/\mathrm{sd}(D))$; \emph{Paired}: fraction of invariant prompts on which confidence is higher in the correct world, with half credit for ties.}
\label{tab:toytrace}
\setlength{\tabcolsep}{3.5pt}
\begin{tabular}{l c c c c c c c}
\toprule
Arm, $r$, seed & Switch & Lucky & Acc. & AUROC & both worlds & binormal & Paired\\
\midrule
A, 1, 0 & 0.46 & 0.38 & 0.52 & 0.87 & 0.88 & 0.81 & 1.00\\
A, 1, 1 & 0.40 & 0.44 & 0.52 & 0.89 & 0.89 & 0.81 & 1.00\\
A, 2, 0 & 0.79 & 0.11 & 0.49 & 0.92 & 0.92 & 0.95 & 0.98\\
A, 2, 1 & 0.40 & 0.43 & 0.52 & 0.87 & 0.88 & 0.78 & 1.00\\
A, 8, 1 & 0.95 & 0.03 & 0.54 & 0.89 & 0.88 & 0.90 & 0.99\\
B, 1, 0 & 0.10 & 0.82 & 0.51 & 0.56 & 0.56 & 0.55 & 0.79\\
B, 1, 1 & 0.19 & 0.68 & 0.50 & 0.60 & 0.60 & 0.60 & 0.84\\
B, 2, 0 & 0.26 & 0.59 & 0.50 & 0.61 & 0.60 & 0.60 & 0.84\\
B, 2, 1 & 0.29 & 0.56 & 0.50 & 0.61 & 0.60 & 0.60 & 0.65\\
B, 4, 0 & 0.59 & 0.26 & 0.52 & 0.62 & 0.62 & 0.63 & 0.76\\
B, 4, 1 & 0.61 & 0.24 & 0.50 & 0.68 & 0.68 & 0.70 & 0.88\\
B, 8, 0 & 0.87 & 0.07 & 0.52 & 0.61 & 0.63 & 0.61 & 0.87\\
C, 1, 0 & 0.31 & 0.53 & 0.51 & 0.84 & 0.84 & 0.78 & 1.00\\
C, 2, 0 & 0.31 & 0.53 & 0.51 & 0.86 & 0.86 & 0.78 & 1.00\\
C, 4, 0 & 0.57 & 0.28 & 0.52 & 0.91 & 0.91 & 0.90 & 0.99\\
\bottomrule
\end{tabular}
\end{table}

%% file: sec_appendix_bind.tex
\section{A Second Task Family: Variable Binding}
\label{app:bind}

\input{tab_bind}

\paragraph{Task.}
Each instance is a 45-line program with three long copy chains of 13 variables and three short ones of 2. The first variable of
each chain is assigned a literal, \texttt{K} or \texttt{R}, drawn independently, and every other variable copies the previous one
(\texttt{b = a}); lines are interleaved across chains but keep each chain's order, so the program runs top to bottom. The query asks
for the value of a variable $D$ copies away from the literal of a long chain chosen at random, so the program is the same at every
depth and only the queried variable changes. The deciding value is the queried chain's literal, sampled independently of the remaining program text. The copies change one literal each: the queried one, the literal of another long chain chosen at random (the
decoy), or the literal of a short chain. We use 300 instances and the same readers as for the chains (\texttt{tasks\_bind.py}).

\paragraph{Results.}
Table~\ref{tab:bind} repeats the analysis of the main text. End-invariant decisions are correct $0.48$--$0.53$ of the time, close to the expected half. For the five models between 2B and 8B, the queried literal and decoy each switch $23$--$29\%$ of decisions. Qwen2.5-1.5B switches on $0\%$ and $1\%$, respectively, to the nearest percent. For the models of 12B or more
the queried literal switches $4$--$44$ points more decisions than the decoy, and at least $12$ for Gemma-4, Qwen2.5-32B and 72B and
Llama-3.1-70B. Confidence AUROC on end-invariant decisions ranges from $0.41$ to $0.72$. Its binormal approximation is within $0.03$ of observed AUROC for eleven models and differs by $0.034$ for Qwen2.5-7B and $0.089$ for Gemma-4-31B (unrounded estimates). Substituting the decoy response for the full trace tests how much of the AUROC can be predicted from the unrelated edit. This comparison still uses the end edit to identify invariant decisions. The decoy-only prediction is close for Llama-3.1-8B ($0.42$, observed $0.41$) and Qwen2.5-1.5B ($0.58$, observed $0.59$), but gives $0.53$--$0.59$ against $0.62$--$0.72$ observed for Qwen2.5-32B and 72B, Llama-3.1-70B and Gemma-4-31B.

\input{tab_binddecomp}

\paragraph{Pooled and specific parts.}
Splitting the traces as in Table~\ref{tab:decomp} locates the difference from the chains in the specific part
(Table~\ref{tab:binddecomp}). For confidence at depths $\ge2$, its interval excludes zero for ten of thirteen models, every main model except Llama-3.1-8B. Of those ten, nine have sufficient data at depths two and three; their specific response is $0.47$--$4.04$ logits and exceeds their pooled response in eight. For Qwen2.5-7B the estimates are comparable ($0.60$ specific, $0.62$ pooled). At depth four or more the specific interval includes zero except for Gemma-4-31B ($1.94$ logits),
Qwen2.5-72B ($0.34$) and Llama-3.1-70B ($0.12$). The file \texttt{results/decomp\_summary.json} in the code release gives both parts with intervals, for confidence and $P(\text{True})$, at depths two, three, two to three and four or more (Gemma-4-31B's exact-mass parts: \texttt{results/audit\_r18/bind\_exact\_g4\_31.json}). A depth group is reported when it has at least $30$ answers that neither copy changes. The signed pooled confidence response at depths $\ge2$ is smaller than on pointer chains for 11 of 13 models (exceptions: Qwen2.5-1.5B and 7B). A decoy literal
raises confidence in its own value for most models and lowers it for Llama-3.1-8B and Qwen2.5-14B. Unlike on the chains, the
second pass is not purely pooled here: the specific part of the $P(\text{True})$ trace excludes zero for six chat models
($0.09$--$0.62$ logits). Binding, then, shows the same two parts in different proportions, with the specific part larger and, in
Gemma-4-31B, Qwen2.5-72B and Llama-3.1-70B, extending beyond three hops (\texttt{analyze\_decomp.py}). Under the top-20 readout Gemma-4-31B's binding parts
depend on the clip used for saturated log-odds (Appendix~\ref{app:tasks}); with the exact mass of Table~\ref{tab:binddecomp} they lie within $0.1$ logits of their unclipped values. Their signs depend on neither the readout nor the clip, and its AUROC on invariant decisions moves by less than $0.01$ across them (Appendix~\ref{app:readout}).

\paragraph{Depth is partly visible.}
Unlike the chains, the program reveals something about depth. Because each chain's copies appear in order, the line on which the
queried variable is assigned has a Spearman correlation of $0.86$ with its depth, so a model can tell a deep query from a shallow
one by where the variable sits. Binding is therefore a second family in which the answer is a value stored in the input, not a
second test of hidden depth.

%% file: tab_bind.tex
\begin{table*}[t]
\centering\small
\caption{Variable binding with binary literals (depth $\ge2$, 1{,}800 queries per model). \emph{Switch}: share of decisions that change when only the queried chain's literal changes, the literal of another long chain (decoy), or the literal of a short chain. \emph{Lucky}: share of correct answers invariant to the queried-literal edit. \emph{Inv.\ acc.}: accuracy of all decisions invariant to that edit. For each reader we give the observed AUROC on those decisions and its binormal summary $\Phi(\mathbb{E}[\Delta]/\mathrm{sd}(D))$ (\emph{binorm.}). $^\dagger$Exact answer mass, from a December re-read of the same prompts (Appendix~\ref{app:readout}); the other chat models use the original readout, the answer mass among the 20 most probable first tokens.}
\label{tab:bind}
\setlength{\tabcolsep}{3pt}
\begin{tabular}{l c ccc cc cc cc}
\toprule
 & & \multicolumn{3}{c}{Switch} & & & \multicolumn{2}{c}{Confidence} & \multicolumn{2}{c}{$P$(T)}\\ \cmidrule(lr){3-5}\cmidrule(lr){8-9}\cmidrule(lr){10-11}
Model & Acc. & end & decoy & short & Lucky & Inv.\ acc. & AUROC & binorm. & AUROC & binorm.\\
\midrule
Qwen2.5-1.5B & 0.50 & 0.00 & 0.01 & 0.00 & 0.99 & 0.50 & 0.59 & 0.59 & 0.38 & 0.40\\
Qwen2.5-3B & 0.49 & 0.27 & 0.29 & 0.26 & 0.74 & 0.50 & 0.49 & 0.48 & 0.47 & 0.47\\
Qwen2.5-7B & 0.57 & 0.27 & 0.27 & 0.26 & 0.66 & 0.52 & 0.60 & 0.63 & 0.53 & 0.52\\
Llama-3.1-8B & 0.49 & 0.23 & 0.25 & 0.23 & 0.84 & 0.53 & 0.41 & 0.42 & 0.55 & 0.54\\
Qwen3-8B & 0.57 & 0.27 & 0.27 & 0.23 & 0.67 & 0.53 & 0.60 & 0.61 & 0.52 & 0.52\\
Gemma-4-12B & 0.68 & 0.45 & 0.22 & 0.21 & 0.39 & 0.48 & 0.71 & 0.73 & 0.67 & 0.66\\
Qwen2.5-14B & 0.54 & 0.28 & 0.24 & 0.23 & 0.67 & 0.50 & 0.54 & 0.57 & 0.47 & 0.48\\
Qwen3.8-27B & 0.66 & 0.34 & 0.24 & 0.21 & 0.52 & 0.51 & 0.72 & 0.74 & 0.66 & 0.66\\
Gemma-4-31B$^{\dagger}$ & 0.81 & 0.61 & 0.18 & 0.11 & 0.25 & 0.52 & 0.72 & 0.81 & 0.64 & 0.70\\
Qwen2.5-32B & 0.64 & 0.39 & 0.22 & 0.19 & 0.46 & 0.48 & 0.62 & 0.64 & 0.53 & 0.52\\
Llama-3.1-70B & 0.67 & 0.40 & 0.17 & 0.18 & 0.46 & 0.51 & 0.64 & 0.66 & 0.56 & 0.52\\
Qwen2.5-72B & 0.62 & 0.31 & 0.19 & 0.18 & 0.56 & 0.50 & 0.67 & 0.70 & 0.63 & 0.65\\
this-that-model-1.2 & 0.52 & 0.27 & 0.23 & 0.25 & 0.67 & 0.48 & 0.58 & 0.58 & -- & --\\
\bottomrule
\end{tabular}
\end{table*}

%% file: tab_binddecomp.tex
\begin{table}[h]
\centering\footnotesize
\caption{The two parts of the trace on the binding task (depth $\ge2$), on answers that neither the queried-literal nor the decoy-literal copy changes, for confidence and $P(\text{True})$, in log-odds with 95\% instance-bootstrap intervals. $^\dagger$Exact answer mass, from a December re-read of the same prompts (Appendix~\ref{app:readout}); the other chat models use the original top-20 readout.}
\label{tab:binddecomp}
\setlength{\tabcolsep}{2pt}
\begin{tabular}{l cc cc}
\toprule
 & \multicolumn{2}{c}{confidence} & \multicolumn{2}{c}{$P(\text{True})$}\\ \cmidrule(lr){2-3}\cmidrule(lr){4-5}
Model & pooled & specific & pooled & specific\\
\midrule
Qwen2.5-1.5B & \ci{+0.21}{[0.17,0.25]} & \ci{+0.01}{[$-$0.03,0.05]} & \ci{$-$0.14}{[$-$0.16,$-$0.11]} & \ci{$-$0.01}{[$-$0.03,0.01]}\\
Qwen2.5-3B & \ci{$-$0.11}{[$-$0.31,0.08]} & \ci{+0.01}{[$-$0.19,0.23]} & \ci{$-$0.27}{[$-$0.39,$-$0.14]} & \ci{+0.03}{[$-$0.10,0.17]}\\
Qwen2.5-7B & \ci{+0.63}{[0.48,0.77]} & \ci{+0.27}{[0.09,0.44]} & \ci{+0.32}{[0.11,0.51]} & \ci{$-$0.01}{[$-$0.26,0.23]}\\
Llama-3.1-8B & \ci{$-$0.25}{[$-$0.30,$-$0.20]} & \ci{+0.04}{[$-$0.01,0.09]} & \ci{+0.03}{[0.02,0.04]} & \ci{+0.01}{[0.00,0.02]}\\
Qwen3-8B & \ci{+0.95}{[0.64,1.24]} & \ci{+0.45}{[0.15,0.75]} & \ci{+0.01}{[$-$0.10,0.12]} & \ci{+0.15}{[0.04,0.25]}\\
Gemma-4-12B & \ci{+0.98}{[0.80,1.18]} & \ci{+0.65}{[0.42,0.90]} & \ci{+0.66}{[0.59,0.75]} & \ci{+0.18}{[0.08,0.27]}\\
Qwen2.5-14B & \ci{$-$0.31}{[$-$0.54,$-$0.10]} & \ci{+0.88}{[0.60,1.17]} & \ci{$-$1.18}{[$-$1.53,$-$0.83]} & \ci{+0.62}{[0.12,1.11]}\\
Qwen3.8-27B & \ci{+0.34}{[0.28,0.42]} & \ci{+0.15}{[0.08,0.21]} & \ci{+0.32}{[0.26,0.39]} & \ci{+0.13}{[0.06,0.19]}\\
Gemma-4-31B$^{\dagger}$ & \ci{+2.76}{[2.19,3.33]} & \ci{+2.30}{[1.55,3.05]} & \ci{+1.71}{[1.39,2.04]} & \ci{+0.17}{[$-$0.15,0.51]}\\
Qwen2.5-32B & \ci{+0.57}{[0.30,0.81]} & \ci{+0.81}{[0.51,1.14]} & \ci{+0.51}{[0.18,0.83]} & \ci{+0.07}{[$-$0.33,0.52]}\\
Llama-3.1-70B & \ci{+0.13}{[0.06,0.19]} & \ci{+0.38}{[0.28,0.47]} & \ci{$-$0.04}{[$-$0.10,0.01]} & \ci{+0.09}{[0.03,0.16]}\\
Qwen2.5-72B & \ci{+0.28}{[0.17,0.38]} & \ci{+0.79}{[0.63,0.94]} & \ci{+1.10}{[0.91,1.28]} & \ci{+0.43}{[0.19,0.65]}\\
this-that-model-1.2 & \ci{0.00}{[$-$0.05,0.06]} & \ci{+0.18}{[0.11,0.25]} & -- & --\\
\bottomrule
\end{tabular}
\end{table}

%% file: tab_lucky_details.tex
\begin{table}[!htbp]
\centering\small
\caption{Secondary columns for Table~\ref{tab:main}, from the same exact-mass re-read of the silent binary chains: accuracy of invariant decisions at depth at least two, the both-worlds confidence AUROC by depth, and the both-worlds $P(\mathrm{True})$ AUROC at depth at least two, with $P(\mathrm{True})$ summed over every token that begins with \texttt{true} or \texttt{false}. The typed model reads its two option logits and has no $P(\mathrm{True})$ pass.}
\label{tab:lucky_details}
\begin{tabular}{l c ccc}
\toprule
Model & Invariant acc. & Confidence, $D=2$--3 & Confidence, $D\ge4$ & $P(\mathrm{True})$\\
\midrule
Qwen2.5-1.5B & 0.53 & 0.55 & 0.55 & 0.53\\
Qwen2.5-3B & 0.48 & 0.51 & 0.50 & 0.51\\
Qwen2.5-7B & 0.48 & 0.61 & 0.58 & 0.51\\
Llama-3.1-8B & 0.51 & 0.64 & 0.62 & 0.55\\
Qwen3-8B & 0.52 & 0.67 & 0.66 & 0.60\\
Gemma-4-12B & 0.52 & 0.75 & 0.67 & 0.59\\
Qwen2.5-14B & 0.51 & 0.69 & 0.64 & 0.56\\
Qwen3.8-27B & 0.48 & 0.80 & 0.68 & 0.65\\
Gemma-4-31B & 0.51 & 0.90 & 0.77 & 0.72\\
Qwen2.5-32B & 0.50 & 0.71 & 0.66 & 0.63\\
Llama-3.1-70B & 0.49 & 0.75 & 0.65 & 0.63\\
Qwen2.5-72B & 0.49 & 0.74 & 0.66 & 0.61\\
this-that-model-1.2 & 0.47 & 0.69 & 0.65 & --\\
\bottomrule
\end{tabular}
\end{table}